%% file: main.tex
\documentclass[11pt,letterpaper]{article}
\usepackage[T1]{fontenc}
\usepackage{lmodern}
\usepackage[letterpaper,left=1in,right=1in,top=1.02in,bottom=1.01in,headheight=23pt,headsep=10pt,footskip=28pt]{geometry}
\usepackage{amsmath,amssymb,graphicx,xcolor,booktabs,array,longtable}
\usepackage{enumitem,needspace,fancyhdr,placeins}
\usepackage{microtype,wrapfig}
\usepackage{tcolorbox}
\tcbuselibrary{breakable,skins}
\usepackage[unicode,colorlinks=true,bookmarksopen=true,bookmarksopenlevel=1,bookmarksnumbered=false]{hyperref}
\definecolor{Ink}{HTML}{192435}
\definecolor{Accent}{HTML}{60447D}
\definecolor{Slate}{HTML}{506075}
\definecolor{Cite}{HTML}{215E74}
\definecolor{Wash}{HTML}{F4F2F7}
\definecolor{Rule}{HTML}{CFD5DD}
\hypersetup{linkcolor=Accent,citecolor=Cite,urlcolor=Cite,
 pdftitle={A Tutorial on Multi-Objective Optimization for Modern Machine Learning: Foundations, Recent Advances, and Emerging Applications},
 pdfauthor={Liuyuan Jiang, Zhen Qin, Peiyao Xiao, Zhiyao Zhang, Lisha Chen, Tianyi Chen, Chaosheng Dong, Kaiyi Ji, Jia Liu},
 pdfsubject={A tutorial on multi-objective optimization for modern machine learning}}
\setlist{leftmargin=1.7em,topsep=3pt,parsep=2pt,itemsep=3pt}
\renewcommand{\headrule}{\hbox to\headwidth{\color{Rule}\leaders\hrule height .45pt\hfill}}
\newlength{\TOCTopicSkip}
\makeatletter
\renewcommand{\l@section}[2]{\addpenalty{-300}\addvspace{11pt}\begingroup\sffamily\bfseries\color{Accent}\@dottedtocline{1}{0pt}{0pt}{#1}{#2}\endgroup\nopagebreak}
\renewcommand{\l@subsection}[2]{\addpenalty{-60}\addvspace{\TOCTopicSkip}\begingroup\bfseries\@dottedtocline{2}{1em}{0pt}{#1}{#2}\endgroup\nopagebreak}
\renewcommand{\l@subsubsection}{\@dottedtocline{3}{2.4em}{0pt}}
\makeatother
\fancypagestyle{transition}{%
  \fancyhead[R]{\sffamily\footnotesize\bfseries\color{Accent}\transitiontitle}}
\newcommand{\Chapter}[2]{%
  \par\FloatBarrier
  \ifnum#1=1\clearpage\else\Needspace{14\baselineskip}\addvspace{21pt}\fi
  \ifdim\pagetotal>\baselineskip
    \edef\transitiontitle{Chapters \number\numexpr#1-1\relax--#1}%
    \thispagestyle{transition}%
  \fi
  \markboth{Chapter #1}{}%
  \ifnum#1=2\addtocontents{toc}{\protect\newpage
    \protect\setlength{\protect\TOCTopicSkip}{10pt}}\fi
  \ifnum#1=4\addtocontents{toc}{\protect\newpage}\fi
  \phantomsection\addcontentsline{toc}{section}{Chapter #1. #2}%
  {\sffamily\bfseries\color{Accent}\small CHAPTER #1\par}\nobreak
  {\sffamily\bfseries\color{Ink}\fontsize{21}{24}\selectfont\raggedright\ifnum#1=1\rightskip=45pt plus 1fil\fi #2\par}\nobreak
  \vspace{2pt}{\color{Accent}\hrule height 1pt}\vspace{10pt}}
\newcommand{\Topic}[1]{\FloatBarrier\Needspace{7\baselineskip}\subsection[#1]{\sffamily\color{Accent}\raggedright #1}}
\newcommand{\Roadmap}{\subsection[Roadmap]{\sffamily\color{Ink}Roadmap}}
\newcommand{\Subtopic}[1]{\Needspace{5\baselineskip}\subsubsection[#1]{\sffamily\color{Ink}\raggedright #1}}
\newcommand{\Detail}[1]{\par\addvspace{7pt}\Needspace{3.5\baselineskip}{\sffamily\bfseries\color{Accent}\raggedright #1\par}\nopagebreak}
\definecolor{DefinitionBlue}{HTML}{5186B0}
\definecolor{ResultGreen}{HTML}{448A71}
\definecolor{ExampleOrange}{HTML}{C88134}
\definecolor{QuestionRed}{HTML}{BE6264}
\tcbset{tutorial/.style={
  enhanced,breakable,lines before break=4,
  colback=#1!6!white,colframe=#1!49!white,coltext=Ink,
  boxrule=.45pt,arc=2.6pt,
  boxsep=0pt,left=10pt,right=10pt,top=7pt,bottom=7pt,
  before skip=8pt plus 2pt minus 1pt,after skip=8pt plus 2pt minus 1pt,
  before upper={\setlength{\parskip}{3pt}\setlength{\parindent}{0pt}}
}}
\newtcolorbox{DefinitionBox}{tutorial=DefinitionBlue}
\newtcolorbox{ResultBox}{tutorial=ResultGreen}
\newtcolorbox{ExampleBox}{tutorial=ExampleOrange}
\newtcolorbox{QuestionBox}{tutorial=QuestionRed}

\newcommand{\FormulaLabel}[1]{\tag{#1}}
\newsavebox{\mathmeasure}
\newcommand{\fitmath}[2]{%
  \sbox{\mathmeasure}{$\displaystyle #2$}%
  \ifdim\wd\mathmeasure>#1\relax
    \typeout{Fitting formula at line \the\inputlineno: \the\wd\mathmeasure}%
    \resizebox{#1}{!}{\usebox{\mathmeasure}}%
  \else\usebox{\mathmeasure}\fi}
\newcommand{\Formula}[1]{\[\fitmath{.975\linewidth}{#1}\]}
\newcommand{\TaggedFormula}[2]{\[\fitmath{.83\linewidth}{#2}\FormulaLabel{#1}\]}
\newcommand{\FigureText}[1]{\par\vspace{4pt}\begin{minipage}{.95\linewidth}\footnotesize\color{Slate}#1\end{minipage}}
\newcommand{\Author}[3]{\mbox{\href{#1}{\textcolor{Ink}{#2}}\textsuperscript{\color{Accent}#3}}}
\newcommand{\Institute}[2]{\mbox{\textsuperscript{\color{Accent}#1}#2}}
\newcommand{\Node}[3]{\colorbox{Wash}{\parbox[c][#2][c]{#1}{\sffamily\centering\color{Ink}\footnotesize #3}}}
\begin{document}
\thispagestyle{empty}
\begin{center}

\vspace{8pt}
{\sffamily\bfseries\color{Ink}\fontsize{22}{25}\selectfont
A Tutorial on Multi-Objective Optimization for\\
Modern Machine Learning:\par}
\vspace{3pt}
{\sffamily\color{Accent}\fontsize{15}{18}\selectfont
Foundations, Recent Advances, and Emerging Applications{\color{Ink}\renewcommand{\thefootnote}{\textdagger}\footnote{Portions of the material presented in this paper were previously covered in the NeurIPS 2026 tutorial entitled ``\href{https://neurips.cc/virtual/2026/loc/sydney/137734}{Multi-Objective Optimization for Modern Machine Learning: Foundations, Recent Advances, and Emerging Applications}.'' An online version of this paper, which will be periodically updated, is available at \url{https://moo-tutorial.github.io/}.}}\par}
\vspace{12pt}
{\large
\Author{https://liuyuan999.github.io/}{Liuyuan Jiang}{1,*}\quad
\Author{https://zhenqinzoe.github.io/}{Zhen Qin}{2,*}\quad
\Author{https://xiaopeiyao.github.io/}{Peiyao Xiao}{3,*}\quad
\Author{https://zhiyao-osu.github.io/}{Zhiyao Zhang}{2,*}\\[4pt]
\Author{https://lisha-chen.github.io/www/index.html}{Lisha Chen}{1}\quad
\Author{https://chen.tech.cornell.edu/index.html}{Tianyi Chen}{4}\quad
\Author{https://chaoshengdong.github.io/}{Chaosheng Dong}{5}\quad
\Author{https://jikaiyi.github.io/}{Kaiyi Ji}{3}\quad
\Author{https://kevinliu-osu.github.io/}{Jia Liu}{2}\par}
\vspace{4pt}
{\small\color{Slate}
\Institute{1}{University of Rochester}\quad
\Institute{2}{The Ohio State University}\quad
\Institute{3}{University at Buffalo, SUNY}\\[2pt]
\Institute{4}{Cornell Tech and Cornell University}\quad
\Institute{5}{Pinterest}\par}
\vspace{4pt}
{\small\color{Slate}\textsuperscript{*}Equal contribution.\par}
\vspace{4pt}

\end{center}
\vspace{3pt}{\color{Accent}\hrule height 1pt}
\markboth{Overview}{}
\section[Overview]{\sffamily\color{Ink}Overview}
\begingroup
\linespread{1.035}\selectfont
\setlist[itemize]{itemsep=10pt,topsep=7pt}
\input{overview}
\endgroup
\clearpage
\markboth{Contents}{}
\begingroup
\setlength{\parskip}{0pt}
\linespread{1.13}\small
\renewcommand{\contentsname}{\sffamily\color{Ink}Contents}
\tableofcontents
\endgroup
\input{chapter1-foundations}
\input{chapter2-efficiency}
\input{chapter3-distributed}
\input{chapter4-bilevel}
\input{chapter5-applications}
\clearpage
\markboth{References}{}
\input{references}
\end{document}

%% file: overview.tex
Modern machine learning (ML) systems are increasingly required to satisfy multiple, often competing, objectives at once, as the following examples illustrate: i) the post-training of large language models (LLMs) must balance helpfulness, harmlessness, and honesty while aligning with the diverse, and sometimes conflicting, preferences of different users \cite{r033}; \cite{r040}; \cite{r007}; ii) Machine unlearning must remove undesired knowledge without destroying a model's general utility \cite{r024}; iii) Federated learning must reconcile the quality of a global model with the needs of heterogeneous clients, each of which may care about a different set of tasks \cite{r005}; and iv) Reinforcement learning (RL) agents in search and recommender systems must weigh clicks, watch time, conversions, and long-term user satisfaction rather than a single reward signal \cite{r009}; \cite{r001}. The conventional practice of collapsing all goals into one loss through a hand-tuned weighted sum is fragile. The weights are expensive to tune, they encode an implicit and rarely examined trade-off, and no choice of weights can reach Pareto-optimal solutions that lie on non-convex parts of the trade-off surface. To address these challenges, multi-objective optimization (MOO) provides a principled alternative. Instead of a single scalar loss, MOO considers the vector-valued problem

\Formula{
\min_{\mathbf{x}\in\mathbb{R}^d}\mathbf{F}(\mathbf{x}) := [f_1(\mathbf{x}),\ldots,f_S(\mathbf{x})]^\top,
}

and seeks \emph{Pareto-optimal} solutions, i.e., points at which no objective can be improved without degrading another, together with the \emph{Pareto front} that collects all such best-possible trade-offs. As trade-offs shift from afterthoughts to first-class design considerations, MOO is emerging as a foundation for next-generation ML and AI systems that must be capable, aligned, fair, and efficient at the same time.

The study of optimal trade-offs predates modern computing by more than a century. Its roots lie in economics, where \cite{r017} and \cite{r031} characterized allocations that cannot be improved for one party without hurting another, which is the origin of the term \emph{Pareto optimality}. A rigorous mathematical theory followed in the mid-twentieth century: \cite{r023} derived first-order optimality conditions for the vector maximum problem, \cite{r021} introduced the notion of proper efficiency, and scalarization techniques, including the weighted-sum \cite{r038}, \(\epsilon\)-constraint \cite{r022}, and weighted-Chebyshev \cite{r035} methods, making MOO a mainstay and an important subfield of operations research and engineering design \cite{r028}; \cite{r018}. Beginning in the 1990s, population-based evolutionary algorithms such as NSGA-II \cite{r014} and MOEA/D \cite{r039} made it possible to approximate an entire Pareto front in a single run, but they scale poorly to the millions or billions of parameters in modern models.

The bridge to deep learning was built by gradient-based MOO methods. Notably, the steepest-descent method of \cite{r020} and the multiple-gradient descent algorithm (MGDA) of \cite{r015} compute, at each iteration, a common descent direction that decreases all objectives simultaneously, and they converge to \emph{Pareto-stationary} points, the multi-objective counterpart of first-order stationarity. Since \cite{r034} recast multi-task learning as MOO, the field has advanced rapidly on several fronts in recent years: gradient-manipulation methods that resolve conflicts among task gradients \cite{r037}; \cite{r026}; \cite{r030}; preference-guided methods that target specific trade-offs or learn the entire Pareto set \cite{r025}; \cite{r027}; \cite{r029}; \cite{r003}; \cite{r011}; provably convergent stochastic algorithms that correct the bias of naïvely combining stochastic gradients \cite{r019}; \cite{r036}; and theory that clarifies the three-way trade-off among optimization, generalization, and conflict avoidance \cite{r010}. Today, MOO underpins multi-task vision and language models, multi-objective LLM alignment \cite{r033}; \cite{r040}, and industrial-scale learning-to-rank and recommendation \cite{r008}; \cite{r016}, and the area has matured enough to warrant dedicated surveys \cite{r013}; \cite{r032}.

Despite this progress, a significant gap remains between the classical MOO literature and the practice of modern ML. For example, classical MOO theory largely presumes deterministic, centralized, and moderately sized problems, whereas today's applications involve billions of parameters, noisy stochastic gradients, data dispersed across devices and organizations, nested decision hierarchies, and sequential interaction with an environment. These features raise key technical challenges that standard MOO methods do not address. (i) \textbf{Efficiency:} MGDA-type methods evaluate \(S\) gradients and solve a quadratic subproblem at every iteration, so their per-iteration backpropagation cost grows linearly with the number of objectives, and their stochastic variants converge slowly and demand many samples. Variance reduction and momentum can improve sample efficiency, as illustrated by STIMULUS \cite{r002}. (ii) \textbf{Distributed data:} In federated and decentralized settings, data cannot be pooled, communication is the bottleneck, and clients may hold different objectives, so a common descent direction can no longer be computed centrally. (iii) \textbf{Hierarchical structure:} Hyperparameter optimization, meta-learning, data reweighting, and many LLM post-training pipelines are bilevel, so multiple upper-level objectives must be handled through hypergradients that depend on an inner problem that may lack strong convexity, and even the right notion of Pareto stationarity must be redefined. (iv) \textbf{Sequential multi-objective decision-making:} In multi-objective RL (MORL), gradients are estimated from correlated Markovian samples, which biases the weights of the common descent direction and raises open questions about sample complexity and the systematic exploration of Pareto-stationary policies. The weighted-Chebyshev actor--critic method MOCHA \cite{r001} addresses the latter question. (v) \textbf{Preferences:} In many real-world applications, practitioners rarely want an arbitrary Pareto-optimal point. Rather, they want the one that matches a stated preference, or a faithful map of the whole Pareto front, both of which are costly to obtain in high dimensions. Existing tutorials and surveys \cite{r012}; \cite{r013}; \cite{r032} focus primarily on standard gradient-based MOO, and to our knowledge no resource yet offers a unified treatment of these emerging settings. This tutorial is our attempt to fill that gap. It aims to present a cohesive framework that connects core MOO principles (Pareto optimality and stationarity, scalarization, and multi-gradient methods) to the efficiency, distributed, hierarchical, and sequential challenges of contemporary AI, balancing intuition, algorithm design, and theoretical guarantees.

\medskip
\textbf{Organization.} The rest of this tutorial is organized into five chapters.

\begin{itemize}[label=\(\bullet\)]
\item \textbf{\hyperref[ch:1]{Chapter 1} (Foundations and Methods of Multi-Objective Optimization)} establishes the foundations used throughout. It covers Pareto optimality and Pareto stationarity, scalarization, MGDA and its stochastic variants, gradient weighting and manipulation, and preference-guided exploration of the Pareto front \cite{r003}; \cite{r010}; \cite{r011}. It closes with benchmarks, software libraries, and evaluation criteria.

\item \textbf{\hyperref[ch:2]{Chapter 2} (MOO Efficiency and Scalability)} examines the computational cost of gradient-based MOO. \hyperref[sec:2.1]{Section 2.1} introduces a cost model. \hyperref[sec:2.2]{Section 2.2} explains how evaluating gradients at a shared representation reduces the cost of computing per-objective gradients. \hyperref[sec:2.3]{Section 2.3} covers objective sampling and periodic weight updates, including PSMGD \cite{r004}. \hyperref[sec:2.4]{Section 2.4} examines scalarization methods that avoid computing a separate gradient for each objective. \hyperref[sec:2.5]{Section 2.5} compares these strategies and discusses open questions.

\item \textbf{\hyperref[ch:3]{Chapter 3} (Distributed Multi-Objective Optimization)} takes MOO beyond a single machine. \hyperref[sec:3.1]{Section 3.1} presents federated multi-objective learning, in which clients with private data, and possibly different sets of objectives, collaboratively solve an MOO problem using algorithms such as FMGDA and FSMGDA \cite{r005}. \hyperref[sec:3.2]{Section 3.2} turns to decentralized MOO over peer-to-peer networks without a central server. \hyperref[sec:3.3]{Section 3.3} compares the two settings and discusses open questions.

\item \textbf{\hyperref[ch:4]{Chapter 4} (Multi-Objective Bilevel Optimization)} examines how the location of multiple objectives changes a bilevel problem. After an overview in \hyperref[sec:4.0]{Section 4.0}, \hyperref[sec:4.1]{Section 4.1} covers multiple upper-level objectives, including the weighted-Chebyshev multi-hyper-gradient-descent (WC-MHGD) method for preference-guided Pareto exploration \cite{r006} and the equality-constrained reformulation used by WC-Penalty \cite{r007}. \hyperref[sec:4.2]{Section 4.2} considers multiple lower-level objectives. \hyperref[sec:4.3]{Section 4.3} considers multiple objectives at both levels.

\item \textbf{\hyperref[ch:5]{Chapter 5} (Applications)} puts these tools to work. \hyperref[sec:5.1]{Section 5.1} examines competing objectives in search, ranking, and recommendation \cite{r008}; \cite{r016}. \hyperref[sec:5.2]{Section 5.2} studies how multilingual speech recognition and translation share an acoustic encoder. \hyperref[sec:5.3]{Section 5.3} discusses cooperative multi-agent reinforcement learning for wireless network optimization. \hyperref[sec:5.4]{Section 5.4} casts LLM unlearning as a trade-off between forgetting targeted knowledge and retaining general capabilities. \hyperref[sec:5.5]{Section 5.5} examines how a policy shapes both long-term returns and the data used to estimate gradients in MORL, with examples from actor--critic learning \cite{r009}.
\end{itemize}

%% file: chapter1-foundations.tex
\Chapter{1}{Foundations and Methods of Multi-Objective Optimization}\label{ch:1}

This section develops the optimization foundations, scalarization and preference models, deterministic and stochastic multiple-gradient methods, alternative gradient aggregation rules, and evaluation tools. All objectives are written as minimization problems unless stated otherwise.

\Topic{1.1 Foundations: Pareto Optimality and Stationarity}\label{sec:1.1}\hypertarget{sec-1-1}{}

In single-objective optimization, we compare two feasible solutions by their values of one function. With several objectives, one solution may improve one criterion and worsen another. Multi-objective optimization (MOO) therefore needs a notion of improvement that does not collapse all objectives into one number at the outset.

Let \(X\subseteq\mathbb R^d\) be a nonempty feasible set, and let \(f_s:X\to\mathbb R\) be the objective indexed by \(s\in[S]=\{1,\ldots,S\}\). We consider minimization of the vector-valued function

\TaggedFormula{1.1.1}{
\min_{\mathbf{x}\in X}\mathbf{F}(\mathbf{x}),
\qquad
\mathbf{F}(\mathbf{x})=\bigl(f_1(\mathbf{x}),\ldots,f_S(\mathbf{x})\bigr)^\top.
}

\begin{DefinitionBox}
\textbf{Notation.} \(S\) is the number of objectives and \(d\) the number of model parameters. Bold lowercase symbols denote vectors, such as \(\mathbf{x}\in\mathbb{R}^d\) and \(\mathbf{w}\in\Delta_S\); \(w_s\) is a scalar component. The vector-valued objective is \(\mathbf{F}\), the gradient matrix is \(G(\mathbf{x})\in\mathbb{R}^{d\times S}\), and the model step size is \(\eta_t>0\). In one-dimensional examples, \(x\in\mathbb{R}\) denotes the scalar coordinate of \(\mathbf{x}\); for two objectives, \(w\in[0,1]\) represents the weight vector \((w,1-w)^\top\).
\end{DefinitionBox}

The notation \(\min \mathbf{F}(\mathbf{x})\) does not assert that the vectors \(\mathbf{F}(\mathbf{x})\) have a total order. It asks which feasible decisions cannot be improved in one objective without a loss in another. Treatments of this viewpoint include \cite{r018} and \cite{r028}.

\begin{QuestionBox}
\emph{Q: If no feasible point minimizes every objective, what does it mean for a solution to be optimal?}
\end{QuestionBox}

\Subtopic{1.1.1 Dominance and Pareto optimality}

\begin{DefinitionBox}
For two feasible decisions \(\mathbf{x},\mathbf{y}\in X\), we say that \textbf{\(\mathbf{y}\) dominates \(\mathbf{x}\)} if

\TaggedFormula{1.1.2}{
f_s(\mathbf{y})\leq f_s(\mathbf{x})\quad\text{for every }s\in[S],
\qquad
f_j(\mathbf{y})<f_j(\mathbf{x})\quad\text{for at least one }j\in[S].
}

The first condition says that \(\mathbf{y}\) is no worse in any objective; the second says that it is better in at least one. A feasible point \(\mathbf{x}^\star\) is \textbf{Pareto optimal}, also called \textbf{efficient}, if no feasible point dominates it. Pareto optimality is a global property: checking it requires comparison with \emph{all} of \(X\).
\end{DefinitionBox}

A weaker notion excludes only a simultaneous \emph{strict} improvement. A point \(\mathbf{x}^\star\) is \textbf{weakly Pareto optimal} if there is no \(\mathbf{y}\in X\) such that \(f_s(\mathbf{y})<f_s(\mathbf{x}^\star)\) for every \(s\in[S]\). Every Pareto-optimal point is weakly Pareto optimal, but the converse need not hold. For instance, if \(X=\{a,b\}\) with \(\mathbf{F}(a)=(0,1)^\top\) and \(\mathbf{F}(b)=(0,0)^\top\), then \(a\) is weakly Pareto optimal: \(b\) does not strictly improve the first objective. Yet \(b\) dominates \(a\), so \(a\) is not Pareto optimal.

\begin{DefinitionBox}
The \textbf{Pareto set} contains the efficient decisions, whereas the \textbf{Pareto front} contains their objective vectors:

\TaggedFormula{1.1.3}{
\mathcal P=\{\mathbf{x}\in X:\mathbf{x}\text{ is Pareto optimal}\},
\qquad
\mathbf{F}(\mathcal P)=\{\mathbf{F}(\mathbf{x}):\mathbf{x}\in\mathcal P\}.
}
\end{DefinitionBox}

This distinction matters when two different decisions have the same objective vector. They are different points in decision space but correspond to one point on the front. If dominance comparisons are restricted to a neighborhood of \(\mathbf{x}^\star\), we obtain \emph{local} Pareto optimality. Local and global claims should not be interchanged.

\Detail{A two-objective example}

\begin{ExampleBox}
Consider \(d=1\), \(X=\mathbb R\), and \(f_1(x)=(x+1)^2\), \(f_2(x)=(x-1)^2\). The first objective is minimized at \(x=-1\); the second at \(x=1\). Every \(x\in[-1,1]\) is Pareto optimal. Moving right within that interval worsens \(f_1\) but improves \(f_2\), and moving left does the reverse. A point \(x<-1\) is dominated by \(-1\), while a point \(x>1\) is dominated by \(1\). Hence

\Formula{
\mathcal P=[-1,1],
\qquad
\mathbf{F}(\mathcal P)=\bigl\{((x+1)^2,(x-1)^2)^\top:x\in[-1,1]\bigr\}.
}

This example has many optimal \emph{trade-offs}, although neither objective has more than one individual minimizer. MOO can describe the entire set of trade-offs; choosing one of them may require a preference supplied by the decision maker.
\end{ExampleBox}

\Subtopic{1.1.2 Scalarization: choosing a trade-off}

A \textbf{scalarization} replaces the vector problem with a parameterized single-objective problem. The simplest choice is the weighted sum. Let \(\Delta_S=\{\mathbf{w}\in\mathbb R^S:w_s\geq0\text{ for all }s\in[S],\ \sum_{s\in[S]}w_s=1\}\). For a chosen \(\mathbf{w}\in\Delta_S\), solve \hypertarget{eq-weighted-sum}{}

\TaggedFormula{1.1.4}{
\min_{\mathbf{x}\in X}\ \sum_{s\in[S]}w_s f_s(\mathbf{x}).
}

The weights encode a preference or a choice of units; they are fixed \emph{before} solving this problem. This differs from MGDA weights, which are recomputed from current gradients at each iteration. The basic guarantee is useful, but the distinction between positive and zero weights matters.

\begin{ResultBox}
\textbf{Proposition 1 (What a weighted sum guarantees).}

Suppose \(\mathbf{x}^\star\) is a global minimizer of \hyperlink{eq-weighted-sum}{Eq. (1.1.4)} for some \(\mathbf{w}\in\Delta_S\). Then \(\mathbf{x}^\star\) is weakly Pareto optimal. If every weight is strictly positive, \(w_s>0\) for all \(s\in[S]\), then \(\mathbf{x}^\star\) is Pareto optimal.
\end{ResultBox}

\textbf{Proof of Proposition 1.} If a feasible \(\mathbf{y}\) strictly improved every objective, then at least one weight is positive and \(\sum_{s\in[S]}w_s f_s(\mathbf{y})<\sum_{s\in[S]}w_s f_s(\mathbf{x}^\star)\), contradicting global optimality. Thus \(\mathbf{x}^\star\) is weakly Pareto optimal. If all weights are positive and \(\mathbf{y}\) dominates \(\mathbf{x}^\star\), every weighted objective difference is nonpositive and at least one is negative. The same contradiction shows that \(\mathbf{x}^\star\) is Pareto optimal. \hfill\(\square\)

In the quadratic example above, assigning weight \(w\) to \(f_1\) and \(1-w\) to \(f_2\) gives the unique minimizer \(x_w=1-2w\). As \(w\) runs from \(0\) to \(1\), weighted sums recover the entire Pareto set \([-1,1]\). This completeness does not hold for every problem.

\begin{ExampleBox}
For a simple counterexample, take a finite feasible set with three objective vectors

\Formula{
\mathbf{F}(a)=(0,2)^\top,\qquad \mathbf{F}(b)=(3/2,3/2)^\top,\qquad \mathbf{F}(c)=(2,0)^\top.
}

All three are Pareto optimal: each improves one coordinate relative to at least one of the others. Yet \(b\) never minimizes a weighted sum. With weights \((w,1-w)\), its scalarized value is \(3/2\), while the smaller value of \(a\) and \(c\) is \(\min\{2(1-w),2w\}\leq1\) for every \(w\in[0,1]\). The point \(b\) is an \textbf{unsupported} efficient solution. Weighted sums recover supported points; on a nonconvex front they can miss trade-offs altogether. Under suitable convexity and closedness conditions on the upper objective image \(\mathbf{F}(X)+\mathbb R_+^S\), supporting-hyperplane arguments give converse results for weakly efficient objective vectors \cite{r018}.
\end{ExampleBox}

\Subtopic{1.1.3 Pareto stationarity: a first-order target}\label{sec:pareto-stationarity}

Global dominance is difficult to test during a gradient-based algorithm. For differentiable objectives and the unconstrained case \(X=\mathbb R^d\), a more accessible target is \emph{Pareto stationarity}. At a point \(\mathbf{x}\), write \(\mathbf{g}_s=\nabla f_s(\mathbf{x})\). A direction \(\mathbf{v}\in\mathbb R^d\) is a \textbf{common first-order descent direction} if \(\mathbf{g}_s^\top \mathbf{v}<0\) for every \(s\in[S]\). We call \(\mathbf{x}\) \textbf{Pareto stationary} if no such direction exists.

\begin{ResultBox}
\textbf{Proposition 2 (The minimum-norm stationarity certificate).}

For differentiable \(f_s:\mathbb R^d\to\mathbb R\), the following are equivalent at \(\mathbf{x}\):

\textbf{(i)} There is no common first-order descent direction at \(\mathbf{x}\).

\textbf{(ii)} \(0\) belongs to the convex hull of the gradients \(\{\mathbf{g}_s:s\in[S]\}\).

\textbf{(iii)} The minimum-norm convex combination of the gradients has norm zero: \hypertarget{eq-stationarity-certificate}{}

\TaggedFormula{1.1.5}{
\min_{\mathbf{w}\in\Delta_S}\left\|\sum_{s\in[S]}w_s \mathbf{g}_s\right\|=0.
}
\end{ResultBox}

\textbf{Proof of Proposition 2.} Conditions (ii) and (iii) are equivalent because the gradient convex hull is the compact set \(\{\sum_{s\in[S]}w_s \mathbf{g}_s:\mathbf{w}\in\Delta_S\}\). If \(0=\sum_s w_s \mathbf{g}_s\), a direction with \(\mathbf{g}_s^\top \mathbf{v}<0\) for every \(s\) would give \(0=\sum_s w_s \mathbf{g}_s^\top \mathbf{v}<0\), a contradiction. Conversely, suppose \(0\) is outside the gradient convex hull \(C\). Let \(\mathbf{u}\) be the nonzero projection of \(0\) onto \(C\). Projection optimality gives \(\mathbf{u}^\top(\mathbf{g}_s-\mathbf{u})\geq0\) for every \(s\), so \(\mathbf{v}=-\mathbf{u}\) satisfies \(\mathbf{g}_s^\top \mathbf{v}\leq-\|\mathbf{u}\|^2<0\) for every \(s\). Thus (i) implies (ii). \hfill\(\square\)

This is the gradient version of Gordan's theorem of alternatives; see Section 5.6 \cite{r041}. It motivates the squared Pareto-stationarity measure \hypertarget{eq-ps-measure}{}

\TaggedFormula{1.1.6}{
R(\mathbf{x}):=\min_{\mathbf{w}\in\Delta_S}\left\|\sum_{s\in[S]}w_s\nabla f_s(\mathbf{x})\right\|^2,
\qquad
R(\mathbf{x})=0\ \Longleftrightarrow\ \mathbf{x}\text{ is Pareto stationary}.
}

A local Pareto optimum must be Pareto stationary in the unconstrained differentiable setting: a common strict descent direction would decrease every objective for a sufficiently small step. The converse is false. For the scalar objectives \(f_1(x)=-x^2\) and \(f_2(x)=-2x^2\), the point \(x=0\) is Pareto stationary because both gradients vanish there, but every nearby nonzero point improves both objectives. For constrained problems, first-order statements must use \emph{feasible} directions or an appropriate tangent cone; \hyperlink{eq-stationarity-certificate}{Eq. (1.1.5)} is the unconstrained characterization.

\Subtopic{1.1.4 Categories of multi-objective methods}

MOO methods can be classified by \textbf{how they compute solutions}, \textbf{when preferences enter}, and \textbf{what they return}. These are different axes, so scalarization, constrained reformulations, gradient manipulation, and preference guidance do not form disjoint categories. The following overview combines the classical treatments of Chapters 3--4 \cite{r018} and Part II \cite{r028} with the deep-learning taxonomy of Sections 3--5 \cite{r013}.

\Detail{Scalarization and constrained reformulations}

\textbf{Scalarization} reduces the vector problem to a parameterized scalar optimization problem. Besides the weighted sum in \hyperlink{eq-weighted-sum}{Eq. (1.1.4)}, a common choice is weighted Tchebycheff scalarization,

\Formula{
\min_{\mathbf{x}\in X}\ \max_{s\in[S]}w_s\bigl(f_s(\mathbf{x})-z_s^{\mathrm{ref}}\bigr),
}

where \(\mathbf{z}^{\mathrm{ref}}\) is a reference objective vector. Such reference-point constructions can reach unsupported trade-offs that weighted sums miss, under appropriate choices of the reference point and weights. Reference points, weights, and objective scaling determine which trade-off is sought Chapter 4 \cite{r018}.

\textbf{Constrained reformulations} encode objective bounds or objective-space geometry through additional constraints. The \textbf{\(\varepsilon\)-constraint method} selects an objective \(k\) and solves

\Formula{
\min_{\mathbf{x}\in X}\ f_k(\mathbf{x})
\qquad\text{subject to}\qquad
f_s(\mathbf{x})\leq\varepsilon_s,\quad s\neq k.
}

The thresholds may express acceptable performance levels or be swept to generate trade-offs. Every Pareto-optimal \(\mathbf{x}^\star\) solves such a problem with \(\varepsilon_s=f_s(\mathbf{x}^\star)\): a feasible point with a smaller \(f_k\) would dominate it. A global minimizer is weakly Pareto optimal; excluding dominated ties requires additional care Part II, Section 3.2 \cite{r028}.

\textbf{Normal-boundary intersection (NBI)} instead constructs a reference simplex from individual-objective minimizers and solves constrained subproblems that extend from points on this simplex toward the objective-space boundary along a normal direction. Varying the simplex coordinates aims to spread the resulting trade-offs across the front \cite{r042}. NBI is a front-generation construction, rather than an objective-threshold rule. In the broad sense of reduction to a scalar optimization problem, both NBI and \(\varepsilon\)-constraint are also scalarizations; ``constrained'' describes their formulation, not a separate class of feasible sets \(X\).

\Detail{Gradient weighting and manipulation in multi-task learning}

The loss-balancing, gradient-weighting, and gradient-manipulation taxonomy is developed in \hyperlink{sec-1-4}{Section 1.4}.

\Detail{Preference timing and the desired output}

Miettinen's classification concerns the decision maker's involvement Part II \cite{r028}:

\begin{itemize}[label=\(\bullet\)]
\item \textbf{A priori:} specify preferences before optimization, for example weights, objective priorities, or acceptable objective bounds.

\item \textbf{A posteriori:} generate a representative set of trade-offs first, then choose a preferred solution.

\item \textbf{Interactive:} alternate optimization with preference feedback, refining the search as the decision maker learns about attainable trade-offs.

\item \textbf{No preference:} compute a compromise using an algorithmic criterion without eliciting preferences from the decision maker. The criterion still embodies a choice of what constitutes a compromise.
\end{itemize}

The survey uses a separate primary classification by \textbf{output}: a single solution, a finite set of solutions, or a learned continuous family approximating the Pareto set. Such a learned family does not itself certify recovery of the entire true Pareto set \cite{r013}.

\begin{center}
\begingroup\setlength{\fboxsep}{5pt}
\begin{tabular}{@{}c@{}c@{}c@{}}
\Node{.32\linewidth}{54pt}{\textbf{Computational mechanism}\\Scalarization / constrained reformulation\\Loss or gradient balancing}&
\Node{.285\linewidth}{54pt}{\textbf{Preference timing}\\A priori / a posteriori\\Interactive / no preference}&
\Node{.31\linewidth}{54pt}{\textbf{Desired output}\\One solution / finite set\\Learned continuous family}\\[2pt]
\Large$\searrow$ & \Large$\downarrow$ & \Large$\swarrow$\\[3pt]
\multicolumn{3}{c}{\Node{.50\linewidth}{21pt}{\textbf{One method combines choices}\\along all three axes}}
\end{tabular}
\endgroup
\end{center}

\emph{The diagram summarizes classification axes rather than disjoint sets.} For example, a weighted sum with user-selected weights is a priori, while sweeping weights and choosing afterward is a posteriori. Sweeping \(\varepsilon\) thresholds or NBI subproblems can likewise support a posteriori selection. A preference-guided gradient method may combine gradient balancing with objective-space constraints. Thus ``uses a preference vector'' does not by itself determine when the decision maker expresses preferences.

\Detail{Preference-guided methods: related work}

Methods based on weights, bounds, target ratios, ordering cones, and Pareto-front approximation are developed in \hyperlink{sec-1-5}{Section 1.5}.

\Subtopic{1.1.5 From concepts to algorithms}

The goal determines the method. A weighted sum selects a solution for a specified preference and can be solved with standard single-objective tools. A front-approximation method seeks multiple nondominated outcomes so a preference can be applied afterward. A gradient-based method such as MGDA instead targets Pareto stationarity without fixing scalarization weights in advance. Its minimum-norm gradient combination is exactly the certificate in Proposition 2; when nonzero, its negative is a common first-order descent direction \cite{r020}; \cite{r015}. The geometry and update rule are developed in \hyperlink{sec-1-3}{Introduction to MGDA}.

Two distinctions are useful when reading convergence results. First, convergence to \(R(\mathbf{x})=0\) concerns \textbf{first-order stationarity}, not global Pareto optimality or a complete approximation of the front. Second, dominance is unchanged by a strictly increasing transformation of an individual objective, but weighted sums and gradient-based directions generally change under rescaling. Objective units therefore matter when choosing weights or interpreting an algorithm's trajectory.

For software frameworks, representative benchmark families, and evaluation protocols, see \hyperlink{sec-1-6}{Benchmarks and Libraries for Multi-Objective Optimization}.

\Subtopic{1.1.6 Surveys and further reading}

For a survey of continuous nonlinear MOO methods, including scalarization and the role of preferences, see \cite{r043}. For deep learning, \cite{r013} reviews gradient-based algorithms, theory, and applications, organizing methods by whether they seek one solution, a finite set, or a learned family. Peitz and Hotegni \cite{r032} provides a complementary taxonomy based on training algorithms and decision-maker needs, spanning supervised, unsupervised, reinforcement, and generative learning.

For the broader multi-task learning context, \cite{r044} surveys task-sharing models, applications, and theoretical analyses. This complements the MOO viewpoint by explaining how tasks share features and parameters, alongside the question of how their objectives are balanced.

\Topic{1.2 Scalarization and Classical Preference Formulations}\label{sec:1.2}

This subsection first establishes what scalarization guarantees, then compares classical ways to encode trade-offs and preferences.

\Subtopic{1.2.1 Pareto guarantees of scalarization methods}

\begin{DefinitionBox}
\textbf{Notation.} In this discussion, \(M\) denotes the number of objectives and \(n\) the decision dimension, so \(M=S\) and \(n=d\) relative to Section 1.1.
\end{DefinitionBox}

Scalarization fixes a parameter \(\theta\) and solves \(\min_{x\in X}\phi(x;\theta)\). Three questions must be separated: the Pareto status of a minimizer for a fixed \(\theta\), whether varying \(\theta\) can recover a specified Pareto point, and what first-order stationarity of the scalar problem implies. The squared residual is

\Formula{
R(x):=\min_{\lambda\in\Delta_M}\left\|\sum_{m\in[M]}\lambda_m\nabla f_m(x)\right\|^2,
\qquad R(x)=0\iff x\text{ is Pareto stationary}.
}

This is the same certificate as \hyperlink{eq-ps-measure}{Eq. (1.1.6)}, written in the notation of the scalarization source.

\Detail{Monotonicity and forward guarantees}

Let \(\phi(x;\theta)=h(F(x);\theta)\) for fixed \(\theta\). If \(h(u;\theta)<h(v;\theta)\) whenever every component of \(u\) is strictly below the corresponding component of \(v\), every global minimizer of \(\phi\) is weakly Pareto optimal. If \(h(u;\theta)<h(v;\theta)\) whenever \(u\leq v\) componentwise with at least one strict inequality, every global minimizer is Pareto optimal. The local versions follow by applying the same argument in a neighborhood of the candidate. Indeed, a point that dominated a scalar minimizer would have a strictly smaller scalar value, contradicting minimality. These statements concern scalarizations over the original feasible set; the \(\varepsilon\)-constraint method changes that set and is treated separately below \cite{r018}, \cite{r028}, \cite{r045}.

For \(X=\mathbb R^n\) and differentiable \(f_m\) and \(h\), a related first-order certificate follows from the chain rule. If every \(\partial h/\partial u_m\) is nonnegative and their sum is positive, then \(\nabla_x\phi(x;\theta)=0\) gives

\Formula{
0=\sum_{m\in[M]}\frac{\partial h}{\partial u_m}(F(x);\theta)\nabla f_m(x).
}

Normalizing the coefficients yields a simplex vector and hence \(R(x)=0\). For a nonsmooth weighted maximum, the corresponding statement uses Clarke stationarity and convex combinations of active weighted gradients. With constraints, the certificate must account for feasible directions or normal-cone/KKT conditions.

The following maps keep fixed-parameter guarantees and varying-parameter recovery separate. Positive weights mean \(\lambda_m>0\) for every \(m\).

\begingroup
\footnotesize
\setlength{\tabcolsep}{3pt}
\renewcommand{\arraystretch}{1.16}
\begin{longtable}{@{}>{\raggedright\arraybackslash}p{\dimexpr(\linewidth-6\tabcolsep)*24/100\relax}>{\raggedright\arraybackslash}p{\dimexpr(\linewidth-6\tabcolsep)*21/100\relax}>{\raggedright\arraybackslash}p{\dimexpr(\linewidth-6\tabcolsep)*21/100\relax}>{\raggedright\arraybackslash}p{\dimexpr(\linewidth-6\tabcolsep)*34/100\relax}@{}}
\toprule
\textbf{Scalarization} & \textbf{Global minimizer} & \textbf{Local minimizer} & \textbf{Scalar stationarity, \(X=\mathbb R^n\)} \\
\midrule\endhead
\bottomrule\endfoot
Weighted sum, \(\lambda\in\Delta_M\) & \textbf{Weak Pareto}; \textbf{Pareto} if all weights are positive & Locally weak Pareto; locally Pareto if positive & \(\nabla\phi=0\Rightarrow R(x)=0\) \\\addlinespace[3pt]
Weighted Tchebycheff, positive weights & \textbf{Weak Pareto}; \textbf{Pareto} if the minimizer is unique & Locally weak Pareto & \(0\in\partial_C\phi(x)\Rightarrow R(x)=0\) \\\addlinespace[3pt]
Augmented Tchebycheff, positive weights and \(\rho>0\) & \textbf{Pareto} & Locally Pareto & \(0\in\partial_C\phi(x)\Rightarrow R(x)=0\) \\\addlinespace[3pt]
\(\varepsilon\)-constraint & \textbf{Weak Pareto}; \textbf{Pareto} after lexicographic tie-breaking & Locally weak Pareto & A local minimizer satisfies \(R(x)=0\) for differentiable objectives; KKT gives a certificate under constraint qualification \\\addlinespace[3pt]
Augmented achievement/reference-point, positive weights and \(\rho>0\) & \textbf{Pareto} & Locally Pareto & \(0\in\partial_C\phi(x)\Rightarrow R(x)=0\) \\\addlinespace[3pt]
Smooth Tchebycheff, positive weights and \(\tau>0\) & \textbf{Pareto} & Locally Pareto & \(\nabla\phi_\tau=0\Rightarrow R(x)=0\) \\
\end{longtable}
\endgroup

\begingroup
\footnotesize
\setlength{\tabcolsep}{3pt}
\renewcommand{\arraystretch}{1.16}
\begin{longtable}{@{}>{\raggedright\arraybackslash}p{\dimexpr(\linewidth-4\tabcolsep)*24/100\relax}>{\raggedright\arraybackslash}p{\dimexpr(\linewidth-4\tabcolsep)*26/100\relax}>{\raggedright\arraybackslash}p{\dimexpr(\linewidth-4\tabcolsep)*50/100\relax}@{}}
\toprule
\textbf{Scalarization family} & \textbf{Pareto-point coverage} & \textbf{Conditions and qualification} \\
\midrule\endhead
\bottomrule\endfoot
Weighted sum & \textbf{Supported points} & Under convexity and suitable closedness of \(F(X)+\mathbb R_+^M\), every \textbf{weakly Pareto-optimal} point is obtainable with some nonnegative weight vector. Positive weights yield Pareto solutions but need not recover every Pareto point, even for convex problems. \\\addlinespace[3pt]
Weighted Tchebycheff & \textbf{All weakly Pareto points}, hence all Pareto points & Given a utopian \(z\) with \(z_m<f_m(x^\star)\) for each \(m\), choose \(\lambda_m\propto[f_m(x^\star)-z_m]^{-1}\). Global scalarized optimality follows from weak Pareto optimality, with no convexity requirement. \\\addlinespace[3pt]
Augmented Tchebycheff & \textbf{Pareto points with bounded trade-offs} & Positive \(\rho\) ensures all global minimizers are Pareto optimal. For a target \(x^\star\), inverse-gap weights plus the explicit bound in \hyperlink{sec-1-2-tchebycheff}{the Tchebycheff discussion} recover it when \(0<\rho\leq 1/B\); this includes suitable properly efficient solutions. \\\addlinespace[3pt]
\(\varepsilon\)-constraint & \textbf{Every Pareto point} & For any Pareto-optimal \(x^\star\), fix \(\varepsilon_m=f_m(x^\star)\) for \(m\ne j\). Then \(x^\star\) globally minimizes objective \(j\) over the restricted feasible set. \\\addlinespace[3pt]
Augmented achievement/reference point & \textbf{Controlled-trade-off/properly efficient points} under suitable parameter choices & Reference-point variation and positive augmentation can recover properly efficient solutions with bounded trade-offs. State precise assumptions for the chosen achievement function. \\\addlinespace[3pt]
Smooth Tchebycheff & \textbf{All Pareto points under front regularity and suitable smoothing} & Lin et al. \cite{r046}, Theorem 3.8 assume a smooth Pareto-front representation with \textbf{positive normal components} and \textbf{bounded second derivatives}, and prove recovery for sufficiently small \(\tau\). Their Corollary 3.9 gives recovery for any \(\tau\) in its convex-front setting. \\
\end{longtable}
\endgroup

A properly efficient solution is Pareto optimal with bounded trade-off ratios. This stronger condition appears in positive-weight support and augmentation-based recovery; it is not implied by ordinary Pareto optimality. The forward guarantees in the first table do not establish completeness of the parameterized family in the second.

\Subtopic{1.2.2 Linear scalarization: weighted sums}

For fixed \(\lambda\in\Delta_M\), the scalar problem is

\Formula{
\min_{x\in X}\sum_{m\in[M]}\lambda_m f_m(x).
}

The proof in \hyperlink{sec-1-1}{Section 1.1} gives weak Pareto optimality for a global minimizer with nonnegative weights and Pareto optimality with strictly positive weights. The local versions follow from local scalar minimality. A unique global minimizer is Pareto optimal even when some weights vanish: a dominating point would tie or improve the scalar value, contradicting uniqueness.

Geometrically, the level sets of a weighted sum are supporting hyperplanes of the attainable objective image. Under convexity and suitable closedness of the upper image \(F(X)+\mathbb R_+^M\), every weakly Pareto point has a supporting nonnegative weight vector. Positive weights recover supported Pareto points, including properly efficient points under the relevant conditions, but need not recover every Pareto point. The three-point example in \hyperlink{sec-1-1}{Section 1.1} has a Pareto-optimal middle point that no weighted sum selects \cite{r018}, \cite{r028}.

\Subtopic{1.2.3 Weighted Tchebycheff scalarization}\hypertarget{sec-1-2-tchebycheff}{}

Let \(z\in\mathbb R^M\) lie strictly below the target objective vector componentwise; a point below each finite ideal value is a convenient utopian choice. Let \(\lambda\in\Delta_M\) have strictly positive components. Weighted Tchebycheff scalarization solves

\Formula{
\min_{x\in X}\max_{m\in[M]}\lambda_m\bigl(f_m(x)-z_m\bigr).
}

Its axis-aligned contours can select unsupported trade-offs that weighted-sum hyperplanes miss. Every global minimizer is weakly Pareto optimal; a unique global minimizer is Pareto optimal. In the unconstrained differentiable-objective setting, Clarke stationarity of the weighted maximum implies Pareto stationarity \cite{r028}, \cite{r048}.

The inverse-gap construction explains recovery without convexity. For any weakly Pareto-optimal \(x^\star\) and \(z_m<f_m(x^\star)\), choose \(\lambda_m\propto[f_m(x^\star)-z_m]^{-1}\). The weighted gaps at \(x^\star\) are equal. A point with a smaller maximum would strictly improve every objective, contradicting weak Pareto optimality. Thus \(x^\star\) globally minimizes this Tchebycheff problem.

The unaugmented maximum can retain dominated ties. For \(X=\{a,b\}\), \(F(a)=(0,1)^\top\), \(F(b)=(0,0)^\top\), \(z=(-1,-1)^\top\), and \(\lambda=(2/3,1/3)^\top\), both points attain the minimum value \(2/3\) although \(b\) dominates \(a\). A positive augmentation removes this tie:

\Formula{
\min_{x\in X}\left\{\max_{m\in[M]}\lambda_m(f_m(x)-z_m)
+\rho\sum_{m\in[M]}\lambda_m(f_m(x)-z_m)\right\},\qquad \rho>0.
}

With positive weights, every global minimizer is Pareto optimal and every local minimizer is locally Pareto optimal. Recovering a \emph{specified} Pareto point additionally requires control of trade-offs. For inverse-gap weights at \(x^\star\), one sufficient condition is a \(B>0\) such that

\Formula{
\sum_{m\in[M]}\lambda_m\bigl(f_m(x^\star)-f_m(y)\bigr)
\leq B\max_{m\in[M]}\lambda_m\bigl(f_m(y)-f_m(x^\star)\bigr)
\qquad\text{for every }y\in X.
}

Then \(0<\rho\leq 1/B\) makes \(x^\star\) a global minimizer of the augmented problem. The maximum's increase offsets any decrease in the weighted sum. The bounded-trade-off condition is related to proper efficiency \cite{r028}, \cite{r047}.

\Subtopic{1.2.4 The \texorpdfstring{\ensuremath{\varepsilon}}{epsilon}-constraint method}

Choose a primary objective \(j\) and upper bounds for the others:

\Formula{
\min_{x\in X}f_j(x)
\quad\text{subject to}\quad f_m(x)\leq\varepsilon_m,\qquad m\ne j.
}

Every global optimizer is weakly Pareto optimal; a dominated tie may remain unless a secondary rule breaks it. Lexicographic tie-breaking among globally optimal points selects a Pareto-optimal solution. Conversely, every Pareto-optimal \(x^\star\) is a global optimizer when \(\varepsilon_m=f_m(x^\star)\) for \(m\ne j\): a feasible point with smaller \(f_j\) would dominate \(x^\star\). This recovery result needs no convexity \cite{r018}, \cite{r028}, \cite{r049}.

Thresholds also determine feasibility and which region of the front is sampled. A loose bound may leave the primary objective almost unconstrained; a tight bound may make the subproblem infeasible. For differentiable objectives over the unconstrained base space, a local optimizer is Pareto stationary: a common strict descent direction would decrease the primary objective and preserve every active threshold for a sufficiently small step. KKT multipliers give an explicit certificate when the relevant constraint qualification holds.

\Subtopic{1.2.5 Reference-point and achievement scalarizing functions}

A reference vector specifies desired objective levels rather than only relative weights. For an aspiration point \(a\in\mathbb R^M\), one achievement scalarization is

\Formula{
\min_{x\in X}\left\{\max_{m\in[M]}\lambda_m\bigl(f_m(x)-a_m\bigr)
+\rho\sum_{m\in[M]}\lambda_m\bigl(f_m(x)-a_m\bigr)\right\}.
}

Positive scaling coefficients and \(\rho>0\) make this objective strictly increasing in every objective value. Therefore global solutions are Pareto optimal and local solutions locally Pareto optimal. The aspiration point may be attainable or unattainable; changing it steers the selected trade-off. Recovery of a specified point depends on controlled trade-offs and the augmentation parameter, separately from the positivity of the scaling coefficients \cite{r047}, \cite{r028}.

\Subtopic{1.2.6 Smooth and differentiable scalarizations}

The Tchebycheff maximum is nonsmooth where several weighted deviations are active. For \(u_m(x)=\lambda_m(f_m(x)-z_m)\) and temperature \(\tau>0\), log-sum-exp smoothing gives

\Formula{
\phi_\tau(x)=\tau\log\sum_{m\in[M]}\exp\bigl(u_m(x)/\tau\bigr),
\qquad
\max_m u_m(x)\leq\phi_\tau(x)\leq\max_m u_m(x)+\tau\log M.
}

The gradient is \(\nabla\phi_\tau(x)=\sum_m p_m(x)\lambda_m\nabla f_m(x)\), where \(p_m(x)=e^{u_m(x)/\tau}/\sum_j e^{u_j(x)/\tau}>0\). With positive weights, scalar stationarity implies Pareto stationarity, and strict monotonicity makes every global minimizer Pareto optimal. Exact recovery is a separate result: Lin et al., Theorem 3.8 \cite{r046} assumes a smooth front with positive normal components and bounded second derivatives and requires sufficiently small \(\tau\); their convex-front corollary uses a different sufficient condition. The function approximation bound alone does not imply exact recovery \cite{r046}.

\Subtopic{1.2.7 Solving scalarized problems and exploring the front}

For a differentiable weighted sum, \(\nabla_x\sum_m\lambda_m f_m(x)=\sum_m\lambda_m\nabla f_m(x)\). This algebra matches an MGDA gradient combination, but scalarization fixes \(\lambda\) to express a preference while MGDA recomputes its weights from local gradient geometry. Smooth scalarizations can use gradient descent. The nonsmooth weighted maximum admits active-index subgradients or an epigraph formulation. With a convex feasible set and convex objectives, the weighted sum, positive-weight Tchebycheff, its augmented form, and log-sum-exp scalarization are convex; the appropriate first-order conditions then certify global \emph{scalarized} optimality. The forward guarantee must still be applied to infer Pareto status.

Repeated solves over a parameter grid produce a finite approximation of the Pareto front, but uniformly spaced parameters need not give uniformly spaced objective vectors. Normal-boundary intersection provides a different objective-space construction, developed below \cite{r042}. Preference-conditioned models in \hyperlink{sec-1-5}{Section 1.5} generate multiple trade-offs without an independent solve for every requested preference. Objective scaling, ideal and nadir estimates, feasibility of added constraints, and the available solver affect the interpretation of a selected point. A stationary point, one preferred solution, and a well-covered front are distinct outputs.

\Subtopic{1.2.8 Classical constrained formulations}

Classical methods express trade-off preferences through objective bounds, aspiration levels, priorities, or geometric constraints in objective space. Each construction gives a scalar constrained subproblem over the original feasible set \(X\). The symbols \(f_s\) and \(\mathbf{F}\) always denote the objectives in the chosen units, including after any fixed normalization. Fixing its parameters selects a trade-off; varying them can generate alternatives for later selection \cite{r028}.

\begingroup
\footnotesize
\setlength{\tabcolsep}{3pt}
\renewcommand{\arraystretch}{1.16}
\begin{longtable}{@{}>{\raggedright\arraybackslash}p{\dimexpr(\linewidth-4\tabcolsep)*25/100\relax}>{\raggedright\arraybackslash}p{\dimexpr(\linewidth-4\tabcolsep)*26/100\relax}>{\raggedright\arraybackslash}p{\dimexpr(\linewidth-4\tabcolsep)*49/100\relax}@{}}
\toprule
\textbf{Method} & \textbf{Preference or geometric control} & \textbf{Constrained construction and distinction} \\
\midrule\endhead
\bottomrule\endfoot
\(\varepsilon\)-constraint & Acceptable upper bounds on the other objectives & Minimize one objective with \(f_s(\mathbf{x})\leq\varepsilon_s\) for the others. Sweeping bounds generates trade-offs; dominated ties need care \cite{r028}. A learning application is given by \cite{r050}. \\\addlinespace[3pt]
Augmented \(\varepsilon\)-constraint (AUGMECON) & Objective bounds and a positive slack augmentation & Reward normalized constraint slacks in the scalar objective to avoid weakly efficient ties. The finite augmentation weight can affect the selected trade-off \cite{r051}. \\\addlinespace[3pt]
Normal-boundary intersection (NBI) & Base points on the convex hull of individual-objective minima & Maximize displacement along an inward normal or quasi-normal, with an objective-space equality linking the displaced point to an attainable objective vector \cite{r042}. \\\addlinespace[3pt]
Normal constraint / normalized normal constraint (NC / NNC) & Moving cuts relative to the anchor simplex & Minimize one objective subject to half-space constraints normal to the anchor directions. Normalize the objectives before constructing the cuts \cite{r052}. \\\addlinespace[3pt]
Goal attainment & An aspiration vector and positive deviation weights & Minimize a common attainment factor under \(\mathbf{F}(\mathbf{x})\leq\mathbf{g}+\alpha\mathbf{w}\). This permits goals to be under- or overachieved \cite{r053}. \\\addlinespace[3pt]
Lexicographic / multi-level constraints & An ordered list of objective priorities & Optimize objectives sequentially while constraining previously optimized values. Zero tolerance preserves strict priority; positive tolerances permit specified degradation \cite{r028}. \\\addlinespace[3pt]
Equal-spacing continuation & A target distance between neighboring objective vectors & Solve successive constrained subproblems with an objective-space distance equality and a condition selecting the next branch \cite{r054}. \\
\end{longtable}
\endgroup

\begin{figure}[!htbp]
\centering
\includegraphics[width=.88\linewidth,height=.38\textheight,keepaspectratio]{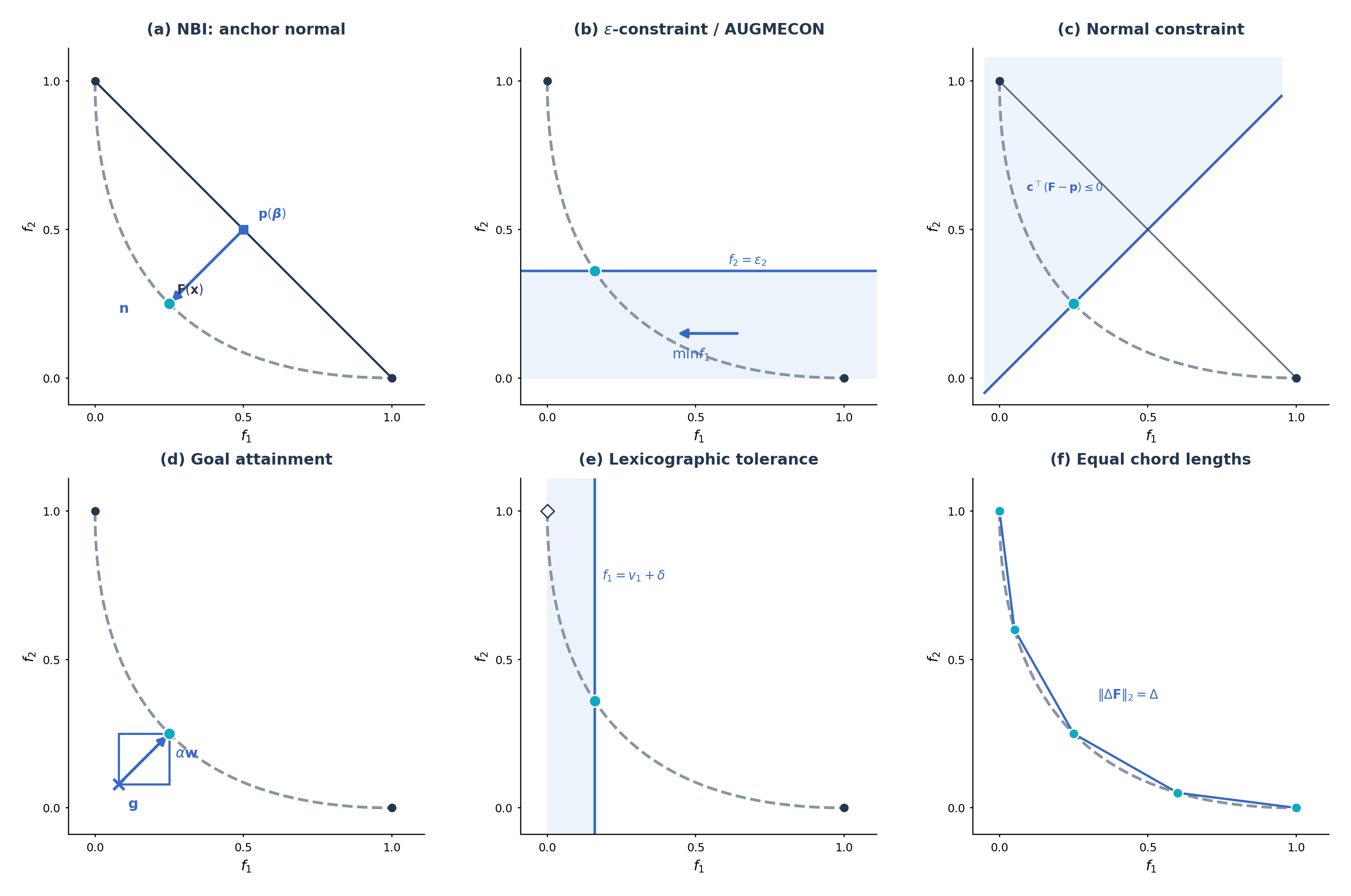}
\FigureText{\textbf{Figure 1.1. Classical constrained constructions for two objectives.} The dashed curve is the common illustrative front \(\{(u^2,(1-u)^2)^\top:u\in[0,1]\}\) in the chosen objective units; cyan dots mark selected solutions. Blue arrows indicate geometric constructions rather than numerical solver trajectories. Panel (b) shows the bound geometry shared by \(\varepsilon\)-constraint and AUGMECON; augmentation changes the scalar objective. Panel (e) illustrates lexicographic / multi-level constraints and uses a positive tolerance for visibility. Panel (f) imposes equal \textbf{chord lengths} in those same objective units. Scalar objectives are \(f_1,f_2\); bold symbols denote vectors, including \(\mathbf{F},\mathbf{x},\mathbf{p},\mathbf{n},\mathbf{c},\mathbf{g},\mathbf{w}\). The constraint \(\mathbf{x}\in X\) is implicit in every panel; \(\boldsymbol{\beta}\in\Delta_2\) in (a), while \(\beta\in[0,1]\) in (c).}
\end{figure}

\Detail{Bounds, goals, and priorities}

For minimization, the \(\varepsilon\)-constraint subproblem is

\Formula{
\min_{\mathbf{x}\in X} f_1(\mathbf{x})
\quad\text{subject to}\quad
f_s(\mathbf{x})\leq\varepsilon_s,\qquad s=2,\ldots,S.
}

AUGMECON introduces slacks \(\xi_s\geq0\) through \(f_s(\mathbf{x})+\xi_s=\varepsilon_s\) and minimizes \(f_1(\mathbf{x})-\rho\sum_{s=2}^S\xi_s/R_s\), where \(R_s>0\) are scaling ranges and \(\rho>0\). The augmentation favors improvement in constrained objectives; exact lexicographic priority requires additional care beyond choosing a small finite \(\rho\) \cite{r051}.

Goal attainment instead solves \(\min_{\mathbf{x}\in X,\,\alpha\in\mathbb R}\alpha\) subject to \(\mathbf{F}(\mathbf{x})\leq\mathbf{g}+\alpha\mathbf{w}\), with an aspiration vector \(\mathbf{g}\) and \(w_s>0\). Positive \(\alpha\) allows shortfall from the goals; negative \(\alpha\) improves on every goal. This is a constrained epigraph form of \(\min_{\mathbf{x}\in X}\max_s (f_s(\mathbf{x})-g_s)/w_s\) \cite{r053}; see also the \href{https://www.mathworks.com/help/optim/ug/multiobjective-optimization-algorithms.html}{goal-attainment formulation}.

For two-objective lexicographic optimization, first find \(v_1=\min_{\mathbf{x}\in X}f_1(\mathbf{x})\), then minimize \(f_2\) subject to \(f_1(\mathbf{x})\leq v_1+\delta\). Setting \(\delta=0\) preserves the best primary value; \(\delta>0\) specifies an acceptable loss in that value \cite{r028}.

\Detail{Anchor geometry: NBI and normal constraints}

Choose objective units before constructing the anchor geometry; fixed ideal-value shifts and positive scaling factors can be used for normalization. We retain the notation \(f_s\) and \(\mathbf{F}\) for the resulting objectives. Assume each individual minimum is attained. Let \(\mathbf{x}^{(s)}\) minimize objective \(s\), and form the anchor matrix \(\Phi=[\mathbf{F}(\mathbf{x}^{(1)}),\ldots,\mathbf{F}(\mathbf{x}^{(S)})]\). For \(\boldsymbol{\beta}\in\Delta_S\), the base point is \(\mathbf{p}(\boldsymbol{\beta})=\Phi\boldsymbol{\beta}\). NBI solves

\Formula{
\max_{\mathbf{x}\in X,\,t\in\mathbb R} t
\quad\text{subject to}\quad
\mathbf{F}(\mathbf{x})=\mathbf{p}(\boldsymbol{\beta})+t\mathbf{n},
}

where \(\mathbf{n}\) is an inward normal or quasi-normal to the anchor simplex. The parameter \(\boldsymbol{\beta}\) locates a base point; it is not a weighted-sum coefficient in the objective \cite{r042}.

For two objectives in these chosen units, let \(\mathbf{a}\) and \(\mathbf{b}\) be the anchors minimizing \(f_1\) and \(f_2\), respectively, and let \(\mathbf{c}=\mathbf{b}-\mathbf{a}\). A normal-constraint subproblem is

\Formula{
\min_{\mathbf{x}\in X}f_2(\mathbf{x})
\quad\text{subject to}\quad
\mathbf{c}^{\top}\bigl(\mathbf{F}(\mathbf{x})-\mathbf{p}(\beta)\bigr)\leq0,
\qquad
\mathbf{p}(\beta)=(1-\beta)\mathbf{a}+\beta\mathbf{b}.
}

The cut retains a half-space, allowing the scalar objective to select a boundary point. Boundary constructions can return dominated candidates, so Pareto filtering can be needed. Equal spacing of anchor parameters also need not yield equal arc-length spacing on the front \cite{r052}.

\Detail{Spacing constraints and continuation}

Equal-spacing continuation adds a condition such as

\Formula{
\left\|\mathbf{F}(\mathbf{x}_{k+1})-\mathbf{F}(\mathbf{x}_k)\right\|_2=\Delta,
\qquad \Delta>0,
}

to a continuation formulation, together with a condition selecting the forward branch. The distance equality controls \textbf{objective-space chord length}; Pareto optimality comes from the accompanying optimality or optimization conditions. It does not follow from the distance equality alone \cite{r054}. These subproblems can use SQP, interior-point, or active-set solvers; the numerical solver and the preference construction are separate choices.

\Topic{1.3 Multiple-Gradient Descent Algorithm}\label{sec:1.3}\hypertarget{sec-1-3}{}

The stationarity certificate in \hyperlink{sec-1-1}{Section 1.1} motivates the minimum-norm direction.

\begin{DefinitionBox}
\textbf{Notation.} In Section 1.3, \(x\in\mathbb R^n\) and \(m\in[M]\) play the roles of \(\mathbf{x}\in\mathbb R^d\) and \(s\in[S]\) above. Section 1.3.4 uses \(S\) for its dataset.
\end{DefinitionBox}

The difficulty is \textbf{gradient conflict}. For two objectives \(f_1\) and \(f_2\), if \(\nabla f_1(x)^\top\nabla f_2(x)<0\), a sufficiently small step along \(-\nabla f_1(x)\) decreases \(f_1\) but increases \(f_2\). Improving one objective can therefore undo progress on another. This motivates \textbf{conflict avoidance}: finding a direction that decreases all objectives together whenever a common descent direction exists, i.e.,

\begin{QuestionBox}
\emph{Q: Can we find a steepest common descent direction that improves all objectives, and maximizes the minimum improvement amount?}
\end{QuestionBox}

The \textbf{Multiple-Gradient Descent Algorithm (MGDA)} answers this question using a small optimization problem. We can build it from the Taylor expansion, then rewrite it as a weighted combination of the gradients.

Early multicriterion methods worked directly with multiple objectives \cite{r055}. Fliege and Svaiter \cite{r020} developed the regularized minimax steepest-descent direction and a componentwise Armijo rule. Désidéri \cite{r015} presented the minimum-norm geometry of MGDA and its common-descent property.

Assume each \(f_m\) is differentiable. For the smoothness-based bounds and step-size guarantees, additionally assume each \(f_m\) is \textbf{\(L\)-smooth}, with a common \(L>0\): \(\|\nabla f_m(x)-\nabla f_m(y)\|\leq L\|x-y\|\) for every \(x,y\in\mathbb{R}^n\) and every \(m\in[M]\). All objectives are minimized, and all gradients are exact. Write \(g_m=\nabla f_m(x)\) when discussing a given point \(x\). Throughout, \(\|\cdot\|\) is the Euclidean norm.

\Subtopic{1.3.1 Direction and geometry}

Starting from \(x_0\), deterministic MGDA evaluates all objective gradients at \(x_t\) and takes the step \hypertarget{eq-mgda-update}{}

\TaggedFormula{1.3.1}{
x_{t+1}=x_t+\alpha_t d_t,
\qquad d_t=d(x_t).
}

where \(\alpha_t>0\) is the step size. The key is to choose \(d_t\) so that all objectives decrease for a sufficiently small step, whenever such a direction exists. We first derive the direction from a Taylor expansion, then show how to compute it through a weighted combination of the objective gradients.

\Detail{Start from the Taylor expansion}

Smoothness lets us bound the remainder in the Taylor expansion. For any direction \(v\) and step \(\alpha>0\),

\Formula{
f_m(x+\alpha v)
\leq f_m(x)+\alpha g_m^\top v
+\frac{L\alpha^2}{2}\|v\|^2.
}

The linear term predicts the change; the quadratic term accounts for curvature. To improve all objectives, we can minimize the largest of these upper bounds on their changes.

Taking the reference step \(\alpha=1/L\) gives

\Formula{
\max_{m\in[M]}\{f_m(x+v/L)-f_m(x)\}
\leq \frac1L\left\{\max_{m\in[M]} g_m^\top v+\frac12\|v\|^2\right\}.
}

Minimizing the right-hand side gives the MGDA direction: \hypertarget{eq-mgda}{}

\TaggedFormula{1.3.2}{
\boxed{
d(x)=\operatorname*{argmin}_{v\in\mathbb{R}^n}
\left\{\max_{m\in[M]} g_m^\top v+\frac12\|v\|^2\right\}.
}
}

This is the steepest-descent formulation of Section 3 \cite{r020}. The coefficient \(1/2\) comes from taking \(\alpha=1/L\) in the smoothness bound. We keep this normalization of \(d(x)\) and choose the actual step length later. The objective in \hyperlink{eq-mgda}{Eq. (1.3.2)} is strongly convex, so the direction is unique. With one objective, it gives the familiar \(d(x)=-\nabla f_1(x)\).

\Detail{Update direction is a weighted combination of the gradients}

We can replace the maximum in \hyperlink{eq-mgda}{Eq. (1.3.2)} by a scalar \(s\):

\Formula{
\min_{v,s}\ s+\frac12\|v\|^2
\qquad\text{subject to}\qquad
g_m^\top v\leq s,\quad m\in[M].
}

Give each inequality a multiplier \(\lambda_m\geq0\). The Lagrangian is

\Formula{
\mathcal{L}(v,s,\lambda)
=\frac12\|v\|^2
+\left(\sum_{m\in[M]}\lambda_m g_m\right)^\top v
+s\left(1-\sum_{m\in[M]}\lambda_m\right).
}

Minimizing over \(s\) forces \(\sum_{m\in[M]}\lambda_m=1\); otherwise the Lagrangian is unbounded below. Minimizing over \(v\) then gives \(v=-\sum_{m\in[M]}\lambda_m g_m\) and the dual objective \(-\frac12\|\sum_{m\in[M]}\lambda_m g_m\|^2\).

The constraints are strictly feasible, for example at \(v=0,s=1\), so strong duality makes this reformulation exact. Maximizing the negative squared norm is equivalent to minimizing the squared norm. Using the simplex \(\Delta_M\) defined above, we obtain \hypertarget{eq-weights}{}

\TaggedFormula{1.3.3}{
\lambda^\star\in
\operatorname*{argmin}_{\lambda\in\Delta_M}
\frac12\left\|\sum_{m\in[M]}\lambda_m g_m\right\|^2,
\qquad
d(x)=-\sum_{m\in[M]}\lambda_m^\star g_m.
}

The weights are computed from the current gradients and can change at every iteration. They are not prescribed preferences over the objectives. Note that \(\lambda^\star\) is not necessarily unique, but \(d(x)\) is unique, which will be discussed below.

This also gives a geometric interpretation: \(-d(x)\) is the point closest to the origin in

\Formula{
C(x)=\operatorname{conv}\{g_1,\ldots,g_M\},
}

the convex hull of the gradients. MGDA moves in the opposite direction.

\Detail{A bi-objective example}

\begin{ExampleBox}
Suppose \(g_1=(1,0)^\top\) and \(g_2=(-2,1)^\top\). Simply taking their negative average gives \((1/2,-1/2)^\top\), whose inner product with \(g_1\) is positive. That direction locally increases the first objective.

Instead, \hyperlink{eq-weights}{Eq. (1.3.3)} chooses weights \((7/10,3/10)\), giving

\Formula{
d=(-1/10,-3/10)^\top.
}

Now \(g_1^\top d=g_2^\top d=-1/10\): both objectives decrease to first order.
\end{ExampleBox}

\begin{figure}[!htbp]
\centering
\includegraphics[width=.61\linewidth,height=.38\textheight,keepaspectratio]{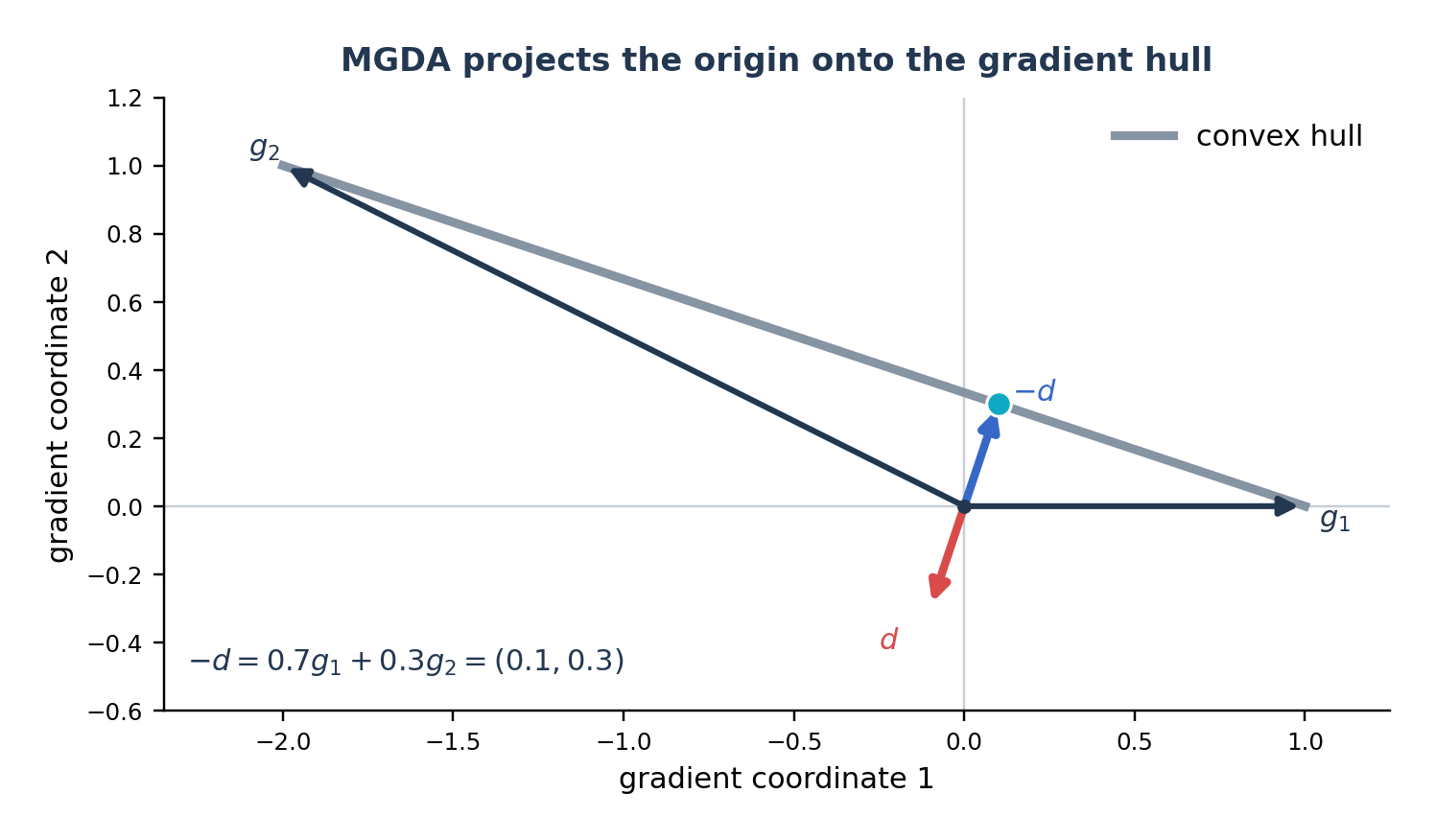}
\FigureText{\textbf{Figure 1.2:} The segment contains all convex combinations of the two gradients. MGDA projects the origin onto this segment and uses its opposite as the update direction.}
\end{figure}

\Detail{Properties of the MGDA direction}

The following proposition collects the basic properties of the MGDA direction. The common-descent inequality \hyperlink{eq-common-descent}{Eq. (1.3.4)} is the central geometric inequality in Lemma 2.1 and Theorem 2.2 \cite{r015}.

\begin{ResultBox}
\textbf{Proposition 3 (Properties of the MGDA direction).}

Fix \(x\in\mathbb{R}^n\) and write \(g_m=\nabla f_m(x)\) and \(d=d(x)\). Let \(\lambda^\star\in\Delta_M\) be any solution of \hyperlink{eq-weights}{Eq. (1.3.3)}. Properties (i), (ii), (iv), and (v) require only differentiability; property (iii) additionally requires the common \(L\)-smoothness assumption above.

\textbf{(i) Uniqueness and norm bound.} The direction \(d\) is unique, even if \(\lambda^\star\) is not, and

\Formula{
\|d\|=\min_{z\in C(x)}\|z\| \leq\min_{m\in[M]}\|g_m\|.
}

\textbf{(ii) Common descent.} Every objective satisfies \hypertarget{eq-common-descent}{}

\TaggedFormula{1.3.4}{
g_m^\top d\leq-\|d\|^2 \quad\text{for every }m\in[M].
}

\textbf{(iii) Decrease with a suitable step.} For every \(\alpha>0\) and \(m\in[M]\),

\Formula{
f_m(x+\alpha d) \leq f_m(x)-\alpha\left(1-\frac{L\alpha}{2}\right)\|d\|^2.
}

Consequently, if \(d\neq0\), every step \(0<\alpha<2/L\) strictly decreases all objectives. Convexity of the objectives is unnecessary.

\textbf{(iv) Pareto stationarity.} The direction vanishes exactly at Pareto-stationary points: \(d=0\) if and only if \(x\) is Pareto stationary.

\textbf{(v) Active weights and optimal value.} Objectives with positive optimal weights have equal directional derivatives: \hypertarget{eq-active-weights}{}

\TaggedFormula{1.3.5}{
\lambda_m^\star>0\ \Longrightarrow\ g_m^\top d=-\|d\|^2, \qquad \max_{m\in[M]}g_m^\top d=-\|d\|^2.
}

The minimum value of the direction subproblem \hyperlink{eq-mgda}{Eq. (1.3.2)} is \(-\frac12\|d\|^2\).
\end{ResultBox}

\textbf{Proof of Proposition 3.}

\textbf{(i)} By \hyperlink{eq-weights}{Eq. (1.3.3)}, \(-d\) is the projection of the origin onto the nonempty, compact convex set \(C(x)\). This projection is unique, so every optimal weight vector gives the same direction \(d\). The weights can still be nonunique, for example when gradients are repeated. Since each \(g_m\in C(x)\), the projection also gives \(\|d\|=\min_{z\in C(x)}\|z\|\leq\min_{m\in[M]}\|g_m\|\).

\textbf{(ii)} For any \(z\in C(x)\), the segment \(-d+t(z+d)\) lies in \(C(x)\) for \(t\in[0,1]\). Since \(-d\) minimizes the squared norm on \(C(x)\), the right derivative of \(\frac12\|-d+t(z+d)\|^2\) at \(t=0\) is nonnegative:

\Formula{
(-d)^\top(z+d)\geq0.
}

Taking \(z=g_m\) and rearranging gives \hyperlink{eq-common-descent}{Eq. (1.3.4)}.

\textbf{(iii)} By \(L\)-smoothness, \(f_m(x+\alpha d)\leq f_m(x)+\alpha g_m^\top d+\frac{L\alpha^2}{2}\|d\|^2\). Substituting (ii) yields the stated bound. When \(d\neq0\) and \(0<\alpha<2/L\), the decrease is strictly positive.

\textbf{(iv)} By \hyperlink{eq-weights}{Eq. (1.3.3)}, \(-d\) is the minimum-norm convex combination of the gradients. Thus \(d=0\) if and only if the minimum-norm value in the stationarity characterization is zero, which is equivalent to Pareto stationarity.

\textbf{(v)} Averaging (ii) with the optimal weights gives

\Formula{
\sum_{m\in[M]}\lambda_m^\star g_m^\top d =(-d)^\top d=-\|d\|^2.
}

Each directional derivative is at most \(-\|d\|^2\), so every term with positive weight must attain equality. Since the weights sum to one, at least one is positive, which also gives the maximum in \hyperlink{eq-active-weights}{Eq. (1.3.5)}. Evaluating the objective in \hyperlink{eq-mgda}{Eq. (1.3.2)} at \(d\) then gives \(-\|d\|^2+\frac12\|d\|^2=-\frac12\|d\|^2\).

\hfill\(\square\)

By (i), the direction norm is a natural stationarity measure. A small value certifies an almost-vanishing convex combination of gradients; it does not by itself certify a small distance to a Pareto optimum. Zero weight does not mean that an objective is ignored: inequality \hyperlink{eq-common-descent}{Eq. (1.3.4)} still applies to it.

\Subtopic{1.3.2 Deterministic algorithm and guarantees}

With the direction available, we still need to choose the step size in the MGDA update \hyperlink{eq-mgda-update}{Eq. (1.3.1)}.

A common choice is componentwise Armijo backtracking, following Sections 4--5 \cite{r020}:

\begin{DefinitionBox}
\textbf{Algorithm 1: Deterministic MGDA}

\begin{enumerate}
\item At \(x_t\), compute every \(\nabla f_m(x_t)\) and solve \hyperlink{eq-weights}{Eq. (1.3.3)}.

\item Stop if \(\|d(x_t)\|\leq\varepsilon\), for a chosen tolerance \(\varepsilon\geq0\).

\item Start with \(\alpha=1\). Repeatedly replace \(\alpha\) by \(\rho\alpha\), with \(\rho\in(0,1)\), until \(f_m(x_t+\alpha d_t)\leq f_m(x_t)+c\alpha\nabla f_m(x_t)^\top d_t\quad\text{for all }m\in[M],\) where \(d_t=d(x_t)\) and \(c\in(0,1)\).

\item Set \(x_{t+1}=x_t+\alpha d_t\) and repeat.
\end{enumerate}
\end{DefinitionBox}

The smoothness bound and \hyperlink{eq-common-descent}{Eq. (1.3.4)} ensure that the Armijo condition holds whenever \(0<\alpha\leq2(1-c)/L\). Backtracking therefore terminates, and every accepted step strictly decreases all objectives when \(d_t\neq0\).

This version uses the unnormalized gradients and exact direction subproblems. Désidéri \cite{r015} also discusses gradient scaling and uses a different step-selection rule. Scaling matters: changing the units of an objective can change the MGDA direction.

The useful distinction is between finding a direction and choosing how far to move. The minimum-norm problem supplies common descent whenever the current point is not Pareto stationary; the line search turns that local property into an actual decrease.

The deterministic analysis uses \(R(x)=\|d(x)\|^2\), with \(d(x)\) defined in \hyperlink{sec-1-3}{Section 1.3}.

\Detail{Smooth nonconvex convergence}

Assume each objective is \textbf{\(L\)-smooth} with a common \(L>0\): \(\|\nabla f_m(x)-\nabla f_m(y)\|\leq L\|x-y\|\) for all \(x,y\) and \(m\). Suppose \textbf{at least one objective}, say \(f_j\), is bounded below by \(f_j^{\inf}>-\infty\). The analysis applies to \textbf{nonconvex objectives} and uses only these smoothness and lower-boundedness assumptions.

\begin{ResultBox}
\textbf{Proposition 4 (Nonconvex rate of deterministic MGDA).}

Let \(d_t=d(x_t)\) and \(x_{t+1}=x_t+L^{-1}d_t\), and suppose the assumptions above hold. Then for every integer \(T\geq1\), \hypertarget{eq-basic-rate}{}

\TaggedFormula{1.3.6}{
\boxed{
\min_{0\leq t<T}R(x_t)
\leq\frac{2L\bigl(f_j(x_0)-f_j^{\inf}\bigr)}{T}.
}
}

Consequently, an iterate with \(\|d(x_t)\|\leq\varepsilon\) is obtained in at most \(O(\varepsilon^{-2})\) iterations, while \(R(x_t)\to0\) along the entire sequence. Every accumulation point, if one exists, is Pareto stationary.
\end{ResultBox}

\textbf{Proof of Proposition 4.} By \(L\)-smoothness and the common-descent inequality \hyperlink{eq-common-descent}{Eq. (1.3.4)},

\TaggedFormula{1.3.7}{
\begin{aligned}
f_m(x_{t+1})
&\leq f_m(x_t)+\frac1L\nabla f_m(x_t)^\top d(x_t)
+\frac{1}{2L}\|d(x_t)\|^2\\
&\leq f_m(x_t)-\frac{1}{2L}R(x_t).
\end{aligned}
}

Apply this bound only to the lower-bounded objective \(f_j\) and sum over \(t=0,\ldots,T-1\):

\TaggedFormula{1.3.8}{
\frac{1}{2L}\sum_{t=0}^{T-1}R(x_t)
\leq f_j(x_0)-f_j(x_T)
\leq f_j(x_0)-f_j^{\inf}.
}

The minimum residual is at most its average, giving \hyperlink{eq-basic-rate}{Eq. (1.3.6)}. Letting \(T\to\infty\) shows \(\sum_{t=0}^\infty R(x_t)<\infty\), hence \(R(x_t)\to0\). The gradients are continuous, so the minimum-norm distance from their convex hull to the origin is continuous in \(x\); any convergent subsequence therefore has a Pareto-stationary limit. \hfill\(\square\)

The proof follows a useful pattern: \textbf{common descent}, \textbf{sufficient decrease}, and a \textbf{lower-bounded objective} imply summability of \(R(x_t)\). The complexity is \(O(\varepsilon^{-2})\) for \(\|d(x_t)\|\leq\varepsilon\), or \(O(\varepsilon^{-1})\) for the squared criterion \(R(x_t)\leq\varepsilon\). Each iteration computes \(M\) gradients and solves a simplex-constrained quadratic subproblem; the bound counts \textbf{full-gradient iterations}. This matches the nonconvex complexity framework of \cite{r056}.

\textbf{Stationarity and iterate convergence.} The theorem establishes convergence of the stationarity measure and Pareto stationarity of accumulation points. Bounded iterates ensure such accumulation points exist, while convergence of the full sequence and Pareto optimality require additional structure. The residual measures \textbf{first-order stationarity}; its relation to solution distance depends on further error-bound conditions.

\Detail{Armijo backtracking and related directions}

\textbf{Armijo backtracking} replaces the fixed step \(1/L\) with a step chosen from objective values. Starting from step size \(1\), choose \(\alpha_t\in\{1,\rho,\rho^2,\ldots\}\), with \(\rho\in(0,1)\), until \textbf{every} objective satisfies

\TaggedFormula{1.3.9}{
f_m(x_t+\alpha_t d_t)
\leq f_m(x_t)+c\alpha_t\nabla f_m(x_t)^\top d_t,
\qquad c\in(0,1).
}

Smoothness guarantees acceptance whenever \(\alpha_t\leq2(1-c)/L\). Thus \(\alpha_t\geq\underline\alpha:=\min\{1,2\rho(1-c)/L\}>0\), and

\TaggedFormula{1.3.10}{
\min_{0\leq t<T}R(x_t)
\leq\frac{f_j(x_0)-f_j^{\inf}}{c\underline\alpha\,T}.
}

The rate is again \(O(\varepsilon^{-2})\) for the direction norm. The same proof extends to approximate directions through two quantitative properties: \textbf{componentwise descent} and \textbf{comparability with the exact MGDA residual}. Lapucci \cite{r057} formalizes this observation using \emph{steepest-descent-related directions} and obtains convergence and complexity guarantees for a broad family of nonconvex methods. For example, suppose an approximate direction \(\widetilde d_t\) satisfies \(\nabla f_m(x_t)^\top\widetilde d_t\leq-a\|\widetilde d_t\|^2\) for every \(m\), together with \(\|\widetilde d_t\|\geq b\|d(x_t)\|\), for constants \(a,b>0\) independent of \(t\). The update \(x_{t+1}=x_t+(a/L)\widetilde d_t\) then satisfies \(f_m(x_{t+1})\leq f_m(x_t)-a^2b^2R(x_t)/(2L)\) by smoothness, giving \(O(\varepsilon^{-2})\) stationarity complexity. The two inequalities give a practical \textbf{relative-quality criterion} for an approximate direction solver.

For convex objectives, appropriate \textbf{multiobjective merit functions} can have faster convergence rates; strong convexity supports linear rates with further regularity \cite{r056}. These rates describe the particular \textbf{merit function or scalarization} analyzed in each theorem.

\Detail{Weaker smoothness assumptions}

The minimum-norm geometry \hyperlink{eq-weights}{Eq. (1.3.3)} and common descent \hyperlink{eq-common-descent}{Eq. (1.3.4)} hold for \textbf{differentiable objectives}. Convergence rates follow by combining them with a quantitative bound on local objective changes. Two important settings are Hölder-continuous gradients and generalized smoothness.

\textbf{Hölder-continuous gradients.} Suppose, for \(0<\nu\leq1\) and \(H>0\), \(\|\nabla f_m(x)-\nabla f_m(y)\|\leq H\|x-y\|^\nu\) for every \(m\). The descent lemma becomes \hypertarget{eq-holder-descent}{}

\TaggedFormula{1.3.11}{
f_m(x+\alpha d)
\leq f_m(x)+\alpha\nabla f_m(x)^\top d
+\frac{H}{1+\nu}\alpha^{1+\nu}\|d\|^{1+\nu}.
}

For \(d=d(x)\neq0\), choose \hypertarget{eq-holder-step}{}

\TaggedFormula{1.3.12}{
\alpha(x)=\left(\frac{1+\nu}{2H}\right)^{1/\nu}
\|d(x)\|^{(1-\nu)/\nu}.
}

Substituting \hyperlink{eq-common-descent}{Eq. (1.3.4)} and \hyperlink{eq-holder-step}{Eq. (1.3.12)} into \hyperlink{eq-holder-descent}{Eq. (1.3.11)} gives

\TaggedFormula{1.3.13}{
f_m(x+\alpha(x)d(x))
\leq f_m(x)-\frac12\left(\frac{1+\nu}{2H}\right)^{1/\nu}
\|d(x)\|^{(1+\nu)/\nu}.
}

Telescoping a lower-bounded objective therefore yields

\TaggedFormula{1.3.14}{
\min_{0\leq t<T}\|d(x_t)\|
=O\!\left(T^{-\nu/(1+\nu)}\right),
\qquad
T=O\!\left(\varepsilon^{-(1+\nu)/\nu}\right).
}

This \textbf{Hölder-smoothness rate} follows directly from the common-descent proof. For \(\nu=1\), it recovers \(O(\varepsilon^{-2})\); smaller \(\nu\) leads to a slower rate. The step length in \hyperlink{eq-holder-step}{Eq. (1.3.12)} adapts to the local norm of the MGDA direction.

\textbf{Generalized \(\ell\)-smoothness.} Neural-network objectives may have curvature that grows with the gradient magnitude, making global \(L\)-smoothness unrealistic. A representative twice-differentiable condition bounds \(\|\nabla^2 f_m(x)\|\) by \(\ell(\|\nabla f_m(x)\|)\) for a nondecreasing function \(\ell\), rather than by one global constant. Zhang et al. \cite{r058} analyze MGDA under their specified generalized-smoothness conditions. Their analysis gives \(O(\varepsilon^{-2})\) deterministic and \(O(\varepsilon^{-4})\) stochastic sample bounds under specified \textbf{Pareto-stationarity and conflict-avoidance criteria}. The analysis combines generalized smoothness with tailored step rules and stochastic-oracle conditions.

\Subtopic{1.3.3 Deterministic extensions and computational cost}

\Detail{Newton, Quasi-Newton, and Curvature-Aware Directions}

Standard MGDA uses a common Euclidean quadratic regularizer \(\|v\|^2/2\). When objectives are ill-conditioned, the resulting direction may be too conservative even though it decreases each objective. Curvature-aware variants modify the local \textbf{direction subproblem}, not merely the outer learning rate.

\textbf{Multiobjective Newton.} A natural local model replaces the linearized changes by second-order approximations:

\TaggedFormula{1.3.15}{
d_N(x)\in\operatorname*{argmin}_{v\in\mathbb R^n}
\max_{m\in[M]}\left\{
\nabla f_m(x)^\top v
+\frac12v^\top\nabla^2f_m(x)v
\right\}.
}

Under \textbf{local strong convexity} and the paper's other regularity assumptions, Fliege, Graña Drummond, and Svaiter (2009) \cite{r059} establish local superlinear convergence, and quadratic convergence with Lipschitz second derivatives. The stronger local rates arise from the \textbf{curvature and regularity} of the second-order model near the solution.

\textbf{Limited-memory quasi-Newton.} Lapucci and Mansueto \cite{r060} use a positive-definite limited-memory approximation to a combination of objective Hessians. Their Wolfe-type line search is well defined in the nonconvex setting, and stronger convexity conditions yield global and \(R\)-linear convergence results. This avoids forming \(M\) full Hessians and is particularly relevant when the decision dimension is large.

\textbf{Barzilai--Borwein scaling.} Chen et al. \cite{r061} address imbalanced objective scales using Barzilai--Borwein-inspired gradient scaling. Their descent framework establishes Pareto-critical accumulation points under the stated conditions and can allow less conservative line-search steps. Gradient scaling changes the geometry of MGDA and allows objective units to influence the resulting \textbf{common-descent direction}.

\Detail{Proximal and Accelerated Multiobjective Methods}

When objectives have nonsmooth regularizers, write \(f_m(x)=h_m(x)+r_m(x)\), where \(h_m\) is smooth and \(r_m\) is proper, convex, and possibly nonsmooth. A multiobjective proximal-gradient step can minimize the worst composite local change:

\TaggedFormula{1.3.16}{
v_t\in\operatorname*{argmin}_{v\in\mathbb R^n}
\left\{\max_{m\in[M]}\Big[
\nabla h_m(x_t)^\top v+r_m(x_t+v)-r_m(x_t)
\Big]+\frac{1}{2\eta_t}\|v\|^2\right\}.
}

This formulation reduces to a scaled MGDA direction when each \(r_m=0\). Tanabe et al. \cite{r062} study proximal methods with and without line search and establish Pareto-stationary accumulation points under their assumptions.

In \textbf{convex composite} problems, \cite{r063} introduce an accelerated proximal variant with an \(O(1/t^2)\) \textbf{merit-function} rate. Sonntag and Peitz \cite{r064} derive inertial multiobjective gradient algorithms and analyze an accelerated \(O(1/t^2)\) merit-value rate in the convex smooth setting. These accelerated rates concern \textbf{convex optimality merit functions}; the squared residual \(R(x_t)\) is the stationarity measure used for nonconvex MGDA above.

\Detail{Constrained and Projected Multiobjective Descent}

For a feasible set \(X\), Pareto stationarity depends on the \textbf{feasible directions} as well as on the objective gradients. The constrained direction must therefore incorporate the geometry of \(X\). For a \textbf{closed convex} set \(X\), one useful feasible-displacement model is

\TaggedFormula{1.3.17}{
v(x)\in\operatorname*{argmin}_{v:\,x+v\in X}
\left\{\max_{m\in[M]}\nabla f_m(x)^\top v
+\frac12\|v\|^2\right\}.
}

Because \(X\) is convex, a step \(x+\alpha v(x)\) stays feasible for \(0\leq\alpha\leq1\). The direction vanishes when there is no feasible direction that strictly decreases every objective to first order; this is \textbf{constrained Pareto stationarity}, which can also be expressed using the feasible tangent/normal cone. For manifolds or nonlinear nonconvex constraints, feasible directions are computed from \textbf{tangent-space or sequential quadratic models} with constraint correction.

Fliege and Vaz \cite{r065} develop an SQP-based constrained, front-oriented algorithm with local Pareto convergence analysis. Désidéri \cite{r066} instead combines tangent-space MGDA directions with a feasibility-correction step. Both illustrate that \textbf{feasibility restoration} is a separate requirement from finding a common-descent direction.

\Detail{Scaling MGDA to large models}

Exact MGDA must obtain all task gradients and solve a small quadratic problem in the task weights. For a network with \(n\) parameters and \(M\) tasks, \textbf{materializing every full gradient} can require \(O(Mn)\) storage before any improvement to the weight solver is considered. The \(M\times M\) Gram matrix \(G^\top G\) is small only when \(M\) is small; constructing it can still require work proportional to \(Mn\). These are separate \textbf{parameter-dimensional} and \textbf{task-dimensional} bottlenecks.

\textbf{Representation-space MGDA (MGDA-UB).} Sener and Koltun \cite{r034} optimize an upper-bound construction using gradients at a shared representation, reducing the cost of forming task-gradient combinations in multi-task networks. The \textbf{representation-space upper bound} determines the weights and associated guarantees, while full-parameter MGDA uses the parameter gradients directly.

\textbf{Fast approximation under generalized smoothness (MGDA-FA).} Zhang et al. \cite{r058} also analyze \textbf{MGDA-FA}, reporting constant extra time/space in their algorithmic cost model while retaining their MGDA accuracy guarantees. The cost statement refers to the \textbf{additional overhead} measured in their algorithmic model.

\Subtopic{1.3.4 Stochastic gradients and exact updates}\label{sec:stochastic-mgda}

\hyperlink{sec-1-3}{Deterministic MGDA} computes a common-descent direction from all objective gradients. In learning problems, those gradients are often estimated from mini-batches. We can still solve the MGDA subproblem \textbf{exactly} at every iteration, but the resulting direction is exact only for the gradient matrix supplied to that subproblem. Stochastic error remains, and the direction is generally biased even when every individual gradient estimate is unbiased.

\begin{QuestionBox}
\emph{Q: If we solve the MGDA direction subproblem exactly using stochastic gradients, when do the iterates approach Pareto stationarity for the empirical objectives?}
\end{QuestionBox}

This section follows v2; September 6 \cite{r068}. The main result covers vanilla stochastic multi-gradient descent (SMG) with growing batches; the paper's Appendix B analyzes fixed-batch momentum variants with the same exact inner solve. Earlier SMG work used increasing batches \cite{r069}, while \cite{r010} analyzed the bias through regularity of the \emph{direction}. The newer proof instead uses regularity of the \emph{direction norm}, which is a simpler stationarity measure.

\Detail{Empirical objectives and stationarity}

\begin{DefinitionBox}
\textbf{Notation.} In this section \(S\) denotes the dataset, whereas \(M\) denotes the number of objectives. Let \(S=(z_1,\ldots,z_N)\) be a fixed dataset and let \(f_{z,m}:\mathbb{R}^n\to\mathbb{R}\) be the loss of objective \(m\in[M]=\{1,\ldots,M\}\) on sample \(z\). The empirical objective and objective vector are

\Formula{
f_{S,m}(x)=\frac1N\sum_{j=1}^N f_{z_j,m}(x),
\qquad
F_S(x)=\bigl(f_{S,1}(x),\ldots,f_{S,M}(x)\bigr)^\top.
}

Write \(G_S(x)=[\nabla f_{S,1}(x),\ldots,\nabla f_{S,M}(x)]\in\mathbb{R}^{n\times M}\) and \(\Delta_M=\{\lambda\in\mathbb{R}^M:\lambda_m\geq0\text{ for }m\in[M],\ \sum_{m\in[M]}\lambda_m=1\}\).
\end{DefinitionBox}

As in the deterministic note, \(x\) is \emph{Pareto stationary} if no direction \(v\) satisfies \(\nabla f_{S,m}(x)^\top v<0\) for every \(m\in[M]\). By the theorem of alternatives, this is equivalent to \(0\in\operatorname{conv}\{\nabla f_{S,m}(x):m\in[M]\}\). We measure its violation by

\TaggedFormula{1.3.18}{
R_S(x):=\min_{\lambda\in\Delta_M}\|G_S(x)\lambda\|^2.
}

Thus \(R_S(x)=0\) exactly at empirical Pareto-stationary points. This is a \textbf{squared} stationarity measure; rates below refer to \(\mathbb{E}[R_S(x_\tau)]\), not to the distance from a Pareto optimum. In particular, a rate for \(R_S\) should not be reported as the same rate for \(\sqrt{R_S}\).

\Detail{Why unbiased task gradients can yield a biased update}

\begin{ExampleBox}
Let \(f_1(x)=f_2(x)=x^2/2\) in one dimension. At \(x=1\), both true gradients equal \(1\), so \hyperlink{eq-weights}{Eq. (1.3.3)} gives \(d(1)=-1\). Let \(\xi\) equal \(+1\) or \(-1\) with probability \(1/2\), and use the unbiased estimates

\TaggedFormula{1.3.19}{
\widehat g_1(1,\xi)=1+2\xi,
\qquad
\widehat g_2(1,\xi)=1-2\xi.
}

Each realization gives the pair \((3,-1)\) or \((-1,3)\). The origin lies in the convex hull of either pair, so \textbf{stochastic MGDA selects \(\widehat d=0\) with probability one}, although the true point is not Pareto stationary. The example shows how instantaneous noisy weights can produce a \textbf{spurious stationary update}.
\end{ExampleBox}

Early stochastic MGDA variants include \cite{r070}, which prove mean-square and almost-sure convergence under their stochastic-algorithm assumptions. Liu and Vicente \cite{r069} make the bias of the stochastic multi-gradient direction explicit and develop rates in convex and strongly convex settings. Their convergence results use distinct \textbf{sampling assumptions and weight-update schemes}.

\Detail{Exact sampled direction and norm stability}

At iteration \(t\), sample a mini-batch \(Z_t\) from \(S\) and form \(Q_t=[q_{t,1},\ldots,q_{t,M}]\), where \(q_{t,m}=\nabla f_{Z_t,m}(x_t)\) is the mini-batch gradient of objective \(m\).

\begin{DefinitionBox}
Vanilla SMG solves the minimum-norm problem completely: \hypertarget{eq-smg-update}{}

\TaggedFormula{1.3.20}{
\lambda_t\in\operatorname*{argmin}_{\lambda\in\Delta_M}\|Q_t\lambda\|^2,
\qquad
d_t=-Q_t\lambda_t,
\qquad
x_{t+1}=x_t+\alpha_t d_t.
}
\end{DefinitionBox}

The optimum weight vector need not be unique, but \(d_t\) is unique: \(-d_t\) is the projection of the origin onto the convex hull of the columns of \(Q_t\). The word \textbf{exact} in \hyperlink{eq-smg-update}{Eq. (1.3.20)} concerns this inner minimum-norm problem. It does not claim that \(Q_t=G_S(x_t)\) or that \(d_t\) equals the full-gradient MGDA direction. In general,

\Formula{
\mathbb{E}[Q_t\mid x_t]=G_S(x_t)
\quad\not\Longrightarrow\quad
\mathbb{E}[d_t\mid x_t]=-G_S(x_t)\lambda^\star_{G_S(x_t)},
}

because \(\lambda_t\) depends nonlinearly on the sampled gradients.

\begin{ResultBox}
\textbf{Proposition 5 (Sampled descent and stability of the stationarity norm).}

For any matrix \(Q=[q_1,\ldots,q_M]\in\mathbb{R}^{n\times M}\), let \(\lambda_Q\in\operatorname*{argmin}_{\lambda\in\Delta_M}\|Q\lambda\|^2\), \(d_Q=-Q\lambda_Q\), and \(r(Q)=\|d_Q\|\). Then:

\textbf{(i)} \(q_m^\top d_Q\leq-\|d_Q\|^2\) for every \(m\in[M]\).

\textbf{(ii)} For all \(Q,Q'\in\mathbb{R}^{n\times M}\),

\TaggedFormula{1.3.21}{
|r(Q)-r(Q')|\leq\|Q-Q'\|_2\leq\|Q-Q'\|_F.
}

The first claim concerns the columns of the matrix used in the update. The second concerns the norm of the MGDA direction, not the direction vector or the optimal weights.
\end{ResultBox}

\textbf{Proof of Proposition 5.} Let \(u=-d_Q=Q\lambda_Q\). Since \(u\) is the projection of the origin onto \(\operatorname{conv}\{q_1,\ldots,q_M\}\), projection optimality gives \(u^\top(q_m-u)\geq0\) for each \(m\). Rearrangement proves (i). For any \(\lambda\in\Delta_M\), the triangle inequality and \(\|\lambda\|_2\leq1\) give \(\|Q\lambda\|\leq\|Q'\lambda\|+\|Q-Q'\|_2\). Choose a minimizer for \(r(Q')\) as the comparator to obtain \(r(Q)\leq r(Q')+\|Q-Q'\|_2\); interchange \(Q\) and \(Q'\) to obtain the reverse inequality. Finally, \(\|Q-Q'\|_2\leq\|Q-Q'\|_F\). \hfill\(\square\)

\begin{ResultBox}
\textbf{Key idea.} Applying (ii) with \(Q'=G_S(x_t)\) gives the key bridge from the stochastic update to empirical stationarity: \hypertarget{eq-stochastic-bridge}{}

\TaggedFormula{1.3.22}{
\sqrt{R_S(x_t)}
=r(G_S(x_t))
\leq\|d_t\|+\|Q_t-G_S(x_t)\|_F.
}

Notice why controlling \(r(Q)=\|d_Q\|\) helps: the direction map itself need not be Lipschitz in \(Q\), and the optimal weights can behave even less regularly Lemma 2 \cite{r068}.
\end{ResultBox}

\Detail{Convergence with growing batches}

\textbf{Assumptions.} Assume every sample loss \(f_{z,m}\) is \(L\)-smooth and every empirical objective is bounded below by \(f_{S,m}^{\inf}:=\inf_x f_{S,m}(x)>-\infty\). Conditional on the history before \(Z_t\) is drawn, suppose the mini-batch gradients are unbiased and satisfy \hypertarget{eq-oracle-assumption}{}

\TaggedFormula{1.3.23}{
\mathbb{E}[q_{t,m}\mid\mathcal F_t]=\nabla f_{S,m}(x_t),
\qquad
\mathbb{E}\!\left[\|q_{t,m}-\nabla f_{S,m}(x_t)\|^2\mid\mathcal F_t\right]
\leq\frac{\sigma^2}{|Z_t|}.
}

Here \(\mathcal F_t\) contains the randomness before the batch at iteration \(t\). Independent uniform sampling \emph{with replacement} from the fixed dataset gives the first condition; a uniform per-sample variance bound gives the second. No bounded-gradient assumption is used. Let \(A_T=\sum_{t=0}^{T-1}\alpha_t\) and \(V_T=\sum_{t=0}^{T-1}\alpha_t/|Z_t|\). Choose an output index \(\tau\) independently of the batches with \(\Pr(\tau=t)=\alpha_t/A_T\).

\begin{ResultBox}
\textbf{Theorem 1 (Exact SMG updates with growing batches; \cite{r068}, Theorem 1).}

Under the assumptions above, let \(x_0\) be deterministic and let \hyperlink{eq-smg-update}{Eq. (1.3.20)} use deterministic step sizes \(0<\alpha_t\leq1/(2L)\) and batch sizes \(|Z_t|\geq1\). For every objective \(m\in[M]\),

\TaggedFormula{1.3.24}{
\hypertarget{eq-smg-rate}{}\mathbb{E}[R_S(x_\tau)]
\leq
\frac{8\bigl(f_{S,m}(x_0)-f_{S,m}^{\inf}\bigr)
+(4+2M)\sigma^2 V_T}{A_T}.
}

The expectation includes both the sampled batches and the randomized output index.
\end{ResultBox}

\textbf{Proof of Theorem 1.} Set \(\xi_{t,m}=q_{t,m}-\nabla f_{S,m}(x_t)\) and \(E_t=Q_t-G_S(x_t)\). Proposition 5(i) and Young's inequality imply \(\nabla f_{S,m}(x_t)^\top d_t\leq-\frac12\|d_t\|^2+\frac12\|\xi_{t,m}\|^2\). The smoothness bound, \(x_{t+1}=x_t+\alpha_t d_t\), and \(L\alpha_t\leq1/2\) therefore give

\Formula{
f_{S,m}(x_{t+1})
\leq f_{S,m}(x_t)-\frac{\alpha_t}{4}\|d_t\|^2
+\frac{\alpha_t}{2}\|\xi_{t,m}\|^2.
}

By \hyperlink{eq-stochastic-bridge}{Eq. (1.3.22)} and \((a+b)^2\leq2a^2+2b^2\), we also have \(R_S(x_t)\leq2\|d_t\|^2+2\|E_t\|_F^2\). Eliminating \(\|d_t\|^2\) yields

\Formula{
\alpha_tR_S(x_t)
\leq8\bigl(f_{S,m}(x_t)-f_{S,m}(x_{t+1})\bigr)
+2\alpha_t\|E_t\|_F^2+4\alpha_t\|\xi_{t,m}\|^2.
}

Take expectations, use \(\mathbb E\|E_t\|_F^2\leq M\sigma^2/|Z_t|\) and \(\mathbb E\|\xi_{t,m}\|^2\leq\sigma^2/|Z_t|\), then sum over \(t\). The objective values telescope and the lower bound \(f_{S,m}^{\inf}\) gives the numerator of \hyperlink{eq-smg-rate}{Eq. (1.3.24)}. Division by \(A_T\) converts the weighted average into \(\mathbb E[R_S(x_\tau)]\). \hfill\(\square\)

\textbf{Corollary (Linearly growing batches).} For a constant step size \(\alpha\in(0,1/(2L)]\) and linearly growing batches \(|Z_t|\geq b(t+1)\), the harmonic-sum bound \(V_T\leq(\alpha/b)(1+\log T)\) gives

\TaggedFormula{1.3.25}{
\mathbb E[R_S(x_\tau)]
\leq
\frac{8\bigl(f_{S,m}(x_0)-f_{S,m}^{\inf}\bigr)}{\alpha T}
+\frac{(4+2M)\sigma^2(1+\log T)}{bT}
=\widetilde O(T^{-1})
}

for fixed problem parameters. This is an \textbf{iteration} rate; when \(|Z_t|=\Theta(t+1)\), the total number of individual sample-gradient evaluations through iteration \(T\) is \(\Theta(T^2)\). The theorem also covers other deterministic batch and step schedules through the ratio \(V_T/A_T\).

\Detail{Regularity-aware MoRe}

Huang and Chen, v2; October 23 \cite{r071} analyze \textbf{MoRe}: solve MGDA when the sampled matrix passes a reduced-nondegeneracy test; otherwise use fixed scalarization weights \(\bar\lambda\in\Delta_M\), skipping the MGDA solve.

\begin{ResultBox}
Their revised Theorem 1 gives \(\widetilde O(T^{-1})\) squared empirical PS convergence. Define \(\Phi(x)=\bar\lambda^\top F_S(x)\) and \(\Delta_0=\Phi(x_0)-\inf_x\Phi(x)\). For constant \(0<\alpha\leq1/(2L)\) and any positive thresholds \(\mu_t\),

\Formula{
\mathbb E\!\left[\min_{0\leq t<T}R_S(x_t)\right]
\leq\frac1T\sum_{t=0}^{T-1}\mathbb E[R_S(x_t)]
\leq
\frac{8\Delta_0}{\alpha T}
+\frac{6M\sigma^2}{T}\sum_{t=0}^{T-1}\frac1{|Z_t|}
=\widetilde O(T^{-1})
\quad\text{when }|Z_t|=\Theta(t+1).
}

The average bound appears in Appendix B.C and also applies to a uniformly sampled iterate. For general \(M\), the PS result requires smoothness, finite lower bounds, and unbiased gradients with bounded variance; bounded gradients and uniform nondegeneracy are unnecessary.
\end{ResultBox}

The separate conflict-avoidance theorem assumes \(M=2\) and bounded gradients. With linear batches and \(\mu_t=\Theta((t+1)^{-1/2})\), the expected \textbf{squared direction error} is \(O((t+1)^{-1/2})\).

\Detail{Exact updates with fixed batches: MoCo and MoCo+}

Growing batches are not the only way to control the discrepancy in \hyperlink{eq-stochastic-bridge}{Eq. (1.3.22)}. Appendix B of \cite{r068} uses a fixed batch size and a tracked gradient matrix \(Y_t=[y_{t,1},\ldots,y_{t,M}]\). Both variants initialize \(Y_0=\nabla F_{Z_0}(x_0)\), then make the \textbf{same exact MGDA update}

\TaggedFormula{1.3.26}{
\lambda_t\in\operatorname*{argmin}_{\lambda\in\Delta_M}\|Y_t\lambda\|^2,
\qquad
d_t=-Y_t\lambda_t,
\qquad
x_{t+1}=x_t+\alpha_t d_t.
}

Here \(\nabla F_Z(x)\) denotes the matrix of all mini-batch objective gradients at \(x\). After computing \(x_{t+1}\), draw a fresh batch \(Z_{t+1}\). The two methods differ in how they update \(Y_t\):

\begin{itemize}[label=\(\bullet\)]
\item \textbf{MoCo} uses exponential gradient tracking \cite{r019}:
\Formula{
Y_{t+1}=(1-\beta_{t+1})Y_t+\beta_{t+1}\nabla F_{Z_{t+1}}(x_{t+1}).
}

\item \textbf{MoCo+} uses a corrected momentum estimator \cite{r072}:
\Formula{
Y_{t+1}
=\nabla F_{Z_{t+1}}(x_{t+1})
+(1-\gamma_{t+1})
\bigl(Y_t-\nabla F_{Z_{t+1}}(x_t)\bigr).
}
\end{itemize}

For MoCo+, both gradient evaluations use the \textbf{same fresh batch}, drawn after \(x_{t+1}\) has been fixed. This coupling controls the noise in the gradient difference. These are the exact-inner-solve variants analyzed in the paper; the originally proposed momentum algorithms may use an inexact inner step or regularization.

The proof keeps the same two ingredients as Theorem 1: descent up to the matrix error \(E_t=Y_t-G_S(x_t)\) and the stability bound \(R_S(x_t)\leq2\|d_t\|^2+2\|E_t\|_F^2\). Momentum supplies a recursion for \(\mathbb E\|E_t\|_F^2\). The comparison below adapts v2, Table 2 \cite{r068}, including the original momentum methods alongside the exact-solve variants. The MoRe row uses Huang and Chen's October v2 \cite{r071}, which supersedes the older MoRe rate in that table. Rates concern the squared PS measure in each paper's setting; \(T\) counts outer iterations and \(\widetilde O\) hides logarithmic factors.

\begingroup
\footnotesize
\setlength{\tabcolsep}{3pt}
\renewcommand{\arraystretch}{1.16}
\begin{longtable}{@{}>{\raggedright\arraybackslash}p{\dimexpr(\linewidth-8\tabcolsep)*21/100\relax}>{\raggedright\arraybackslash}p{\dimexpr(\linewidth-8\tabcolsep)*12/100\relax}>{\raggedright\arraybackslash}p{\dimexpr(\linewidth-8\tabcolsep)*20/100\relax}>{\raggedright\arraybackslash}p{\dimexpr(\linewidth-8\tabcolsep)*26/100\relax}>{\raggedright\arraybackslash}p{\dimexpr(\linewidth-8\tabcolsep)*21/100\relax}@{}}
\toprule
\textbf{Method} & \textbf{Batch} & \textbf{Used continuity} & \textbf{Variance/bias control} & \textbf{Squared PS measure convergence rate} \\
\midrule\endhead
\bottomrule\endfoot
SMG (prior) \cite{r069} & \(\Theta(t+1)\) & Assumed Lipschitz \(\lambda_Q^\star\) & Growing batches & convex rates only, no nonconvex PS rate \\\addlinespace[3pt]
CR-MOGM \cite{r073} & \(\Theta(1)\) & --- & Exponential averaging of aggregation weights & \(O(T^{-1/4})\) \\\addlinespace[3pt]
MoCo\(^\dagger\) \cite{r019} & \(\Theta(1)\) & --- & Momentum on gradients, regularization, and one inner SGD step & \(O(T^{-1/2})\) \\\addlinespace[3pt]
SMG (reanalysis) \cite{r010} & \(\Theta(t+1)\) & Proved \(\frac{1}{2}\)-Hölder direction \(d_Q\) & Growing batches & \(\widetilde{O}(T^{-1/4})\) \\\addlinespace[3pt]
ASSMG\(^\ddagger\) \cite{r177} & Adaptive & Assumed Lipschitz \(\lambda_Q^\star\) & Adaptive batches with a relative-error batch test & \(O(T^{-1})\) \\\addlinespace[3pt]
MoCo+ \cite{r072} & \(\Theta(1)\) & --- & STORM-type momentum on gradients and one inner SGD step & \(O(T^{-2/3})\) \\\addlinespace[3pt]
MoRe (v2, Theorem 1 \cite{r071}) & \(\Theta(t+1)\) & Proved Lipschitz norm \(\|d_Q\|\) for PS analysis & Regularity test and fixed-weight scalarization fallback & \(\widetilde{O}(T^{-1})\) \\\addlinespace[3pt]
SMG (reanalysis, Theorem 1 \cite{r068}) & \(\Theta(t+1)\) & Proved Lipschitz norm \(\|d_Q\|\) & Growing batches & \(\widetilde{O}(T^{-1})\) \\\addlinespace[3pt]
MoCo (exact MGDA, reanalysis, Theorem 4 \cite{r068}) & \(\Theta(1)\) & Proved Lipschitz norm \(\|d_Q\|\) & Exponential-type momentum on gradients & \(O(T^{-1/2})\) \\\addlinespace[3pt]
MoCo+ (exact MGDA, Theorem 5 \cite{r068}) & \(\Theta(1)\) & Proved Lipschitz norm \(\|d_Q\|\) & STORM-type momentum on gradients & \(\widetilde{O}(T^{-2/3})\) \\
\end{longtable}
\endgroup

In the ``Used continuity'' column, ``Assumed'' means an extra hypothesis, ``Proved'' means an established property, and ``---'' means no continuity of the unregularized MGDA map is invoked directly. MoRe v2 uses norm stability for PS convergence; direction regularity motivates its branch test.

The MoCo rate marked \(\dagger\) is its original Theorem 3: it requires bounded gradients and objective values along the trajectory, plus a bias condition satisfied by unbiased oracles. Its Theorem 1 gives \(O(T^{-1/12})\) under weaker conditions. CR-MOGM's nonconvex result also assumes bounded gradients and trajectory objective values. The ASSMG rate marked \(\ddagger\) uses adaptive batches without a total stochastic-gradient evaluation bound. The 2024 SMG reanalysis uses bounded gradients; \cite{r068}'s exact-solve results and MoRe v2's PS theorem do not. These iteration rates have different sampling costs and guarantee settings.

For the exact-solve MoCo rate in Theorem 4, \(\alpha_t,\beta_{t+1}=\Theta(T^{-1/2})\) are constant over a fixed horizon, with sufficiently small constants; diminishing schedules proportional to \((t+1)^{-1/2}\) instead give \(\widetilde O(T^{-1/2})\). For exact-solve MoCo+, Theorem 5 uses \(\alpha_t=\Theta((t+1)^{-1/3})\) and \(\gamma_{t+1}=c_\gamma\alpha_t^2\) with admissible constants. Both use fixed batches; MoCo+ evaluates each fresh batch at two consecutive iterates.

The point of the analysis is that exact solution of the inner MGDA problem preserves a useful projection inequality, while the stochastic estimator error determines whether that sampled direction says anything about empirical Pareto stationarity. The norm stability in Proposition 5 connects those two pieces without imposing Lipschitz continuity on the weights.

\Subtopic{1.3.5 Inexact and reused weight updates}\label{sec:inexact-mgda}

An exact MGDA solve minimizes a quadratic over \(\Delta_M\) before each model update. An inexact method instead carries its weights across iterations and takes one or a few projected steps. This saves aggregation work but introduces an additional error: the chosen combination need not satisfy the projection inequality in Proposition 5(i). The original MoCo and MoCo+ belong to this class; the exact-solve variants above replace their weight recursion by a complete minimum-norm solve.

\Detail{Descent with inexact updates}

For a matrix estimate \(Q_t\) and any feasible weights \(\lambda_t\in\Delta_M\), set \(u_t=Q_t\lambda_t\), \(d_t=-u_t\), and \(x_{t+1}=x_t-\alpha_tu_t\). Define the inner optimality residual

\TaggedFormula{1.3.27}{
\eta_t:=\max_{m\in[M]}\bigl\{\|u_t\|^2-q_{t,m}^\top u_t\bigr\}
=\max_{\lambda\in\Delta_M}
\left\langle Q_t^\top Q_t\lambda_t,\lambda_t-\lambda\right\rangle
\geq0.
}

This is the Frank--Wolfe gap of \(h_t(\lambda)=\frac12\|Q_t\lambda\|^2\) at \(\lambda_t\). It vanishes at an exact minimizer and gives \(q_{t,m}^\top d_t\leq-\|d_t\|^2+\eta_t\) for every objective. Norm stability still gives

\Formula{
R_S(x_t)\leq2\|u_t\|^2+2\|E_t\|_F^2,
\qquad E_t:=Q_t-G_S(x_t),
}

because \(r(Q_t)\leq\|Q_t\lambda_t\|\) for every feasible \(\lambda_t\). Thus, approximation affects the descent inequality even though the stationarity comparison survives.

\begin{ResultBox}
\textbf{Proposition 6 (An inexact-update extension of Theorem 1; derived here).}

Suppose the empirical objectives are \(L\)-smooth and bounded below, and \(x_0\) is deterministic. Let \(Q_t\) be any gradient-matrix estimates, let \(\lambda_t\in\Delta_M\), and assume the expectations below are finite. With deterministic \(0<\alpha_t\leq1/(2L)\) and an independent output index satisfying \(\Pr(\tau=t)=\alpha_t/A_T\), for every \(m\in[M]\), \hypertarget{eq-inexact-rate}{}

\TaggedFormula{1.3.28}{
\mathbb E[R_S(x_\tau)]
\leq\frac{1}{A_T}\left[
8\bigl(f_{S,m}(x_0)-f_{S,m}^{\inf}\bigr)
+\sum_{t=0}^{T-1}\alpha_t\left(
8\mathbb E[\eta_t]
+2\mathbb E\|E_t\|_F^2
+4\mathbb E\|E_{t,m}\|^2
\right)\right],
}

where \(E_{t,m}\) is the \(m\)-th column of \(E_t\).
\end{ResultBox}

\textbf{Proof of Proposition 6.} Since \(\nabla f_{S,m}(x_t)=q_{t,m}-E_{t,m}\), the residual inequality and Young's inequality give

\Formula{
\nabla f_{S,m}(x_t)^\top d_t
\leq-\frac12\|d_t\|^2+\eta_t+\frac12\|E_{t,m}\|^2.
}

Smoothness and \(L\alpha_t\leq1/2\) imply

\Formula{
f_{S,m}(x_{t+1})
\leq f_{S,m}(x_t)-\frac{\alpha_t}{4}\|d_t\|^2
+\alpha_t\eta_t+\frac{\alpha_t}{2}\|E_{t,m}\|^2.
}

Use \(R_S(x_t)\leq2\|d_t\|^2+2\|E_t\|_F^2\), rearrange, take expectations, and telescope as in Theorem 1. \hfill\(\square\)

\textbf{Consequence.} For raw mini-batch gradients satisfying \hyperlink{eq-oracle-assumption}{Eq. (1.3.23)}, \hyperlink{eq-inexact-rate}{Eq. (1.3.28)} is exactly \hyperlink{eq-smg-rate}{Eq. (1.3.24)} plus \(8A_T^{-1}\sum_t\alpha_t\mathbb E[\eta_t]\). Hence a fixed nonzero inner tolerance leaves an error floor in this bound. With constant steps and linear batches, \(\mathbb E[\eta_t]=O((t+1)^{-1})\) suffices to preserve \(\widetilde O(T^{-1})\) convergence. These are sufficient conditions derived here, not the convergence theorems of the methods below. Their fixed-batch proofs exploit estimator recursions or telescoping weight errors rather than requiring this nonnegative residual to be small at every iteration.

\Detail{Momentum and double sampling control different errors}

\textbf{MoCo and MoCo+.} Fernando et al. \cite{r019} use a tracked matrix \(Y_t\) and a projected weight step of the form

\Formula{
\lambda_{t+1}
=\Pi_{\Delta_M}\!\left[\lambda_t-\gamma_t
\bigl(Y_t^\top Y_t+\rho_t I\bigr)\lambda_t\right].
}

Here \(\gamma_t\) is a weight stepsize and \(\rho_t\geq0\) regularizes the weight problem; this notation is local to this subsection.

The model step uses \(Y_t\lambda_t\) in the original MoCo ordering. Gradient tracking controls sampling error, while the projected recursion controls weight error. Positive regularization makes the weight problem strongly convex; it also changes its minimizer. The best displayed \(O(T^{-1/2})\) rate is Theorem 3 under the boundedness and oracle conditions noted above.

MoCo+ \cite{r072} combines a STORM-type recursive gradient estimator with an inexact weight step. Its \(O(T^{-2/3})\) squared PS rate improves the sampling exponent, while avoiding a complete MGDA solve at each iteration. The exact-solve MoCo+ analysis above has the same exponent up to logarithms, with a different inner update and assumptions.

\textbf{MoDo.} Chen et al. \cite{r010} estimate the Gram-matrix action using two independent gradient samples. Conditional on the history \(\mathcal F_t\), for history-measurable \(\lambda_t\) and independent unbiased \(Q_t^{(1)},Q_t^{(2)}\),

\Formula{
\mathbb E\!\left[(Q_t^{(1)})^\top Q_t^{(2)}\lambda_t\mid\mathcal F_t\right]
=G_S(x_t)^\top G_S(x_t)\lambda_t.
}

A single projected step uses this estimator plus \(\rho\lambda_t\). Double sampling removes the covariance term that appears in \(\mathbb E[Q_t^\top Q_t]\); it does not make the nonlinear MGDA direction unbiased. Remark 3 gives the squared empirical PS bound \(O((\alpha T)^{-1}+\alpha+\gamma+\rho)\), yielding \(O(T^{-1/2})\) for \(\alpha,\gamma=\Theta(T^{-1/2})\) and \(\rho=O(T^{-1/2})\). Its CA-distance bound can remain constant under this choice. The reference is the expanded JMLR version of the NeurIPS 2023 paper listed in Chen's table.

\textbf{SDMGrad.} Xiao et al. \cite{r036} use independent double sampling for a direction-oriented weight problem. With the gradient \(g_0(x)=G_S(x)\bar\lambda\) of a fixed reference scalarization and parameter \(\kappa\geq0\), its target and sampled model step are (with \(q_{0,t}=Q_t\bar\lambda\))

\Formula{
\min_{\lambda\in\Delta_M}\frac12\|G_S(x)\lambda+\kappa g_0(x)\|^2,
\qquad
x_{t+1}=x_t-\alpha_t\bigl(Q_t\lambda_t+\kappa q_{0,t}\bigr).
}

The case \(\kappa=0\) recovers the MGDA target. Theorem 3 gives \(O(T^{-1/2})\) squared PS convergence with one inner projected step, constant \(\kappa\), and fixed batches. This setting permits constant-level CA error. Requiring vanishing CA error uses a different inner-work budget; the displayed rate does not claim both properties at the same cost.

\Detail{Comparison of inexact, modified, and reused updates}

The table selects the corresponding rows of v2, Table 2 \cite{r068}. It retains the five-column format above. ``---'' means that the analysis does not directly assume continuity of the unregularized MGDA weights or direction; regularized weight maps can still have useful regularity. The rates suppress objective-count dependence and use each source's objective and probability setting.

\begingroup
\footnotesize
\setlength{\tabcolsep}{3pt}
\renewcommand{\arraystretch}{1.16}
\begin{longtable}{@{}>{\raggedright\arraybackslash}p{\dimexpr(\linewidth-8\tabcolsep)*22/100\relax}>{\raggedright\arraybackslash}p{\dimexpr(\linewidth-8\tabcolsep)*12/100\relax}>{\raggedright\arraybackslash}p{\dimexpr(\linewidth-8\tabcolsep)*16/100\relax}>{\raggedright\arraybackslash}p{\dimexpr(\linewidth-8\tabcolsep)*31/100\relax}>{\raggedright\arraybackslash}p{\dimexpr(\linewidth-8\tabcolsep)*19/100\relax}@{}}
\toprule
\textbf{Method} & \textbf{Batch} & \textbf{Used continuity} & \textbf{Variance/bias control} & \textbf{Squared PS measure convergence rate} \\
\midrule\endhead
\bottomrule\endfoot
CR-MOGM \cite{r073} & \(\Theta(1)\) & --- & Weight momentum and one inner SGD step & \(O(T^{-1/4})\) \\\addlinespace[3pt]
MoCo\(^\dagger\) \cite{r019} & \(\Theta(1)\) & --- & Gradient momentum, regularized weights, one projected weight step & \(O(T^{-1/2})\) \\\addlinespace[3pt]
MoDo (NeurIPS 2023 precursor) \cite{r010} & \(\Theta(1)\) & --- & Independent double sampling and one projected weight step & \(O(T^{-1/2})\) \\\addlinespace[3pt]
SDMGrad\(^\S\) \cite{r036} & \(\Theta(1)\) & --- & Double sampling; one weight step for a direction-oriented target & \(O(T^{-1/2})\) \\\addlinespace[3pt]
MoCo+ \cite{r072} & \(\Theta(1)\) & --- & STORM-type gradient momentum and one projected weight step & \(O(T^{-2/3})\) \\\addlinespace[3pt]
SGSMGrad\(^\P\) \cite{r058} & \(\Theta(1)\) & --- & Double sampling, one weight step, high-probability control & \(O(T^{-1/2})\) \\\addlinespace[3pt]
PSMGD\(^\ast\) \cite{r004} & \(\Theta(1)\) & --- & Periodic subproblem solves and blended, reused weights & \(O(T^{-1/2})\) \\
\end{longtable}
\endgroup

\(\dagger\) MoCo's rate uses its stronger Theorem 3 assumptions; \(O(T^{-1/12})\) is the weaker-condition guarantee. \(\S\) SDMGrad's one-step rate allows constant-level CA error. \(\P\) SGSMGrad's rate is a high-probability guarantee under generalized smoothness, not an expectation bound under the globally \(L\)-smooth assumptions of Proposition 6. \(\ast\) PSMGD solves a subproblem periodically and reuses weights, so it is included as a related approximation to the current MGDA update rather than a one-step inner solver.

\textbf{Related mechanisms.} CR-MOGM averages aggregation weights to reduce their correlation with current gradient noise \cite{r073}. Its framework also permits base aggregation rules beyond MGDA, so a weight-averaging step should not be identified with gradient tracking.

SGSMGrad \cite{r058} combines double sampling with projected weight updates under generalized \(\ell\)-smoothness. Its analysis controls objective values and gradient sizes through a stopping-time argument, without assuming globally bounded gradients. The stochastic theorem gives an \(O(\epsilon^2)\) average squared stationarity bound with high probability after \(T=\Theta(\epsilon^{-4})\) iterations, explaining the \(O(T^{-1/2})\) entry. Stronger iteration-wise CA guarantees require additional warm-start and batch costs.

PSMGD \cite{r004} computes a new sampled MGDA solution every prescribed number of iterations, blends it with earlier weights, and reuses the weights between refreshes. Its nonconvex theorem assumes smoothness, unbiased gradients with bounded variance, bounded weights and gradients, and an upper bound on objective values. The approximation error comes from blending and staleness even when each scheduled subproblem is solved exactly. The reported rate requires the paper's prescribed parameter choices; it does not cover arbitrary refresh intervals.

These methods reduce different costs and errors: momentum improves gradient estimates, double sampling estimates the weight gradient without a same-sample covariance bias, and periodic updates reduce weight-refresh frequency. Small PS error alone does not imply that every update closely tracks the exact MGDA direction. For fixed-size batches and a fixed number of sampling calls per iteration, squared PS rates of \(T^{-1/2}\) and \(T^{-2/3}\) correspond to \(O(\epsilon^{-2})\) and \(O(\epsilon^{-3/2})\) sampling costs for a squared PS tolerance \(\epsilon\), respectively, with the stated qualifications. Growing-batch SMG's \(\widetilde O(T^{-1})\) iteration rate instead uses \(\Theta(T^2)\) samples. Comparing iteration exponents therefore also requires checking sampling, inner-solve work, and the desired CA guarantee.

\Topic{1.4 Other Gradient Weighting and Manipulation Methods}\label{sec:1.4}\hypertarget{sec-1-4}{}

Beyond MGDA, these methods balance task gradients or modify them to address conflicts during training.

\Subtopic{1.4.1 Mechanisms and taxonomy}

This section combines Part IV of the AAAI 2024 tutorial \cite{r012} with the single-solution taxonomy in Section 3 and Figure 2 of the survey \cite{r013}. Task losses are objectives; the methods differ in how they balance losses, weight gradients, or modify gradient signals.

Using the notation above, at a fixed \(\mathbf{x}\in\mathbb R^d\), let

\Formula{
\mathbf{g}_s=\nabla f_s(\mathbf{x}),\qquad
G=G(\mathbf{x})=[\mathbf{g}_1,\ldots,\mathbf{g}_S]\in\mathbb R^{d\times S},\qquad
\mathbf{g}_0=\frac1S\sum_{s\in[S]}\mathbf{g}_s,\qquad
f_0(\mathbf{x})=\frac1S\sum_{s\in[S]}f_s(\mathbf{x}).
}

Here \(\mathbf{g}_0=\nabla f_0(\mathbf{x})\) is the \textbf{average gradient}, not a zeroth task. Every method below uses the update convention

\Formula{
\mathbf{x}_{t+1}=\mathbf{x}_t+\eta_t \mathbf{d}_t,\qquad \eta_t>0.
}

Thus \(\mathbf{d}\) is the direction actually added to \(\mathbf{x}\), and \(-\mathbf{d}\) is the gradient-like vector shown in the figure. Pairwise conflict means \(\mathbf{g}_i^\top \mathbf{g}_j<0\); common first-order descent requires the stronger condition \(\mathbf{g}_s^\top \mathbf{d}<0\) for \textbf{every} \(s\in[S]\). The formulas describe unconstrained updates of the shared parameters using exact gradients.

\Detail{What is balanced or modified?}

\textbf{Loss balancing} chooses or learns coefficients in a scalar objective, such as \(\sum_s w_s f_s(\mathbf{x})\). With the weights held fixed during the model step, its gradient is \(G\mathbf{w}\). \textbf{Gradient weighting} chooses coefficients using gradient geometry or training dynamics and takes \(\mathbf{d}=-G\mathbf{w}\); the coefficient constraints depend on the method. \textbf{Gradient manipulation} first changes individual gradient signals, then aggregates them. These describe mechanisms: a projection can also be expressed as a linear combination of the original gradients.

\par\addvspace{9pt}
\noindent\begin{minipage}{\linewidth}
\centering
\begingroup\setlength{\fboxsep}{4pt}
\setlength{\unitlength}{1pt}
\resizebox{.93\linewidth}{!}{%
\begin{picture}(450,119)(0,-21)
\put(0,43){\Node{72pt}{28pt}{\textbf{Find one solution}}}
\put(81,62){\vector(1,1){30}}
\put(81,60){\vector(1,-1){30}}
\put(112,73){\Node{126pt}{33pt}{\textbf{Loss balancing}\\UW, IMTL-L, RLW}}
\put(112,12){\Node{126pt}{28pt}{\textbf{Gradient balancing}}}
\put(247,31){\vector(1,1){44}}
\put(247,30){\vector(4,-1){44}}
\put(292,56){\Node{150pt}{39pt}{\textbf{Gradient weighting}\\MGDA, CAGrad, Nash-MTL\\GradNorm, IMTL-G}}
\put(292,0){\Node{150pt}{31pt}{\textbf{Gradient manipulation}\\PCGrad, GradVac, GradDrop}}
\end{picture}}\par\vspace{3pt}%
\endgroup
\FigureText{\textbf{Figure 1.3:} Single-solution branch of the survey taxonomy, with representative methods.

Adapted from Chen et al., Figure 2 and Section 3 \cite{r013}. Here, CAGrad is classified as gradient weighting; ``gradient manipulation'' also has a broader usage in the literature.}
\end{minipage}\par

\begingroup
\setlength{\parskip}{7pt plus 1pt minus 1pt}
\addtolength{\abovedisplayskip}{3pt}
\addtolength{\belowdisplayskip}{3pt}
\addtolength{\abovedisplayshortskip}{3pt}
\addtolength{\belowdisplayshortskip}{3pt}
\Subtopic{1.4.2 Gradient weighting}

Gradient-based treatment of multiple objectives predates modern multi-task learning. Mukai \cite{r055} provides an early algorithmic foundation for multicriterion optimization.

\textbf{MGDA baseline.} \hyperlink{sec-1-3}{Section 1.3} derives the minimum-norm gradient combination and its common-descent certificate. The methods below choose or alter gradient updates using different criteria.

\textbf{CAGrad: control departure from the average gradient.} Conflict-Averse Gradient Descent chooses the direction with the best worst-task first-order improvement inside a ball around \(-\mathbf{g}_0\) \cite{r026}:

\Formula{
\mathbf{d}_{\mathrm{CA}}\in\operatorname*{argmax}_{\mathbf{v}\in\mathbb R^d}
\min_{s\in[S]}\bigl(-\mathbf{g}_s^\top \mathbf{v}\bigr)
\qquad\text{subject to}\qquad
\|\mathbf{v}+\mathbf{g}_0\|\leq c\|\mathbf{g}_0\|.
}

For \(c>0\), write \(\mathbf{g}_{\mathbf{w}}=G\mathbf{w}\). The corresponding weight problem and direction are

\Formula{
\mathbf{w}^{\mathrm{CA}}\in\operatorname*{argmin}_{\mathbf{w}\in\Delta_S}
\left\{\mathbf{g}_0^\top \mathbf{g}_{\mathbf{w}}+c\|\mathbf{g}_0\|\,\|\mathbf{g}_{\mathbf{w}}\|\right\},
\qquad
\mathbf{d}_{\mathrm{CA}}=-\mathbf{g}_0-c\|\mathbf{g}_0\|\frac{\mathbf{g}_{\mathbf{w}^{\mathrm{CA}}}}{\|\mathbf{g}_{\mathbf{w}^{\mathrm{CA}}}\|},
}

where the direction formula applies when \(\mathbf{g}_{\mathbf{w}^{\mathrm{CA}}}\neq0\); degenerate cases can be handled through the primal problem. For \(c=0\), \(\mathbf{d}_{\mathrm{CA}}=-\mathbf{g}_0\). The normalization factor in the second term is needed to satisfy the ball constraint. When \(0\leq c<1\) and \(\mathbf{g}_0\neq0\), every feasible \(\mathbf{v}\) satisfies \(\mathbf{g}_0^\top \mathbf{v}\leq-(1-c)\|\mathbf{g}_0\|^2<0\). CAGrad therefore preserves descent of the \textbf{average} objective, while improving the worst-task linear prediction within that neighborhood; it need not decrease every individual objective.

The CAGrad panel of Figure 1.4 shows the ball centered at \(\mathbf{g}_0\) in gradient space: the red arrow is \(-\mathbf{d}_{\mathrm{CA}}\), while the actual parameter update points in the opposite direction.

\textbf{Nash-MTL: choose weights through bargaining.} Nash-MTL treats each task's predicted improvement as a utility in a bargaining problem \cite{r030}. Under its nonstationary, linearly independent-gradient setting, a representative direction satisfies

\Formula{
G^\top G\,\boldsymbol{\alpha}=1/\boldsymbol{\alpha},\qquad \boldsymbol{\alpha}\in\mathbb R_{++}^S,
\qquad \mathbf{d}_{\mathrm{Nash}}=-G\boldsymbol{\alpha},
}

where \(1/\boldsymbol{\alpha}\) is the elementwise reciprocal. These positive coefficients are \textbf{not} constrained to \(\Delta_S\). In particular, \(\mathbf{g}_s^\top \mathbf{d}_{\mathrm{Nash}}=-1/\alpha_s<0\). The bargaining construction is invariant to positive rescaling of individual objectives; its assumptions and treatment of stationarity should accompany this property.

\Detail{FAMO: loss-based adaptive weighting}

Liu, Feng, Stone, and Liu \cite{r067} propose \textbf{FAMO}, which balances task-loss progress using \(O(1)\) additional time and space in its stated scaling model instead of storing each full task gradient. FAMO learns task weights from \textbf{loss changes}, while MGDA chooses weights by minimizing the norm of an aggregate gradient. Their computational costs and optimization objectives are correspondingly different.

\Needspace{11\baselineskip}
\Subtopic{1.4.3 Gradient manipulation}

For PCGrad and GradVac, write the corrected task gradients as \(\widetilde{\mathbf{g}}_s\) and aggregate them as \(\mathbf{d}=-\sum_s\widetilde{\mathbf{g}}_s\). GradDrop instead masks gradient signals at a chosen activation layer before backpropagation to the model parameters.

\textbf{PCGrad: remove conflicting components before aggregation.} Projecting Conflicting Gradients starts with \(\widetilde{\mathbf{g}}_s\leftarrow \mathbf{g}_s\). For each task \(s\), it visits the other tasks \(j\neq s\) in a random order and, only if \(\widetilde{\mathbf{g}}_s^\top \mathbf{g}_j<0\), performs

\Formula{
\widetilde{\mathbf{g}}_s\leftarrow
\widetilde{\mathbf{g}}_s-
\frac{\widetilde{\mathbf{g}}_s^\top \mathbf{g}_j}{\|\mathbf{g}_j\|^2}\,\mathbf{g}_j.
}

The comparison uses the current modified gradient \(\widetilde{\mathbf{g}}_s\) and the other task's original gradient \(\mathbf{g}_j\); zero \(\mathbf{g}_j\) can be skipped. The update is \(\mathbf{d}_{\mathrm{PC}}=-\sum_{s\in[S]}\widetilde{\mathbf{g}}_s\) \cite{r037}. Averaging instead of summing changes only the overall scale, which can be absorbed into \(\eta_t\). For a conflicting pair, this projection removes the component opposed to \(\mathbf{g}_j\). With more than two tasks, later projections can reintroduce earlier conflicts, so pairwise surgery does not give MGDA's general common-descent certificate.

\textbf{GradVac: align gradients to an adaptive similarity target.} Gradient Vaccine maintains a moving target for each task pair's cosine similarity \cite{r074}. Let

\Formula{
\rho_{sj}=\frac{\widetilde{\mathbf{g}}_s^\top\mathbf{g}_j}{\|\widetilde{\mathbf{g}}_s\|\,\|\mathbf{g}_j\|}
}

be the current cosine similarity and let \(\bar\rho_{sj}\) be its exponential-moving-average target. For nonzero gradients and \(|\bar\rho_{sj}|<1\), if \(\rho_{sj}<\bar\rho_{sj}\), the pairwise correction is

\Formula{
\widetilde{\mathbf{g}}_s\leftarrow\widetilde{\mathbf{g}}_s+
\frac{\|\widetilde{\mathbf{g}}_s\|}{\|\mathbf{g}_j\|}
\left(
\frac{\bar\rho_{sj}\sqrt{1-\rho_{sj}^2}}{\sqrt{1-\bar\rho_{sj}^2}}-\rho_{sj}
\right)\mathbf{g}_j.
}

This increases similarity toward the target, which may be positive even when the gradients do not conflict. A zero target recovers PCGrad's correction for a conflicting pair. As with PCGrad, a pairwise correction alone does not establish common descent for all tasks.

\textbf{GradDrop: resolve coordinatewise sign disagreement.} GradDrop uses a probabilistic mask at a shared activation layer \cite{r075}. At each location, it uses the relative positive and negative gradient magnitudes to select a sign, then retains gradient contributions with that sign. The masked aggregate is backpropagated through the shared network. This differs from PCGrad's projection and GradVac's cosine target: it operates on coordinatewise gradient signals rather than solving for a common parameter-space descent direction.

\endgroup
\begin{center}
\begin{minipage}{\linewidth}\centering
\includegraphics[width=.73\linewidth,height=.38\textheight,keepaspectratio]{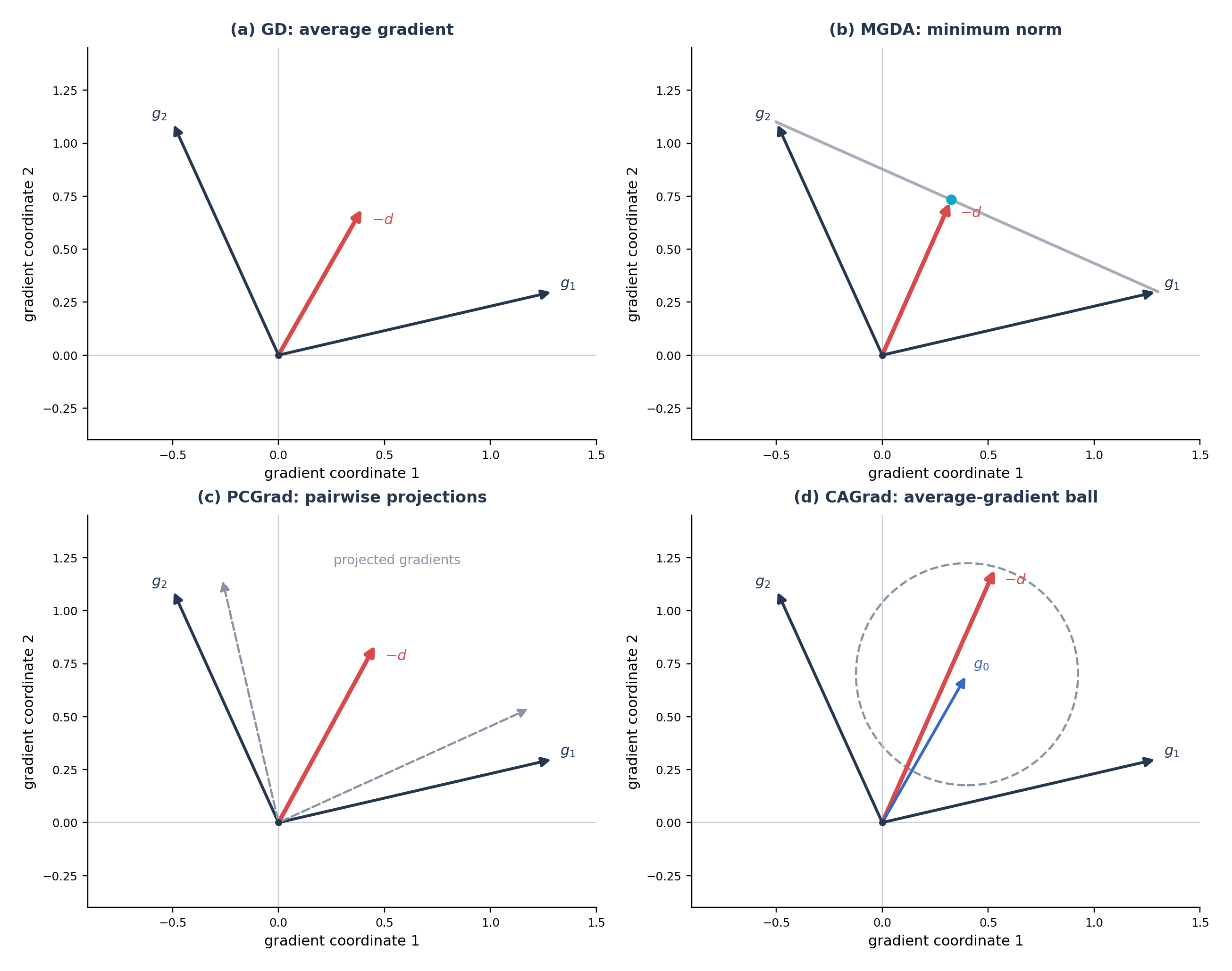}
\FigureText{\textbf{Figure 1.4:} Comparison of GD, MGDA, PCGrad, and CAGrad for two conflicting task gradients.}
\end{minipage}
\end{center}

Adapted from Figure 2 \cite{r026}. Black arrows are the task gradients \(\mathbf{g}_1\) and \(\mathbf{g}_2\); red arrows show \(-\mathbf{d}\), consistently with the update \(\mathbf{x}_{t+1}=\mathbf{x}_t+\eta_t\mathbf{d}_t\). Gray dashed arrows in the PCGrad panel are the projected gradients. In the CAGrad panel, the blue arrow is \(\mathbf{g}_0\) and the dashed circle has radius \(c\|\mathbf{g}_0\|\). The PCGrad panel uses the average of its two projected gradients; using their sum, as in the text, changes only the step-size scale. The sketches illustrate gradient geometry, with method-specific magnitudes.

\Subtopic{1.4.4 Geometric synthesis}

Hu et al. \cite{r076} organize aggregation rules through gradient geometry and primal subproblems. In this section's sign convention, write \(\mathbf{u}=-\mathbf{d}\). Two useful geometric requirements are

\Formula{
\mathbf{u}\in\operatorname{conv}\{\mathbf{g}_1,\ldots,\mathbf{g}_S\},
\qquad G^\top\mathbf{u}\geq0.
}

The first makes \(\mathbf{u}\) a convex combination of task gradients; the second makes \(\mathbf{d}=-\mathbf{u}\) nonascending for every task to first order. Dual-cone projection enforces the second requirement. Their primal formulations also describe rules that may allow conflicts, such as capped MGDA. The table includes their PCGrad+, Greedy-DCP, and mixed-aggregator scheduling constructions.

\Subtopic{1.4.5 Method comparison}

The summary uses the survey's mechanisms and adds dual-cone projection and aggregator scheduling where useful. These mechanisms can overlap.

\begingroup
\footnotesize
\setlength{\tabcolsep}{3pt}
\renewcommand{\arraystretch}{1.16}
\begin{longtable}{@{}>{\raggedright\arraybackslash}p{\dimexpr(\linewidth-6\tabcolsep)*18/100\relax}>{\raggedright\arraybackslash}p{\dimexpr(\linewidth-6\tabcolsep)*18/100\relax}>{\raggedright\arraybackslash}p{\dimexpr(\linewidth-6\tabcolsep)*50/100\relax}>{\raggedright\arraybackslash}p{\dimexpr(\linewidth-6\tabcolsep)*14/100\relax}@{}}
\toprule
\textbf{Method} & \textbf{Family} & \textbf{Mechanism and distinction} & \textbf{Original reference} \\
\midrule\endhead
\bottomrule\endfoot
MGDA & Gradient weighting & Choose a minimum-norm convex combination of task gradients. Its negative is a common first-order descent direction whenever the exact combination is nonzero. & \cite{r015}; \cite{r034} \\\addlinespace[3pt]
Capped MGDA & Gradient weighting & Cap individual MGDA simplex weights to limit their influence; the CVaR-derived rule can permit task conflicts. & \cite{r076} \\\addlinespace[3pt]
CAGrad & Gradient weighting & Improve the worst-task first-order prediction within a ball around the negative average gradient. For \(0\leq c<1\), preserve first-order descent of the average loss when its gradient is nonzero. & \cite{r026} \\\addlinespace[3pt]
PCGrad & Gradient manipulation & Project away conflicting components of task gradients before aggregation. With more than two tasks, later projections can reintroduce earlier conflicts. & \cite{r037} \\\addlinespace[3pt]
PCGrad+ & Repeated gradient projection & Repeat half-space projections toward jointly nonconflicting corrected gradients; practical inner solves require a numerical tolerance. & \cite{r076} \\\addlinespace[3pt]
GradVac & Gradient manipulation & Correct task gradients when their cosine similarity is below an adaptive target, including positively aligned pairs. & \cite{r074} \\\addlinespace[3pt]
Nash-MTL & Gradient weighting & Choose positive gradient coefficients through Nash bargaining over predicted task improvements. The coefficients need not sum to one; the exact bargaining direction gives common first-order descent under the assumptions stated above. & \cite{r030} \\\addlinespace[3pt]
FairGrad & Gradient weighting & Choose gradient coefficients by maximizing an \(\alpha\)-fair utility of predicted task improvements. The fairness parameter interpolates between different allocation criteria; proportional fairness recovers the Nash-MTL criterion. & \cite{r077} \\\addlinespace[3pt]
PIVRG & Gradient weighting & Use task-performance information to weight inverse improvement utilities and reduce variance of performance across tasks. & \cite{r078} \\\addlinespace[3pt]
UPGrad & Gradient weighting & Project each task gradient onto the cone of vectors with nonnegative inner product with every task gradient, then average the projections. Equivalent Gram-matrix quadratic programs determine the aggregate coefficients. & \cite{r079} \\\addlinespace[3pt]
DualProj / GEM-style projection & Dual-cone projection & Project the average gradient once onto the nonconflicting cone. GEM uses related constraints against stored-task gradients in continual learning. & \cite{r079}; \cite{r080} \\\addlinespace[3pt]
DCGD & Dual-cone gradient aggregation & Construct updates nonconflicting with the PDE-residual and boundary-loss gradients; designed for physics-informed neural networks. & \cite{r081} \\\addlinespace[3pt]
ConFIG & Normalized-gradient aggregation & Solve a normalized-gradient linear system and rescale its direction to balance projections; introduced for physics-informed neural networks. & \cite{r082} \\\addlinespace[3pt]
Greedy-DCP & Dual-cone projection & Select the largest-norm individually projected task gradient instead of averaging the projections. & \cite{r076} \\\addlinespace[3pt]
Mixed Aggregator Scheduling (MAS) & Aggregator scheduling & Alternate nonconflicting aggregation rules using random or round-robin schedules, with coefficient normalization to control relative update scales. & \cite{r076} \\\addlinespace[3pt]
Aligned-MTL & Gradient weighting & Align the principal components of the gradient matrix to improve its conditioning and reduce conflicting or dominating gradient effects; allow predefined task weights. & \cite{r083} \\\addlinespace[3pt]
DB-MTL & Gradient weighting with loss balancing & Apply logarithmic loss transformations to balance loss scales, then rescale task-gradient magnitudes using the maximum gradient norm. & \cite{r084} \\\addlinespace[3pt]
GradNorm & Gradient weighting & Adjust task weights using gradient magnitudes and relative training rates. & \cite{r085} \\\addlinespace[3pt]
GradDrop & Gradient manipulation & Stochastically mask gradient signals at a shared activation layer according to sign consistency. & \cite{r075} \\\addlinespace[3pt]
IMTL-G & Gradient weighting & Balance projections of the aggregate onto normalized task-gradient directions. & \cite{r086} \\\addlinespace[3pt]
IMTL-L & Loss balancing & Learn task-loss transformations to balance their scales. & \cite{r086} \\\addlinespace[3pt]
Uncertainty weighting (UW) & Loss balancing & Learn loss weights through task-dependent homoscedastic uncertainty. This is loss balancing. & \cite{r087} \\\addlinespace[3pt]
Random loss weighting (RLW) & Loss balancing & Sample weights for the scalarized loss at each iteration. & \cite{r088} \\\addlinespace[3pt]
Random gradient weighting (RGW) & Gradient weighting & Sample coefficients for combining task gradients. & \cite{r088} \\\addlinespace[3pt]
Dynamic task prioritization (DTP) & Loss balancing & Adapt loss weights to prioritize tasks according to learning difficulty. & \cite{r089} \\
\end{longtable}
\endgroup

For implementation frameworks, benchmark families, and evaluation protocols, see \hyperlink{sec-1-6}{Benchmarks and Libraries for Multi-Objective Optimization}.

\Topic{1.5 Preference-Guided Solutions and Pareto-Front Exploration}\label{sec:1.5}\hypertarget{sec-1-5}{}

Preference-guided methods differ in whether they return one chosen solution, a finite collection, or a learned family of trade-offs.

\Subtopic{1.5.1 Specified preferences}

Preference guidance specifies which trade-offs are desirable, through scalarization weights, objective bounds, target ratios, priorities, or an ordering of improvement directions. The discussion below draws on the preference-guided methods and Pareto-front approximation literature reviewed in FERERO, Section 4 and Appendix B \cite{r011} and more recent work on front sampling, with references to the original works.

The comparison follows the finite-set and learned-family branches of \cite{r013}. Section and figure numbering here follows the arXiv version, Sections 4--5 and Figure 2 \cite{r013}, which distinguishes preference-vector methods, set-generation methods, hypernetworks, preference-conditioned networks, and model combinations. A learned continuous family is an approximation; its parameterization alone does not certify recovery of the full Pareto set.

\Detail{Reference vectors and preference constraints}

\begingroup
\footnotesize
\setlength{\tabcolsep}{3pt}
\renewcommand{\arraystretch}{1.16}
\begin{longtable}{@{}>{\raggedright\arraybackslash}p{\dimexpr(\linewidth-4\tabcolsep)*22/100\relax}>{\raggedright\arraybackslash}p{\dimexpr(\linewidth-4\tabcolsep)*28/100\relax}>{\raggedright\arraybackslash}p{\dimexpr(\linewidth-4\tabcolsep)*50/100\relax}@{}}
\toprule
\textbf{Method} & \textbf{Preference input or selection role} & \textbf{Main idea and distinction} \\
\midrule\endhead
\bottomrule\endfoot
Weighted sum and Tchebycheff scalarization & Weights and, for Tchebycheff, a reference point & Solve a parameterized scalar problem. Weighted sums can miss unsupported trade-offs; the choice of scalarization and objective scaling affects which solutions are reachable. See the \hyperlink{sec-1-1}{scalarization overview}. \\\addlinespace[3pt]
Smooth Tchebycheff scalarization (STCH) & Weights, a reference point, and a smoothing parameter & Smooth the Tchebycheff maximum to obtain a differentiable scalarization for gradient methods while retaining preference-dependent trade-off control \cite{r046}. \\\addlinespace[3pt]
Pareto Multi-Task Learning (PMTL) & Reference vectors defining objective-space regions & Decompose the problem into constrained subproblems and use gradient-based updates within the corresponding regions. A region preference does not require exact alignment with its reference ray \cite{r025}. \\\addlinespace[3pt]
Exact Pareto Optimal (EPO) search & Desired ratios between task losses & Seek a Pareto solution whose weighted losses are balanced, corresponding to a ray in objective space. Controlled ascent can worsen some losses to move toward the desired trade-off \cite{r027}. \\\addlinespace[3pt]
WC-MGDA and XWC-MGDA & Weighted Chebyshev preferences and their extension relative to a reference model & Combine preference alignment with Pareto-stationarity conditions. The extended formulation accommodates shifted reference geometry rather than requiring a ray from the origin \cite{r003}. \\\addlinespace[3pt]
Preference-based MGDA (PMGDA) & A preference-violation function for a target ray or region of interest & Alternate prediction steps that improve objectives with correction steps that reduce preference violation. Correction can permit objective increases. \cite{r090}. \\\addlinespace[3pt]
Dynamic barrier gradient descent & Objective constraints or lexicographic priorities & Optimize a secondary loss while respecting a primary-loss requirement; lexicographic optimization treats improvement of the primary objective as having priority \cite{r091}. \\\addlinespace[3pt]
FERERO & An ordering cone together with affine constraints on objective values & Combine preferences over improvement directions with bounds, ratios, or shifted objective-space constraints in a constrained vector optimization framework \cite{r011}. \\\addlinespace[3pt]
GMOOAR & Reference vectors adapted during optimization & Use bilevel optimization to adapt reference vectors to the underlying front while optimizing the corresponding trade-off solutions. \cite{r092}. \\
\end{longtable}
\endgroup

\Subtopic{1.5.2 Finite-set coverage and sampling}

\begingroup
\footnotesize
\setlength{\tabcolsep}{3pt}
\renewcommand{\arraystretch}{1.16}
\begin{longtable}{@{}>{\raggedright\arraybackslash}p{\dimexpr(\linewidth-4\tabcolsep)*22/100\relax}>{\raggedright\arraybackslash}p{\dimexpr(\linewidth-4\tabcolsep)*28/100\relax}>{\raggedright\arraybackslash}p{\dimexpr(\linewidth-4\tabcolsep)*50/100\relax}@{}}
\toprule
\textbf{Method} & \textbf{Preference input or selection role} & \textbf{Main idea and distinction} \\
\midrule\endhead
\bottomrule\endfoot
Hypervolume gradient methods (GradHV / HIGA-MO) & A hypervolume reference point; alternatives for later selection & Optimize the hypervolume of a finite solution set using objective gradients. The reference point affects the set-quality criterion; it is not a target ray. \cite{r093}. \\\addlinespace[3pt]
Multi-objective Stein variational gradient descent (MOO-SVGD) & No explicit target preference required; generate diverse alternatives for later selection & Combine multi-gradient improvement with particle repulsion to encourage diversity when approximating the Pareto front \cite{r094}. \\\addlinespace[3pt]
Uniform multi-objective designs (UMOD) & A desired representative distribution of trade-offs & Optimize a max-packing design on the front as a surrogate for minimizing fill distance. This targets set coverage rather than one prescribed ray. \cite{r095}. \\\addlinespace[3pt]
Few for Many (F4M) & A small solution budget for many objectives & Use Tchebycheff set scalarization so each objective is served by at least one solution. Complementary objective coverage differs from densely approximating the front. \cite{r096}. \\\addlinespace[3pt]
Sum-of-minimum optimization (SoM) & Set-level objective coverage without a prescribed preference vector & Minimize the sum of best-achieved objective values across a small set of decisions, allowing different decisions to specialize in different objectives. \cite{r097}. \\\addlinespace[3pt]
Many-objective multi-solution transport (MosT) & Objective-to-solution assignments learned by optimal transport & Alternate transport-based assignments with multi-objective updates to learn a few complementary solutions, each emphasizing a subset of objectives. \cite{r098}. \\\addlinespace[3pt]
SURF & Objective-space arc-length positions, or a menu for later preference selection & Reconstruct the map from scalarization weights to normalized cumulative arc length and sample its inverse for approximately uniform coverage of the reachable front. Uniform weights generally do not give uniform coverage v2 \cite{r099}. \\\addlinespace[3pt]
Multiple-target sampling gradient descent (MT-SGD) & Multiple target distributions; no user-specified objective-space ray required & Evolve intermediate distributions toward multiple targets. Its asymptotic connection to MGDA links the sampling formulation to multi-objective optimization \cite{r100}. \\
\end{longtable}
\endgroup

\Subtopic{1.5.3 Learned solution families}

\Detail{Hypernetworks}

\begingroup
\footnotesize
\setlength{\tabcolsep}{3pt}
\renewcommand{\arraystretch}{1.16}
\begin{longtable}{@{}>{\raggedright\arraybackslash}p{\dimexpr(\linewidth-4\tabcolsep)*22/100\relax}>{\raggedright\arraybackslash}p{\dimexpr(\linewidth-4\tabcolsep)*28/100\relax}>{\raggedright\arraybackslash}p{\dimexpr(\linewidth-4\tabcolsep)*50/100\relax}@{}}
\toprule
\textbf{Method} & \textbf{Preference input or selection role} & \textbf{Main idea and distinction} \\
\midrule\endhead
\bottomrule\endfoot
Pareto HyperNetworks (PHN) & Preference vectors supplied to a hypernetwork; trade-offs can be selected after training & Learn a preference-to-model map to generate models for different operating points without independently training one model per preference. The learned family approximates the front \cite{r029}. \\\addlinespace[3pt]
Controllable Pareto Multi-Task Learning (CPMTL) & Preference vectors conditioning a hypernetwork & Learn a preference-to-parameter map using preference-conditioned multi-objective optimization, enabling trade-off control at inference time. \cite{r101}. \\\addlinespace[3pt]
PHN-HVI & Multiple trade-off vectors sampled together & Generate several models with a hypernetwork and jointly maximize their hypervolume, coupling the quality of the generated solutions. \cite{r102}. \\\addlinespace[3pt]
SUHNPF & A learned constrained Pareto manifold for later trade-off selection & Use Fritz--John conditions and guided double gradient descent to learn a weak Pareto manifold; apply the learned manifold to generate target-model parameters. \cite{r103}. \\\addlinespace[3pt]
Hyper-Trans & Reference vectors and split feasibility constraints & Replace an MLP hypernetwork with a transformer-based hypernetwork for controllable Pareto-front learning within the specified constraint region. \cite{r104}. \\\addlinespace[3pt]
Pareto set learning for expensive MOO (PSL) & Preference vectors indexing a learned set of candidate decisions & Learn a continuous Pareto-set approximation within Bayesian optimization, supporting exploration of trade-off regions under a limited objective-evaluation budget \cite{r105}. \\
\end{longtable}
\endgroup

\Detail{Preference-conditioned networks}

\begingroup
\footnotesize
\setlength{\tabcolsep}{3pt}
\renewcommand{\arraystretch}{1.16}
\begin{longtable}{@{}>{\raggedright\arraybackslash}p{\dimexpr(\linewidth-4\tabcolsep)*22/100\relax}>{\raggedright\arraybackslash}p{\dimexpr(\linewidth-4\tabcolsep)*28/100\relax}>{\raggedright\arraybackslash}p{\dimexpr(\linewidth-4\tabcolsep)*50/100\relax}@{}}
\toprule
\textbf{Method} & \textbf{Preference input or selection role} & \textbf{Main idea and distinction} \\
\midrule\endhead
\bottomrule\endfoot
COSMOS & Preference vectors supplied directly to the predictive network & Train a preference-conditioned model with scalarized losses and an angular alignment penalty, avoiding a hypernetwork that generates every model parameter. \cite{r106}. \\\addlinespace[3pt]
You Only Train Once (YOTO) & Coefficients parameterizing the loss function & Train one model over a distribution of losses and condition its outputs on the loss coefficients, allowing trade-off changes at inference time. \cite{r107}. \\\addlinespace[3pt]
Controllable dynamic multi-task architectures (DYMU) & Task-importance preferences and a computational budget & Condition both network weights and a tree-structured architecture on user inputs, allowing inference-time control over task trade-offs and computation. \cite{r108}. \\
\end{longtable}
\endgroup

\Detail{Model combinations}

\begingroup
\footnotesize
\setlength{\tabcolsep}{3pt}
\renewcommand{\arraystretch}{1.16}
\begin{longtable}{@{}>{\raggedright\arraybackslash}p{\dimexpr(\linewidth-4\tabcolsep)*22/100\relax}>{\raggedright\arraybackslash}p{\dimexpr(\linewidth-4\tabcolsep)*28/100\relax}>{\raggedright\arraybackslash}p{\dimexpr(\linewidth-4\tabcolsep)*50/100\relax}@{}}
\toprule
\textbf{Method} & \textbf{Preference input or selection role} & \textbf{Main idea and distinction} \\
\midrule\endhead
\bottomrule\endfoot
Pareto Manifold Learning (PaMaL) & Preference coefficients for weight-space interpolation & Jointly train base models and interpolate their parameters to obtain a continuous family of task trade-offs. \cite{r109}. \\\addlinespace[3pt]
LORPMAN & Preference coefficients combining low-rank model components & Combine a shared main network with low-rank components to reduce the parameter cost of learning a preference-dependent model family. \cite{r110}. \\\addlinespace[3pt]
Preference-aware Pareto merging (YOMO / Pareto Merging) & Preferences over the tasks of pretrained models & Use a preference-aware low-rank tensor parameterization to learn a family of merged models in one merging process. \cite{r111}. \\\addlinespace[3pt]
Panacea & A vector of preferences over alignment objectives & Inject preferences into singular values of SVD-based low-rank adapters, allowing a single LLM to adapt to different trade-offs. \cite{r112}. \\\addlinespace[3pt]
Mixture-of-experts model fusion & Preferences controlling the fusion of pretrained task models & Learn preference-dependent routers that combine specialized model weights into different trade-off models. \cite{r113}. \\\addlinespace[3pt]
Pareto low-rank adapters (PaLoRA) & Preference coefficients interpolating task-specific adapters & Learn a shared base network and task-specific low-rank adapters, with a preference-sampling schedule supporting a continuous family of trade-offs. \cite{r114}. \\
\end{longtable}
\endgroup

\Needspace{8\baselineskip}
\Subtopic{1.5.4 Preference-guided policy methods}

\begingroup
\footnotesize
\setlength{\tabcolsep}{3pt}
\renewcommand{\arraystretch}{1.16}
\begin{longtable}{@{}>{\raggedright\arraybackslash}p{\dimexpr(\linewidth-4\tabcolsep)*22/100\relax}>{\raggedright\arraybackslash}p{\dimexpr(\linewidth-4\tabcolsep)*28/100\relax}>{\raggedright\arraybackslash}p{\dimexpr(\linewidth-4\tabcolsep)*50/100\relax}@{}}
\toprule
\textbf{Method} & \textbf{Preference input or selection role} & \textbf{Main idea and distinction} \\
\midrule\endhead
\bottomrule\endfoot
Pareto Policy Adaptation (PPA) & Distributions over linear preferences in multi-objective reinforcement learning & Adapt a policy to a preference distribution through a loss based on a Pareto-stationarity solver and implicit differentiation \cite{r115}. \\\addlinespace[3pt]
Pareto Policy Pool (P3) & Reference vectors defining regions of the return--uncertainty front & Learn a pool of policies through constrained bi-objective problems in model-based offline reinforcement learning, allowing later selection among trade-offs \cite{r116}. \\
\end{longtable}
\endgroup

For EPO, a positive preference vector \(\mathbf{r}\) encodes the target relation \(r_1f_1(\mathbf{x})=\cdots=r_Sf_S(\mathbf{x})\), so the target ray is proportional to \((1/r_1,\ldots,1/r_S)\). This illustrates why scalarization weights and desired loss ratios should not be treated as interchangeable. Exact ray alignment also requires the ray to intersect attainable objective values; an algorithm cannot satisfy an infeasible preference \cite{r027}.

\textbf{PMGDA: prediction and preference correction.} Let \(h(\mathbf{F}(\mathbf{x}))\geq0\) measure violation of a desired ray or region, with zero indicating satisfaction. PMGDA uses a prediction step to improve the objectives along a direction tangent to the preference constraint, and a correction step to reduce violation when the preference is not satisfied. The correction step can allow some objective values to increase. Prediction manages objective improvement, while correction explicitly steers toward preference satisfaction \cite{r090}.

\textbf{FERERO: preferences over values and improvement directions.} FERERO distinguishes \emph{absolute preferences}, which restrict preferred objective values, from \emph{relative preferences}, which define an ordering cone. Absolute preferences take the form

\Formula{
B_{\mathrm{g}}\mathbf{F}(\mathbf{x})+\mathbf{b}_{\mathrm{g}}\leq0,
\qquad
B_{\mathrm{h}}\mathbf{F}(\mathbf{x})+\mathbf{b}_{\mathrm{h}}=0,
}

where the matrices and offsets specify the desired region. Relative preferences use a polyhedral cone \(C_A=\{\mathbf{y}:A\mathbf{y}\geq0\}\) to define improvement through \(A\mathbf{F}(\mathbf{x})\). The identity \(A=I_S\) recovers the usual componentwise ordering. The framework combines these ingredients with gradient-based updates and includes single-loop deterministic and stochastic variants with convergence guarantees under their stated assumptions \cite{r011}. These two kinds of preference describe \emph{what} is specified; a priori, a posteriori, and interactive describe \emph{when} it is specified.

\textbf{Learning or generating many trade-offs.} Rather than solving a new problem independently for every preference, \textbf{Pareto HyperNetworks} learn a preference-to-model map \cite{r029}. \textbf{Pareto set learning for expensive MOO} learns a continuous approximation of the Pareto set within a Bayesian optimization framework, allowing exploration of different trade-off regions under a limited evaluation budget \cite{r105}. In reinforcement learning, \textbf{Pareto Policy Adaptation} adapts policies to distributions over preferences \cite{r115}, while \textbf{Pareto Policy Pool} constructs policies in different reference-vector regions to trade off model return and uncertainty in model-based offline learning \cite{r116}. These approaches can support selection after training even though preference vectors are used during training.

\textbf{Parameterization and training are separate choices.} Hypernetworks, directly conditioned networks, and model combinations describe how preferences enter the model. Their training can use scalarized losses, preference-aware updates, or a set-level criterion. For example, PHN considers scalarization and EPO-based training \cite{r029}, whereas PHN-HVI trains jointly generated models through hypervolume maximization \cite{r102}. These choices affect preference alignment and coverage even when the architecture is unchanged.

\textbf{Local continuous exploration.} A related route constructs a local continuous Pareto-set approximation from an existing solution using gradient and Hessian information, rather than learning a global preference-conditioned generator \cite{r117}. Local expansion does not establish coverage of the entire front.

\textbf{SURF: geometry-aware sampling of trade-offs.} SURF (Sampling Uniformly along the Pareto Front) adjusts scalarization weights to obtain approximately uniform objective-space coverage v2 \cite{r099}. For two objectives, let \(\mathbf{x}_w^\star\) minimize \(wf_1(\mathbf{x})+(1-w)f_2(\mathbf{x})\) over \(X\), and suppose \(\mathbf{z}(w)=\mathbf{F}(\mathbf{x}_w^\star)\) smoothly traces the front with positive speed. Define the normalized cumulative arc length

\Formula{
\Phi(w)=\frac{\int_0^w\|\mathbf{z}'(\tau)\|\,\mathrm{d}\tau}{\int_0^1\|\mathbf{z}'(\tau)\|\,\mathrm{d}\tau}.
}

Equal arc-length positions correspond to weights \(w_j=\Phi^{-1}(j/K)\) for \(j=0,\ldots,K\), where \(K\) is the number of intervals. SURF alternates scalarized solves with reconstruction of \(\Phi\). This supports a posteriori selection from an evenly spaced menu; a prescribed normalized arc-length position \(q\) can also be targeted using \(w=\Phi^{-1}(q)\). Its bi-objective linear-scalarization analysis gives linear convergence of the CDF reconstruction error to an \(O(K^{-2})\) discretization floor under the stated assumptions. Coverage depends on the chosen scalarization's reachable front, and Euclidean arc length depends on objective scaling.

\textbf{Front approximation without an explicit target preference.} The related probabilistic approaches include multi-objective Stein variational gradient descent, which combines gradient-based improvement with particle repulsion to encourage diverse solutions \cite{r094}, and multiple-target sampling gradient descent, which evolves distributions toward multiple targets and connects asymptotically to MGDA \cite{r100}. These methods are relevant to preference-based decision making through the alternatives they generate, even when their updates do not target a user-specified ray.

\textbf{Connections to vector and constrained optimization.} Cone-based preferences build on classical vector optimization \cite{r118} and steepest descent for general cone-induced orders Graña \cite{r119}. Related constrained MOO algorithms include SQP-based methods \cite{r065} and descent methods using active sets for equality and inequality constraints \cite{r120}. These provide optimization machinery that can be used with preference constraints; the preference model and the numerical solver remain separate choices. Convergence to a stationary or KKT point under specified assumptions should be distinguished from global Pareto optimality, exact preference satisfaction, and coverage of the full front.

\Subtopic{1.5.5 Gradient-based front exploration}

A single MGDA trajectory produces \textbf{one} candidate point. To explore the front, one can instead maintain a \textbf{set of candidates}, improve their stationarity, and add or redistribute candidates to reach less-covered regions. Lapucci and Mansueto \cite{r121} improve \textbf{front steepest descent} to address the limited front coverage of earlier versions while retaining their asymptotic convergence properties.

This separates a \textbf{local optimization certificate} (\(R(x)\approx0\) for each candidate) from a \textbf{global allocation criterion} (how solutions are spread over the front). Front-coverage guarantees additionally quantify the \textbf{distribution of candidate solutions}.

\Topic{1.6 Benchmarks, Libraries, and Evaluation}\label{sec:1.6}\hypertarget{sec-1-6}{}

Libraries and benchmarks support different optimization goals, so evaluation should match the type of solution a method returns.

\Subtopic{1.6.1 Libraries and their scope}

\begingroup
\footnotesize
\setlength{\tabcolsep}{3pt}
\renewcommand{\arraystretch}{1.16}
\begin{longtable}{@{}>{\raggedright\arraybackslash}p{\dimexpr(\linewidth-6\tabcolsep)*17/100\relax}>{\raggedright\arraybackslash}p{\dimexpr(\linewidth-6\tabcolsep)*23/100\relax}>{\raggedright\arraybackslash}p{\dimexpr(\linewidth-6\tabcolsep)*41/100\relax}>{\raggedright\arraybackslash}p{\dimexpr(\linewidth-6\tabcolsep)*19/100\relax}@{}}
\toprule
\textbf{Library} & \textbf{Setting and implementation} & \textbf{Main role} & \textbf{Paper and resources} \\
\midrule\endhead
\bottomrule\endfoot
\textbf{LibMOON} & Gradient-based MOO; Python/PyTorch & Compare finite-solution MOO, Pareto set learning, and multi-objective Bayesian optimization on synthetic and learning problems. & \cite{r122}; \href{https://github.com/xzhang2523/libmoon}{code}; \href{https://libmoondocs.readthedocs.io/en/latest/}{docs} \\\addlinespace[3pt]
\textbf{LibMTL} & Deep multi-task learning; Python/PyTorch & Compare loss/gradient balancing strategies and network architectures within a common training framework. & \cite{r123}; \href{https://github.com/median-research-group/LibMTL}{code}; \href{https://libmtl.readthedocs.io/}{docs} \\\addlinespace[3pt]
\textbf{pymoo} & General MOO, especially evolutionary methods; Python & Customize algorithms and operators, run constrained and unconstrained problems, and evaluate or visualize solution sets. & \cite{r124}; \href{https://github.com/anyoptimization/pymoo}{code}; \href{https://pymoo.org/}{docs} \\\addlinespace[3pt]
\textbf{PlatEMO} & Evolutionary MOO; MATLAB & Run comparative experiments across algorithms and benchmark families, with a graphical interface and result export. & \cite{r125}; \href{https://github.com/BIMK/PlatEMO}{code and documentation} \\\addlinespace[3pt]
\textbf{jMetal} & Multi-objective metaheuristics; Java & Develop algorithms and conduct experiments using shared problems, quality indicators, and statistical reporting. & \cite{r126}; \href{https://github.com/jMetal/jMetal}{code}; \href{https://jmetal.readthedocs.io/}{docs} \\\addlinespace[3pt]
\textbf{DeepMTL2R} & Multi-task learning to rank; deep learning & Compare MTL strategies and inspect trade-offs among relevance criteria in ranking models. & \cite{r016}; \href{https://github.com/amazon-science/DeepMTL2R}{code and documentation} \\\addlinespace[3pt]
\textbf{MO-Gymnasium / MORL-Baselines} & Multi-objective reinforcement learning; Python & Pair environments with vector rewards with algorithm implementations and evaluation tools. & \cite{r127}; \href{https://mo-gymnasium.farama.org/}{environments}; \href{https://github.com/LucasAlegre/morl-baselines}{baselines} \\
\end{longtable}
\endgroup

For gradient aggregation experiments, LibMTL provides a common training pipeline in which the balancing rule can be varied while the architecture and data protocol are held fixed \cite{r123}. For preference sweeps and Pareto-set approximation, LibMOON provides solvers and metrics organized around those outputs \cite{r122}. This distinction also appears in Chen et al., Section 8.2 \cite{r013}. These are different experimental questions; an algorithm's inclusion in a library does not make every benchmark configuration comparable.

\Subtopic{1.6.2 Multi-task learning benchmarks}

The following table covers all 13 entries in Table 3 and Section 8.1 \cite{r013}, with links to the original datasets and papers. The column \(S\) describes the task or attribute configuration used in the survey; the optimization objectives must still be specified for each experiment. Dataset sizes refer to different units, as indicated below.

\begingroup
\footnotesize
\setlength{\tabcolsep}{3pt}
\renewcommand{\arraystretch}{1.16}
\begin{longtable}{@{}>{\raggedright\arraybackslash}p{\dimexpr(\linewidth-6\tabcolsep)*20/100\relax}>{\raggedright\arraybackslash}p{\dimexpr(\linewidth-6\tabcolsep)*12/100\relax}>{\raggedright\arraybackslash}p{\dimexpr(\linewidth-6\tabcolsep)*28/100\relax}>{\raggedright\arraybackslash}p{\dimexpr(\linewidth-6\tabcolsep)*40/100\relax}@{}}
\toprule
\textbf{Benchmark and source} & \textbf{\(S\) in survey setup} & \textbf{Tasks or attributes} & \textbf{Scale and protocol} \\
\midrule\endhead
\bottomrule\endfoot
NYUv2 \cite{r128} & 3 & Segmentation, depth, surface normals & 1,449 labeled images: 795 train / 654 test. \\\addlinespace[3pt]
Taskonomy \cite{r129} & 26 & Visual prediction tasks & Approximately 4M images; experiments often select a task subset. \\\addlinespace[3pt]
Cityscapes \cite{r130} & 2 & Segmentation and depth & 2,975 train / 500 validation images in the usual MTL protocol. \\\addlinespace[3pt]
QM9 \cite{r131} & 11 & Selected molecular-property regression targets & Approximately 130K molecules; specify the selected targets and filtering. \\\addlinespace[3pt]
Office-31 \cite{r132} & 3 & Amazon, DSLR, Webcam classification & 4,110 images; 31 classes per domain. \\\addlinespace[3pt]
Office-Home \cite{r133} & 4 & Art, Clipart, Product, Real-World classification & Approximately 15,500 images; 65 classes per domain. \\\addlinespace[3pt]
CelebA \cite{r134} & 40 & Binary facial-attribute classification & 202,599 images; use the official train/\allowbreak validation/\allowbreak test partitions. \\\addlinespace[3pt]
CIFAR-100 \cite{r135} & 20 & One five-class task per superclass & 50K train / 10K test images; this is a task decomposition of the 100-class dataset. \\\addlinespace[3pt]
Meta-World MT10 / MT50 \cite{r136} & 10 / 50 & Robot-manipulation tasks & Interactive environments; report environment version, interaction budget, and evaluation episodes. \\\addlinespace[3pt]
XTREME \cite{r137} & 9 & Cross-lingual classification, structured prediction, QA, retrieval & 40 languages; approximately 597K examples reported in the survey. \\\addlinespace[3pt]
PKU-SafeRLHF \cite{r138} & 2 & Helpfulness and harmlessness preferences & Approximately 82K in the survey; the linked card describes 83.4K preference entries, each with two responses. \\\addlinespace[3pt]
UltraFeedback \cite{r139} & 4 & Instruction following, truthfulness, honesty, helpfulness & 63,967 prompts, four responses per prompt, with GPT-4 feedback. \\\addlinespace[3pt]
HelpSteer2 \cite{r140} & 5 & Helpfulness, correctness, coherence, complexity, verbosity & 21,362 prompt--response records with human ratings; paired records share prompts. \\
\end{longtable}
\endgroup

\textbf{Task counts depend on the formulation.} Office domains become separate objectives when each domain has its own loss. CIFAR-100 becomes a 20-objective problem only under the specified superclass decomposition. For QM9, the survey selects 11 targets, whereas the linked PyTorch Geometric loader exposes 19 regression targets \cite{r131}. Record target indices, units, and normalization. Likewise, Meta-World's task returns and the multiple reward components within one MORL environment define different objective constructions \cite{r136}.

\textbf{Sample counts depend on the release and unit.} Cityscapes has 5,000 finely annotated images overall; the 3,475 used here are the training and validation images, rather than the full dataset \cite{r130}. For LLM data, distinguish prompts, responses, and preference pairs, and pin the dataset revision and split. Multiple annotations supply candidate training signals; define which become losses or rewards and how they are evaluated. For example, complexity and verbosity may be target attributes rather than quantities to maximize without qualification \cite{r140}.

\Subtopic{1.6.3 Complementary benchmark families}

These benchmarks extend the deep-learning dataset table above to synthetic geometry, fairness, ranking, and vector-reward control.

\begingroup
\footnotesize
\setlength{\tabcolsep}{3pt}
\renewcommand{\arraystretch}{1.16}
\begin{longtable}{@{}>{\raggedright\arraybackslash}p{\dimexpr(\linewidth-4\tabcolsep)*23/100\relax}>{\raggedright\arraybackslash}p{\dimexpr(\linewidth-4\tabcolsep)*31/100\relax}>{\raggedright\arraybackslash}p{\dimexpr(\linewidth-4\tabcolsep)*46/100\relax}@{}}
\toprule
\textbf{Family} & \textbf{Examples and source} & \textbf{What to examine} \\
\midrule\endhead
\bottomrule\endfoot
Synthetic objective geometry & \href{https://pymoo.org/problems/multi/zdt.html}{ZDT}, \href{https://pymoo.org/problems/many/dtlz.html}{DTLZ}, and \href{https://pymoo.org/problems/many/wfg.html}{WFG}, available through evolutionary benchmark platforms & Front shape, multimodality, scaling with \(d\) and \(S\), and coverage of different trade-offs. Check each problem's differentiability and variable types before using a gradient solver. \\\addlinespace[3pt]
Accuracy--fairness trade-offs & Adult fair-classification experiments in LibMOON \cite{r122} & The trade-off between predictive loss and a fairness surrogate, together with the corresponding held-out fairness measure. \\\addlinespace[3pt]
Multiple ranking criteria & DeepMTL2R \cite{r016} & Per-criterion ranking quality and trade-offs among relevance signals. \\\addlinespace[3pt]
Sequential decision making & Deep-Sea-Treasure, Minecart, and multi-objective control environments in MO-Gymnasium \cite{r127} & Expected return vectors, policy-set coverage, preference-dependent utility, and environment interaction cost. \\
\end{longtable}
\endgroup

A dataset alone does not define a MOO benchmark. The objectives, task grouping, train/\allowbreak validation/\allowbreak test split, preprocessing, model, and evaluation budget are part of the benchmark. In reinforcement learning, rewards are typically maximized; negate the return objectives when expressing them in the minimization notation above.

\Subtopic{1.6.4 Evaluation matched to the output}

\textbf{One solution.} Report all held-out task metrics and the stated preference criterion, together with single-task and simple scalarization baselines. For gradient methods, record whether gradients are computed with respect to shared parameters or shared representations. Report training time and memory alongside iteration counts, since gradient aggregation can change the cost per iteration.

For the datasets above, also report the metrics appropriate to each task: classification accuracy, segmentation overlap, depth or normal errors, molecular-property errors, ranking scores, or task success rates. For multilingual benchmarks, specify aggregation across tasks and languages. For LLM alignment, report the attribute scores and the evaluator used, and distinguish reward-model fitting from evaluation of the generated responses. A single average can conceal which objectives improve or deteriorate.

\textbf{A solution set or a preference-conditioned model.} Evaluate objective vectors at a fixed number of returned solutions or queried preferences. Hypervolume measures the region dominated by the returned objective vectors relative to a reference point; larger values are better. IGD measures distance from a reference front sample to the returned set; smaller values are better. Both are described in the \href{https://pymoo.org/misc/indicators.html}{pymoo indicator documentation}. State objective normalization, the hypervolume reference point, and how the IGD reference set was obtained. On learning problems, the true front is generally unavailable, so an empirical reference set should be identified as such.

\textbf{Controlled comparisons.} Fix data splits, model capacity, tuning budgets, stopping rules, and random seeds across methods. For front approximation, include the cost of all preference runs or population members. For Pareto set learning, distinguish model-training cost from the cost of querying additional preferences. Report variation across independent runs. A stationarity residual, a test-task score, and a front-coverage indicator answer different questions and should be interpreted separately.

%% file: chapter2-efficiency.tex
\Chapter{2}{MOO Efficiency and Scalability}\label{ch:2}

Recall from Chapter 1 that we consider

\Formula{
\min_{\mathbf{x}\in\mathbb{R}^d}\mathbf{F}(\mathbf{x}) := [f_1(\mathbf{x}),\ldots,f_S(\mathbf{x})]^\top .
}

Most gradient-based MOO methods follow the same recipe: at each iteration, compute the gradient of every objective, combine the gradients into one direction that decreases all objectives, and take a step along it. The prototype is MGDA \cite{r020}; \cite{r015}, which solves

\Formula{
\mathbf{w}^* = \arg\min_{\mathbf{w}\in\Delta_S}\Big\|\sum_{s=1}^S w_s \nabla f_s(\mathbf{x})\Big\|^2
}

over the probability simplex \(\Delta_S\) and updates along \(\mathbf{d} = -\sum_{s} w_s^* \nabla f_s(\mathbf{x})\). Later methods keep this template and change only the combination rule: they project away conflicting components \cite{r037}, maximize the worst-case improvement near the average gradient \cite{r026}, solve a bargaining game \cite{r030}, steer toward a preferred direction \cite{r036}, or enforce fairness across objectives \cite{r077}.

The recipe handles conflicts and converges to Pareto-stationary points, but it is expensive in two ways.

\begin{itemize}[label=\(\bullet\)]
\item \textbf{Per-iteration cost.} Each iteration needs \(S\) backward passes instead of one, \(O(Sd)\) memory to store the gradients, and \(O(S^2 d)\) work to form their pairwise inner products. The cost is therefore \(O(S)\) per iteration, compared with \(O(1)\) for single-objective training.

\item \textbf{Sample cost.} In the stochastic setting, the weights are computed from the same noisy gradients to which they are applied, so plugging minibatch gradients into MGDA yields a \emph{biased} update. Early analyses controlled this bias with growing batch sizes \cite{r069}. Bias-corrected methods based on momentum or slowly moving weights \cite{r073}; \cite{r019}; \cite{r036} remove this requirement but can still need more samples than their single-objective counterparts.
\end{itemize}

These overheads are negligible for a few objectives and a small model, but not for modern workloads such as multi-task models with many tasks, multi-objective alignment of large language models \cite{r033}; \cite{r040}, and industrial-scale ranking and recommendation \cite{r008}; \cite{r016}. With billions of parameters, \(S\) backward passes or \(S\) stored gradient copies per step are impractical, and every extra sample is costly. The cheapest fallback is a weighted sum \(\sum_s w_s f_s(\mathbf{x})\) with fixed, heuristic \cite{r087}; \cite{r085}; \cite{r143}, or random \cite{r088} weights. It needs a single backward pass but, as discussed in the Overview, gives up the principled treatment of conflicts and any guarantee that all objectives improve.

\begin{QuestionBox}
\textbf{Central question.} Can we keep the benefits of multi-objective methods (handling conflicts, balancing objectives, and converging to Pareto-stationary points) while matching the sample efficiency of single-objective optimization and reducing the per-iteration cost from \(O(S)\) to \(O(1)\)?
\end{QuestionBox}

\Roadmap

\textbf{Section 2.1} introduces a simple cost model and identifies where the \(O(S)\) cost comes from. \textbf{Sections 2.2--2.4} reduce this cost in three complementary ways, and \textbf{Section 2.5} compares them and discusses open directions.

\begin{center}
\begin{minipage}{\linewidth}\centering
\includegraphics[width=.69\linewidth,height=.38\textheight,keepaspectratio]{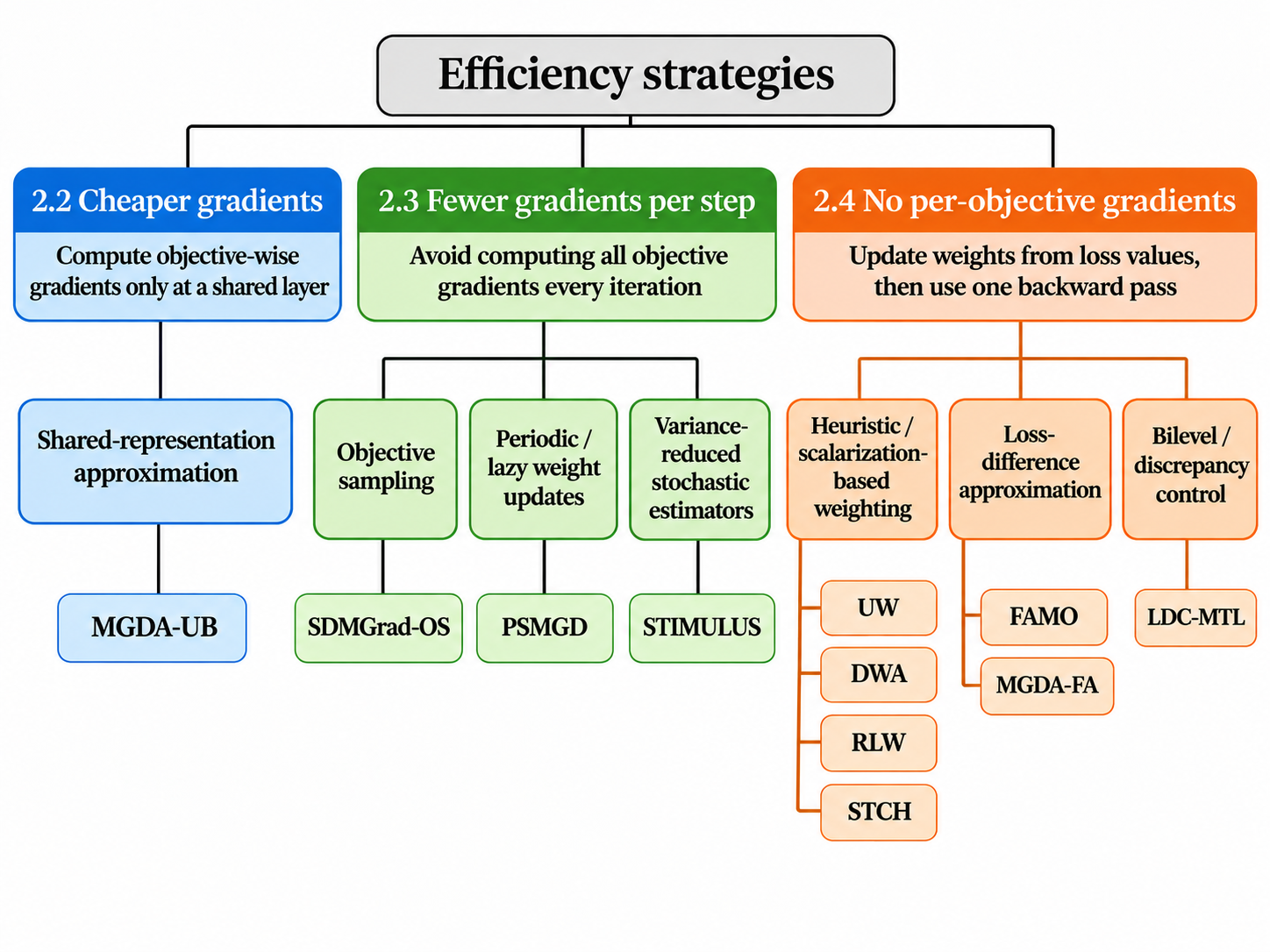}
\FigureText{\textbf{Figure 1:} Taxonomy of methods for improving MOO efficiency and scalability.}
\end{minipage}
\end{center}

\begingroup
\footnotesize
\setlength{\tabcolsep}{3pt}
\renewcommand{\arraystretch}{1.16}
\begin{longtable}{@{}>{\raggedright\arraybackslash}p{\dimexpr(\linewidth-6\tabcolsep)*11/100\relax}>{\raggedright\arraybackslash}p{\dimexpr(\linewidth-6\tabcolsep)*19/100\relax}>{\raggedright\arraybackslash}p{\dimexpr(\linewidth-6\tabcolsep)*44/100\relax}>{\raggedright\arraybackslash}p{\dimexpr(\linewidth-6\tabcolsep)*26/100\relax}@{}}
\toprule
\textbf{Section} & \textbf{Strategy} & \textbf{Key idea} & \textbf{Representative methods} \\
\midrule\endhead
\bottomrule\endfoot
2.2 & \textbf{Cheaper} gradients & Compute objective-wise gradients only at a shared representation, so the backbone is traversed once & MGDA-UB \cite{r034} \\\addlinespace[3pt]
2.3 & \textbf{Fewer} gradients & Evaluate a random subset of objectives per step, or recompute the weights only periodically & SDMGrad-OS \cite{r036}, PSMGD \cite{r004} \\\addlinespace[3pt]
2.4 & \textbf{No} per-objective gradients & Set or update the weights from loss values; take one backward pass on the weighted loss & STCH \cite{r046}, FAMO \cite{r067}, MGDA-FA \cite{r058}, LDC-MTL \cite{r141} \\
\end{longtable}
\endgroup

For each strategy, we explain the key idea, present representative algorithms, and weigh the efficiency gained against the guarantees given up.

\begin{DefinitionBox}
\textbf{Notation.} \(S\) is the number of objectives and \(d\) the number of model parameters.

\Formula{
G(\mathbf{x}) = [\nabla f_1(\mathbf{x}),\ldots,\nabla f_S(\mathbf{x})]\in\mathbb{R}^{d\times S}
}

is the gradient matrix, and \(\mathbf{w}\in\Delta_S\) denotes aggregation weights, so that \(G(\mathbf{x})\mathbf{w}=\sum_s w_s\nabla f_s(\mathbf{x})\). Stochastic gradients on a minibatch \(\xi\) are written \(\nabla f_s(\mathbf{x};\xi)\). The model step size is \(\eta\); when the weights are updated by gradient steps, their step size is \(\beta\).
\end{DefinitionBox}

\Topic{2.1 Where Does the Cost Come From?}\label{sec:2.1}

To compare methods on an equal footing, we use \textbf{linear scalarization} (LS), i.e., minimizing \(\sum_{s} w_s f_s(\mathbf{x})\) with fixed weights, as the \(O(1)\) baseline. Its per-iteration cost equals that of single-objective training.

\Subtopic{2.1.1 A simple cost model}

One iteration of a gradient-based MOO method has three cost components.

\begin{enumerate}
\item \textbf{Gradients.} Let \(C_{\mathrm{bp}}\) be the cost of one backward pass, typically a small multiple of the forward-pass cost. Computing all objective-wise gradients takes \(S\) backward passes, i.e., \(S\cdot C_{\mathrm{bp}}\). This holds even in multi-task learning, where the objectives share one forward pass: each gradient with respect to the shared parameters is a separate vector--Jacobian product. LS needs a single backward pass on \(\sum_s w_s f_s(\mathbf{x})\).

\item \textbf{Memory.} The \(S\) gradients must be held simultaneously before they are combined, which takes \(O(Sd)\) memory on top of the model. The stored activations usually must also stay alive across the \(S\) backward passes. For large models, this alone can exceed GPU memory.

\item \textbf{Aggregation.} Most combination rules depend on the gradients only through the Gram matrix \(G^\top G\in\mathbb{R}^{S\times S}\), which costs \(O(S^2 d)\) to form. Solving the resulting \(S\)-dimensional subproblem costs \(C_{\mathrm{sub}}(S)\), independent of \(d\), and forming the direction \(\mathbf{d}=-G\mathbf{w}\) costs \(O(Sd)\).
\end{enumerate}

\begin{ResultBox}
\textbf{Per-iteration cost of standard gradient-based MOO}

\Formula{
\underbrace{S\cdot C_{\mathrm{bp}}}_{\text{gradients}} \;+\; \underbrace{O(S^2 d)}_{\text{Gram matrix}} \;+\; \underbrace{C_{\mathrm{sub}}(S)}_{\text{subproblem}}\quad\text{time},\qquad O(Sd)\ \text{extra memory}.
}

For comparison, LS costs \(C_{\mathrm{bp}} + O(d)\) time and \(O(d)\) extra memory.
\end{ResultBox}

For deep networks, \(C_{\mathrm{bp}}\) far exceeds the cost of \(d\)-dimensional vector operations, so the first term dominates and the cost grows \textbf{linearly in \(S\)}; this is what we mean by "\(O(S)\) per iteration." With many objectives, such as the 40 attribute tasks of CelebA, the \(O(S^2 d)\) Gram-matrix term also becomes noticeable.

\Subtopic{2.1.2 Applying the model to representative methods}

\begin{itemize}[label=\(\bullet\)]
\item \textbf{MGDA} \cite{r015}; \cite{r034} solves the min-norm problem
\Formula{
\mathbf{w}^* = \arg\min_{\mathbf{w}\in\Delta_S}\|G\mathbf{w}\|^2 = \arg\min_{\mathbf{w}\in\Delta_S}\mathbf{w}^\top (G^\top G)\mathbf{w},
}
a quadratic program over the simplex, usually solved by a few Frank--Wolfe iterations on \(G^\top G\).

\item \textbf{PCGrad} \cite{r037} visits the tasks in random order and projects each gradient onto the normal plane of every gradient it conflicts with (negative inner product), then sums the results. This takes up to \(O(S^2)\) projections of cost \(O(d)\) each.

\item \textbf{CAGrad} \cite{r026} seeks a direction near the average gradient \(\mathbf{g}_0=\frac1S\sum_s\nabla f_s(\mathbf{x})\) that maximizes the worst-case local improvement. Its dual is an \(S\)-dimensional problem that depends on \(G\) only through \(G^\top G\) and \(G^\top\mathbf{g}_0\).

\item \textbf{Nash-MTL} \cite{r030} treats the objectives as bargaining players. Its weights \(\boldsymbol{\alpha}\in\mathbb{R}^S_{>0}\) satisfy \(G^\top G\,\boldsymbol{\alpha} = 1/\boldsymbol{\alpha}\) (elementwise), found by solving a sequence of \(S\)-dimensional convex problems; its \(C_{\mathrm{sub}}(S)\) is typically the largest of the four.
\end{itemize}

\Subtopic{2.1.3 Where the bottleneck lies}

\begingroup
\footnotesize
\setlength{\tabcolsep}{3pt}
\renewcommand{\arraystretch}{1.16}
\begin{longtable}{@{}>{\raggedright\arraybackslash}p{\dimexpr(\linewidth-6\tabcolsep)*34/100\relax}>{\raggedright\arraybackslash}p{\dimexpr(\linewidth-6\tabcolsep)*21/100\relax}>{\raggedright\arraybackslash}p{\dimexpr(\linewidth-6\tabcolsep)*21/100\relax}>{\raggedright\arraybackslash}p{\dimexpr(\linewidth-6\tabcolsep)*24/100\relax}@{}}
\toprule
\textbf{Method} & \textbf{Backward passes} & \textbf{Extra memory} & \textbf{Aggregation time} \\
\midrule\endhead
\bottomrule\endfoot
Linear scalarization & \(1\) & \(O(d)\) & \(O(d)\) \\\addlinespace[3pt]
MGDA & \(S\) & \(O(Sd)\) & \(O(S^2 d) + C_{\mathrm{sub}}(S)\) \\\addlinespace[3pt]
PCGrad & \(S\) & \(O(Sd)\) & \(O(S^2 d)\) \\\addlinespace[3pt]
CAGrad & \(S\) & \(O(Sd)\) & \(O(S^2 d) + C_{\mathrm{sub}}(S)\) \\\addlinespace[3pt]
Nash-MTL & \(S\) & \(O(Sd)\) & \(O(S^2 d) + C_{\mathrm{sub}}(S)\) \\
\end{longtable}
\endgroup

The four methods differ mainly in the aggregation rule, which affects only lower-order terms. They share the same bottleneck: \textbf{all \(S\) objective-wise gradients at every iteration}. Reaching \(O(1)\) cost requires breaking the dominant term \(S\cdot C_{\mathrm{bp}}\) in one of three ways:

\begin{itemize}[label=\(\bullet\)]
\item \textbf{Cheaper:} make each objective-wise gradient cost less than \(C_{\mathrm{bp}}\), e.g., by computing it only at a shared representation (Section 2.2);

\item \textbf{Fewer:} compute fewer than \(S\) gradients per iteration on average, e.g., by sampling objectives or reusing weights (Section 2.3);

\item \textbf{None:} compute no objective-wise gradients, e.g., by updating the weights from loss values (Section 2.4).
\end{itemize}

\Topic{2.2 Cheaper Gradients: Shared-Representation Approximation}\label{sec:2.2}

The cost model charges a full backward pass for every objective-wise gradient. In a multi-task network, however, most of that pass is spent in the backbone shared by all objectives. If the gradients are compared \emph{before} they enter the backbone, each objective needs a backward pass only through its own (usually small) head, and the backbone is traversed once. This is the idea of MGDA-UB \cite{r034}, the first method to make MGDA practical for deep multi-task networks.

\begin{ResultBox}
\textbf{Key idea.} Compare the objectives' gradients at the encoder's \emph{output} \(Z\), which requires backpropagating only through the task heads, then backpropagate \textbf{once} through the encoder with the combined gradient.
\end{ResultBox}

\Subtopic{2.2.1 Setup: hard parameter sharing}

A shared encoder with parameters \(\theta^{\mathrm{sh}}\in\mathbb{R}^{d_{\mathrm{sh}}}\) maps a minibatch of \(N\) inputs to a representation \(Z\in\mathbb{R}^{N\times q}\), and each objective has a head with parameters \(\theta^s\), so that \(f_s = \ell_s\big(h_s(Z;\theta^s)\big)\). Since each head is trained by its own objective only, conflicts arise only in \(\theta^{\mathrm{sh}}\), and MGDA needs only the shared-parameter gradients. By the chain rule,

\Formula{
\nabla_{\theta^{\mathrm{sh}}} f_s = \mathbf{J}^\top \nabla_Z f_s, \qquad \mathbf{J} := \frac{\partial Z}{\partial \theta^{\mathrm{sh}}} \in \mathbb{R}^{m\times d_{\mathrm{sh}}},\quad m := Nq,
}

with \(\nabla_Z f_s\) flattened into \(\mathbb{R}^m\). The Jacobian \(\mathbf{J}\) is common to all objectives; the \(S\) expensive backward passes of MGDA multiply by the same \(\mathbf{J}^\top\) once per objective.

\Subtopic{2.2.2 MGDA-UB}

MGDA-UB replaces the MGDA subproblem with a cheaper surrogate, obtained in two steps.

\textbf{Step 1: Bound the MGDA objective.} Every shared-parameter gradient factors through the same Jacobian, so

\Formula{
\Big\|\sum_{s} w_s \nabla_{\theta^{\mathrm{sh}}} f_s\Big\|^2 = \Big\|\mathbf{J}^\top \sum_{s} w_s \nabla_Z f_s\Big\|^2 \;\le\; \|\mathbf{J}\|^2\,\Big\|\sum_{s} w_s \nabla_Z f_s\Big\|^2 .
}

\textbf{Step 2: Minimize the bound.} The factor \(\|\mathbf{J}\|^2\) does not depend on \(\mathbf{w}\), so it can be dropped:

\Formula{
\mathbf{w}^{\mathrm{UB}} \in \arg\min_{\mathbf{w}\in\Delta_S}\Big\|\sum_{s=1}^S w_s \nabla_Z f_s\Big\|^2 .
}

This is the MGDA min-norm problem, moved from the parameter space \(\mathbb{R}^{d_{\mathrm{sh}}}\) to the representation space \(\mathbb{R}^m\). It needs only the representation gradients \(\nabla_Z f_s\), each of which costs a backward pass through one head rather than through the whole network.

\begin{DefinitionBox}
\textbf{Algorithm 1: MGDA-UB (one iteration)}

\begin{enumerate}
\item \textbf{Forward.} Run one forward pass through the encoder and all heads.

\item \textbf{Head gradients.} For each \(s\), backpropagate \(f_s\) through head \(s\) only, obtaining \(\nabla_Z f_s\) and \(\nabla_{\theta^s} f_s\).

\item \textbf{Weights.} Solve the min-norm problem on \(\{\nabla_Z f_s\}_{s=1}^S\) (e.g., by Frank--Wolfe) to obtain \(\mathbf{w}^{\mathrm{UB}}\).

\item \textbf{Encoder update.} Backpropagate the weighted loss \(\sum_s w^{\mathrm{UB}}_s f_s\) through the encoder \textbf{once}. This yields \(\mathbf{J}^\top\mathbf{v}\) with \(\mathbf{v} := \sum_s w^{\mathrm{UB}}_s\nabla_Z f_s\), and \(\theta^{\mathrm{sh}}\) is updated along \(-\mathbf{J}^\top\mathbf{v}\).

\item \textbf{Head updates.} Update each \(\theta^s\) along its own gradient \(-\nabla_{\theta^s} f_s\).
\end{enumerate}
\end{DefinitionBox}

\textbf{Two objectives.} For \(S=2\), step 3 has a closed form. With \(\mathbf{g}_s = \nabla_Z f_s\),

\Formula{
w_1 = \mathrm{clip}_{[0,1]}\!\left(\frac{\langle \mathbf{g}_2-\mathbf{g}_1,\,\mathbf{g}_2\rangle}{\|\mathbf{g}_1-\mathbf{g}_2\|^2}\right),\qquad w_2 = 1-w_1 .
}

\Subtopic{2.2.3 The guarantee and its scope}

\begin{ResultBox}
\textbf{Theorem (\cite{r034}, Theorem 1).} Assume \(\mathbf{J}\) has full rank. Then either

\begin{itemize}[label=\(\bullet\)]
\item (a) \(\sum_s w^{\mathrm{UB}}_s\nabla_{\theta^{\mathrm{sh}}} f_s = 0\) and the current parameters are Pareto stationary, or

\item (b) \(-\sum_s w^{\mathrm{UB}}_s\nabla_{\theta^{\mathrm{sh}}} f_s\) is a descent direction that decreases all objectives.
\end{itemize}
\end{ResultBox}

Part (a) follows from the chain rule: when \(\mathbf{J}^\top\) is injective, \(\mathbf{J}^\top\mathbf{v}=0\) exactly when \(\mathbf{v}=0\).

\begin{QuestionBox}
\textbf{A caveat on part (b).} The min-norm optimality conditions in the representation space give \(\langle\nabla_Z f_s,\mathbf{v}\rangle \ge \|\mathbf{v}\|^2\) for every \(s\), as in MGDA. The directional derivative along the actual parameter update, however, is

\Formula{
\big\langle \nabla_{\theta^{\mathrm{sh}}} f_s,\, \mathbf{J}^\top\mathbf{v}\big\rangle = \nabla_Z f_s^\top \big(\mathbf{J}\mathbf{J}^\top\big)\mathbf{v}.
}

Common descent therefore transfers exactly when \(\mathbf{J}\mathbf{J}^\top\) is a multiple of the identity and approximately when \(\mathbf{J}\) is well conditioned. In other words, MGDA-UB solves the min-norm problem in the Euclidean geometry of the representation, while MGDA effectively solves it in the geometry induced by \(\mathbf{J}\mathbf{J}^\top\); the two can give different weights. The theorem is best read as a statement about the bound being minimized, not as an equivalence with MGDA.
\end{QuestionBox}

\Subtopic{2.2.4 Cost}

Let \(C_{\mathrm{enc}}\) and \(C_{\mathrm{head}}\) be the backward costs of the encoder and of one head, so that \(C_{\mathrm{bp}}\approx C_{\mathrm{enc}} + C_{\mathrm{head}}\).

\begingroup
\footnotesize
\setlength{\tabcolsep}{3pt}
\renewcommand{\arraystretch}{1.16}
\begin{longtable}{@{}>{\raggedright\arraybackslash}p{\dimexpr(\linewidth-6\tabcolsep)*25/100\relax}>{\raggedright\arraybackslash}p{\dimexpr(\linewidth-6\tabcolsep)*31/100\relax}>{\raggedright\arraybackslash}p{\dimexpr(\linewidth-6\tabcolsep)*22/100\relax}>{\raggedright\arraybackslash}p{\dimexpr(\linewidth-6\tabcolsep)*22/100\relax}@{}}
\toprule
\textbf{Method} & \textbf{Backward cost} & \textbf{Extra memory} & \textbf{Gram matrix} \\
\midrule\endhead
\bottomrule\endfoot
Linear scalarization & \(C_{\mathrm{enc}} + S\,C_{\mathrm{head}}\) & \(O(d)\) & --- \\\addlinespace[3pt]
MGDA & \(S\,(C_{\mathrm{enc}} + C_{\mathrm{head}})\) & \(O(S d_{\mathrm{sh}})\) & \(O(S^2 d_{\mathrm{sh}})\) \\\addlinespace[3pt]
MGDA-UB & \(C_{\mathrm{enc}} + S\,C_{\mathrm{head}}\) & \(O(S m)\) & \(O(S^2 m)\) \\
\end{longtable}
\endgroup

When the heads are light (\(C_{\mathrm{head}}\ll C_{\mathrm{enc}}\)) and the representation is small (\(m\ll d_{\mathrm{sh}}\)), MGDA-UB costs about as much as LS. Sener \& Koltun \cite{r034} report that the training time of MGDA grows roughly linearly with the number of tasks, whereas that of MGDA-UB stays nearly flat, making MGDA-style weighting usable on the 40 tasks of CelebA.

\Subtopic{2.2.5 Other representation-level methods}

Nothing above is specific to the min-norm rule: any aggregation rule can be applied to \(\{\nabla_Z f_s\}\) instead of \(\{\nabla_{\theta^{\mathrm{sh}}} f_s\}\) with the same cost profile. Several methods work this way or offer such a variant.

\begin{itemize}[label=\(\bullet\)]
\item \textbf{IMTL-G} \cite{r086} computes closed-form "impartial" weights, which give the aggregated gradient equal projections onto every task's unit gradient, from gradients with respect to the shared feature.

\item \textbf{GradDrop} \cite{r075} resolves sign conflicts by stochastically masking gradient components at a chosen activation layer, typically the last shared one.

\item \textbf{RotoGrad} \cite{r142} homogenizes task gradients at the shared representation, in magnitude and direction, by learning task-specific rotations of the representation.

\item \textbf{Aligned-MTL-UB} \cite{r083} applies the same upper-bound argument to Aligned-MTL, which aligns the principal components of the gradient matrix to remove conflicts and dominance.

\item \textbf{Library support.} LibMTL \cite{r123} exposes representation-level gradients as a generic option, so MGDA, PCGrad, GradVac, CAGrad, Nash-MTL, and other aggregators can all run on \(\nabla_Z f_s\).
\end{itemize}

\Subtopic{2.2.6 Limitations}

The approach needs no change to the aggregation rule and no new hyperparameters, but it has three limitations.

\begin{QuestionBox}
\textbf{Limitations.}

\begin{itemize}[label=\(\bullet\)]
\item \textbf{Architecture dependence.} It requires a shared representation followed by task-specific heads. When objectives share the whole network, as in multi-objective LLM alignment where several rewards are computed from the same output, there is no cheap head and the savings vanish. With large heads (e.g., dense-prediction decoders), the \(S\,C_{\mathrm{head}}\) term is no longer negligible.

\item \textbf{Approximate weights.} The weights are computed in a different geometry, and conflicts that arise inside the encoder are invisible at \(Z\). The approximation often works well in practice, but there is no general bound on the gap between \(\mathbf{w}^{\mathrm{UB}}\) and \(\mathbf{w}^*\).

\item \textbf{Per-iteration savings only.} The Gram matrix still costs \(O(S^2 m)\), with \(m=Nq\) growing with the batch size. The weights are still computed from the same minibatch to which they are applied, so the bias of stochastic MGDA, and hence the sample cost, is unchanged.
\end{itemize}
\end{QuestionBox}

\begin{ResultBox}
\textbf{Takeaway.} Section 2.2 keeps \(S\) objective-wise gradients per iteration but makes each one cheap, and works best with a large shared backbone and light heads. Sections 2.3 and 2.4 instead reduce the \emph{number} of objective-wise gradients and do not rely on a particular architecture.
\end{ResultBox}

\Topic{2.3 Fewer Gradients: Objective Sampling and Periodic Weight Updates}\label{sec:2.3}

Instead of making each objective-wise gradient cheaper, we can compute fewer of them.

\begin{ResultBox}
\textbf{Key idea.} Not every objective's gradient is needed at every step.

\begin{itemize}[label=\(\bullet\)]
\item \textbf{Objective sampling} (Section 2.3.1) evaluates only \(n<S\) objectives per step and rescales so that every estimate stays unbiased. It reduces \emph{how many} gradients are computed per step.

\item \textbf{Periodic weight updates} (Section 2.3.2) refresh the weights every \(R\) steps and take cheap weighted-loss steps in between. It reduces \emph{how often} all \(S\) gradients are needed.
\end{itemize}
\end{ResultBox}

\Subtopic{2.3.1 Objective sampling: SDMGrad-OS}

Minibatching removes the dependence of the per-iteration cost on the dataset size, but not on \(S\). A natural next step is to sample objectives as well. The difficulty is that the weights come from a subproblem that is quadratic in the gradients, so naively dropping objectives biases them. SDMGrad-OS \cite{r036}, the objective-sampling variant of SDMGrad, avoids this bias.

\Detail{Background: direction-oriented weighting}

SDMGrad chooses the weights by solving

\Formula{
\mathbf{w}_\lambda^*(\mathbf{x})\in\arg\min_{\mathbf{w}\in\Delta_S}
\frac12\big\|G(\mathbf{x})\mathbf{w}+\lambda\mathbf{g}_0(\mathbf{x})\big\|^2,
\qquad
\mathbf{g}_0(\mathbf{x})=G(\mathbf{x})\widetilde{\mathbf{w}},
}

where \(\widetilde{\mathbf{w}}\in\Delta_S\) defines a preferred direction (e.g., the average gradient) and the scalar \(\lambda\ge 0\) sets how strongly the update is pulled toward it; \(\lambda=0\) recovers MGDA. Instead of solving this exactly, SDMGrad runs \(K\) projected stochastic gradient steps on \(\mathbf{w}\) per iteration, and each step still needs the gradients of all \(S\) objectives.

\Detail{Sampling and rescaling}

SDMGrad-OS draws independent masks \(b_s\sim\mathrm{Bernoulli}(n/S)\), where \(n\le S\) is the expected number of sampled objectives, and forms

\Formula{
H(\mathbf{x};\xi,\mathcal{I})=
\big[b_1\nabla f_1(\mathbf{x};\xi),\ldots,b_S\nabla f_S(\mathbf{x};\xi)\big],
}

where \(\mathcal{I}\) denotes the sampling randomness. Only objectives with \(b_s=1\) need a backward pass. Since \(\mathbb{E}[H]=\frac{n}{S}G(\mathbf{x})\), the rescaled matrix \(\frac{S}{n}H\) is unbiased for \(G(\mathbf{x})\).

The subproblem gradient, \(G^\top\big(G\mathbf{w}+\lambda\mathbf{g}_0\big)\), is a product of two gradient-dependent factors, so SDMGrad-OS estimates the factors with independent samples \(\xi,\xi'\) and masks \(\mathcal{I},\mathcal{I}'\):

\Formula{
\frac{S^2}{n^2}\,H(\mathbf{x}_t;\xi,\mathcal{I})^\top
\Big(H(\mathbf{x}_t;\xi',\mathcal{I}')\mathbf{w}_{t,k}
+\lambda\,H(\mathbf{x}_t;\xi',\mathcal{I}')\widetilde{\mathbf{w}}\Big).
}

By independence, the expectation of the product is the product of the expectations, so the estimate is unbiased at the inner iterate \(\mathbf{w}_{t,k}\). After \(K\) inner steps, the model moves along

\Formula{
\mathbf{d}_t=\frac{S}{n}\,H(\mathbf{x}_t;\zeta,\widetilde{\mathcal{I}})
\big(\mathbf{w}_{t,K}+\lambda\widetilde{\mathbf{w}}\big),
}

with a fresh sample \(\zeta\) and mask \(\widetilde{\mathcal{I}}\).

\Detail{The cost--variance trade-off}

Every sampled matrix (two per inner step and one for the model update) needs \(n\) objective-wise gradients in expectation instead of \(S\), so the savings are largest when \(S\) is large and \(n\) is small. The price is variance: rescaling by \(\gamma := S/n\) inflates it, and \(\gamma\) appears explicitly in the convergence bounds. Smaller \(n\) means cheaper iterations but more of them.

\Detail{Guarantees}

Under Lipschitz-continuous gradients, unbiased stochastic gradients with bounded variance, and bounded gradients, \cite{r036} bound two quantities: the \textbf{Pareto-stationarity gap} \(\frac1T\sum_t\mathbb{E}\|G(\mathbf{x}_t)\mathbf{w}_t^*\|^2\), with \(\mathbf{w}_t^*\in\arg\min_{\mathbf{w}\in\Delta_S}\|G(\mathbf{x}_t)\mathbf{w}\|^2\), and the \textbf{conflict-avoidance (CA) distance} between the expected update direction and the ideal direction given by the exact subproblem.

\begingroup
\footnotesize
\setlength{\tabcolsep}{3pt}
\renewcommand{\arraystretch}{1.16}
\begin{longtable}{@{}>{\raggedright\arraybackslash}p{\dimexpr(\linewidth-8\tabcolsep)*22/100\relax}>{\raggedright\arraybackslash}p{\dimexpr(\linewidth-8\tabcolsep)*16/100\relax}>{\raggedright\arraybackslash}p{\dimexpr(\linewidth-8\tabcolsep)*23/100\relax}>{\raggedright\arraybackslash}p{\dimexpr(\linewidth-8\tabcolsep)*22/100\relax}>{\raggedright\arraybackslash}p{\dimexpr(\linewidth-8\tabcolsep)*17/100\relax}@{}}
\toprule
\textbf{Regime} & \textbf{Inner steps} & \textbf{Stationarity rate} & \textbf{Samples per objective} & \textbf{CA distance} \\
\midrule\endhead
\bottomrule\endfoot
CA-accurate (Theorem 2) & \(K\) grows with \(T\) & \(\widetilde O\big(\sqrt{S\gamma/T}\big)\) & \(\widetilde O(\epsilon^{-6})\) & \(O(\epsilon)\) \\\addlinespace[3pt]
Fast (Theorem 4) & \(K=1\) & \(O\big(S\gamma/\sqrt{T}\big)\) & \(O(\epsilon^{-2})\) & Constant \\
\end{longtable}
\endgroup

Tracking the conflict-avoidant direction accurately requires many inner samples per iteration. If a constant CA distance is acceptable, one inner step suffices and the sample complexity matches standard stochastic optimization.

\begin{ExampleBox}
\textbf{Scope.} The guarantees hold \emph{in expectation}. They do not imply that every objective decreases at every iteration, since a sampled step can ignore some objectives entirely. They also do not identify the best \(n\): the bounds grow with \(\gamma\) while the savings grow as \(n\) shrinks, and the right balance depends on how expensive each objective's gradient is relative to the rest of the iteration.
\end{ExampleBox}

\Subtopic{2.3.2 Periodic weight updates: PSMGD}

Objective sampling still recomputes the weights at every step. PSMGD \cite{r004} asks whether they need to be recomputed at all.

\Detail{Motivation: the weights move slowly}

MGDA recomputes its weights every iteration, paying \(S\) backward passes, an \(O(S^2 d)\) Gram matrix, and a subproblem solve each time; on QM-9 with 11 objectives, it takes 12.94 min/epoch versus 1.70 for LS. LS never updates its weights and ignores how conflicts evolve. Empirically, adaptive weights matter but change slowly. On the two-objective Fonseca problem, whose Pareto front is non-convex, LS with random fixed weights reaches only the two endpoints of the front, whereas MGDA finds trade-off points along it; yet the MGDA weights stabilize within about five iterations. On Multi-MNIST, the per-iteration MGDA weights mostly stay within \([0.4,0.6]\) \cite{r004}.

This is an empirical observation, not a general property: the weights can move faster early in training or when task relationships shift. It nevertheless suggests that most per-step recomputations are redundant.

\Detail{The algorithm}

Write \(\Phi(\mathbf{x},\mathbf{w})=\sum_s w_s f_s(\mathbf{x})\) for the scalarized objective, so \(\nabla_{\mathbf{x}}\Phi = G(\mathbf{x})\mathbf{w}\), and \(\Phi(\mathbf{x},\mathbf{w};\xi)\) for its minibatch version.

\begin{DefinitionBox}
\textbf{Algorithm 2: PSMGD}

For \(t=0,1,\ldots,T-1\):

\begin{enumerate}
\item Sample a minibatch \(\xi_t\).

\item \textbf{If} \(t \bmod R = 0\) (weight-update step): compute all \(S\) stochastic gradients and set
\Formula{
\hat{\mathbf{w}}_t\in\arg\min_{\mathbf{w}\in\Delta_S}\Big\|\sum_{s} w_s\nabla f_s(\mathbf{x}_t;\xi_t)\Big\|^2,\qquad \mathbf{w}_t=\alpha_t\mathbf{w}_{t-R}+(1-\alpha_t)\hat{\mathbf{w}}_t,
}
with \(\mathbf{w}_0=\hat{\mathbf{w}}_0\) and momentum \(\alpha_t\in[0,1]\).

\item \textbf{Else} (reuse step): set \(\mathbf{w}_t=\mathbf{w}_{t-1}\).

\item Update \(\mathbf{x}_{t+1}=\mathbf{x}_t-\eta_t\nabla_{\mathbf{x}}\Phi(\mathbf{x}_t,\mathbf{w}_t;\xi_t)\). On a reuse step, this is one backward pass of a fixed weighted loss, exactly as in LS.
\end{enumerate}
\end{DefinitionBox}

Over a block of \(R\) iterations, PSMGD needs \(S+R-1\) backward passes and one subproblem solve, whereas stochastic MGDA needs \(RS\) passes and \(R\) solves. The period \(R\) interpolates between the two extremes: \(R=1\) with \(\alpha_t\equiv0\) recovers stochastic MGDA, and \(R\ge T\) recovers LS with weights fixed at initialization.

The momentum plays two roles. In practice, it smooths the single-minibatch estimate \(\hat{\mathbf{w}}_t\). In the analysis, \(1-\alpha_t\) bounds how far the weights move at each update, which controls both the bias from sample-dependent weights and the drift of the scalarized objective being optimized.

\Detail{Guarantees}

The analysis assumes \(L\)-smooth objectives, unbiased stochastic gradients with bounded variance, and bounded gradients and objective values, plus bounded iterates (convex case) or \(\mu\)-strong convexity (strongly convex case). Unlike the analysis of SMG \cite{r069}, it does \textbf{not} require the optimal-weight map \(\mathbf{w}^*(\mathbf{x})\) to be Lipschitz, an assumption that is hard to verify in practice.

Convergence is measured by \(\|\nabla_{\mathbf{x}}\Phi(\mathbf{x}_t,\mathbf{w}_t)\|^2\), which upper-bounds the Pareto-stationarity gap \(\min_{\mathbf{w}\in\Delta_S}\|G(\mathbf{x}_t)\mathbf{w}\|^2\) because \(\mathbf{w}_t\in\Delta_S\). With suitable schedules for \(\eta_t\) and \(\alpha_t\), PSMGD converges at rate \(O(1/\sqrt T)\) in the non-convex and convex cases and \(O(1/T)\) in the strongly convex case. The error terms from weight drift and sample-dependent weights are summed only over weight-update steps, so infrequent updates do not slow the rate.

Because an MGDA iteration costs \(S\) backward passes and a PSMGD reuse step costs one, iteration counts are misleading. Xu et al. \cite{r004} therefore measure \textbf{backpropagation (BP) complexity}, the total number of backward passes to reach accuracy \(\epsilon\). If \(T_\epsilon\) iterations are needed, PSMGD uses \(\frac{T_\epsilon}{R}(S+R-1)\) backward passes.

\begin{ResultBox}
\textbf{Key result.} With \(R=\Omega(S)\), the factor \((S+R-1)/R\) is \(O(1)\), so the BP complexity is \(O(1/\epsilon^2)\) in the non-convex and convex cases and \(O(1/\epsilon)\) in the strongly convex case, the same orders as SGD on a single objective.
\end{ResultBox}

\Needspace{7\baselineskip}
\Detail{Scope and practice}

\begin{ExampleBox}
\textbf{Scope.} The bounds certify Pareto stationarity, not the quality of the trade-off. LS, the limit \(R\to\infty\), also converges to a Pareto-stationary point. Periodic MGDA updates affect \emph{which} stationary point is reached and how balanced the trajectory is, which the stationarity measure does not capture. The bounds should therefore not be read as recommending an arbitrarily large \(R\).
\end{ExampleBox}

In practice, \(R\) is tuned empirically. On QM-9, \(R=4\) gives \(\Delta m\%=88.2\) at 2.61 min/epoch and \(R=32\) gives \(116.2\) at 2.07 min/epoch, versus \(177.6\) for LS and \(120.5\) for MGDA (lower is better). All PSMGD variants are about \(5\)--\(6\times\) faster per epoch than MGDA. Because it needs fewer epochs, PSMGD also reaches a target test loss sooner than LS in wall-clock time (109 versus 170 minutes; MGDA takes 755) \cite{r004}.

\Detail{Comparison with other stochastic MOO methods}

\begingroup
\footnotesize
\setlength{\tabcolsep}{3pt}
\renewcommand{\arraystretch}{1.16}
\begin{longtable}{@{}>{\raggedright\arraybackslash}p{\dimexpr(\linewidth-6\tabcolsep)*27/100\relax}>{\raggedright\arraybackslash}p{\dimexpr(\linewidth-6\tabcolsep)*22/100\relax}>{\raggedright\arraybackslash}p{\dimexpr(\linewidth-6\tabcolsep)*23/100\relax}>{\raggedright\arraybackslash}p{\dimexpr(\linewidth-6\tabcolsep)*28/100\relax}@{}}
\toprule
\textbf{Method} & \textbf{Weight updates} & \textbf{Lipschitz \(\mathbf{w}^*\) assumed} & \textbf{BP complexity (non-convex)} \\
\midrule\endhead
\bottomrule\endfoot
SMG \cite{r069} & Every step & Yes & \(O(S/\epsilon^2)\) \\\addlinespace[3pt]
CR-MOGM \cite{r073}, MoCo \cite{r019}, MoDo \cite{r010}, SDMGrad \cite{r036} & Every step & No & \(O(S/\epsilon^2)\) \\\addlinespace[3pt]
PSMGD \cite{r004} & Every \(R\) steps & No & \(O\big((S+R-1)/(R\epsilon^2)\big)\) \\
\end{longtable}
\endgroup

The methods in the second row differ in how they correct the bias of stochastic weights, but all compute \(S\) gradients per step. PSMGD reduces how often this happens, and the two ideas are in principle compatible.

\begin{ResultBox}
\textbf{Takeaway.} Section 2.3 lowers the \emph{average} number of objective-wise gradients per iteration: from \(S\) to \(n\) for SDMGrad-OS and to \((S+R-1)/R\) for PSMGD, while keeping convergence to Pareto stationarity. Both still compute objective-wise gradients some of the time; Section 2.4 removes them entirely.
\end{ResultBox}

\Topic{2.4 No Per-Objective Gradients: Scalarization-based Methods}\label{sec:2.4}

The most scalable option is to avoid objective-wise gradients altogether: determine or update the weights from objective \emph{values}, and update the model with a single backward pass on the weighted loss

\Formula{
\mathcal{L}_t(\mathbf{x})=\sum_{s=1}^S w_s(t)f_s(\mathbf{x}).
}

This removes the \(S\cdot C_{\mathrm{bp}}\) term, so the per-iteration cost matches LS for any \(S\) and any architecture. The question is how much multi-objective behavior can be recovered from loss values alone. We group methods by how much they aim to recover:

\begin{itemize}[label=\(\bullet\)]
\item \textbf{Scalarization-based methods} (Section 2.4.1) sets the weights by a rule on the losses, without imitating a multi-gradient method: UW \cite{r087}, DWA \cite{r143}, RLW \cite{r088}, and STCH \cite{r046}.

\item \textbf{Approximating multi-gradient updates} (Section 2.4.2) uses loss changes between iterations as a proxy for the gradient inner products that multi-gradient methods need: FAMO \cite{r067} and MGDA-FA \cite{r058}.

\item \textbf{Loss-discrepancy control} (Section 2.4.3) balances the objectives directly through a bilevel formulation: LDC-MTL \cite{r141}.
\end{itemize}

\Subtopic{2.4.1 Scalarization and loss-based weighting}

\Detail{Uncertainty weighting (UW)}

Kendall et al. \cite{r087} derive the weights from each task's \emph{homoscedastic uncertainty}: noise inherent in the task's observations that does not depend on the input but may differ across tasks, such as measurement noise in a regression target. With a learnable noise level \(\sigma_s>0\) per task and independent Gaussian noise, maximizing the likelihood of \(S\) regression tasks leads to

\Formula{
\min_{\mathbf{x},\boldsymbol{\sigma}}\;\sum_{s=1}^{S}
\left(
\frac{1}{2\sigma_s^2}f_s(\mathbf{x})
+\log\sigma_s
\right),
}

where \(f_s\) is the squared-error loss. The effective weight \(w_s=1/(2\sigma_s^2)\) is smaller for noisier tasks, and the \(\log\sigma_s\) term prevents \(\sigma_s\) from growing without bound and switching the task off. \(\mathbf{x}\) and \(\boldsymbol{\sigma}\) are trained jointly with one backward pass; the paper also extends the formulation to classification.

\Detail{Dynamic weight average (DWA)}

Liu et al. \cite{r143} weight each objective by its recent rate of loss reduction. With \(\bar f_s(t)\) the average loss of objective \(s\) in epoch \(t\),

\Formula{
w_s(t) = \frac{S\exp(r_s(t-1)/\tau)}
{\sum_{j=1}^{S}\exp(r_j(t-1)/\tau)},
\qquad
r_s(t-1)=\frac{\bar f_s(t-1)}{\bar f_s(t-2)},
}

where \(\tau>0\) is a temperature. Objectives that improve more slowly (larger \(r_s\)) get larger weights; a larger \(\tau\) makes the weights more uniform, and \(\sum_s w_s(t)=S\). The weights are fixed within each epoch, uniform in the first two epochs, and cost almost nothing to compute.

\Detail{Random loss weighting (RLW)}

Lin et al. \cite{r088} draw the weights at random at every iteration:

\Formula{
\widetilde{w}_s(t)\sim\mathcal{N}(0,1),
\qquad
w_s(t)=
\frac{\exp(\widetilde{w}_s(t))}
{\sum_{j=1}^{S}\exp(\widetilde{w}_j(t))},
}

so \(\mathbf{w}_t\in\Delta_S\) and is independent of the losses. The paper also studies uniform, Dirichlet, and Bernoulli sampling. RLW is a simple baseline for testing whether a carefully designed weighting rule is actually needed.

\Detail{Smooth Tchebycheff scalarization (STCH)}

Lin et al. \cite{r046} start from Tchebycheff scalarization, which minimizes the largest preference-weighted gap to the ideal point,

\Formula{
\min_{\mathbf{x}}\max_{s\in[S]}
p_s(f_s(\mathbf{x})-z_s^*),
}

where \(\mathbf{p}\in\Delta_S\) encodes preferences and \(z_s^*\) is the ideal value of objective \(s\). To remove the nonsmooth maximum, STCH uses the log-sum-exp approximation

\Formula{
\mathcal{L}_{\mathrm{STCH}}(\mathbf{x})=\mu\log
\sum_{s=1}^S
\exp\left(
\frac{p_s(f_s(\mathbf{x})-z_s^*)}{\mu}
\right),
}

with smoothing parameter \(\mu>0\). Its gradient is

\Formula{
\nabla \mathcal{L}_{\mathrm{STCH}}(\mathbf{x})=\sum_{s=1}^S \underbrace{\pi_s(\mathbf{x})\,p_s}_{=:\,w_s(\mathbf{x})}\,\nabla f_s(\mathbf{x}),
\qquad
\pi_s(\mathbf{x}) = \frac{
\exp\left(p_s(f_s(\mathbf{x})-z_s^*)/\mu\right)
}{
\sum_{j}
\exp\left(p_j(f_j(\mathbf{x})-z_j^*)/\mu\right)
},
}

so STCH is a weighted loss whose weights depend only on objective values, reference values, and preferences, and one backward pass suffices. Objectives with larger weighted gaps get more emphasis, increasingly so as \(\mu\) decreases.

\Needspace{7.5\baselineskip}
\begin{ResultBox}
\textbf{Guarantees \cite{r046}.} A global minimizer of \(\mathcal{L}_{\mathrm{STCH}}\) is weakly Pareto optimal, and Pareto optimal if all preferences are positive or the minimizer is unique (Theorem 3.7). Under mild conditions and for small enough \(\mu\), every Pareto-optimal solution is attained for some preference vector (Theorem 3.8). In the nonconvex case, every stationary point of \(\mathcal{L}_{\mathrm{STCH}}\) is Pareto stationary (Theorem 3.10).
\end{ResultBox}

\Detail{Comparison}

\begingroup
\footnotesize
\setlength{\tabcolsep}{3pt}
\renewcommand{\arraystretch}{1.16}
\begin{longtable}{@{}>{\raggedright\arraybackslash}p{\dimexpr(\linewidth-8\tabcolsep)*21/100\relax}>{\raggedright\arraybackslash}p{\dimexpr(\linewidth-8\tabcolsep)*29/100\relax}>{\raggedright\arraybackslash}p{\dimexpr(\linewidth-8\tabcolsep)*15/100\relax}>{\raggedright\arraybackslash}p{\dimexpr(\linewidth-8\tabcolsep)*17/100\relax}>{\raggedright\arraybackslash}p{\dimexpr(\linewidth-8\tabcolsep)*18/100\relax}@{}}
\toprule
\textbf{Method} & \textbf{Weight determination} & \textbf{Backward passes} & \textbf{Extra weight memory} & \textbf{Weight computation} \\
\midrule\endhead
\bottomrule\endfoot
Linear scalarization & Fixed & \(1\) & \(O(S)\) & \(O(1)\) \\\addlinespace[3pt]
UW & Learned task uncertainty & \(1\) & \(O(S)\) & \(O(S)\) \\\addlinespace[3pt]
DWA & Historical loss ratios & \(1\) & \(O(S)\) & \(O(S)\) \\\addlinespace[3pt]
RLW & Random sampling & \(1\) & \(O(S)\) & \(O(S)\) \\\addlinespace[3pt]
STCH & Preference-weighted gaps to the ideal point & \(1\) & \(O(S)\) & \(O(S)\) \\
\end{longtable}
\endgroup

"Weight computation" counts the scalar operations needed to obtain the \(S\) weights, excluding loss evaluation and backpropagation. All methods match LS in backward passes.

\begin{QuestionBox}
\textbf{Limitations.} None of these methods reproduces the conflict-avoiding behavior of rules such as MGDA. UW, DWA, and RLW are heuristic or random and give no guarantee that all objectives improve. STCH has Pareto guarantees for its minimizers, but its weights target the worst-off objective rather than a common descent direction.
\end{QuestionBox}

\Subtopic{2.4.2 Approximating multi-gradient updates from loss changes}

\begin{ResultBox}
\textbf{Key observation.} Multi-gradient methods update their weights using the gradient inner products \(G^\top G\), and these can be \emph{observed} through the losses. After a small step \(\mathbf{x}_{t+1}=\mathbf{x}_t-\eta\,\mathbf{d}_t\), a first-order Taylor expansion gives

\Formula{
f_s(\mathbf{x}_t)-f_s(\mathbf{x}_{t+1})\approx\eta\,\nabla f_s(\mathbf{x}_t)^\top\mathbf{d}_t \quad\text{for every } s.
}

If \(\mathbf{d}_t = G(\mathbf{x}_t)\mathbf{w}_t\), the vector of loss decreases approximates \(\eta\,G^\top G\,\mathbf{w}_t\), which is \(\eta\) times the gradient of the min-norm objective \(\frac12\|G\mathbf{w}\|^2\) at \(\mathbf{w}_t\). A gradient step on the weights can therefore be taken from loss values alone.
\end{ResultBox}

FAMO \cite{r067} applies this observation to log-losses to balance relative improvement, and MGDA-FA \cite{r058} applies it to the raw losses to approximate MGDA.

\Detail{FAMO}

\textbf{Objective.} FAMO aims to decrease all losses at roughly equal \emph{relative} rates. For a step \(\mathbf{x}_{t+1}=\mathbf{x}_t-\eta\mathbf{d}\), the relative improvement of task \(s\) is

\Formula{
r_s(\eta,\mathbf{d})=\frac{f_s(\mathbf{x}_t)-f_s(\mathbf{x}_{t+1})}
{f_s(\mathbf{x}_t)},
}

with losses assumed strictly positive. Measuring relative rather than absolute improvement makes the method insensitive to loss scales. FAMO maximizes the worst-case relative improvement with a quadratic penalty on the step:

\Formula{
\max_{\mathbf{d}\in\mathbb{R}^d}
\min_{s\in[S]}
\frac{r_s(\eta,\mathbf{d})}{\eta}
-\frac{1}{2}\|\mathbf{d}\|^2.
}

\textbf{Reduction to MGDA on log-losses.} For small steps, \(r_s(\eta,\mathbf{d})/\eta \approx \nabla f_s^\top\mathbf{d}/f_s = \nabla\log f_s^\top\mathbf{d}\), so the problem becomes \(\max_{\mathbf{d}}\min_s \nabla\log f_s(\mathbf{x})^\top\mathbf{d} - \frac12\|\mathbf{d}\|^2\). Its dual (\cite{r067}, Proposition 3.1) is

\Formula{
\mathbf{w}^*(\mathbf{x})
\in
\arg\min_{\mathbf{w}\in\Delta_S}
\frac{1}{2}
\big\|
\widetilde G(\mathbf{x})\mathbf{w}
\big\|^2, \qquad \mathbf{d}^*(\mathbf{x})=\widetilde G(\mathbf{x})\mathbf{w}^*(\mathbf{x}),
}

with \(\widetilde G(\mathbf{x}) := [\nabla\log f_1(\mathbf{x}),\ldots,\nabla\log f_S(\mathbf{x})]\), i.e., MGDA applied to the log-losses. Given the weights, \(\mathbf{d}^*\) is the gradient of \(\sum_s w^*_s\log f_s(\mathbf{x})\) and costs one backward pass.

\textbf{Weight update from loss changes.} FAMO amortizes the subproblem over training by taking one gradient step on the weights per iteration,

\Formula{
\mathbf{w}_{t+1}=\mathbf{w}_t-\beta\,\boldsymbol{\delta}_t,
\qquad \boldsymbol{\delta}_t=\widetilde G_t^\top \widetilde G_t\mathbf{w}_t,\quad \widetilde G_t := \widetilde G(\mathbf{x}_t).
}

By the key observation applied to the log-losses,

\Formula{
\boldsymbol{\delta}_t \approx
\frac{1}{\eta}
\begin{bmatrix}
\log f_1(\mathbf{x}_t)-\log f_1(\mathbf{x}_{t+1})\\
\vdots\\
\log f_S(\mathbf{x}_t)-\log f_S(\mathbf{x}_{t+1})
\end{bmatrix},
}

so the weight update needs only the log-losses before and after the model step. In practice, FAMO parameterizes \(\mathbf{w}\) as a softmax over logits, applies the update to the logits via the chain rule, and adds a small regularization term.

\Detail{MGDA-FA}

\textbf{Objective.} MGDA-FA \cite{r058} targets the MGDA direction itself, through the regularized min-norm problem

\Formula{
\mathbf{w}^*(\mathbf{x})=\arg\min_{\mathbf{w}\in\Delta_S}
\Big\{
\frac{1}{2}\|G(\mathbf{x})\mathbf{w}\|^2+\frac{\rho}{2}\|\mathbf{w}\|^2
\Big\},
}

where \(\rho>0\) makes the problem strongly convex with a unique solution.

\textbf{Weight update from loss changes.} MGDA-FA takes one projected gradient step on the weights per iteration,

\Formula{
\mathbf{w}_{t+1}=\Pi_{\Delta_S}\Big[
\mathbf{w}_t-\beta
\big(
G(\mathbf{x}_t)^\top G(\mathbf{x}_t)\mathbf{w}_t
+\rho\mathbf{w}_t
\big)
\Big].
}

For the model update \(\mathbf{x}_{t+1}=\mathbf{x}_t-\eta\, G(\mathbf{x}_t)\mathbf{w}_t\), Taylor expansion gives

\Formula{
\mathbf{F}(\mathbf{x}_t)-\mathbf{F}(\mathbf{x}_{t+1})
=\eta\, G(\mathbf{x}_t)^\top G(\mathbf{x}_t)\mathbf{w}_t-\mathbf{r}_t,
\qquad \|\mathbf{r}_t\| = O(\eta^2)
}

for smooth objectives. Substituting yields the gradient-free weight update

\Formula{
\mathbf{w}_{t+1}=\Pi_{\Delta_S}\Big[
\mathbf{w}_t-\beta
\Big(
\frac{\mathbf{F}(\mathbf{x}_t)-\mathbf{F}(\mathbf{x}_{t+1})}{\eta}
+\rho\mathbf{w}_t
\Big)
\Big].
}

Each iteration is one backward pass on \(\sum_s w_s(t)f_s(\mathbf{x})\) plus a weight update from the observed loss changes, at the price of an extra loss evaluation and an \(O(\eta)\) error in the weight gradient.

\begin{ResultBox}
\textbf{Guarantees \cite{r058}.} For deterministic MOO with lower-bounded, twice-differentiable objectives satisfying generalized \(\ell\)-smoothness (which includes standard \(L\)-smoothness), and with suitable step sizes, regularization, and a warm start:

\begin{itemize}[label=\(\bullet\)]
\item \(\frac{1}{T}\sum_{t=0}^{T-1}\|G(\mathbf{x}_t)\mathbf{w}_t\|^2=O(\epsilon^2)\) (Theorem 4);

\item the \emph{iteration-wise} CA distance satisfies \(\|G(\mathbf{x}_t)\mathbf{w}_t^*-G(\mathbf{x}_t)\mathbf{w}_t\|=O(\epsilon)\), i.e., the loss-based weights track the exact regularized MGDA weights at every iteration (Theorem 5).
\end{itemize}

Under the parameter choices needed for the second guarantee, an \(\epsilon\)-accurate Pareto-stationary point with \(O(\epsilon)\) iteration-wise CA distance is reached in \(O(\epsilon^{-11})\) iterations. No global bounded-gradient assumption is required.
\end{ResultBox}

\Detail{Comparison: FAMO and MGDA-FA}

\begingroup
\fontsize{8}{9.6}\selectfont
\setlength{\tabcolsep}{3pt}
\renewcommand{\arraystretch}{1.16}
\begin{longtable}{@{}>{\raggedright\arraybackslash}p{\dimexpr(\linewidth-10\tabcolsep)*13/100\relax}>{\raggedright\arraybackslash}p{\dimexpr(\linewidth-10\tabcolsep)*25/100\relax}>{\raggedright\arraybackslash}p{\dimexpr(\linewidth-10\tabcolsep)*19/100\relax}>{\raggedright\arraybackslash}p{\dimexpr(\linewidth-10\tabcolsep)*14/100\relax}>{\raggedright\arraybackslash}p{\dimexpr(\linewidth-10\tabcolsep)*15/100\relax}>{\raggedright\arraybackslash}p{\dimexpr(\linewidth-10\tabcolsep)*14/100\relax}@{}}
\toprule
\textbf{Method} & \textbf{Target of the weights} & \textbf{Loss signal} & \textbf{Backward passes} & \textbf{Extra weight memory} & \textbf{Weight computation} \\
\midrule\endhead
\bottomrule\endfoot
FAMO & Equal relative improvement (MGDA on log-losses) & Log-loss differences & \(1\) & \(O(S)\) & \(O(S)\) \\\addlinespace[3pt]
MGDA-FA & Regularized MGDA direction & Loss differences & \(1\) & \(O(S)\) & \(O(S\log S)\) \\
\end{longtable}
\endgroup

Both need one backward pass plus one extra loss evaluation per iteration and never store the \(d\times S\) gradient matrix. The \(O(S\log S)\) entry comes from the Euclidean projection onto the simplex.

\begin{QuestionBox}
\textbf{Limitation.} Both methods replace exact gradient information with loss differences, which introduces two sources of error.

\begin{itemize}[label=\(\bullet\)]
\item \textbf{Step-size error.} The loss difference matches \(\eta\,G^\top G\,\mathbf{w}_t\) only to first order, so the larger the model step \(\eta\), the less accurate the weight update. MGDA-FA's analysis accounts for this error, but its stronger CA guarantee also requires a warm start.

\item \textbf{Sampling noise.} In minibatch training, \(f_s(\mathbf{x}_t)\) and \(f_s(\mathbf{x}_{t+1})\) are usually evaluated on different minibatches. Their difference then mixes two effects, the model update and the change of minibatch, and only the first carries information about \(G^\top G\,\mathbf{w}_t\).
\end{itemize}
\end{QuestionBox}

\Subtopic{2.4.3 Loss-discrepancy control: LDC-MTL}

Xiao et al. \cite{r141} proposed Loss Discrepancy Control for Multi-Task Learning (LDC-MTL), which aims to achieve balanced task performance by explicitly controlling discrepancies among objective losses. Unlike FAMO and MGDA-FA, which approximate multi-gradient updates using loss differences, LDC-MTL determines the aggregation weights through a bilevel optimization formulation. The main idea is to minimize the weighted sum of losses while adjusting the weights to reduce the gaps between different task losses. Specifically, LDC-MTL considers the following bilevel problem:

\Formula{
\begin{aligned}
&\min_{\mathbf{W}}\sum_{i=1}^{S-1}|\tau_il_i(\mathbf{x})-\tau_{i+1}l_{i+1}(\mathbf{x})|:=f(\mathbf{W},\mathbf{x}),\\
&\text{s.t.  }\mathbf{x}^*\in\arg\min_{\mathbf{x}}\sum_{s=1}^{S}\sigma_s(\mathbf{W})f_s(\mathbf{x}):=g(\mathbf{W},\mathbf{x}),
\end{aligned}
}

where \(\boldsymbol{\sigma}(\mathbf{W})\in\Delta_S\) denotes the objective weights generated by a lightweight routing network parameterized by \(\mathbf{W}\). The coefficients \(\boldsymbol{\tau}\) control the relative importance of task-loss discrepancies, with the paper considering \(\boldsymbol{\tau}=\boldsymbol{\sigma}(\mathbf{W})\) and \(\boldsymbol{\tau}=\mathbf{1}\). The lower-level problem optimizes the model parameters through a weighted loss, while the upper-level problem adjusts the routing parameters to reduce the discrepancies between adjacent weighted task losses. Thus, the formulation encourages balanced objective values without requiring all losses to be exactly equal.

\begin{figure}[!htbp]
\centering
\includegraphics[width=.75\linewidth,height=.38\textheight,keepaspectratio]{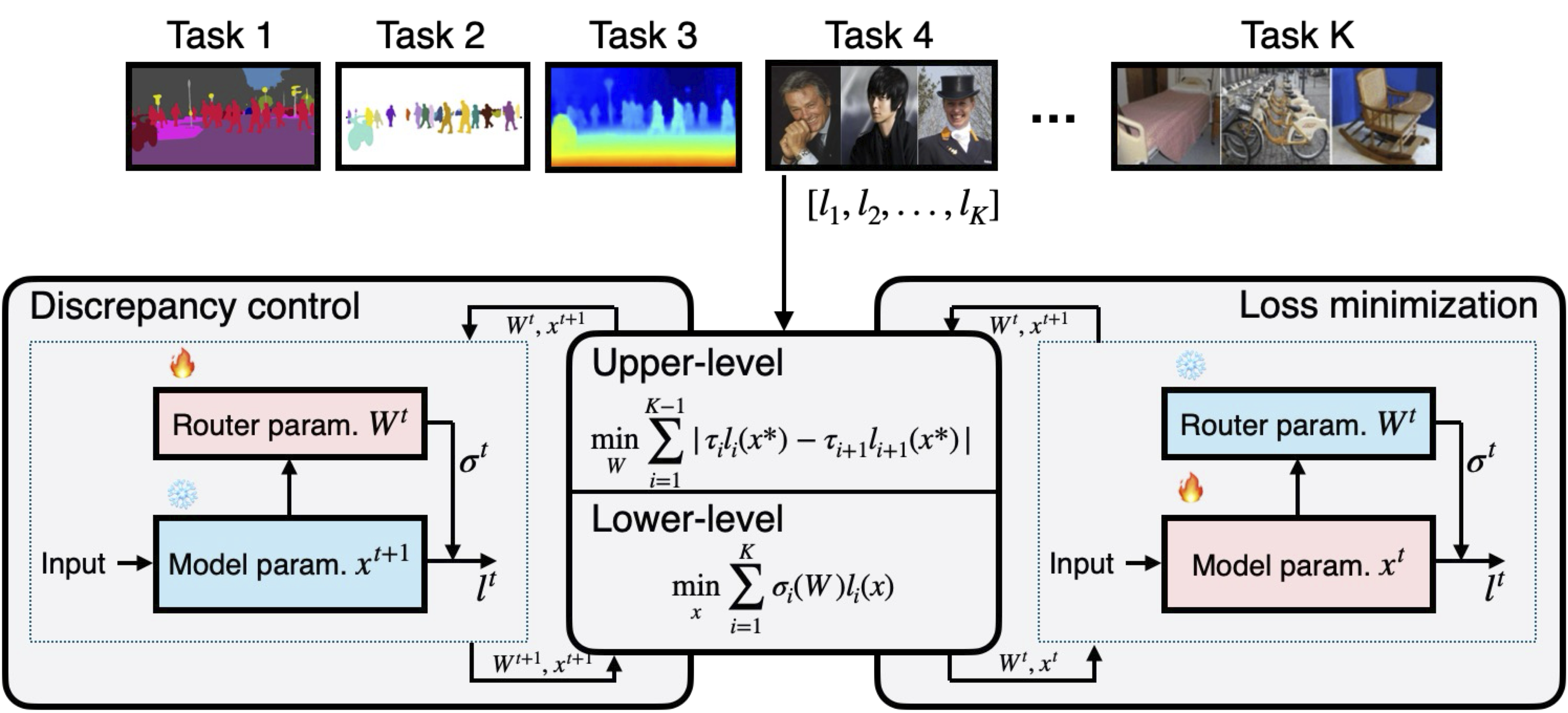}
\FigureText{\textbf{Figure 2:} Bilevel loss discrepancy control pipeline for multi-task learning.}
\end{figure}

However, directly solving this bilevel problem requires repeatedly optimizing the lower-level model and differentiating through its solution, introducing substantial computational overhead. To avoid this cost, LDC-MTL reformulates the lower-level optimality requirement through the value-function constraint,

\Formula{
\min_{\mathbf{W},\mathbf{x}}f(\mathbf{W},\mathbf{x})\;\;\text{s.t. }g(\mathbf{W},\mathbf{x})-g(\mathbf{W},\mathbf{x}^*)
\leq 0.
}

Introducing a penalty coefficient \(\lambda>0\) gives the penalized objective

\Formula{
\min_{\mathbf{W},\mathbf{x}}f(\mathbf{W},\mathbf{x})+\lambda(g(\mathbf{W},\mathbf{x})-g(\mathbf{W},\mathbf{x}^*))
}

The penalty controls the trade-off between minimizing loss discrepancies and approaching a minimizer of the weighted lower-level objective. A conventional first-order bilevel method would still require an inner optimization loop to approximate \(\mathbf{x}^*(\mathbf{W})\). LDC-MTL instead observes empirically that the gradient of the lower-level objective with respect to the routing parameters, evaluated near the lower-level solution, is substantially smaller than the corresponding gradient at the current model parameters.

\begin{figure}[!htbp]
\centering
\includegraphics[width=.88\linewidth,height=.38\textheight,keepaspectratio]{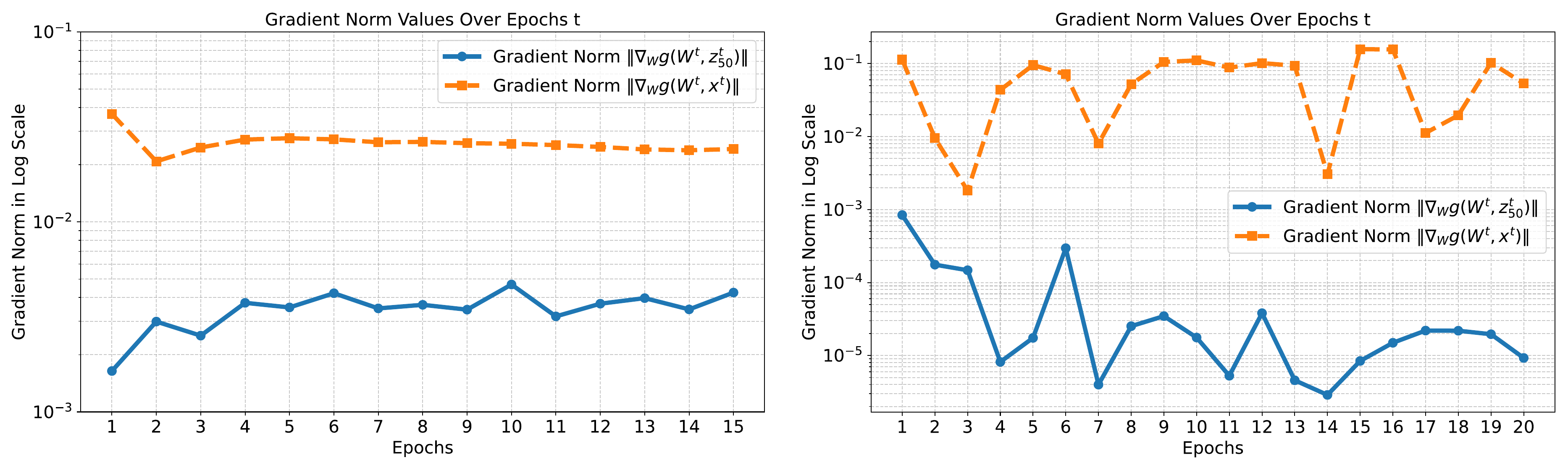}
\FigureText{\textbf{Figure 3:} Gradient norm values during the training process on the CelebA and Cityscapes datasets.}
\end{figure}

Motivated by this observation, it neglects the lower-level solution-dependent term and performs the simplified updates:

\Formula{
\begin{aligned}
&\mathbf{x}_{t+1}=\mathbf{x}_{t}-\eta\left[\nabla_{\mathbf{x}}f(\mathbf{W}_t,\mathbf{x}_t)+\lambda\nabla_{\mathbf{x}}g(\mathbf{W}_t,\mathbf{x}_t)\right]\\
&\mathbf{W}_{t+1}=\mathbf{W}_{t}-\eta
\left[\nabla_{\mathbf{W}}f(\mathbf{W}_t,\mathbf{x}_t)+\lambda\nabla_{\mathbf{W}}g(\mathbf{W}_t,\mathbf{x}_t)\right].
\end{aligned}
}

These updates correspond to gradient descent on the simplified objective \(f(\mathbf{W},\mathbf{x})+\lambda g(\mathbf{W},\mathbf{x})\). Consequently, the model and routing parameters can be updated jointly through a single backward pass, without computing individual objective gradients, Hessian-vector products, or nested lower-level optimization loops. The method therefore achieves \(O(1)\) backward-pass complexity with respect to the number of objectives, while requiring only \(O(S)\) scalar loss and weight information. LDC-MTL also provides theoretical convergence guarantees.

\Needspace{8\baselineskip}
\begin{ResultBox}
\textbf{Guarantees.} Under Lipschitz continuity, smoothness, and a Polyak--\L{}ojasiewicz (PL) condition on the lower-level objective, Theorem 1 of \cite{r141} establishes convergence to an \(\epsilon\)-accurate stationary point of the penalized bilevel problem. If this stationary point is a local/global solution to the penalized problem, it is also a local/global solution to the constrained problem and satisfies the following Pareto-stationarity guarantee:

\Formula{
\min_{\mathbf{w}\in\Delta_S}
\|G(\mathbf{x})\mathbf{w}\|^2=\mathcal{O}(\epsilon).
}

The guarantee extends to the simplified single-loop LDC-MTL algorithm when the omitted lower-level routing-gradient term is \(O(\epsilon)\). Thus, the simplified algorithm retains the theoretical guarantee under an additional approximation condition.
\end{ResultBox}

\begin{ResultBox}
\textbf{Takeaway.} Section 2.4 matches the per-iteration cost of LS for any \(S\) and any architecture. The methods differ in how much multi-objective behavior they recover: none (RLW), heuristic balance (UW, DWA), Pareto guarantees for the minimizer of a fixed scalarization (STCH), or an approximation of the multi-gradient direction with explicit error control (FAMO, MGDA-FA).
\end{ResultBox}

\Topic{2.5 Summary and Open Directions}\label{sec:2.5}

The three strategies attack different parts of the cost model of Section 2.1 and trade efficiency against fidelity to the multi-gradient update in different ways.

\begingroup
\footnotesize
\setlength{\tabcolsep}{3pt}
\renewcommand{\arraystretch}{1.16}
\begin{longtable}{@{}>{\raggedright\arraybackslash}p{\dimexpr(\linewidth-8\tabcolsep)*16/100\relax}>{\raggedright\arraybackslash}p{\dimexpr(\linewidth-8\tabcolsep)*21/100\relax}>{\raggedright\arraybackslash}p{\dimexpr(\linewidth-8\tabcolsep)*21/100\relax}>{\raggedright\arraybackslash}p{\dimexpr(\linewidth-8\tabcolsep)*20/100\relax}>{\raggedright\arraybackslash}p{\dimexpr(\linewidth-8\tabcolsep)*22/100\relax}@{}}
\toprule
\textbf{Strategy} & \textbf{Representative methods} & \textbf{Objective-wise gradients per iteration} & \textbf{What is kept} & \textbf{What is given up} \\
\midrule\endhead
\bottomrule\endfoot
Cheaper (2.2) & MGDA-UB, IMTL-G, RotoGrad, Aligned-MTL-UB & \(S\), but through the heads only & Any aggregation rule; one encoder pass & Exact MGDA weights; needs a shared representation with light heads \\\addlinespace[3pt]
Fewer (2.3) & SDMGrad-OS, PSMGD & \(n\) in expectation (SDMGrad-OS); \((S+R-1)/R\) on average (PSMGD) & Convergence to Pareto stationarity; CA distance (SDMGrad-OS) & Per-step descent on all objectives; extra variance (\(\gamma=S/n\)) or stale weights \\\addlinespace[3pt]
None (2.4) & UW, DWA, RLW, STCH, FAMO, MGDA-FA, LDC-MTL & \(0\) & LS cost for any \(S\) and architecture & Exact gradient information; guarantees range from none to approximate MGDA \\
\end{longtable}
\endgroup

\textbf{Which strategy to use.} With a large shared backbone and light heads, Section 2.2 keeps the most multi-gradient fidelity at nearly LS cost. When \(S\) is large, Sections 2.3 and 2.4 scale better. When all objectives share the whole network, as in multi-objective LLM alignment, only the methods of Sections 2.3 and 2.4 reduce the cost.

\textbf{How to evaluate.} Methods with the same convergence rate can differ by a factor of \(S\) in computation, so iteration counts alone are misleading. Comparisons should report backward passes or wall-clock time, individual objective values (not only averages such as \(\Delta m\%\)), and sensitivity to efficiency parameters such as \(n\) and \(R\), since a cheaper method that converges to a less balanced solution does not offer the same benefit.

\Needspace{5\baselineskip}
\textbf{Open directions.}

\begin{itemize}[label=\(\bullet\)]
\item \textbf{Combining strategies.} The strategies are complementary: for example, PSMGD's weight-update steps could compute their gradients at a shared representation, and objective sampling could be used on those steps. How the respective guarantees compose remains to be worked out.

\item \textbf{Adaptive efficiency parameters.} \(n\) and \(R\) are currently fixed and tuned by hand. Choosing them adaptively, e.g., refreshing the weights only when the gradient geometry changes, could reduce cost without sacrificing balance.

\item \textbf{Stochastic analysis of loss-based approximations.} The guarantees for MGDA-FA are stated for deterministic MOO. Extending them to minibatch loss differences, where sampling noise enters the weight update directly, is a natural next step.
\end{itemize}

%% file: chapter3-distributed.tex
\Chapter{3}{Distributed Multi-Objective Optimization}\label{ch:3}

Gradient-based multi-objective optimization (MOO) methods such as MGDA assume that one machine can evaluate every objective's gradient at the current model and combine these gradients into a common descent direction. In many applications, however, data and objectives are spread across devices or organizations that train collaboratively without sharing raw data. In an e-commerce recommender system, for example, different customer groups may care about different combinations of price, brand, and delivery speed \cite{r005}; mobile robots planning trajectories may each weigh fuel usage against travel time differently \cite{r146}. An update that improves one participant's objective may then hurt another's. Minimizing a single average loss can hide these differences, while a fixed weighted sum commits to a particular trade-off that may not suit all participants. Distributed MOO makes these competing goals explicit and seeks Pareto trade-offs, where improving one objective requires sacrificing another. This allows collaboration to account for individual objectives alongside overall performance.

Different architectures organize this collaboration in different ways. In \textbf{federated learning}, a central server typically collects local updates and coordinates how objectives are balanced. In \textbf{decentralized learning}, participants communicate directly with their neighbors and must coordinate both their models and the trade-offs they pursue without a central server. \textbf{Hierarchical architectures} combine multiple levels of coordination, such as local groups and a global server. This chapter focuses on federated and decentralized MOO, examining how each architecture balances competing objectives using local information and limited communication.

Distribution changes the MGDA recipe in three ways.

\begin{itemize}[label=\(\bullet\)]
\item \textbf{Inexact gradients.} No participant sees the global gradients. In federated learning, the server receives updates from a sample of clients, computed along separate local trajectories, so the gradients that MGDA combines are only estimated.

\item \textbf{Communication.} With \(S\) objectives and a model of \(d\) parameters, sending one update per objective costs \(\Theta(Sd)\) values per participant per round, which grows with the number of objectives.

\item \textbf{No common coordinator.} Without a server, agents must agree on both the model and the trade-off through neighbor exchanges alone.
\end{itemize}

\begin{QuestionBox}
\textbf{Central question.} Can participants that hold only local data, and coordinate through a server or only with their neighbors, still converge to a Pareto-stationary shared model with an agreed trade-off, while tolerating local training and sending close to one model-sized message per round?
\end{QuestionBox}

\Roadmap

\textbf{Section 3.1} studies federated MOO, where a server coordinates the clients. It first identifies where one federated round departs from MGDA and then follows four methods that address them. \textbf{Section 3.2} studies decentralized MOO, where agents communicate only with their neighbors, and \textbf{Section 3.3} compares the two architectures and discusses open directions.

\begingroup
\footnotesize
\setlength{\tabcolsep}{3pt}
\renewcommand{\arraystretch}{1.16}
\begin{longtable}{@{}>{\raggedright\arraybackslash}p{\dimexpr(\linewidth-6\tabcolsep)*11/100\relax}>{\raggedright\arraybackslash}p{\dimexpr(\linewidth-6\tabcolsep)*26/100\relax}>{\raggedright\arraybackslash}p{\dimexpr(\linewidth-6\tabcolsep)*37/100\relax}>{\raggedright\arraybackslash}p{\dimexpr(\linewidth-6\tabcolsep)*26/100\relax}@{}}
\toprule
\textbf{Section} & \textbf{Architecture} & \textbf{Coordination problem} & \textbf{Representative methods} \\
\midrule\endhead
\bottomrule\endfoot
3.1 & \textbf{Federated}: a server aggregates client updates & Combine updates that favor different objectives, computed by heterogeneous clients after local training & FedMGDA+ \cite{r147}, FMOL \cite{r005}, FedCMOO \cite{r145}, DREAM \cite{r148} \\\addlinespace[3pt]
3.2 & \textbf{Decentralized}: agents exchange information with their neighbors & Agree on both the model and the preferences over objectives without a server & \cite{r146} \\
\end{longtable}
\endgroup

For each method, we explain the key idea, present the algorithm, and state what its guarantee certifies and what it leaves out.

\Topic{3.1 Federated Multi-Objective Learning}\label{sec:3.1}

\Subtopic{From Client Conflicts to Communication Efficiency and Drift Correction}

Federated learning distributes model training across clients while keeping their datasets local. A server coordinates training by collecting client updates and producing a shared model. When several objectives must be optimized, this coordination involves an additional decision: how should the system combine updates that favor different objectives?

\begin{ResultBox}
\textbf{Insight.} The difficulty comes from two interacting dimensions. Different objectives may prefer different directions, while different clients may provide different estimates of the same objective. Local training introduces further changes because clients evaluate gradients along their own optimization trajectories. Consequently, the server must coordinate objectives using information that is both distributed and approximate.
\end{ResultBox}

We assume familiarity with MGDA and focus on what changes when objectives and data are distributed.

\Needspace{9\baselineskip}
\begin{DefinitionBox}
\textbf{Notation.} Following the Overview, we use \(\mathbf{x}\in\mathbb{R}^d\) for the model parameters, \(S\) for the number of objectives, and \(\mathbf{F}(\mathbf{x})=[f_1(\mathbf{x}),\ldots,f_S(\mathbf{x})]^\top\) for the objective vector. We additionally use \(N\) for the number of clients, \(f_{s,i}(\mathbf{x})\) for the local loss of objective \(s\) at client \(i\), and \(\mathbf{J}(\mathbf{x}):=[\nabla f_1(\mathbf{x}),\ldots,\nabla f_S(\mathbf{x})]\in\mathbb{R}^{d\times S}\) for the matrix of global objective gradients, so that \(\mathbf{J}(\mathbf{x})\boldsymbol{\lambda}=\sum_s\lambda_s\nabla f_s(\mathbf{x})\). Vectors and matrices are written in bold; individual losses and weight components are scalars. The probability simplex is \(\Delta_m:=\{\boldsymbol{\lambda}\in\mathbb{R}^m:\lambda_j\geq0,\ \sum_{j=1}^{m}\lambda_j=1\}\) for any positive integer \(m\).
\end{DefinitionBox}

\Subtopic{Where a Federated Round Departs from MGDA}

With access to all data, MGDA would compute the global gradients at the current model and set

\Formula{
\boldsymbol{\lambda}^t=\arg\min_{\boldsymbol{\lambda}\in\Delta_S}\big\|\mathbf{J}(\mathbf{x}^t)\boldsymbol{\lambda}\big\|^2,
\qquad
\mathbf{x}^{t+1}=\mathbf{x}^t-\eta\,\mathbf{J}(\mathbf{x}^t)\boldsymbol{\lambda}^t.
}

The MGDA direction vanishes exactly when the Pareto-stationarity residual

\Formula{
\mathcal{R}(\mathbf{x}):=\min_{\boldsymbol{\lambda}\in\Delta_S}\big\|\mathbf{J}(\mathbf{x})\boldsymbol{\lambda}\big\|^2
}

is zero, that is, at Pareto-stationary points. Most of the guarantees in this section bound \(\mathcal{R}\) or a quantity that upper-bounds it.

A federated round proceeds differently: the server broadcasts \(\mathbf{x}^t\), sampled clients train locally for several steps, the clients upload their updates, and the server computes weights from these updates and moves the model. The server therefore never sees \(\mathbf{J}(\mathbf{x}^t)\), only an estimate \(\widehat{\mathbf{J}}^t\) assembled from client updates. Five departures from MGDA shape the methods in this section.

\begingroup
\footnotesize
\setlength{\tabcolsep}{3pt}
\renewcommand{\arraystretch}{1.16}
\begin{longtable}{@{}>{\raggedright\arraybackslash}p{\dimexpr(\linewidth-4\tabcolsep)*22/100\relax}>{\raggedright\arraybackslash}p{\dimexpr(\linewidth-4\tabcolsep)*42/100\relax}>{\raggedright\arraybackslash}p{\dimexpr(\linewidth-4\tabcolsep)*36/100\relax}@{}}
\toprule
\textbf{Departure} & \textbf{What changes in the weight problem} & \textbf{Treated in} \\
\midrule\endhead
\bottomrule\endfoot
\textbf{Client sampling} & The weights are computed from a random subset of clients, whose objectives may conflict & FedMGDA+ (3.1.1); FedCMOO (3.1.3) also bounds its error \\\addlinespace[3pt]
\textbf{Uneven task assignment} & Each task's gradient is averaged over a different subset of clients & FMOL (3.1.2) \\\addlinespace[3pt]
\textbf{Local drift} & Updates are computed along local trajectories rather than at \(\mathbf{x}^t\) & FMOL (3.1.2) bounds it; FedCMOO (3.1.3) reduces it; DREAM (3.1.4) corrects it \\\addlinespace[3pt]
\textbf{Communication} & One update per objective costs \(\Theta(Sd)\) per client per round & FedCMOO (3.1.3) \\\addlinespace[3pt]
\textbf{Nonlinear weighting} & Weights computed from noisy estimates are biased even when the estimates are unbiased & DREAM (3.1.4) \\
\end{longtable}
\endgroup

The four methods appear in chronological order; the table shows which departures each one targets.

\Subtopic{3.1.1 FedMGDA+: Treating Clients as Objectives}

FedMGDA+ is the earliest of the four methods. It brings MGDA into federated learning by treating each client as an objective, and its analysis accounts for the first departure, client sampling.

\Detail{Why Average Performance Is Not Enough}

A standard federated objective takes the form

\Formula{
\min_{\mathbf{x}\in\mathbb{R}^d} f_{\mathrm{avg}}(\mathbf{x})
=\sum_{i=1}^{N}p_i f_i(\mathbf{x}),
\qquad
p_i\geq0,\quad \sum_{i=1}^{N}p_i=1,
}

where \(f_i\) is the loss of client \(i\).

A decrease in \(f_{\mathrm{avg}}\) can hide an increase in an individual client's loss. To see this, consider an update \(\mathbf{x}^+=\mathbf{x}-\eta\mathbf{d}\). Its first-order effect on client \(i\) is

\Formula{
f_i(\mathbf{x}^+)-f_i(\mathbf{x})
\approx-\eta\langle\nabla f_i(\mathbf{x}),\mathbf{d}\rangle.
}

The weighted average can improve even when some inner products are negative. The aggregation weights therefore influence which clients benefit from training.

\Detail{Preserve Individual Client Objectives}

Hu et al. \cite{r147} instead treat each client's loss as a separate objective, which gives the vector problem

\Formula{
\min_{\mathbf{x}\in\mathbb{R}^d}\mathbf{F}(\mathbf{x})
:=\begin{bmatrix}f_1(\mathbf{x})&\cdots&f_N(\mathbf{x})\end{bmatrix}^\top
}

with \(S=N\) objectives.

\begin{ResultBox}
\textbf{Key idea.} Run MGDA on the sampled clients' updates, treating each update as one objective's gradient, so that aggregation seeks a common descent direction instead of a fixed average. Normalize the updates first so that no client dominates by scale \cite{r147}.
\end{ResultBox}

FedMGDA+ also restricts the adaptive weights to stay near a prescribed vector \(\mathbf{p}\), for example the FedAvg weights:

\Formula{
\boldsymbol{\lambda}\in\Delta_N,
\qquad
\|\boldsymbol{\lambda}-\mathbf{p}\|_\infty\leq\epsilon.
}

The radius \(\epsilon\) sets how far aggregation may move away from these weights, balancing average performance against client-level trade-offs: \(\epsilon=0\) recovers FedAvg with weights \(\mathbf{p}\), and \(\epsilon=1\) recovers MGDA \cite{r147}.

\begin{DefinitionBox}
\textbf{Algorithm 1: FedMGDA+ (one round)}

\begin{enumerate}
\item \textbf{Client sampling.} The server chooses a subset \(I_t\) of the clients and broadcasts \(\mathbf{x}^t\).

\item \textbf{Local training.} Each client \(i\in I_t\) runs \(k\) local epochs of minibatch gradient steps on \(f_i\), starting from \(\mathbf{x}^t\), and returns its accumulated update \(\mathbf{g}_i\), its starting model minus its final local model.

\item \textbf{Normalization.} The server normalizes each update, \(\bar{\mathbf{g}}_i=\mathbf{g}_i/\|\mathbf{g}_i\|\).

\item \textbf{Weights.} The server solves
\Formula{
\boldsymbol{\lambda}^*=\arg\min_{\boldsymbol{\lambda}\in\Delta_{|I_t|},\ \|\boldsymbol{\lambda}-\mathbf{p}_{I_t}\|_\infty\leq\epsilon}\Big\|\sum_{i\in I_t}\lambda_i\bar{\mathbf{g}}_i\Big\|^2,
}
where \(\mathbf{p}_{I_t}\in\Delta_{|I_t|}\) is the prescribed weighting of the sampled clients.

\item \textbf{Model update.} \(\mathbf{x}^{t+1}=\mathbf{x}^t-\eta_t\sum_{i\in I_t}\lambda^*_i\bar{\mathbf{g}}_i\).
\end{enumerate}
\end{DefinitionBox}

\Detail{Guarantees}

\textbf{Assumptions.} Client losses are smooth and Lipschitz continuous, and at least one client loss is bounded from below. The analysis covers the single-local-update setting, with one local gradient step per round, and requires suitable step sizes and a sufficiently small error in the estimated common descent direction. Theorem 1a takes the weights from the whole simplex, that is, \(\epsilon=1\).

\textbf{Metric.} The analysis bounds the Pareto-stationarity residual \(\mathcal{R}(\mathbf{x})\) defined at the start of Section 3.1, with the client losses as the objectives (\(S=N\)).

\begin{ResultBox}
\textbf{Theorem (\cite{r147}, Theorems 1a and 2).} Under these assumptions, FedMGDA+ satisfies

\Formula{
\lim_{T\to\infty}
\min_{0\leq t\leq T}
\mathbb{E}\bigl[\mathcal{R}(\mathbf{x}^t)\bigr]=0.
}

In the same single-local-update setting, if all client losses are convex and each round includes a strongly convex client objective whose weight is bounded away from zero, choosing \(\eta_t=2/[c(t+2)]\) yields

\Formula{
\mathbb{E}\!\left[
\operatorname{dist}(\mathbf{x}^t,\mathcal{X}_{\mathrm{PS}})^2
\right]
\leq \frac{4M^2}{c^2(t+3)}
=O(1/t),
}

where \(\mathcal{X}_{\mathrm{PS}}\) is the Pareto-stationary set, \(M\) is the Lipschitz constant, and \(c>0\) captures the curvature condition. The distance to this set also converges to zero almost surely \cite{r147}.
\end{ResultBox}

Theorem 1a gives no rate. How fast the residual vanishes depends on how quickly the error of the estimated common descent direction decreases, which in turn depends on how aggressively clients are subsampled and how heterogeneous they are \cite{r147}.

\Detail{What Common Descent Does Not Guarantee}

\begin{QuestionBox}
\textbf{Limitations.} With exact gradients and suitable steps, a common descent direction improves participating objectives. Stochastic estimates and multiple local steps complicate this property; the practical algorithm should not be interpreted as guaranteeing that every client's loss decreases in every round. Common descent is also a different notion of fairness from uniform test accuracy across clients; the paper evaluates the two separately \cite{r147}.
\end{QuestionBox}

\Subtopic{3.1.2 FMOL: Separating Clients and Tasks}

FedMGDA+ associates one objective with each client. A broader setting requires separate representations for clients and tasks: several clients may contribute to the same task, and one client may contribute to several tasks.

\Detail{A General Federated Formulation}

Yang et al. \cite{r005} introduce a framework with \(N\) clients and \(S\) objectives, which they call tasks. Let \(f_{s,i}(\mathbf{x})\) denote the local loss for task \(s\) at client \(i\), and let \(\mathcal{C}_s\) contain the clients contributing to that task. The global objective of task \(s\) is

\Formula{
f_s(\mathbf{x})=\frac{1}{|\mathcal{C}_s|}
\sum_{i\in\mathcal{C}_s}f_{s,i}(\mathbf{x}).
}

With these global scalar losses \(f_s\), the system jointly optimizes

\Formula{
\min_{\mathbf{x}\in\mathbb{R}^d}\mathbf{F}(\mathbf{x})
:=\begin{bmatrix}f_1(\mathbf{x})&\cdots&f_S(\mathbf{x})\end{bmatrix}^\top.
}

\begin{ResultBox}
\textbf{Insight.} Clients may possess different task subsets. FMOL therefore distinguishes objective heterogeneity from data heterogeneity \cite{r005}.
\end{ResultBox}

\begingroup
\footnotesize
\setlength{\tabcolsep}{3pt}
\renewcommand{\arraystretch}{1.16}
\begin{longtable}{@{}>{\raggedright\arraybackslash}p{\dimexpr(\linewidth-4\tabcolsep)*24/100\relax}>{\raggedright\arraybackslash}p{\dimexpr(\linewidth-4\tabcolsep)*34/100\relax}>{\raggedright\arraybackslash}p{\dimexpr(\linewidth-4\tabcolsep)*42/100\relax}@{}}
\toprule
\textbf{Dimension} & \textbf{What varies?} & \textbf{Optimization consequence} \\
\midrule\endhead
\bottomrule\endfoot
Across tasks & The global objectives \(f_s\) & Task directions can conflict \\\addlinespace[3pt]
Across clients & Local functions \(f_{s,i}\) for a given task & Local updates can differ \\\addlinespace[3pt]
Across task assignments & The sets \(\mathcal{C}_s\) & Tasks receive information from different clients \\
\end{longtable}
\endgroup

\begin{ResultBox}
\textbf{Key idea.} Aggregate in two stages: average the updates \emph{within} each task to estimate that task's global gradient, then run MGDA \emph{across} tasks on these averages to balance the objectives.
\end{ResultBox}

\Detail{How One Training Round Works}

FMOL introduces FMGDA and FSMGDA, using full and stochastic gradients, respectively \cite{r005}.

\begin{DefinitionBox}
\textbf{Algorithm 2: FMGDA / FSMGDA (one round)}

\begin{enumerate}
\item \textbf{Local training.} Each client initializes a separate local trajectory for each available task from the broadcast model \(\mathbf{x}^t\) and performs local updates.

\item \textbf{Upload.} Each client returns one accumulated update per available task, the sum of its local gradients for that task.

\item \textbf{Task averaging.} The server averages these updates within each task, giving \(\mathbf{u}_s^t\).

\item \textbf{Weights.} The server solves a simplex-constrained minimum-norm problem across tasks:
\Formula{
\boldsymbol{\lambda}_t=\arg\min_{\boldsymbol{\lambda}\in\Delta_S}\left\|\sum_{s=1}^{S}\lambda_s\mathbf{u}_s^t\right\|^2.
}

\item \textbf{Model update.} \(\mathbf{x}^{t+1}=\mathbf{x}^t-\eta_g\sum_{s=1}^{S}\lambda_{t,s}\mathbf{u}_s^t\).
\end{enumerate}
\end{DefinitionBox}

\Detail{Why Local Training Changes the Geometry}

For a local trajectory \(\mathbf{x}_{s,i}^{t,k}\), the discrepancy from the gradient at the broadcast model can be decomposed as

\Formula{
\begin{aligned}
&\nabla f_{s,i}(\mathbf{x}_{s,i}^{t,k})-\nabla f_s(\mathbf{x}^t)\\
&=\underbrace{
\nabla f_{s,i}(\mathbf{x}_{s,i}^{t,k})
-\nabla f_{s,i}(\mathbf{x}^t)
}_{\text{movement along the local trajectory}}
+\underbrace{
\nabla f_{s,i}(\mathbf{x}^t)-\nabla f_s(\mathbf{x}^t)
}_{\text{client heterogeneity}}.
\end{aligned}
}

Under smoothness, the first term grows with the distance traveled locally. Even when averaging cancels client differences at a shared point, clients subsequently evaluate gradients at different points. Accumulated updates can therefore differ from the columns of \(\mathbf{J}(\mathbf{x}^t)\) that MGDA needs.

FMOL separates local and server learning rates to keep these errors small \cite{r005}; DREAM (Section 3.1.4) instead corrects the drift itself.

\Detail{Guarantees}

\textbf{Assumptions.} For non-convex objectives, FMGDA assumes \(L\)-smooth global losses, bounded local gradients, and at least one lower-bounded objective. FSMGDA instead assumes unbiased stochastic gradients with bounded second moments, at least one lower-bounded objective, and the regularity condition

\Formula{
\mathbb{E}\left[
\|\nabla f_{s,i}(\mathbf{x};\xi)
-\nabla f_{s,i}(\mathbf{y};\xi')\|^2
\right]
\leq
\alpha\|\mathbf{x}-\mathbf{y}\|^2+\beta\sigma^2,
}

where \(\xi\) and \(\xi'\) are independent samples.

\textbf{Metric.} The analysis measures the squared norm of the true global gradients combined using the algorithm's weights:

\Formula{
\mathbf{g}_t
:=\sum_{s=1}^S\lambda_{t,s}\nabla f_s(\mathbf{x}^t).
}

Since \(\boldsymbol{\lambda}_t\in\Delta_S\), this upper-bounds the Pareto-stationarity residual:

\Formula{
\mathcal{R}(\mathbf{x}^t)\leq\|\mathbf{g}_t\|^2.
}

\begin{ResultBox}
\textbf{Theorem (\cite{r005}, Corollaries 2 and 6).} For a fixed number of local steps, FMGDA uses a suitable constant server learning rate and a local learning rate \(\eta_L=O(T^{-1/2})\), yielding

\Formula{
\min_{0\leq t<T}\mathcal{R}(\mathbf{x}^t)
\leq
\min_{0\leq t<T}\|\mathbf{g}_t\|^2
=O(T^{-1}).
}

FSMGDA uses \(\eta_g=O(T^{-1/2})\), \(\eta_L=O(T^{-1/4})\), and additionally requires \(\beta=O(\eta_g)\), yielding

\Formula{
\min_{0\leq t<T}\mathbb{E}\!\left[
\mathcal{R}(\mathbf{x}^t)\right]
\leq
\min_{0\leq t<T}\mathbb{E}\|\mathbf{g}_t\|^2
=O(T^{-1/2}).
}

In the \((\alpha,\beta)\) condition, \(\sigma^2\) is a generic constant rather than the gradient variance \cite{r005}.
\end{ResultBox}

FMGDA's \(O(1/T)\) rate matches that of centralized MGD, and with a single client FMGDA reduces to MGD. The underlying bound (\cite{r005}, Theorem 1) separates an optimization error, which vanishes as \(T\) grows, from an error caused by local steps and data heterogeneity, which the local learning rate \(\eta_L\) controls.

\Subtopic{3.1.3 FedCMOO: Computing Weights from Gradient Relationships}

Local steps reduce how often clients communicate, but not how much: in FMOL each client still uploads one \(d\)-dimensional update per task, \(\Theta(Sd)\) values per round. FedCMOO removes this dependence on \(S\).

\Detail{What the Server Actually Needs}

The minimum-norm weight problem depends on the relationships between gradients. With the gradient matrix \(\mathbf{J}(\mathbf{x})\) from the notation, define

\Formula{
\mathbf{Q}(\mathbf{x})=\mathbf{J}(\mathbf{x})^\top\mathbf{J}(\mathbf{x}).
}

Then

\Formula{
\|\mathbf{J}(\mathbf{x})\boldsymbol{\lambda}\|^2
=\boldsymbol{\lambda}^\top\mathbf{Q}(\mathbf{x})\boldsymbol{\lambda}.
}

The diagonal entries of \(\mathbf{Q}\) describe gradient magnitudes. Its off-diagonal entries describe alignment or conflict. The min-norm weights therefore depend on the gradients only through the \(S\times S\) matrix \(\mathbf{Q}\), so the server needs \(\mathbf{Q}\) rather than the \(d\times S\) matrix \(\mathbf{J}\).

A useful distinction is that a global Gram matrix generally cannot be obtained by averaging local Gram matrices. If \(\mathbf{J}=\sum_i p_i\mathbf{J}_i\), then

\Formula{
\mathbf{J}^\top\mathbf{J}
=\sum_{i,j}p_ip_j\mathbf{J}_i^\top\mathbf{J}_j.
}

The cross-client terms also contribute.

\Detail{Determine Weights Before Local Training}

Askin et al. \cite{r145} propose FedCMOO, which estimates \(\mathbf{Q}\) from compressed client information at the start of each round and fixes the task weights before local training. Because local Gram matrices cannot simply be averaged, the clients send compressed Jacobians; the server averages these and then forms the Gram matrix of the average.

\begin{DefinitionBox}
\textbf{Algorithm 3: FedCMOO (one round)}

\begin{enumerate}
\item \textbf{Jacobian sketch.} The server samples clients, which send compressed Jacobian information that helps the server approximate the global Gram matrix.

\item \textbf{Weights.} The server updates the task weights \(\boldsymbol{\lambda}_t\) and broadcasts them.

\item \textbf{Local training.} Each client trains on the weighted local loss
\Formula{
L_i^t(\mathbf{x})=\sum_{s=1}^{S}\lambda_{t,s}f_{s,i}(\mathbf{x}).
}

\item \textbf{Upload.} Each client uploads one aggregate model update.

\item \textbf{Model update.} The server averages these updates and takes a global step.
\end{enumerate}
\end{DefinitionBox}

\begin{ResultBox}
\textbf{Key idea.} Fix the task weights at the start of each round, before local training, so that each client trains on one weighted loss and uploads one update, instead of training and uploading one update per task as in FMOL.
\end{ResultBox}

Because each client follows one trajectory instead of one per task, local models drift less than in FSMGDA; the experiments of \cite{r145} illustrate this effect.

\Detail{Communication Savings}

Each sampled client uploads two model-sized messages per round: its compressed Jacobian, whose rank is chosen so that it has about \(d\) entries, and its model update. The upload is therefore \(\Theta(d)\) per client per round instead of \(\Theta(Sd)\). The savings are in communication only: local training still computes stochastic gradients for all \(S\) objectives \cite{r145}.

\Detail{Guarantees}

\textbf{Assumptions.} Local losses are smooth, with bounded gradients and bounded client heterogeneity. Stochastic gradients are unbiased with bounded variance. The analyzed variant uses unbiased compression with controlled variance, independent samples for Gram-matrix estimation, and one weight-update step per round.

\textbf{Metric.} The analysis measures the time-averaged expected squared norm of the weighted global gradient:

\Formula{
\frac{1}{T}\sum_{t=0}^{T-1}
\mathbb{E}\|\mathbf{g}_t\|^2,
\qquad
\mathbf{g}_t
:=\sum_{s=1}^S\lambda_{t,s}\nabla f_s(\mathbf{x}^t).
}

Since \(\boldsymbol{\lambda}_t\in\Delta_S\), the Pareto-stationarity residual satisfies

\Formula{
\mathcal{R}(\mathbf{x}^t)\leq\|\mathbf{g}_t\|^2.
}

\begin{ResultBox}
\textbf{Theorem (\cite{r145}, Corollary 1.1).} Let \(K\) denote the number of local steps. With client learning rate \(\eta_L=1/(LK\sqrt{KT})\), server learning rate \(\eta_g=\sqrt{K}\), and weight-update step size \(\eta_\lambda=1/(S\sqrt{T})\), FedCMOO satisfies

\Formula{
\frac{1}{T}\sum_{t=0}^{T-1}
\mathbb{E}\!\left[\mathcal{R}(\mathbf{x}^t)\right]
\leq
\frac{1}{T}\sum_{t=0}^{T-1}
\mathbb{E}\|\mathbf{g}_t\|^2
\leq \frac{C}{\sqrt{T}},
}

where \(C\) is independent of \(T\) but depends on problem and algorithm parameters. Consequently, achieving an expected squared stationarity residual at most \(\delta\) for a uniformly sampled iterate requires \(T=O(\delta^{-2})\) communication rounds \cite{r145}.
\end{ResultBox}

The underlying bound (\cite{r145}, Theorem 1) separates the errors caused by changing weights, partial client participation, and local drift. The rate matches the best-known rate for single-objective federated learning under similar conditions. Because local training computes stochastic gradients for all \(S\) objectives, the sample complexity grows linearly in \(S\), whereas \cite{r145} report \(O(S^4)\) for FSMGDA. The analysis also drops the requirement \(\beta=O(\eta_g)\) that FSMGDA's stochastic rate needs.

\begin{QuestionBox}
\textbf{Limitations.} The practical implementation compresses with randomized SVD, which is biased, so the theorem covers the simplified variant described above rather than the algorithm run in the experiments. In addition, with \(\eta_\lambda=0\) FedCMOO reduces to FedAvg on a fixed weighted sum, and the bound keeps the same dominant terms. The \(O(1/\sqrt{T})\) rate therefore certifies convergence to Pareto stationarity but not a benefit from adapting the weights; the paper supports that benefit with experiments \cite{r145}.
\end{QuestionBox}

\Subtopic{3.1.4 DREAM: Correcting Drift Before Adaptive Aggregation}

Communication efficiency answers how much information is transmitted. Directional reliability asks whether the transmitted information leads to an appropriate multi-objective update.

\Detail{Two Sources of Directional Error}

Local training can shift task updates away from global gradients. Adaptive aggregation introduces another difficulty because its weights depend nonlinearly on the estimated gradients.

Let \(\mathcal{G}(\mathbf{J})\) denote the operation that computes weights from \(\mathbf{J}\) and returns their combined direction. Even if \(\widehat{\mathbf{J}}\) is unbiased,

\Formula{
\mathbb E[\widehat{\mathbf{J}}]=\mathbf{J},
}

we generally cannot conclude that

\Formula{
\mathbb E[\mathcal{G}(\widehat{\mathbf{J}})]
=\mathcal{G}(\mathbf{J}).
}

Unbiased inputs do not automatically produce an unbiased output after a nonlinear transformation.

DREAM studies this interaction between intra-task client drift and inter-task aggregation bias \cite{r148}.

\Detail{Improve Inputs to the Weight Solver}

\begin{ResultBox}
\textbf{Key idea.} Clean the inputs before weighting them: task-wise control variates remove the systematic drift of local updates, and momentum smooths their stochastic fluctuations, the noise behind the aggregation bias above, so the weight solver receives more accurate task updates \cite{r148}.
\end{ResultBox}

Let the columns of \(\mathbf{D}_t\) be the aggregated task updates, which play the role of \(\widehat{\mathbf{J}}^t\). The server computes the weights from a regularized min-norm problem, in its basic form

\Formula{
\boldsymbol{\lambda}_t
=\arg\min_{\boldsymbol{\lambda}\in\Delta_S}
\frac12\|\mathbf{D}_t\boldsymbol{\lambda}\|^2
+\frac{\rho}{2}\|\boldsymbol{\lambda}\|^2.
}

The general framework replaces \(\mathbf{D}_t\) by \(\mathbf{D}_t\mathbf{A}^\top\), where the task correction matrix \(\mathbf{A}\) can encode scalarization, prioritization, or interactions between tasks; the basic form is \(\mathbf{A}=\mathbf{I}\). The server either solves the problem exactly (\textbf{Exact-Update}) or takes a single projected gradient step on the weights per round (\textbf{Step-Update}) \cite{r148}.

The regularizer makes the weight problem strongly convex, so the weights change smoothly with the task updates, which the analysis needs. The price is a bias that vanishes only as \(\rho\to0\), which is why \(\rho\) decreases with \(T\) in the guarantees below \cite{r148}.

\Detail{Guarantees}

\textbf{Assumptions.} Local losses are smooth, global objective gradients are bounded, and stochastic gradients are unbiased with bounded variance. The analysis assumes full participation, with every client contributing to every task, and lower-bounded objectives. Step-Update additionally requires bounded client heterogeneity and almost-surely bounded stochastic gradient noise; Exact-Update does not require these additional conditions.

\textbf{Metric.} For \(\mathbf{A}=\mathbf{I}\), the analysis bounds the Pareto-stationarity residual \(\mathcal{R}(\mathbf{x})\) itself.

\begin{ResultBox}
\setlength{\abovedisplayskip}{5pt}\setlength{\belowdisplayskip}{5pt}
\textbf{Theorem (\cite{r148}, Theorem 4.8 and Corollary 4.9).} With momentum parameter \(\gamma\), local learning rate \(\eta_L\), server learning rate \(\eta_g\), and regularization strength \(\rho\) chosen as

\Formula{
\gamma=\Theta\!\left(\sqrt{\frac{N}{T}}\right),
\qquad
\eta_L=\Theta(T^{-1/2}),
\qquad
\eta_g=\Theta\!\left(\sqrt{\frac{N}{T}}\right),
\qquad
\rho=\Theta\!\left(\frac{1}{\sqrt{NT}}\right),
}

DREAM achieves

\Formula{
\min_{0\leq t<T}
\mathbb{E}\!\left[\mathcal{R}(\mathbf{x}^t)\right]
=O\!\left(\frac{1}{\sqrt{NT}}\right),
}

for sufficiently large \(T\) and constants satisfying the theorem's stability conditions. This holds for Exact-Update and, with a sufficiently small constant weight-update step size, Step-Update~\cite{r148}.
\end{ResultBox}

The rate improves with the number of clients: for fixed \(T\), doubling \(N\) shrinks the bound by a factor of \(1/\sqrt{2}\). Zhou et al. \cite{r148} describe this as the first such linear speedup for federated MOO that does not rely on bounded data heterogeneity, for Exact-Update. Momentum is essential to the result: with \(\gamma=1\) the variance term in the bound does not vanish, even as \(T\to\infty\).

\Detail{Stationarity and Direction Accuracy}

Beyond stationarity, DREAM bounds the conflict-avoidant (CA) distance between its update direction \(\mathbf{d}^{t+1}\) and the ideal direction \(\mathbf{J}(\mathbf{x}^t)\boldsymbol{\lambda}_0^*(\mathbf{x}^t)\), where \(\boldsymbol{\lambda}_0^*\) solves the weight problem with \(\rho=0\).

\begin{ResultBox}
\textbf{Theorem (\cite{r148}, Theorem 4.11 and Corollary 4.12).} For Exact-Update with the parameter schedule above, the CA distance vanishes at the same rate \(O(1/\sqrt{NT})\) as stationarity. For Step-Update, choosing \(\eta_g=\Theta(T^{-3/5})\), \(\gamma=\Theta(T^{-2/5})\), and \(\rho=\Theta(T^{-2/5})\) gives \(O(T^{-2/5})\), reflecting a trade-off between tracking error and regularization bias.
\end{ResultBox}

\begin{ExampleBox}
\textbf{Remark.} These results distinguish progress toward a stationary solution from accurate tracking of the intended direction. Both rely on full participation, with every client contributing to every task, so the client-count speedup should not be read as a guarantee for arbitrary participation patterns. The strongly convex analysis (Theorem 4.13) instead shows contraction toward a regularization-dependent neighborhood \cite{r148}.
\end{ExampleBox}

\Subtopic{3.1.5 Comparing Federated Multi-Objective Methods}

\begingroup
\footnotesize
\setlength{\tabcolsep}{3pt}
\renewcommand{\arraystretch}{1.16}
\begin{longtable}{@{}>{\raggedright\arraybackslash}p{\dimexpr(\linewidth-8\tabcolsep)*15/100\relax}>{\raggedright\arraybackslash}p{\dimexpr(\linewidth-8\tabcolsep)*22/100\relax}>{\raggedright\arraybackslash}p{\dimexpr(\linewidth-8\tabcolsep)*26/100\relax}>{\raggedright\arraybackslash}p{\dimexpr(\linewidth-8\tabcolsep)*17/100\relax}>{\raggedright\arraybackslash}p{\dimexpr(\linewidth-8\tabcolsep)*20/100\relax}@{}}
\toprule
\textbf{Method} & \textbf{Main coordination problem} & \textbf{Central design choice} & \textbf{Upload per client per round} & \textbf{Non-convex rate} \\
\midrule\endhead
\bottomrule\endfoot
FedMGDA+ & Conflicting client objectives & Adaptive client aggregation and normalization & \(\Theta(d)\) & Asymptotic only \\\addlinespace[3pt]
FMOL & Tasks distributed across heterogeneous clients & Task-specific local training and two-stage aggregation & \(\Theta(Sd)\) & \(O(1/T)\) (FMGDA), \(O(1/\sqrt{T})\) (FSMGDA) \\\addlinespace[3pt]
FedCMOO & Communication that grows with objective count & Compressed gradient relationships and weighted local training & \(\Theta(d)\) & \(O(1/\sqrt{T})\) \\\addlinespace[3pt]
DREAM & Drifted inputs to nonlinear aggregation & Control variates, momentum, and regularized weights & \(\Theta(Sd)\) & \(O(1/\sqrt{NT})\) \\
\end{longtable}
\endgroup

Upload counts the model-sized vectors a client sends per round (for FMOL and DREAM, a client holding all \(S\) objectives). Rates are for the Pareto-stationarity measures in the guarantees above, under each paper's assumptions.

\begin{ResultBox}
\textbf{Takeaway.} The four methods place the multi-objective decision at different points of a federated round. FedMGDA+ treats each client as an objective at aggregation, FMOL separates tasks from clients and combines task updates after local training, FedCMOO fixes the weights before local training to reduce the per-client upload from \(\Theta(Sd)\) to \(\Theta(d)\), and DREAM corrects drift before the weights are computed. All four certify convergence toward Pareto stationarity, not the quality of the selected trade-off. Section 3.2 removes the server.
\end{ResultBox}

\Topic{3.2 Decentralized Multi-Objective Optimization}\label{sec:3.2}

\Subtopic{From Neighbor Communication to Preference Coordination}

Decentralized learning organizes agents over a communication graph. Each agent performs local computation and exchanges information with its neighbors, while maintaining its own estimate of a shared model. Without a central server, information must propagate through successive exchanges before it can influence the entire network. When agents optimize competing objectives, these exchanges must support both agreement on the model and coordination of the trade-off.

\begin{ResultBox}
\textbf{Insight.} The difficulty comes from two interacting sources of disagreement. Agents can hold different local estimates because they use local information. They can also prefer different compromises among objectives, even when their local estimates coincide. Neighbor averaging helps reconcile decisions, but does not by itself specify which objectives should receive greater importance. A decentralized MOO method must therefore explain how local interactions produce a common decision with an interpretable trade-off.
\end{ResultBox}

This section uses Blondin and Hale's preference-aware algorithm as a representative example and focuses on what neighbor-only communication changes \cite{r146}.

\begin{QuestionBox}
\textbf{Key question.} How can agents coordinate their objective priorities while optimizing, rather than assuming that a common preference vector has already been agreed upon?
\end{QuestionBox}

\Subtopic{3.2.1 Problem Formulation: Decisions and Preferences}

Following the Overview, consider

\Formula{
\min_{\mathbf{x}\in\mathcal{X}}\mathbf{F}(\mathbf{x}),
\qquad
\mathbf{F}(\mathbf{x}):=[f_1(\mathbf{x}),\ldots,f_S(\mathbf{x})]^\top,
}

where \(\mathbf{x}\in\mathbb{R}^d\) and \(\mathcal{X}\) is a common feasible set. We call \(\mathbf{x}\) the decision, use \(N\) for the number of agents, and write \(\mathbf{x}_i^t\) for agent \(i\)'s local estimate of the decision.

In the one-objective-per-agent setting, \(S=N\) and agent \(i\) knows only \(f_i\). A preference vector \(\boldsymbol{\lambda}\in\Delta_S\) with positive entries defines the scalarized objective

\Formula{
f_{\boldsymbol{\lambda}}(\mathbf{x})
=\sum_{s=1}^S\lambda_s f_s(\mathbf{x}).
}

Different preference vectors can select different solutions. Consequently, agents that agree on \(\mathbf{x}\) may still disagree about the objective they intend to optimize. Conversely, agreeing on preferences does not ensure that their local estimates have converged.

\Subtopic{3.2.2 Interlacing Preference Consensus and Optimization}

Blondin and Hale study differentiable convex objectives, a common nonempty compact convex feasible set, and a connected undirected graph. Each agent knows its own objective and assigns a positive priority to every objective, collected in its preference vector \(\boldsymbol{\lambda}_i\in\Delta_S\) \cite{r146}.

\begin{ResultBox}
\textbf{Key idea.} Interlace two consensus processes. In every iteration, agents average their priorities with their neighbors and use the current priorities to weight their neighbors' estimates, so agreement on the trade-off and on the model is reached together rather than one after the other.
\end{ResultBox}

In our notation, each agent \(i\) runs the following steps at iteration \(t\).

\begin{DefinitionBox}
\textbf{Algorithm 4: Preference consensus interlaced with optimization (agent \(i\), iteration \(t\))}

\begin{enumerate}
\item \textbf{Preference consensus.} Average preferences with the neighbors \(\mathcal{N}_i\):
\Formula{
\boldsymbol{\lambda}_i^{t+1}=\boldsymbol{\lambda}_i^t+c\sum_{j\in\mathcal{N}_i}\left(\boldsymbol{\lambda}_j^t-\boldsymbol{\lambda}_i^t\right).
}

\item \textbf{Decision mixing.} Combine the neighbors' local estimates, using information weights determined by the current preferences.

\item \textbf{Local step.} Take a local gradient step and project onto \(\mathcal{X}\).
\end{enumerate}
\end{DefinitionBox}

With a small enough step size \(c\), given in the assumptions below, preferences converge to

\Formula{
\overline{\boldsymbol{\lambda}}
=\frac{1}{N}\sum_{i=1}^N\boldsymbol{\lambda}_i^0.
}

The resulting information matrix is stochastic but generally not doubly stochastic: each agent's weights sum to one, but different agents' weights for the same objective need not. Many distributed optimization analyses assume doubly stochastic mixing, so the paper develops a new convergence analysis \cite{r146}.

\Detail{Guarantees}

\textbf{Assumptions.} Each agent's objective is continuously differentiable and convex. Agents share a nonempty compact convex feasible set and communicate over a connected undirected graph. Initial priorities are strictly positive, and the consensus step size \(c\) is smaller than the inverse of the largest node degree. The optimization step sizes decrease and satisfy

\Formula{
\eta_t\to0,
\qquad
\sum_{t=0}^{\infty}\eta_t=\infty,
\qquad
\sum_{t=0}^{\infty}\eta_t^2<\infty.
}

\textbf{Metric.} The analysis measures decision disagreement

\Formula{
E_i^t:=\|\mathbf{x}_i^t-\overline{\mathbf{x}}^t\|,
\qquad
\overline{\mathbf{x}}^t
:=\frac{1}{N}\sum_{i=1}^N\mathbf{x}_i^t,
}

and the distance of each local estimate to a common limit \(\mathbf{x}^{\star}\).

\Needspace{8\baselineskip}
\begin{ResultBox}
\textbf{Theorem (\cite{r146}, Theorems 4.1 and 4.2).} The consensus-error bound has the form

\Formula{
E_i^t
\leq
C_1\beta^{t-1}
+C_2\sum_{r=0}^{t-2}\beta^{t-r}\eta_r
+C_3\eta_{t-1},
\qquad 0<\beta<1,
}

where the constants and mixing factor depend on the problem, network, and initial preferences. The first term captures geometric decay of initial disagreement; the remaining terms capture perturbations from optimization steps.

Consequently, \(E_i^t\to0\), and all agents converge to a common solution \(\mathbf{x}^{\star}\), which the paper describes as optimal with respect to the agreed preferences:

\Formula{
\lim_{t\to\infty}\|\mathbf{x}_i^t-\mathbf{x}^{\star}\|=0,
\qquad \forall i.
}

The paper also provides an optimization-distance bound involving accumulated consensus errors and step sizes, rather than a single universal \(O(1/T)\) rate \cite{r146}.
\end{ResultBox}

The mixing factor \(\beta\) depends on the smallest initial priority and the number of agents. Convergence slows as the smallest priority decreases or the number of agents grows, so the agents' priorities affect not only the final trade-off but also how fast agreement is reached \cite{r146}.

\Subtopic{3.2.3 Discussion: What Does Decentralized Coordination Achieve?}

\Detail{The Selected Trade-Off Matters}

\begin{QuestionBox}
\textbf{Limitations.} For strictly positive weights, a global minimizer of the weighted objective is Pareto optimal: a dominating point would necessarily have a smaller weighted objective. However, this property does not identify which Pareto solution is desirable. Preference selection remains consequential, and agreement on an average preference vector need not satisfy every agent's original priorities.

Preference averaging also serves a different purpose from MGDA's gradient-based weight selection. It negotiates supplied priorities, whereas MGDA chooses weights from the current gradient geometry. A run targeting one compromise should therefore not be interpreted as recovering the entire Pareto front.
\end{QuestionBox}

\Detail{Extending Beyond One Objective per Agent}

In decentralized multi-task learning, objectives and agents need not coincide. A global task loss may instead take the form

\Formula{
f_s(\mathbf{x})=\frac{1}{N}\sum_{i=1}^N f_{s,i}(\mathbf{x}).
}

Now the network must also estimate each task's global gradient from local contributions. Parameter consensus alone does not remove differences between those contributions. This introduces an additional coordination problem beyond negotiating preferences, so the one-objective-per-agent result should not be transferred directly to this setting.

\begin{ResultBox}
\textbf{Takeaway.} Without a server, agents must reconcile both their model estimates and their preferences through neighbor exchanges. Blondin and Hale interlace preference averaging with projected gradient steps, so all agents converge to a common solution, with a trade-off influenced by their initial preferences. Extending this guarantee beyond one objective per agent also requires estimating each task's global gradient from local contributions.
\end{ResultBox}

\Topic{3.3 Summary and Open Directions}\label{sec:3.3}

Returning to the central question, the answer is a partial yes. In the federated setting, FMOL, FedCMOO, and DREAM converge, under their respective assumptions, to Pareto-stationary points despite several local steps per round. FedCMOO also cuts the upload to \(\Theta(d)\) per client per round, although its guarantee covers a simplified variant, and DREAM corrects drift. In none of the four federated methods, however, do the participants negotiate the trade-off: the server derives the weights from the current gradients, possibly modified by DREAM's task correction matrix. In the decentralized setting, Blondin and Hale's method reaches agreement on both the model and the trade-off, but only for convex objectives with one objective per agent.

Federated and decentralized MOO differ in who coordinates the trade-off and in what their guarantees certify.

\begingroup
\footnotesize
\setlength{\tabcolsep}{3pt}
\renewcommand{\arraystretch}{1.16}
\begin{longtable}{@{}>{\raggedright\arraybackslash}p{\dimexpr(\linewidth-8\tabcolsep)*21/100\relax}>{\raggedright\arraybackslash}p{\dimexpr(\linewidth-8\tabcolsep)*17/100\relax}>{\raggedright\arraybackslash}p{\dimexpr(\linewidth-8\tabcolsep)*19/100\relax}>{\raggedright\arraybackslash}p{\dimexpr(\linewidth-8\tabcolsep)*19/100\relax}>{\raggedright\arraybackslash}p{\dimexpr(\linewidth-8\tabcolsep)*24/100\relax}@{}}
\toprule
\textbf{Setting} & \textbf{Representative methods} & \textbf{Who sets the weights} & \textbf{What is kept} & \textbf{What is given up} \\
\midrule\endhead
\bottomrule\endfoot
Federated, adaptive aggregation (3.1.1, 3.1.2, 3.1.4) & FedMGDA+, FMOL, DREAM & The server, from client updates in each round & Common-descent weighting; convergence to Pareto stationarity & Exact gradients, since updates are sampled, drifted, or noisy; FMOL and DREAM upload \(\Theta(Sd)\) per client \\\addlinespace[3pt]
Federated, communication-efficient (3.1.3) & FedCMOO & The server, from a compressed Gram-matrix estimate, before local training & \(\Theta(d)\) upload per client; \(O(1/\sqrt{T})\) stationarity rate & A guarantee for the practical compressor; a theoretical benefit of adaptive over fixed weights \\\addlinespace[3pt]
Decentralized (3.2) & Blondin \& Hale & Agents, by averaging their initial priorities & Agreement on the model and the priorities without a server & Non-convex objectives are not covered; the weights follow the average priority rather than the current gradient conflicts \\
\end{longtable}
\endgroup

\textbf{Which method to use.} When each client is a stakeholder and the concern is that averaging sacrifices some of them, FedMGDA+ applies MGDA directly to client updates, and \(\epsilon\) interpolates between FedAvg and MGDA. When clients hold different subsets of tasks, the FMOL formulation is needed, with FMGDA and FSMGDA as baseline algorithms. When the number of objectives makes uploads the bottleneck, FedCMOO reduces the per-client upload from \(\Theta(Sd)\) to \(\Theta(d)\). When local drift and stochastic noise dominate and all clients participate, DREAM corrects the drift and also bounds the error of its update direction. Without a server, Blondin and Hale's method applies to convex objectives with one objective per agent, provided the agents accept the average of their initial priorities.

\textbf{How to evaluate.} Methods with the same convergence rate can differ by a factor of \(S\) in communication, so round counts alone are misleading. Comparisons should report cumulative uploaded data, counting both messages and payload sizes, together with local computation, individual objective values rather than only their average, and sensitivity to the number of local steps. Decentralized methods should also report agreement between local models and the preferences finally selected. Theoretical comparisons should state the stationarity metric, the participation assumptions, and the parameter schedules. Pareto stationarity is a first-order condition; it does not establish global Pareto optimality or coverage of the Pareto front.

\Needspace{5\baselineskip}
\textbf{Open directions.}

\begin{itemize}[label=\(\bullet\)]
\item \textbf{Partial participation.} DREAM's guarantees, including its speedup in \(N\), assume that every client contributes to every task in every round. Extending drift correction to sampled clients and to uneven task assignments, the setting that FMOL formulates, is a natural next step.

\item \textbf{Combining compression and drift correction.} FedCMOO reduces communication and DREAM corrects drift, but each analysis covers only its own mechanism. Whether compressed Gram-matrix estimates can feed a drift-corrected, regularized weight solver while keeping both guarantees is not covered by either paper.

\item \textbf{Decentralized MOO beyond one convex objective per agent.} Blondin and Hale's analysis covers convex objectives with one objective per agent. Decentralized multi-task settings additionally require each task's global gradient to be estimated through neighbors (Section 3.2.3); combining this estimation with preference consensus, and extending the analysis to non-convex objectives, remain to be worked out.
\end{itemize}

%% file: chapter4-bilevel.tex
\Chapter{4}{Multi-Objective Bilevel Optimization}\label{ch:4}

\Topic{4.0 Overview}\label{sec:4.0}

Modern machine learning increasingly involves complex model architectures and learning procedures with structured dependencies among different decision variables. Examples include selecting hyperparameters based on the performance of the resulting trained models, learning shared representations that support task-specific adaptation, and adjusting task weights according to the performance achieved after training. While conventional MOO provides a principled framework for characterizing trade-offs among competing objectives, treating all decision variables as jointly optimized quantities does \emph{not} adequately capture hierarchical dependencies in which some variables must solve optimization problems parameterized by others. These challenges motivate \textbf{multi-objective bilevel optimization (MOBO)} and the development of theoretical and algorithmic foundations that explicitly account for both competing objectives and nested optimization structures.

In this section, we review recent work on MOBO problems. Combining multiple objectives with a bilevel structure gives rise to different formulations, depending on which level involves multiple objectives. \textbf{First}, when multiple objectives appear only at the upper level, they share a common single-objective lower-level subproblem. This formulation can arise when optimizing fine-tuning configurations for a pretrained model: the lower level adapts the model under a given configuration, while the upper level balances multiple evaluation criteria, such as accuracy, fairness, and robustness. \textbf{Second}, when multiple objectives appear only at the lower level, the formulation can capture the selection of a preferred solution from the lower-level Pareto set according to an additional upper-level criterion. For example, the lower level may characterize trade-offs among task-specific training losses, while the upper level guides the choice among these trade-offs based on validation performance or user preferences. We focus on these two formulations and trace their development in recent years. \textbf{Finally}, we briefly discuss the more general setting in which both levels involve multiple objectives.

\Topic{4.1. MOBO with Multiple Objectives at Upper Level}\label{sec:4.1}

The MOBO problem with multiple objectives at upper level \textbf{(MOBO-U)} can be formulated as follows:

\TaggedFormula{MOBO-U}{
\begin{aligned}
& \min_{\mathbf{x},\mathbf{y}} \mathbf{F}(\mathbf{x},\mathbf{y}) = \big[f_{1}(\mathbf{x},\mathbf{y}), \dotsc, f_{S}(\mathbf{x},\mathbf{y})\big]^\top \\
& \text{s.t. } \mathbf{y}\in \mathcal{M}(\mathbf{x}) := \arg\min_{\mathbf{y}} g(\mathbf{x},\mathbf{y}),
\end{aligned}
}

where \(S\) denotes the number of tasks, \(\mathbf{x}\in\mathbb{R}^p, \mathbf{y}\in\mathbb{R}^q\) are optimization variables with \(d=p+q\), and \(\mathbf{F}, g\) refer to upper-level (UL) and lower-level (LL) functions, respectively.

MOBO-U problem captures an important requirement in modern machine learning: balancing competing downstream objectives that depend on a shared training or adaptation process. Compared with conventional MOO, the key difficulty lies in accounting for how lower-level solutions respond to upper-level decisions. Inexact lower-level optimization can bias hypergradient estimates, compromising common descent directions and complicating preference-guided Pareto exploration. Without lower-level strong convexity, the solution mapping may also be set-valued, posing further challenges to differentiation and the characterization of Pareto stationarity. Representative applications include multi-task adaptation of foundation models, multi-objective actor--critic learning, and data weighting for RLHF reward modeling and LLM alignment. We are now ready to review several representative algorithms for the MOBO-U problem.

\Subtopic{4.1.1 Foundations and Early Algorithmic Developments}

A natural starting point is to extend MGDA to the bilevel setting. Under the lower-level strong convexity (LLSC) condition, the LL solution \(\mathbf{y}^*(\mathbf{x})\) is uniquely determined, and each UL objective can be written as \(\phi_s(\mathbf{x}) := f_s(\mathbf{x},\mathbf{y}^*(\mathbf{x}))\). MGDA combines the hypergradients through:

\Formula{
\begin{aligned}
& \boldsymbol{\lambda}^*(\mathbf{x})\in\arg\min_{\boldsymbol{\lambda}\in\Delta_S}\left\|\sum_{s=1}^{S}\lambda_s\nabla\phi_s(\mathbf{x})\right\|^2, \\
& \mathbf{d}(\mathbf{x}) = \sum_{s=1}^{S}\lambda_s^*(\mathbf{x})\nabla\phi_s(\mathbf{x}),
\end{aligned}
}

where \(\Delta_S := \{\boldsymbol{\lambda}\in\mathbb{R}^S:\lambda_s\geq 0,\sum_{s=1}^{S}\lambda_s=1\}\). If \(\mathbf{d}(\mathbf{x})\neq 0\), then \(-\mathbf{d}(\mathbf{x})\) is a common descent direction; otherwise, \(\mathbf{x}\) is Pareto stationary. Compared to the conventional MGDA, however, both the LL solution and the hypergradients must be approximated.

Ye et al. \cite{r149} introduce \textbf{MOML}, an early gradient-based framework for the MOBO-U problem. MOML combines inner-loop LL updates with an MGDA-type UL step based on approximate hypergradients. Its analysis establishes asymptotic convergence of Pareto stationary solutions under the LLSC condition and upper-level P-convexity conditions. The cost of approximating the LL response and differentiating through it nevertheless remains a major concern.

Subsequent works address this computational difficulty from different perspectives. \textbf{FORUM}, proposed by \cite{r150}, uses a value-function-based reformulation and first-order multi-gradient aggregation to avoid second-order derivative evaluations. Its finite-time analysis controls KKT stationarity and feasibility. \textbf{gMOBA}, proposed by \cite{r152}, instead tracks the LL solution and the auxiliary variables needed for hypergradient approximation within a single loop, and establishes asymptotic Pareto-stationarity guarantees. These methods improve different aspects of the computation, while leaving further questions about stochastic scenario, preference guidance, and the dependence on LLSC.

\subsubsection[{4.1.2 Stochastic Gradient Bias and Correction: MoCo [40]}]{\sffamily\color{Ink}\raggedright 4.1.2 Stochastic Gradient Bias and Correction: MoCo \cite{r019}}

The extension from deterministic to stochastic MGDA is not straightforward. Even when each stochastic gradient is unbiased, the combination weights are computed from the same random gradients and depend on them nonlinearly. Consequently, the resulting combination need not be an unbiased estimate of the true MGDA direction. In MOBO-U, this difficulty is compounded by the additional bias from approximate LL solutions and hypergradient computations. Thus, controlling each objective's gradient estimate alone does not immediately guarantee a reliable common descent direction.

\begin{ResultBox}
\textbf{Key ideas.} \textbf{MoCo \cite{r019}} addresses this issue by introducing a tracking variable for each objective's gradient. It uses the tracked estimates to update the combination weights through a projected gradient step for a regularized MGDA subproblem, and then updates the UL variable along the resulting direction. This avoids solving the weight subproblem exactly at every iteration. The central idea is to control the errors in gradient tracking and weight estimation together, so that the computed direction approaches the true MGDA direction.
\end{ResultBox}

Although MoCo is initially developed for stochastic MOO, Section 3.2 extends the framework to nested problems with biased hypergradient estimates. This formulation allows each objective to have its own LL subproblem. When these LL variables are separate blocks, their objectives can be summed into a single scalar LL objective, bringing the problem within the MOBO-U formulation above. The paper considers both simultaneous UL/LL updates and multiple inner LL updates; the latter provide more accurate hypergradient estimates at an additional computational cost.

MoCo establishes finite-time bounds on the average expected squared norm of the true MGDA direction. Writing \(T\) for the number of outer iterations, the general bound is \(\mathcal{O}(S^{\frac{1}{2}}T^{-\frac{1}{12}})\). Bounded objective values improve this to \(\mathcal{O}(ST^{-\frac{2}{5}})\), while the stronger gradient-estimation condition supported by multiple inner updates yields \(\mathcal{O}(ST^{-\frac{1}{2}})\). These results show why the accuracy of the inner computation must be considered when interpreting the convergence rate.

MoCo provides a theoretical basis for stochastic MOBO-U, but its nested analysis still relies on LLSC and its update rule does not explicitly incorporate user preferences. This leaves a further question: how can the decision-maker guide which trade-off is obtained?

\subsubsection[{4.1.3 Preference-Guided Pareto Exploration: WC-MHGD [177]}]{\sffamily\color{Ink}\raggedright 4.1.3 Preference-Guided Pareto Exploration: WC-MHGD \cite{r006}}

Pareto stationarity alone does not determine which trade-off among the UL objectives is desirable. For example, two stationary solutions may assign very different priorities to the tasks, even though both satisfy the Pareto stationarity criterion. This motivates \textbf{WC-MHGD}, which explicitly incorporates preference information into MOBO-U and supports the exploration of different trade-offs.

\begin{ResultBox}
\textbf{Key ideas.} \textbf{WC-MHGD \cite{r006}} combines multi-hypergradient descent with weighted-Chebyshev (WC) scalarization. For a positive preference vector \(\mathbf{r}\in\Delta_S\), the WC problem takes the form

\Formula{
\min_{\mathbf{x}}\max_{s\in[S]}\{r_s\phi_s(\mathbf{x})\},
}

with a suitable translation of the objective values when needed. Compared with linear scalarization, WC scalarization can represent trade-offs on nonconvex Pareto fronts. Even better, the translated single-objective problem is equivalent to the original MOO problem. Specifically, when varying the preference vector \(\mathbf{r}\) across the simplex, the solution to the WC-scalarized problem restores the entire Pareto front.
\end{ResultBox}

WC-MHGD incorporates the WC preference term into an MGDA-type quadratic subproblem:

\TaggedFormula{WC-MHGD}{
\begin{aligned}
& \min_{\boldsymbol{\lambda}\geq\mathbf{0}} \underbrace{\left\|\mathbf{K}(\mathbf{r}\odot\boldsymbol{\lambda})\right\|^2}_{\mathrm{MHGD}} - u\underbrace{\boldsymbol{\lambda}^\top(\mathbf{r}\odot\boldsymbol{\Phi}(\mathbf{x}_k))}_{\text{WC-Scalarization}} \\
& \text{s.t. } \mathbf{1}^\top\boldsymbol{\lambda}=1.
\end{aligned}
}

At each outer iteration, it first approximates the LL solution and then all UL hypergradients \(\boldsymbol{\Phi}(\mathbf{x}_k)\), using either conjugate-gradient or Neumann-series techniques. It then computes a direction by solving this WC-MHGD problem, a quadratic program that balances stationarity and WC scalarization through a tunable parameter \(u\). The main difficulty is to preserve the relationship between the computed direction and Pareto stationarity despite the errors introduced by the LL approximation. The analysis therefore controls these errors together with the preference-dependent direction.

\Needspace{14\baselineskip}
\begin{wrapfigure}{r}{.47\linewidth}
\centering
\includegraphics[width=\linewidth]{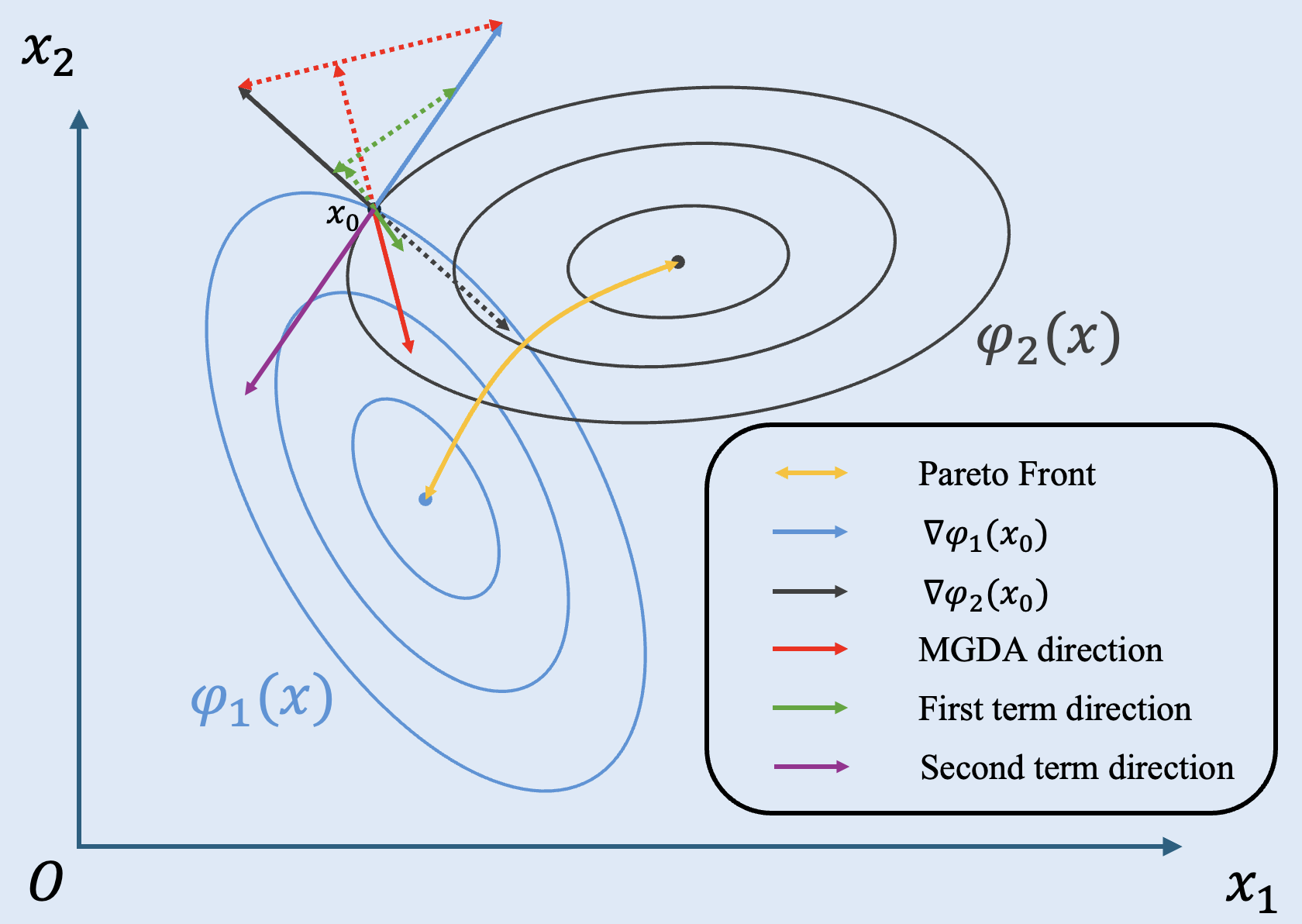}
\end{wrapfigure}
Under LLSC and the stated regularity conditions, WC-MHGD provides finite-time guarantees in both deterministic and stochastic settings. The deterministic bound contains an \(\mathcal{O}(T^{-1})\) term together with LL and hypergradient approximation errors. The stochastic bound additionally depends on sampling and truncation errors, so the same outer-iteration dependence should not be interpreted as the same total computational cost. With suitable parameter choices, the reported oracle complexities scale as \(\widetilde{\mathcal{O}}(\epsilon^{-1})\) and \(\widetilde{\mathcal{O}}(\epsilon^{-2})\) in the deterministic and stochastic settings.

WC-MHGD thus adds preference guidance to the convergence analysis and enables systematic exploration by varying the preference vector. However, both its design and the analysis still depend on the LLSC condition.

\subsubsection[{4.1.4 Beyond Lower-Level Strong Convexity: WC-Penalty [176]}]{\sffamily\color{Ink}\raggedright 4.1.4 Beyond Lower-Level Strong Convexity: WC-Penalty \cite{r007}}

The LLSC condition plays a central role in the preceding hypergradient-based methods: it ensures a unique LL solution and, together with smoothness, supports implicit differentiation. Under lower-level general convexity (LLGC), however, \(\mathcal{M}(\mathbf{x})\) may contain multiple solutions, and the LL Hessian may be singular. The reduced objectives \(\phi_s(\mathbf{x})\) can therefore no longer be defined through a unique differentiable LL response without additional assumptions. As a result, relaxing the LLSC condition not only prevents the hypergradient-based algorithm design, but also makes it unclear to understand the optimality of MOBO-U problems.

\Needspace{12.5\baselineskip}
\begin{ResultBox}
\textbf{Key idea.} \textbf{WC-Penalty \cite{r007}} address this difficulty through an equality-constrained reformulation. For the unconstrained, differentiable, convex LL problem, the condition \(\mathbf{y}\in\mathcal{M}(\mathbf{x})\) is equivalent to \(\nabla_{\mathbf{y}}g(\mathbf{x},\mathbf{y})=0\). Hence, MOBO-U can be written as

\TaggedFormula{ECMO}{
\begin{aligned}
& \min_{\mathbf{z}} \mathbf{F}(\mathbf{z}) \\
& \text{s.t. } \mathbf{h}(\mathbf{z}) := \nabla_{\mathbf{y}}g(\mathbf{x},\mathbf{y}) = 0,
\end{aligned}
}

where \(\mathbf{z}:=[\mathbf{x}^\top,\mathbf{y}^\top]^\top\) and \(\mathbf{F}(\mathbf{z})\) denotes \(\mathbf{F}(\mathbf{x},\mathbf{y})\). This representation retains LL optimality as an explicit constraint and avoids selecting a single LL response. The resulting problem is an equality constrained multi-objective optimization (ECMO) problem.
\end{ResultBox}

\Needspace{10\baselineskip}
\begin{wrapfigure}{r}{.40\linewidth}
\centering
\includegraphics[width=\linewidth]{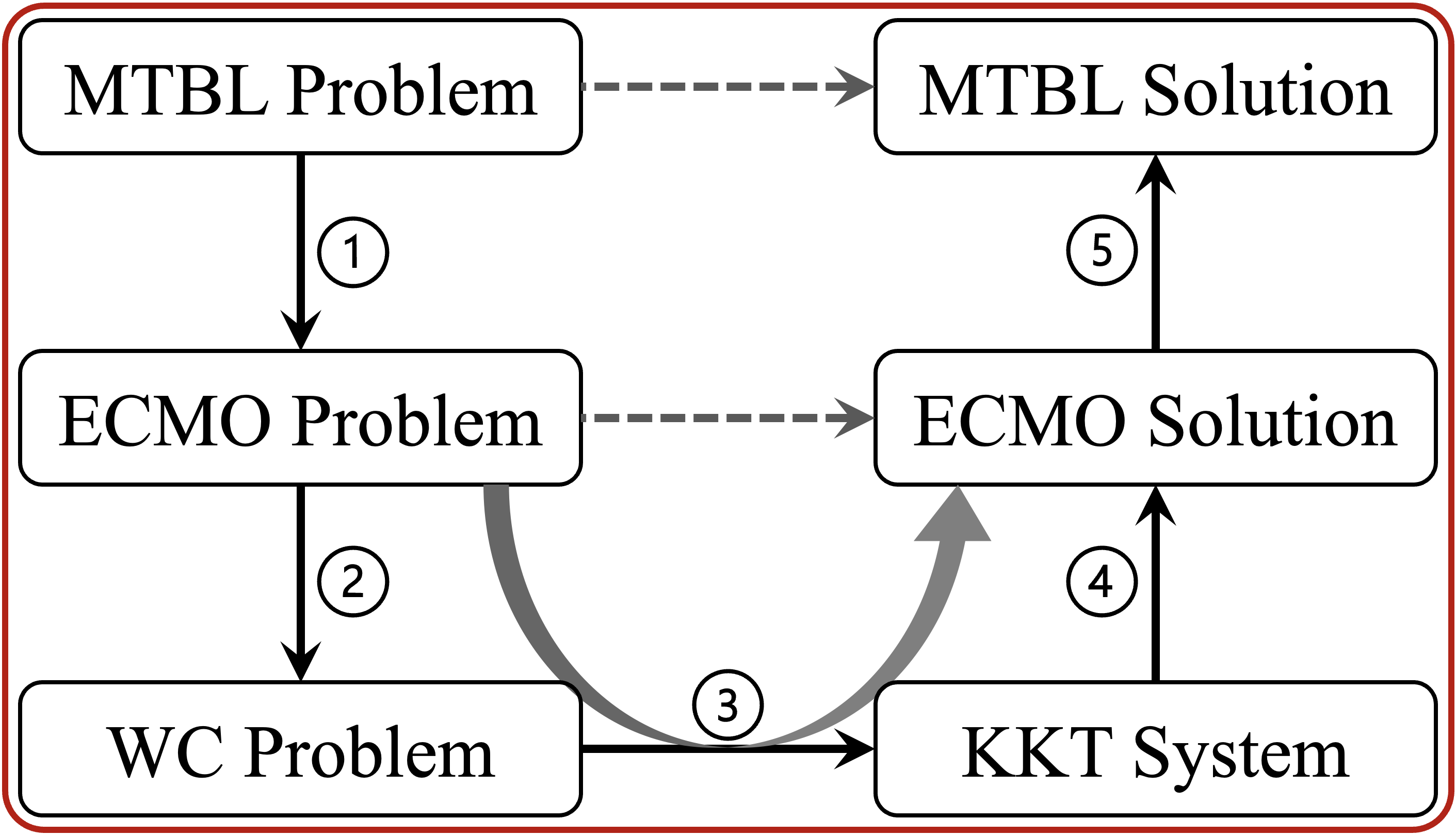}
\end{wrapfigure}
The main challenge then becomes characterizing stationarity while accounting for feasibility. The paper uses WC scalarization and its KKT conditions to construct a preference-dependent stationarity residual, and proposes \textbf{WC-Penalty} to control this residual. Specifically, it introduces an epigraph variable and nonnegative slack variables for the WC inequalities, penalizes the resulting equalities together with the ECMO constraints, and applies projected gradient updates. The algorithm has a single-loop structure. Although it avoids Hessian inversion, its application to MOBO-U still requires derivatives of \(\mathbf{h}=\nabla_{\mathbf{y}}g\), and thus second-order information about \(g\).

Under the stated smoothness and constraint-qualification assumptions, WC-Penalty achieves an \(\mathcal{O}(ST^{-\frac{1}{2}})\) bound on the average squared KKT residual. A stochastic counterpart provides a high-probability bound of the same order with a horizon-dependent batch size. These guarantees account for feasibility as well as stationarity, and should therefore be distinguished from bounds on the unconstrained MGDA direction.

Its limitations include the remaining convexity and regularity requirements, the conditioning introduced by penalty parameters, and the sampling cost of the stochastic guarantee. Extending this approach to nonconvex LL problems requires further care, since LL stationarity is then insufficient to guarantee LL optimality.

\Subtopic{4.1.5 Alternative Formulations and Related MTL Methods}

A different decision criterion is considered by \textbf{MORBiT} \cite{r151}, which minimizes the worst UL objective. The method uses a single-loop stochastic gradient descent-ascent scheme and establishes finite-time stationarity guarantees for the min-max formulation under LLSC. This formulation is useful for robust representation learning and hyperparameter optimization, where protecting the worst-performing objective is the main concern. Its guarantee concerns the selected worst-case criterion, rather than preference-guided exploration of multiple trade-offs.

Related MTL methods also provide useful perspectives on balancing objectives. \textbf{FairGrad} \cite{r077} introduces fairness criteria for allocating task improvements and provides a convergence guarantee. \textbf{LDC-MTL} \cite{r141} develops a bilevel formulation for controlling loss discrepancies and connects its convergence to Pareto stationarity. \textbf{ConsMTL} \cite{r153} uses a bilevel design to coordinate shared and task-specific parameters. These works illustrate different ways to manage task conflicts, but their formulations and guarantees need to be distinguished from those for the general MOBO-U problem.

\Subtopic{4.1.6 Discussion and Comparison}

\begin{ResultBox}
\textbf{Takeaway.} MOML, FORUM, gMOBA represent the prior MOBO-U algorithmic designs. The subsequent works address three remaining questions in MOBO-U problems: how to control stochastic estimation errors, how to incorporate preferences into the search for Pareto stationary solutions, and how to proceed when the LL solution is no longer uniquely determined. MoCo, WC-MHGD, and WC-Penalty provide representative approaches to these questions, respectively. The following table summarizes the main structural differences; each guarantee also requires standard assumptions such as smoothness, boundedness, and estimation conditions.
\end{ResultBox}

\begingroup
\fontsize{8}{9.6}\selectfont
\setlength{\tabcolsep}{3pt}
\renewcommand{\arraystretch}{1.16}
\begin{longtable}{@{}>{\raggedright\arraybackslash}p{\dimexpr(\linewidth-10\tabcolsep)*17/100\relax}>{\raggedright\arraybackslash}p{\dimexpr(\linewidth-10\tabcolsep)*12/100\relax}>{\raggedright\arraybackslash}p{\dimexpr(\linewidth-10\tabcolsep)*15/100\relax}>{\raggedright\arraybackslash}p{\dimexpr(\linewidth-10\tabcolsep)*18/100\relax}>{\raggedright\arraybackslash}p{\dimexpr(\linewidth-10\tabcolsep)*15/100\relax}>{\raggedright\arraybackslash}p{\dimexpr(\linewidth-10\tabcolsep)*23/100\relax}@{}}
\toprule
\textbf{Algorithm (Reference)} & \textbf{Loop Type} & \textbf{Setting} & \textbf{Main Structural Assumptions} & \textbf{Preference} & \textbf{Convergence Criterion and Guarantee} \\
\midrule\endhead
\bottomrule\endfoot
MOML \cite{r149} & Double-loop & Deterministic & LLSC, UL P-convexity & Preference-free & Pareto optimality; asymptotic \\\addlinespace[3pt]
FORUM \cite{r150} & Double-loop & Deterministic & LLSC & Preference-free & Pareto stationarity; finite-time \\\addlinespace[3pt]
gMOBA \cite{r152} & Single-loop & Deterministic & LLSC & Preference-free & Pareto stationarity; asymptotic \\\addlinespace[3pt]
MoCo \cite{r019} & Nested updates & Stochastic & LLSC & Preference-free & Pareto stationarity; finite-time \\\addlinespace[3pt]
WC-MHGD \cite{r006} & Double-loop & Det. \& Stoch. & LLSC & Preference-aware & Pareto stationarity; finite-time \\\addlinespace[3pt]
WC-Penalty \cite{r007} & Single-loop & Det. \& Stoch. & LLGC & Preference-aware & Pareto stationarity; finite-time \\\addlinespace[3pt]
MORBiT \cite{r151} & Single-loop & Stochastic & LLSC & Worst-case criterion & Min-max stationarity; finite-time \\
\end{longtable}
\endgroup

\begin{QuestionBox}
\textbf{Limitations.} Several questions remain open for developing more general and efficient MOBO-U methods. These include solving problems without assuming LL convexity, further reducing computational costs as the model size and number of objectives grow, and developing efficient strategies to explore the entire Pareto front with good coverage and diversity.
\end{QuestionBox}

\Topic{4.2 MOBO with Multiple Objectives at Lower Level}\label{sec:4.2}

The MOBO problem with multiple objectives at lower level (MOBO-L) can be formulated as follows:

\TaggedFormula{MOBO-L}{
\begin{aligned}
& \min_{\mathbf{x}} f(\mathbf{x}) \\
& \text{s.t. } \mathbf{x}\in \mathcal{M} := \arg\min_{\mathbf{x}} G(\mathbf{x}) = \arg\min_{\mathbf{x}} \big[g_{1}(\mathbf{x}), \dotsc, g_{S}(\mathbf{x})\big]^\top,
\end{aligned}
}

where \(S\) denotes the number of tasks, \(\mathbf{x}\in\mathbb{R}^p\) is optimization variable, and \(f, G\) refer to upper-level (UL) and lower-level (LL) functions, respectively.

\Topic{4.3 MOBO with Multiple Objectives at Both Levels}\label{sec:4.3}

When both levels involve multiple objectives, the MOBO problems can be expressed as:

\TaggedFormula{MOBO-UL}{
\begin{aligned}
& \min_{\mathbf{x},\mathbf{y}} \mathbf{F}(\mathbf{x},\mathbf{y}) = \big[f_{1}(\mathbf{x},\mathbf{y}), \dotsc, f_{S}(\mathbf{x},\mathbf{y})\big]^\top \\
& \text{s.t. } \mathbf{y}\in \mathcal{P}(\mathbf{x}),
\end{aligned}
}

where \(S\) denotes the number of tasks, \(\mathbf{x}\in\mathbb{R}^p, \mathbf{y}\in\mathbb{R}^q\) are optimization variables with \(d=p+q\), and \(\mathbf{F}\) refers to upper-level function, and \(\mathcal{P}(x)\) is the set of efficient solutions of a multi-objective lower-level problem.

This setting has received limited attention in the machine learning literature and poses substantial challenges, since the upper-level optimization must account for trade-offs among its own objectives while remaining constrained by a lower-level Pareto solution set that varies with \(\mathbf{x}\). A relevant contribution is \cite{r152}, who discuss this setting in Remark 3.1 as an extension of gMOBA, a method originally proposed to solve the MOBO-U problem.

Let \(g_1,\dotsc,g_m\) denote the lower-level objectives. Yang et al. \cite{r152} Assumes that each \(g_j(\mathbf{x},\cdot)\) is \(\mu\)-strongly convex, and the authors characterize \(\mathcal{P}(\mathbf{x})\) through weighted-sum scalarization: \(\mathbf{y}\in\mathcal{P}(\mathbf{x})\) if and only if \(\mathbf{y}=\mathbf{y}^{\star}(\mathbf{x},\boldsymbol{\lambda}):=\arg\min_{\mathbf{y}\in\mathbb{R}^q}\sum_{j=1}^{T}\lambda_j g_j(\mathbf{x},\mathbf{y})\) for some \(\boldsymbol{\lambda}\in\Delta_T:=\{\boldsymbol{\lambda}\in\mathbb{R}^T:\boldsymbol{\lambda}\geq 0,\ \sum_{j=1}^{T}\lambda_j=1\}\). Treating \(\boldsymbol{\lambda}\) as an additional upper-level variable yields an equivalent bilevel problem with a scalar lower-level objective. The resulting problem can thus be addressed by gMOBA using approximate hypergradients and a multi-objective proximal update, as mentioned in Section 4.1.1.

\begin{QuestionBox}
\textbf{Limitations.} Nevertheless, this extension relies on lower-level strong convexity (LLSC), requiring every \(g_j(\mathbf{x},\cdot)\) to be strongly convex. Beyond this assumption, the scalarized lower-level problem may admit multiple solutions, and its weighted-sum characterization need not coincide with \(\mathcal{P}(\mathbf{x})\). Specifically, in the general convexity and nonconvex cases, weighted-sum scalarization may additionally fail to recover the Pareto solutions. These limitations highlight the need for a systematic study of MOBO problems with multiple objectives at both levels, particularly with a well-defined lower-level solution set and beyond the LLSC assumption.
\end{QuestionBox}

%% file: chapter5-applications.tex
\begingroup
\setlength{\parskip}{3pt plus 1pt minus 1pt}
\setlength{\abovedisplayskip}{7pt plus 2pt minus 2pt}
\setlength{\belowdisplayskip}{7pt plus 2pt minus 2pt}
\setlength{\LTpre}{5pt}
\setlength{\LTpost}{5pt}
\Chapter{5}{Applications}\label{ch:5}

Since \cite{r034} cast multi-task learning as multi-objective optimization (MOO), gradient-based MOO has been applied across search and recommendation, speech, vision, language, Networking, reinforcement learning, and more recently, multi-reward alignment of large language models (see \cite{r013} for a survey).

\Topic{5.1. Multi-Objective Search and Recommender Systems}\label{sec:5.1}

Web-scale search and recommendation are where these methods have had their most consequential industrial uptake, for two reasons: the objectives are business and user outcomes that genuinely conflict --- clicks, conversions, dwell time, gross merchandise volume (GMV), pricing, delivery speed, content quality, and the avoidance of explicit negative feedback --- and are already co-trained in shared multi-task rankers on billions of examples, so gradient conflict arises by default; and these systems have the A/B-testing infrastructure to check whether a training-time Pareto improvement survives online. The result is a continuous line of deployments since 2019 whose lineage is traceable. PE-LTR (Alibaba, RecSys 2019) first brought KKT-based weight solving into a production e-commerce ranker and validated it with a live A/B test on CTR and GMV \cite{r154}; PAPERec (Tencent, WWW 2021) personalized the objective weights per user by rewarding the norm of the weighted gradient sum \cite{r156}; and PMORS (Tencent, CIKM 2024) applied a Frank--Wolfe MGDA solver at the pre-ranking stage to trade off consistency with the downstream ranker against recency-weighted suppression of disliked content, reporting +1.45\% GMV and +0.89\% CTR after deployment on WeChat Channels Ads in May 2023 \cite{r159}. A second line attacks the cost of gradient balancing itself. MultiBalance (Meta, 2024) balances per-task gradients at the shared feature representation rather than over billions of shared parameters, cutting the training-throughput overhead of MGDA-style balancing from 70--80\% to 0.42\% while improving normalized entropy by up to 0.738\% on production feeds models \cite{r160}; GradCraft (Kuaishou, KDD 2024) combines gradient-magnitude alignment with global conflict projection and reports +0.505\% watch time in a one-week online experiment \cite{r158}. Closely related gradient-based formulations enforce business guardrails through augmented-Lagrangian learning to rank in Amazon product search \cite{r178}; \cite{r179}, robust min--max objective mixing in query autocomplete \cite{r180}, preference-conditioned policy gradients for controllable re-ranking at Taobao \cite{r181}, and constrained actor--critic learning for sequential objectives at Kuaishou \cite{r182}.

\Subtopic{5.1.1. Multi-Objective Recommender Systems}

Industrial recommenders are cascades: a retrieval stage produces thousands of candidates, a light pre-ranking model trims them, a heavy ranking model scores the survivors, and a re-ranking or blending stage composes the final list (\cite{r159}, Fig. 1). The ranking model is almost always a multi-task network: a shared bottom maps categorical features through large embedding tables and numerical features through small towers, an interaction module produces a \emph{shared representation}, and one head per user behavior --- click, like, share, comment, watch time, purchase --- is trained on top of it (Figure 1). Two facts about this architecture shape how gradient-based MOO is used. First, the embedding tables dominate the parameter count: in the three public production models \cite{r160} tabulate, the categorical module holds 5--18 billion parameters against 1 million to 1.7 billion for everything else, so anything that needs per-task gradients over the shared parameters is expensive. Second, the behaviors genuinely conflict --- on Taobao data the CTR and GMV losses of a ranker are negatively correlated (Pearson \(-\)0.34, \cite{r154}, Fig. 1), and in short-video feeds a model that is better at predicting views is routinely worse at predicting interactions. Gradient-based MOO therefore enters at three distinct layers: the loss weights of the shared ranking model, the objective trade-off of a particular cascade stage, and the policy that produces the final list.

\begin{figure}[!htb]
\centering
\includegraphics[width=.66\linewidth,height=.38\textheight,keepaspectratio]{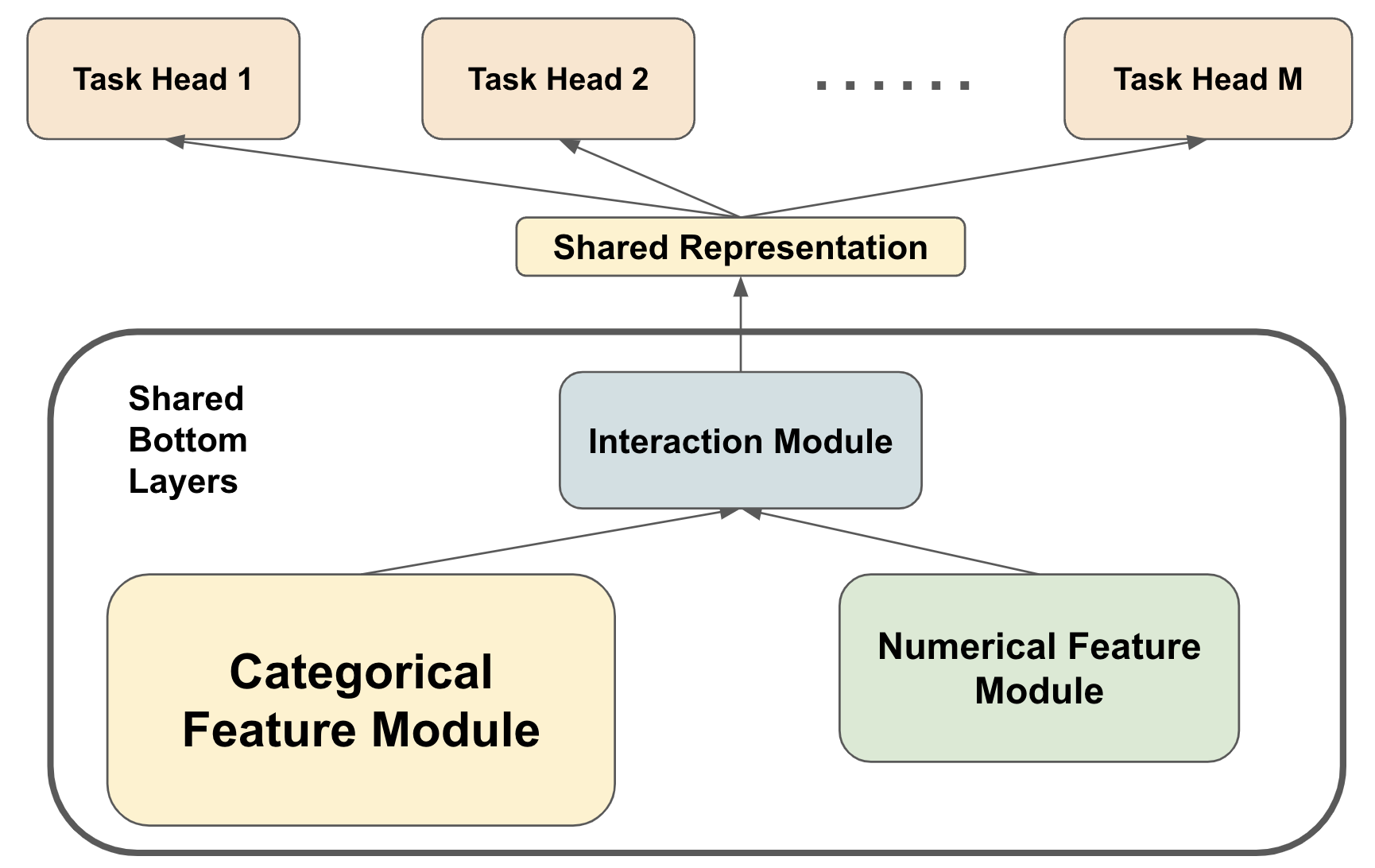}
\FigureText{Figure 1. The general multi-task ranking architecture in industrial recommendation: shared bottom layers (categorical and numerical feature modules plus an interaction module) feed a shared representation consumed by one head per task. Reproduced from \cite{r160}, Fig.~1.}
\end{figure}

\textbf{KKT-based scalarization at the stage level.} The lineage that starts with PE-LTR \cite{r154} keeps the familiar weighted-sum loss \(\sum_i \omega_i L_i(\theta)\) but solves for the weights rather than tuning them. At each step the weights are the minimizer of

\Formula{
\min_{\omega}\ \Big\|\sum_{i=1}^{K}\omega_i \nabla_\theta L_i(\theta)\Big\|_2^2
\quad\text{s.t.}\quad \sum_i \omega_i = 1,\ \ \omega_i \ge c_i ,
}

which is the MGDA min-norm problem \cite{r015} with lower bounds \(c_i\) that encode business priorities (for an e-commerce platform, a floor on the GMV weight). PE-LTR solves it in two steps --- a relaxed quadratic program followed by a non-negative least-squares correction --- and generates a Pareto frontier by sweeping the bounds; its three-day online test against a price\(\cdot\)CTR\(\cdot\)CVR heuristic reported CTR +13.80\% and GMV +3.62\%. PAPERec \cite{r156} observes that a single global \(\omega\) is wrong for a heterogeneous user base and replaces it with a per-user weight vector emitted by an actor network, trained with a critic whose reward is \(-\|\sum_j \omega_j \nabla_\theta L_j\|_2\); deployed in WeChat Top Stories, it improved CTR by 1.11\% and item dwell time by 3.26\% over fixed-weight fusion. PMORS \cite{r159} moves the same solver to the pre-ranking stage, where the two objectives are \emph{consistency} with the downstream ranker (a pairwise LTR loss against the ranker's scores) and \emph{recency} --- a penalty \(L_{FG} = -\sum_i w_i \log(1-p(\mathbf{x}_i))\) on candidates that users recently skipped, with weights \(w_i\) obtained by Ebbinghaus-style decay \(e^{-t/S}\) of fast-slip rates over windows of 10 minutes, 3 hours, 1 day and 7 days (Figure 2). The min-norm weights are computed by Frank--Wolfe at every step. The ablation is the most instructive part of the paper: sweeping a fixed \(\alpha_{LTR}\in\{0.5,\dots,1.0\}\) traces the expected consistency--recency trade-off, but the adaptive solver lands \emph{off} that curve, with KuaiRec CTR +11.3\% and Recall@10\_1 +35.2\% over the pure-LTR model, versus +6.6\% and +22.2\% for the best fixed weight. Online on WeChat Channels Ads the system raised GMV by 1.45\% and CTR by 0.89\% while lowering the fast-slip rate by 0.63\%, and has served main traffic since May 2023.

\begin{figure}[!htb]
\centering
\includegraphics[width=.90\linewidth,height=.38\textheight,keepaspectratio]{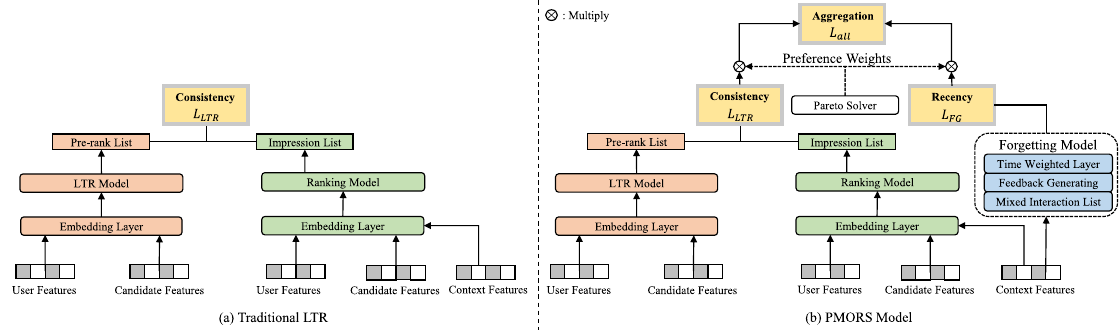}
\FigureText{Figure 2. PMORS. (a) Conventional pre-ranking: the pre-ranking model (orange) is trained for consistency with a fixed, pretrained ranking model (green). (b) PMORS adds a forgetting model (blue) that scores a recency objective from decayed negative feedback, and a Pareto optimization solver that aggregates the two losses and returns the preference weights that drive the model toward Pareto efficiency. Reproduced from \cite{r159}, Fig.~2.}
\end{figure}

\Needspace{19\baselineskip}
\begin{wrapfigure}{r}{.44\linewidth}
\centering
\includegraphics[width=\linewidth]{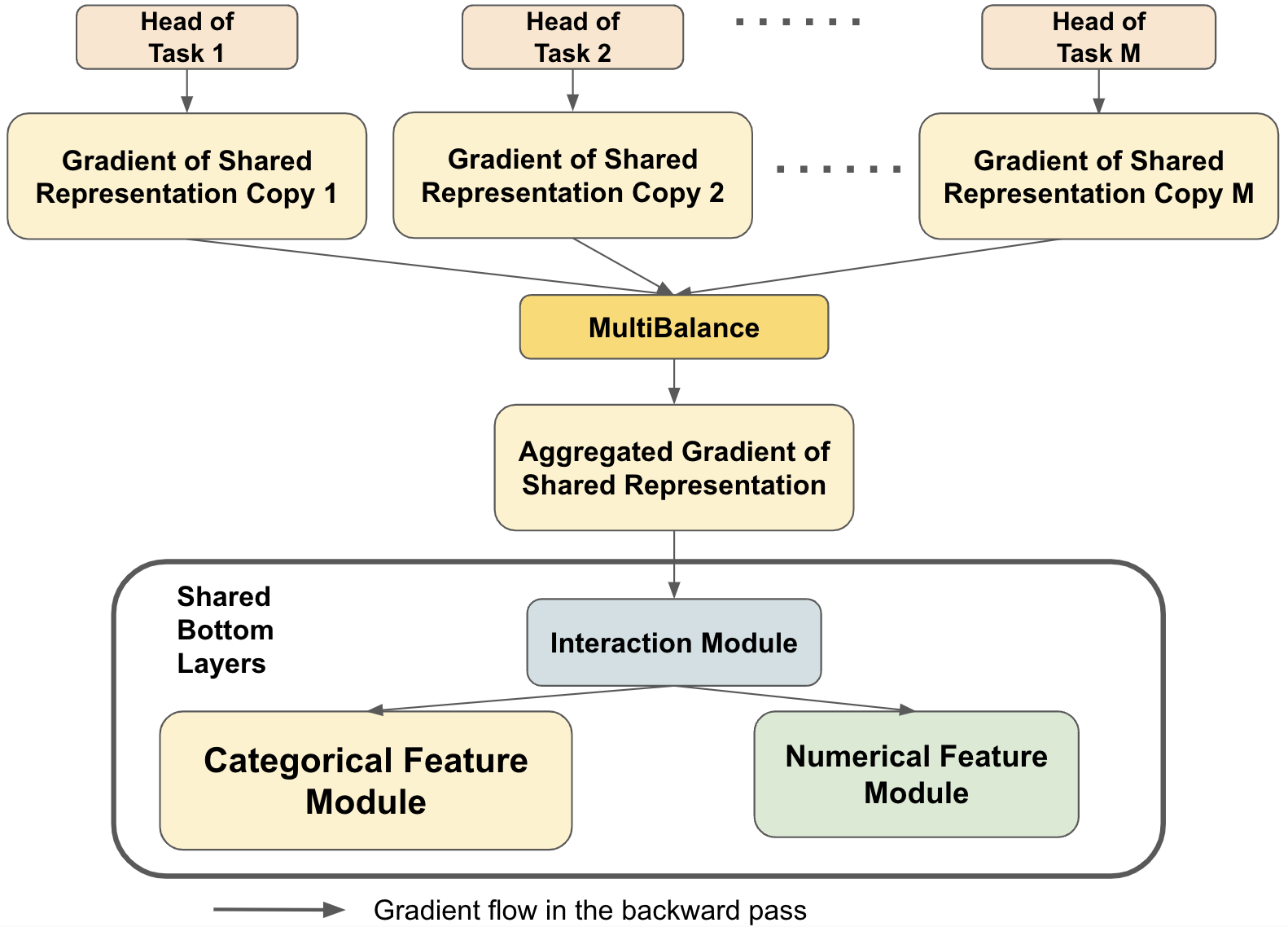}
\par\vspace{3pt}{\footnotesize\color{Slate}\raggedright Figure 3. MultiBalance backward pass. Each head back-propagates into its own copy of the shared representation; MultiBalance combines the \(M\) representation gradients into one aggregated gradient, which then flows once through the shared bottom layers. Reproduced from \cite{r160}, Fig.~2(b).\par}
\end{wrapfigure}
\textbf{Gradient balancing inside the shared model.} The second use of gradient MOO targets negative transfer among the heads of the ranking model itself, and here the cost structure above becomes decisive. Textbook MGDA or PCGrad needs the gradient of every task loss with respect to the shared parameters, i.e. \(M\) backward passes through the embedding tables; on Meta's production models this reduced training throughput by 82\% when applied to the interaction module alone and could not be run on the categorical module at all (\cite{r160}, Table 2).

MultiBalance sidesteps the backbone: the shared representation is copied \(M\) times in the forward pass, one copy per head, so that a single backward pass yields each task's gradient with respect to its copy (Figure 3). The min-norm weights are then solved over these representation gradients --- with a regularizer pulling toward a prior \(\lambda_0\) and an exponential moving average of per-task gradient norms to tame mini-batch variance --- and the weighted sum is back-propagated once through the shared bottom. Theorem 1 of the paper shows that an \(\epsilon\)-stationary point of the representation-level problem is an \((\ell\epsilon+\delta)\)-Pareto-stationary point in parameter space, where \(\delta\) bounds the residual contributed by the categorical module on the batch. The result is a 0.42\% throughput cost, a 0.738\% normalized-entropy gain on a feeds model, and a 0.091\% CVR gain on ads --- alongside a 0.032\% CTR \emph{loss} on ads, which the authors accept as the price of the CVR improvement. Removing the moving average flips the feeds-B gain to \(-\)0.122\%, a reminder that stochastic gradient-combination weights need stabilization \cite{r073}. GradCraft \cite{r158} attacks the same problem from the direction side: it first rescales every task gradient toward the largest norm (a hyper-parameter \(\tau\) controls how far), then projects each gradient against \emph{all} conflicting gradients simultaneously rather than pairwise as in PCGrad (Figure 4). On Kuaishou's production traffic this delivered +0.505\% watch time and +1.746\% shares in a week-long A/B test against the deployed multi-task baseline.

\begin{figure}[!htb]
\centering
\includegraphics[width=.56\linewidth,height=.38\textheight,keepaspectratio]{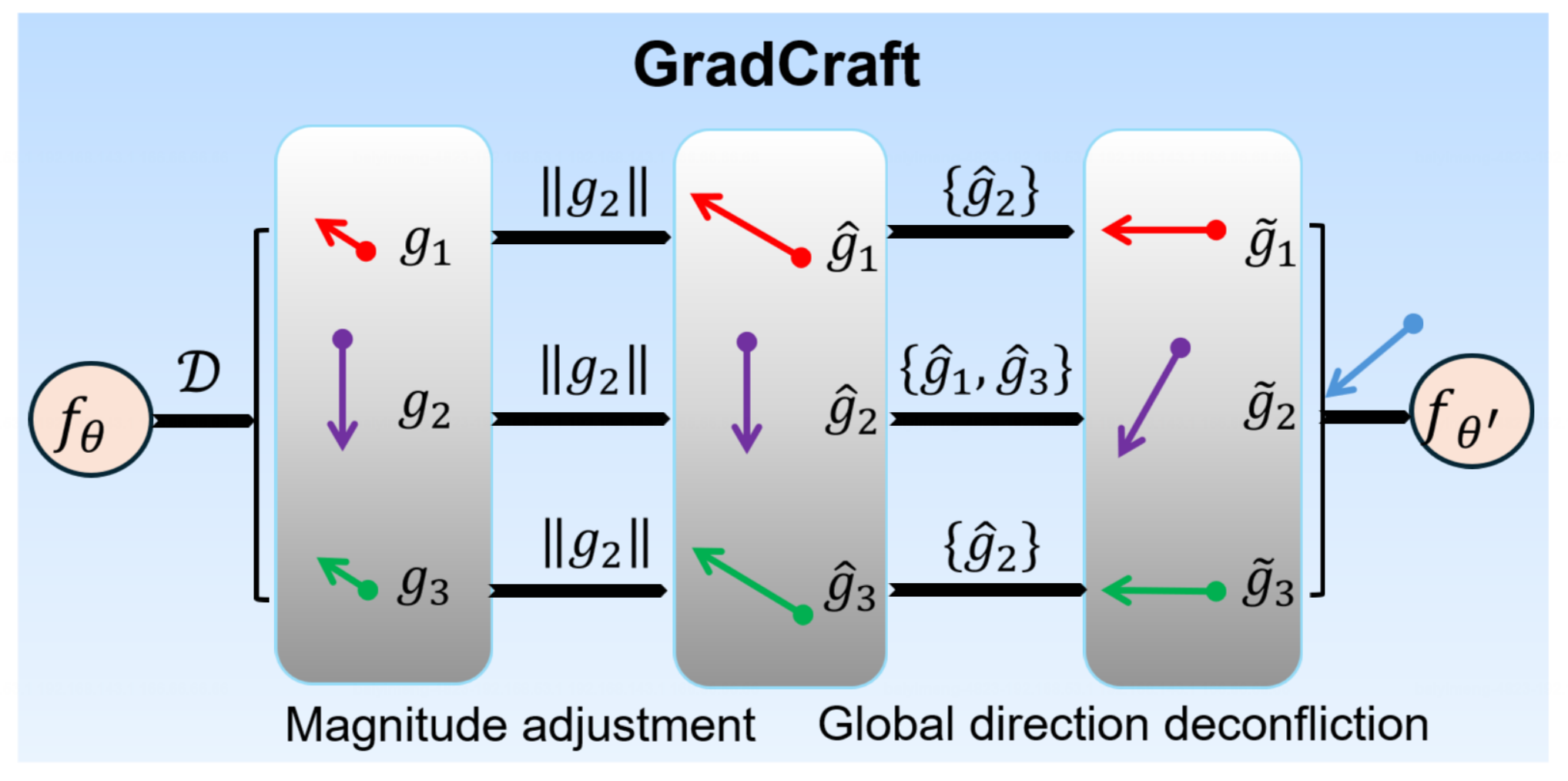}
\FigureText{Figure 4. GradCraft. Task gradients \(g_i\) are first magnitude-aligned to the largest norm (\(\hat g_i\)), then each is projected against the set of gradients it conflicts with (\(\tilde g_i\)) before aggregation. Reproduced from \cite{r158}, Fig.~1.}
\end{figure}

\Needspace{21\baselineskip}
\begin{wrapfigure}{r}{.54\linewidth}
\centering
\includegraphics[width=\linewidth]{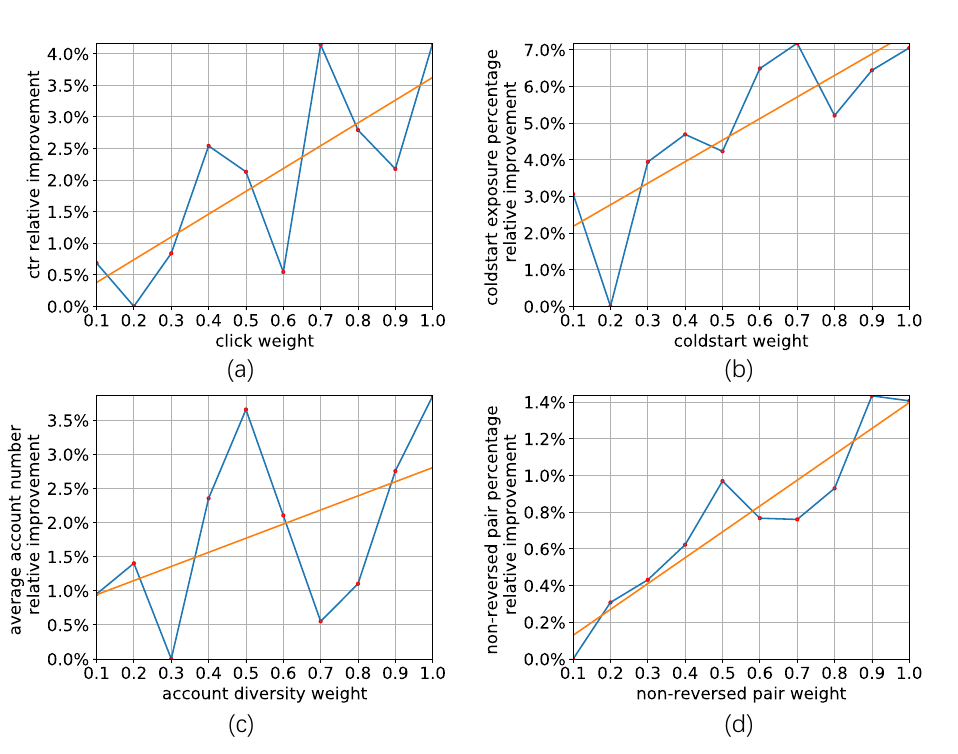}
\par\vspace{3pt}{\footnotesize\color{Slate}\raggedright Figure 5. Controllability online: relative change in each business metric as its own preference weight is varied in the CMR re-ranker (blue), with a linear fit (orange). Reproduced from \cite{r181}, Fig.~5.\par}
\end{wrapfigure}
\textbf{MOO at the policy layer.} Once the ranker exists, a further set of trade-offs --- diversity, cold-start exposure, freshness, long-term retention --- lives in the list-construction policy, and here the gradient methods are policy gradients. CMR \cite{r181} conditions a Taobao re-ranker on a preference vector through a hypernetwork and trains it with REINFORCE on the preference-weighted list reward, so that operators can move along the trade-off at serving time without retraining; its online experiments show each metric responding roughly monotonically to its own preference weight (Figure 5). TSCAC \cite{r182} treats watch time as the primary return and interactions as constraints in a constrained MDP, trains auxiliary actor--critics first and then the main policy under a proximity constraint; fully launched at Kuaishou, it gained 0.379\% watch time and 3.376\% shares while comments fell 0.619\%. Two lessons carry across all three layers. The weights that balance training losses, the weights that fuse predicted scores at serving time, and the business preference over outcomes are different objects --- PAPERec is interesting precisely because it ties the first to the third --- and an MOO method must be evaluated at the layer it actually changes. And a Pareto-stationary training objective does not imply a Pareto-optimal online operating point: every paper above reports at least one secondary metric that moved the wrong way.

\FloatBarrier
\endgroup
\Subtopic{5.1.2. Multi-Objective Search Ranking}

Search ranking shares the multi-objective structure of recommendation --- a primary relevance or purchase objective plus secondary objectives such as revenue, product quality, defect rate, delivery speed, brand mix, and, in autocomplete, the quality of the suggested query --- but differs in three respects that change how gradient-based MOO is applied. The dominant production rankers are still gradient-boosted trees in the LambdaMART family, so gradients are taken with respect to the \emph{scores} \(\mathbf{s}\) rather than model parameters and each boosting round fits a tree to a combined pseudo-gradient \(g(\mathbf{s}) = \sum_k \alpha_k \nabla_{\mathbf{s}} C_k(\mathbf{s})\); the target metrics (NDCG, purchase NDCG) are non-differentiable and are optimized through metric-weighted pairwise surrogates; and the requirements arrive from stakeholders as bounds --- "improve relevance as much as possible while keeping revenue within \(-\)1\% of production" --- which makes a constrained formulation more natural than a scalarization. Early work at Microsoft already reflected this: \cite{r183} modified the lambda gradients so that a click-derived objective could improve only where it did not hurt human-judged relevance, a lexicographic rather than weighted combination.

\textbf{Constraints as the interface to the business.} AL-LambdaMART \cite{r178} made the constrained view explicit. With \(C^{pm}\) the primary surrogate cost and \(C^t\) the secondary costs, each rescaled so that a bound \(b^t = 0.9\) means "no worse than 10\% below baseline", the problem is

\Formula{
\min_{\mathbf{s}}\ C^{pm}(\mathbf{s}) \quad\text{s.t.}\quad C^{t}(\mathbf{s}) \le b^{t},\ t=1,\dots,T,
}

solved by an augmented Lagrangian whose dual variables are updated at every boosting iteration, \(\alpha^t_k = \max\!\big(0,\ \mu\,(C^t(\mathbf{s}) - b^t) + \alpha^t_{k-1}\big)\), so that multipliers grow only on constraints that are currently violated. The practical contribution is a "one-shot" protocol: a sensitivity sweep on each secondary objective alone fixes its bound, after which a single constrained run produces the model. On MSLR-10K this reached the target of \(\ge\)+1\% on all five secondary objectives with relevance held within \(-\)1\% in one build, where a linear-weighting search needed more than 200 full models to find a single feasible one (Table 2). On Amazon's product-search data the same procedure gained 2--4\% on three secondary objectives with the purchase objective statistically flat, and the paper states that an online A/B test confirmed the behavior, although no online numbers are disclosed.

\Needspace{8.5\baselineskip}
\emph{Table 2. AL-LambdaMART versus linear weighting on MSLR-10K (percentage gain over the unconstrained baseline). From \cite{r178}, Table 1.}

\begingroup
\fontsize{8}{9.6}\selectfont
\setlength{\tabcolsep}{3pt}
\renewcommand{\arraystretch}{1.16}
\begin{longtable}{@{}>{\raggedright\arraybackslash}p{\dimexpr(\linewidth-14\tabcolsep)*18/100\relax}>{\raggedright\arraybackslash}p{\dimexpr(\linewidth-14\tabcolsep)*10/100\relax}>{\raggedright\arraybackslash}p{\dimexpr(\linewidth-14\tabcolsep)*11/100\relax}>{\raggedright\arraybackslash}p{\dimexpr(\linewidth-14\tabcolsep)*13/100\relax}>{\raggedright\arraybackslash}p{\dimexpr(\linewidth-14\tabcolsep)*14/100\relax}>{\raggedright\arraybackslash}p{\dimexpr(\linewidth-14\tabcolsep)*9/100\relax}>{\raggedright\arraybackslash}p{\dimexpr(\linewidth-14\tabcolsep)*15/100\relax}>{\raggedright\arraybackslash}p{\dimexpr(\linewidth-14\tabcolsep)*10/100\relax}@{}}
\toprule
\textbf{Model} & \textbf{Relevance} & \textbf{PageRank} & \textbf{QualityScore} & \textbf{QualityScore2} & \textbf{UrlClick} & \textbf{Url\allowbreak Dwell\allowbreak Time} & \textbf{Full model builds} \\
\midrule\endhead
\bottomrule\endfoot
AL-LambdaMART & \(-\)0.82 & +10.38 & +1.16 & +1.26 & +10.87 & +12.06 & 1 \\\addlinespace[3pt]
Linear weighting & \(-\)0.89 & +4.83 & +1.00 & +1.34 & +13.60 & +15.30 & 200+ \\
\end{longtable}
\endgroup

Garakani et al. \cite{r179} supply the online evidence the 2020 paper withheld. A high-precision BERT cross-encoder, too expensive to score every candidate online, is run offline to produce query--product relevance labels for the full training set; AL-LambdaMART then maximizes relevance NDCG subject to a revenue-surrogate bound set to "at least flat" against the production model. Two online experiments in one marketplace improved overall NDCG@16 by 0.29\% and 0.49\% (p < 0.05), with gains on both head/torso and tail queries and revenue reported flat (Table 3). The design is worth teaching as a pattern: expensive supervision is paid for once offline, the business guardrail is written into the training problem as a constraint, and the online test --- not the satisfied surrogate constraint --- is what establishes that revenue did not move.

\Needspace{8.5\baselineskip}
\emph{Table 3. Online relevance quality (NDCG@16) of the constrained ranker versus production, by query-frequency segment. From \cite{r179}, Table 5; all entries p < 0.05.}

\begingroup
\footnotesize
\setlength{\tabcolsep}{3pt}
\renewcommand{\arraystretch}{1.16}
\begin{longtable}{@{}>{\raggedright\arraybackslash}p{\dimexpr(\linewidth-6\tabcolsep)*25/100\relax}>{\raggedright\arraybackslash}p{\dimexpr(\linewidth-6\tabcolsep)*25/100\relax}>{\raggedright\arraybackslash}p{\dimexpr(\linewidth-6\tabcolsep)*25/100\relax}>{\raggedright\arraybackslash}p{\dimexpr(\linewidth-6\tabcolsep)*25/100\relax}@{}}
\toprule
\textbf{Experiment} & \textbf{Overall} & \textbf{Head + torso} & \textbf{Tail} \\
\midrule\endhead
\bottomrule\endfoot
1 & +0.29\% & +0.19\% & +0.44\% \\\addlinespace[3pt]
2 & +0.49\% & +0.52\% & +0.42\% \\
\end{longtable}
\endgroup

\textbf{Preference-directed and robust combinations.} When the number of objectives grows, bounds become hard to set and the preference-directed methods of the MOO literature become relevant. Mahapatra et al. \cite{r157} bring EPO, weighted-Chebyshev MGDA, augmented-Lagrangian and dynamic-barrier combinations into the boosting loop by computing all of them on score-space gradients and fitting trees to the result, and evaluate on Amazon labels for purchase, historical purchase, relevance, brandedness and delivery speed. Their main practical finding is that the per-iteration combination coefficients fluctuate badly in a tree ensemble and must be smoothed with a moving average before the preference is actually tracked --- the boosting analogue of MultiBalance's EMA. The evaluation is offline; the companion MO-LightGBM library \cite{r184} makes the twelve variants reproducible. A different route is taken by \cite{r180} for query autocomplete, where a neural pairwise ranker must balance customer-behavior ranking against query quality. Rather than fix the mixture, they train with ALMO \cite{r185}, a min--max formulation that optimizes against the worst admissible mixture of the two losses while the mixture weights are learned jointly. A four-week A/B test on one million prefixes raised GMV by 0.26\% and shopping-item diversity by 0.41\%; the public AOL experiment in the same paper shows an MRR decline, so the robustness is against the mixture, not a guarantee that every metric improves.

Three observations distinguish the search case from recommendation. Because the optimization object is a score vector rather than a parameter vector, every gradient-MOO method --- MGDA, EPO, augmented Lagrangian, ALMO --- ports to tree ensembles unchanged, which is why Amazon could compare so many of them on one platform. Because requirements come as guardrails, constrained formulations dominate, and the main skill they demand is choosing bounds on surrogate losses that correspond to acceptable movements in online KPIs. And the public online evidence is thinner: Amazon confirms online behavior but withholds magnitudes in two of the three papers, so the tutorial should present search as the domain where the \emph{formulation} is best understood and recommendation as the domain where the \emph{online evidence} is richest.

\Subtopic{5.1.3. Comparison table}

We next summarize Pareto-stationarity and gradient-conflict solvers (MGDA / KKT / projection) in Table 4.

\Needspace{8.5\baselineskip}
\emph{Table 4. \textbf{Evidence labels.} \textbf{Deployed} = explicit production launch / serving main traffic. \textbf{Online} = live controlled experiment reported; full rollout not stated. \textbf{Industrial offline} = company-scale data and production models, no user-facing A/B metrics. \textbf{Research} = public benchmark only.}

\begingroup
\footnotesize
\setlength{\tabcolsep}{3pt}
\renewcommand{\arraystretch}{1.16}
\begin{longtable}{@{}>{\raggedright\arraybackslash}p{\dimexpr(\linewidth-2\tabcolsep)*24/100\relax}>{\raggedright\arraybackslash}p{\dimexpr(\linewidth-2\tabcolsep)*76/100\relax}@{}}
\toprule
\textbf{Paper} & \textbf{\textbf{PE-LTR} --- A Pareto-Efficient Algorithm for Multiple Objective Optimization in E-Commerce Recommendation \cite{r154}} \\*\addlinespace[3pt]
\textbf{Venue} & RecSys 2019 \\\addlinespace[3pt]
\textbf{Company \(\cdot\) surface} & Alibaba \(\cdot\) e-commerce recommendation (Taobao-scale) \\\addlinespace[3pt]
\textbf{Objectives} & CTR and GMV (price-weighted purchase loss) \\\addlinespace[3pt]
\textbf{Gradient-MOO mechanism} & KKT-condition scalarization: min-norm weights with \textbf{lower bounds \(\omega_i\ge c_i\)}; two-step solver (relaxed QP \(\to\) non-negative least squares) \\\addlinespace[3pt]
\textbf{Online evidence (verified)} & \textbf{Online.} 3-day A/B vs. LETORIF (price\(\cdot\)CTR\(\cdot\)CVR), all p<0.01 (\S{}6.4, Table 3); full rollout not stated \\\addlinespace[3pt]
\textbf{Reported outcome} & CTR \textbf{+13.80\%}, IPV \textbf{+23.76\%}, PAY \textbf{+20.09\%}, GMV \textbf{+3.62\%} \\\midrule
\textbf{Paper} & \textbf{Multi-Gradient Descent for Multi-Objective Recommender Systems \cite{r155}} \\*\addlinespace[3pt]
\textbf{Venue} & AAAI WICRS workshop 2020 \\\addlinespace[3pt]
\textbf{Company \(\cdot\) surface} & --- (method paper) \\\addlinespace[3pt]
\textbf{Objectives} & Accuracy, revenue, quality-type objectives \\\addlinespace[3pt]
\textbf{Gradient-MOO mechanism} & Classical \textbf{MGDA} with gradient normalization \\\addlinespace[3pt]
\textbf{Online evidence (verified)} & \textbf{Research} \\\addlinespace[3pt]
\textbf{Reported outcome} & Algorithm demonstration; no industrial deployment \\\midrule
\textbf{Paper} & \textbf{\textbf{PAPERec} --- Personalized Approximate Pareto-Efficient Recommendation \cite{r156}} \\*\addlinespace[3pt]
\textbf{Venue} & WWW 2021 \\\addlinespace[3pt]
\textbf{Company \(\cdot\) surface} & Tencent \(\cdot\) WeChat Top Stories ranking \\\addlinespace[3pt]
\textbf{Objectives} & CTR and item dwell time \\\addlinespace[3pt]
\textbf{Gradient-MOO mechanism} & Per-user objective weights from an actor--critic whose reward is \textbf{\(-\|\Sigma_j \omega_j\nabla L_j\|_2\)} (Pareto-stationarity surrogate); KKT-based scalarization \\\addlinespace[3pt]
\textbf{Online evidence (verified)} & \textbf{Deployed} >3 months; 7-day online evaluation, >6M users (\S{}3.5, \S{}4.5, Table 3) \\\addlinespace[3pt]
\textbf{Reported outcome} & CTR \textbf{+1.11\%}, system dwell time \textbf{+1.33\%}, item dwell time \textbf{+3.26\%}, click-type diversity \textbf{+15.34\%} \\\midrule
\textbf{Paper} & \textbf{Multi-Label Learning to Rank through Multi-Objective Optimization \cite{r157}} \\*\addlinespace[3pt]
\textbf{Venue} & KDD 2023 \\\addlinespace[3pt]
\textbf{Company \(\cdot\) surface} & Amazon / NUS \(\cdot\) commerce LTR (proprietary labels) \\\addlinespace[3pt]
\textbf{Objectives} & Purchase, relevance, brandedness, delivery speed, \ldots{} \\\addlinespace[3pt]
\textbf{Gradient-MOO mechanism} & Combine \textbf{score-space gradients} with EPO, WC-MGDA, augmented Lagrangian; coefficient smoothing; then fit boosted trees \\\addlinespace[3pt]
\textbf{Online evidence (verified)} & \textbf{Industrial offline} only \\\addlinespace[3pt]
\textbf{Reported outcome} & Better preference alignment and frontier coverage than linear scalarization; no live lift \\\midrule
\textbf{Paper} & \textbf{\textbf{GradCraft} --- Elevating Multi-task Recommendations through Holistic Gradient Crafting \cite{r158}} \\*\addlinespace[3pt]
\textbf{Venue} & KDD 2024 \\\addlinespace[3pt]
\textbf{Company \(\cdot\) surface} & Kuaishou (with USTC) \(\cdot\) short-video multi-task ranking \\\addlinespace[3pt]
\textbf{Objectives} & Viewing tasks (effective view, long view) and interaction tasks (like, follow, forward, \ldots{}) \\\addlinespace[3pt]
\textbf{Gradient-MOO mechanism} & \textbf{Magnitude alignment} to max gradient norm (\(\tau\)) followed by \textbf{global projection} against all conflicting task gradients at once (generalizes PCGrad) \\\addlinespace[3pt]
\textbf{Online evidence (verified)} & \textbf{Online.} 1-week A/B on production traffic, >15M users, vs. Kuaishou's production MTL baseline (\S{}4.5, Table 4); deployment not stated \\\addlinespace[3pt]
\textbf{Reported outcome} & Watch time \textbf{+0.505\%}, effective views \textbf{+0.950\%}, shares \textbf{+1.746\%} \\\midrule
\textbf{Paper} & \textbf{\textbf{PMORS} --- Pareto-based Multi-Objective Recommender System with Forgetting Curve \cite{r159}} \\*\addlinespace[3pt]
\textbf{Venue} & CIKM 2024 (pp. 4603--4611) \\\addlinespace[3pt]
\textbf{Company \(\cdot\) surface} & Tencent \(\cdot\) WeChat Channels Ads \(\cdot\) short-video ad \textbf{pre-ranking} \\\addlinespace[3pt]
\textbf{Objectives} & Consistency with downstream ranker (LTR loss) vs. recency-weighted fast-slip penalty (Ebbinghaus forgetting curve) \\\addlinespace[3pt]
\textbf{Gradient-MOO mechanism} & MGDA min-norm weights solved by \textbf{Frank--Wolfe} (Alg. 1); weights re-solved each step and used to aggregate losses \\\addlinespace[3pt]
\textbf{Online evidence (verified)} & \textbf{Deployed.} A/B test on WeChat Channels, May 2023, vs. previous online LTR model; "now serving the main traffic" (\S{}4.3, Table 3) \\\addlinespace[3pt]
\textbf{Reported outcome} & GMV \textbf{+1.45\%}, CTR \textbf{+0.89\%}, Recall@10\_1 \textbf{+3.0\%}, FastSlipRate \textbf{\(-\)0.63\%}, FastSlipAction \textbf{\(-\)0.50\%} \\\midrule
\textbf{Paper} & \textbf{\textbf{MultiBalance} --- Multi-Objective Gradient Balancing in Industrial-Scale Multi-Task Recommendation System \cite{r160}} \\*\addlinespace[3pt]
\textbf{Venue} & arXiv, Nov 2024 (preprint) \\\addlinespace[3pt]
\textbf{Company \(\cdot\) surface} & Meta \(\cdot\) ads and feeds MTL ranking models \\\addlinespace[3pt]
\textbf{Objectives} & Ads: CTR, CVR, Conv|imp; feeds: undisclosed engagement tasks \\\addlinespace[3pt]
\textbf{Gradient-MOO mechanism} & Per-task gradients taken w.r.t. the \textbf{shared representation} (one backward pass); weights learned by projected update toward min-norm with prior \(\lambda\)\(_0\); \textbf{EMA of gradient magnitudes} for stability \\\addlinespace[3pt]
\textbf{Online evidence (verified)} & \textbf{Industrial offline.} Production-scale models, billions of samples; eval NE and training QPS only --- no user-facing A/B (Tables 2--3) \\\addlinespace[3pt]
\textbf{Reported outcome} & Feeds NE gain \textbf{+0.476\% / +0.738\%}; ads CVR NE \textbf{+0.091\%}, CTR NE \textbf{\(-\)0.032\%}; training QPS drop \textbf{0.42\%} vs. \textbf{82\%} for parameter-level MGDA/MoCo \\\midrule
\end{longtable}
\endgroup

\Topic{5.2. Multilingual Speech Recognition and Translation}\label{sec:5.2}

Multilingual speech processing places several learning objectives on the same acoustic encoder. Automatic speech recognition (ASR) produces a transcript in the source language, speech-to-text translation (ST) produces text in another language, and self-supervised learning extracts acoustic structure from unlabeled recordings. Sharing an encoder allows these tasks to transfer information, but also couples their updates: the features useful for predicting a transcript need not yield the best translation, and supervised adaptation can change representations learned from unlabeled speech. In this setting, MOO enters through three concrete choices: how to balance language--task gradients, how to preserve acoustic representations while adapting the model, and how to steer the resulting model toward a requested task trade-off.

\Subtopic{5.2.1. Constrained Multilingual Learning}

M\textsuperscript{2}ASR \cite{r161} uses a shared Conformer encoder with separate language--task output heads. Its CoVoST configuration has 22 recognition heads and 21 translation heads. Both kinds of supervised head use connectionist temporal classification (CTC), while contrastive predictive coding (CPC) supplies a self-supervised acoustic loss. Thus, this early formulation combines recognition, translation, and representation learning within one model; its translation loss should be distinguished from the cross-entropy objective used in the later Objective Soups experiments.

Let the positive integers \(d_{\mathrm{enc}}\) and \(d_{\mathrm{head}}\) count encoder and output-head parameters, respectively, and let \(n=d_{\mathrm{enc}}+d_{\mathrm{head}}\) be the total number of trainable parameters. Let \(\theta\in\mathbb R^{d_{\mathrm{enc}}}\) denote the shared encoder parameters and \(\phi\in\mathbb R^{d_{\mathrm{head}}}\) the output-head parameters, so that the full decision vector is \(x=(\theta,\phi)\in\mathbb R^n\). Let \(M\) be the number of supervised language--task objectives and, for each index \(i\in\{1,\ldots,M\}\), let \(f_i:\mathbb R^n\to\mathbb R\) be the corresponding training loss. Define their objective vector as \(F(x)=(f_1(x),\ldots,f_M(x))^\top\in\mathbb R^M\). Let \(u:\mathbb R^{d_{\mathrm{enc}}}\to\mathbb R\) be the self-supervised acoustic loss, \(u_\star\) its minimum value, and \(\varepsilon\geq0\) the permitted gap from that minimum. The constrained MOO formulation is

\Formula{
\min_{x\in\mathbb R^n}\ F(x)
\quad\text{subject to}\quad u(\theta)-u_\star\leq\varepsilon.
}

The constraint limits degradation of the self-supervised acoustic objective during supervised adaptation. Let \(\eta\geq0\) be a penalty coefficient and define the penalized objective \(\widetilde f_i(x)=f_i(x)+\eta[u(\theta)-u_\star]\). Let \(\lambda=(\lambda_1,\ldots,\lambda_M)\in\mathbb R^M\) contain nonnegative supervised-objective weights summing to one, and let \(\nabla_\theta\) denote the gradient with respect to the encoder. Then

\Formula{
\sum_{i=1}^{M}\lambda_i\nabla_\theta\widetilde f_i
=\sum_{i=1}^{M}\lambda_i\nabla_\theta f_i+\eta\nabla_\theta u.
}

Figure 6 illustrates the shared model and this constrained encoder update.

\begin{figure}[!htb]
\centering
\includegraphics[width=.78\linewidth,height=.38\textheight,keepaspectratio]{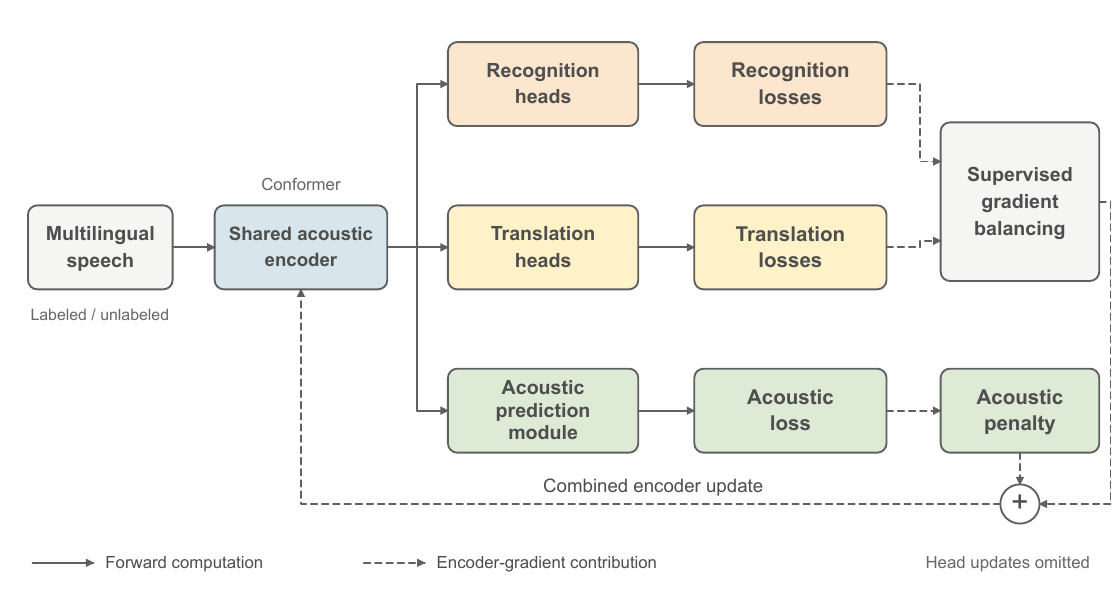}
\FigureText{Figure 6. Shared speech model and constrained encoder update. A shared acoustic encoder supports automatic speech recognition (ASR), speech-to-text translation (ST), and acoustic self-supervision. The constrained formulation balances supervised encoder gradients and adds a separately weighted acoustic gradient. Solid arrows show forward computation; dashed arrows show encoder-gradient contributions. Each supervised head also receives its own task gradient, omitted here. M\textsuperscript{2}ASR uses connectionist temporal classification (CTC) for both supervised tasks; Objective Soups uses CTC for ASR and cross-entropy for ST. Original schematic based on \cite{r161} and \cite{r162}.}
\end{figure}

Adaptive weights redistribute influence among supervised tasks, while the acoustic gradient retains coefficient \(\eta\). The constant \(u_\star\) disappears from the update, and each output head receives its own supervised gradient. A finite penalty biases training toward the acoustic constraint; it does not by itself certify feasibility. These are coupled first-order updates, rather than an exact solution of the lower-level problem at every iteration. \href{https://www.isca-archive.org/interspeech_2024/saif24_interspeech.pdf}{M\textsuperscript{2}ASR, Section 3}

The reported static and dynamic variants compare weighting strategies within the joint-training framework. With its 58.4-million-parameter encoder, M\textsuperscript{2}ASR reports high-resource-language average ASR word error rates of 30.0\% for pre-training followed by fine-tuning, 27.5\% for static joint weighting, and 26.4\% for dynamic weighting. Its corresponding translation-output word error rates are 34.9\%, 32.7\%, and 31.9\%. Word error rate (WER) measures word-level substitutions, deletions, and insertions relative to reference length; lower values are better. These averages concern the reported language subsets, and the translation measurements are WER rather than BLEU. \href{https://www.isca-archive.org/interspeech_2024/saif24_interspeech.pdf}{M\textsuperscript{2}ASR, Tables 2--3}

\Subtopic{5.2.2. Hierarchical Multi-Objective Training}

Objective Soups \cite{r162} extends this constrained design by comparing three recipes for multilingual speech processing (MSP): vectorized single-level MSP (VS-MSP), vectorized objectives with a lower-level constraint (VC-MSP), and vectorized multilevel MSP (VM-MSP). Its principal Conformer experiment uses CTC recognition heads, a Transformer translation component trained with cross-entropy, and CPC self-supervision. The five recognition objectives cover English, French, German, Spanish, and Catalan; four additional objectives translate the non-English languages into English. Thus the encoder must accommodate nine supervised losses, in addition to the acoustic objective.

\textbf{Single-level and constrained formulations.} For any positive integer \(r\), let \(\Delta_r\) denote the set of nonnegative real vectors of length \(r\) whose entries sum to one. Let the nonnegative integer \(t\) index training iterations, let \(\alpha_t>0\) be the encoder step size, and let \(\eta_t\geq0\) be the current acoustic penalty. Subscript \(t\) denotes the current parameters or weights, and \(\lambda_{\mathrm u,t}\) denotes the dynamic weight of self-supervision in VS-MSP. Evaluate supervised gradients at \(x_t=(\theta_t,\phi_t)\) and the acoustic gradient at \(\theta_t\). The first two formulations differ as follows:

\Formula{
\begin{aligned}
\text{VS-MSP:}\quad
\theta_{t+1}
&=\theta_t-\alpha_t\left[
\sum_{i=1}^{M}\lambda_{i,t}\nabla_\theta f_i
+\lambda_{\mathrm u,t}\nabla_\theta u\right],
&& (\lambda_{1,t},\ldots,\lambda_{M,t},\lambda_{\mathrm u,t})\in\Delta_{M+1},\\
\text{VC-MSP:}\quad
\theta_{t+1}
&=\theta_t-\alpha_t\left[
\sum_{i=1}^{M}\lambda_{i,t}\nabla_\theta f_i
+\eta_t\nabla_\theta u\right],
&&\lambda_t\in\Delta_M.
\end{aligned}
}

VS-MSP places every loss in one vector objective, so acoustic learning competes for weight with recognition and translation. VC-MSP balances the supervised objectives and retains acoustic learning through a separately controlled penalty. The difference changes the role of self-supervision, even though both methods use a weighted encoder update.

\textbf{Task-based hierarchical optimization.} VM-MSP additionally groups supervised objectives into optimization levels. Let \(\mathcal A\) and \(\mathcal T\) partition the supervised indices into recognition and translation tasks. Let \(a_{i,t}\) for \(i\in\mathcal A\) and \(b_{j,t}\) for \(j\in\mathcal T\) be nonnegative weights summing to one separately within each group. Let \(\rho_t\geq0\) control the translation-group penalty. With recognition at the upper level and translation below it, the reported encoder update has the form

\Formula{
\theta_{t+1}=\theta_t-\alpha_t\left[
\sum_{i\in\mathcal A}a_{i,t}\nabla_\theta f_i
+\rho_t\sum_{j\in\mathcal T}b_{j,t}\nabla_\theta f_j
+\eta_t\nabla_\theta u\right].
}

Swapping the supervised groups gives the other task ordering. Gradient balancing now operates within groups, while penalties control their interaction. The paper calls the lower-to-upper order self-supervision, recognition, translation \textbf{UAS}, and the order self-supervision, translation, recognition \textbf{USA}. These labels describe the hierarchy used in coupled training, not three independently trained models. This is the application-specific modeling choice: recognition and translation can share acoustic features without requiring all of their language-specific losses to participate in one common balancing problem. \href{https://arxiv.org/html/2508.09228v1\#S3}{Objective Soups, Equations 5--11 and Table 1}

Figure 7 compares the three ways of organizing the objectives.

\begin{figure}[!htb]
\centering
\includegraphics[width=.78\linewidth,height=.38\textheight,keepaspectratio]{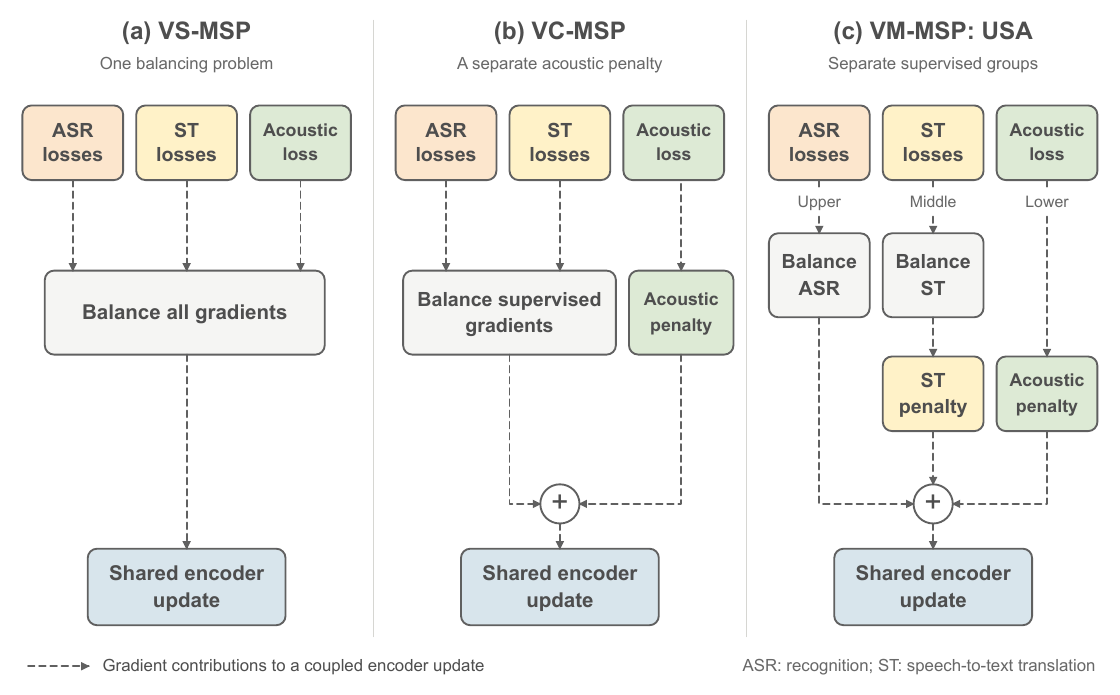}
\FigureText{Figure 7. Three ways to organize multilingual speech objectives. Objective organization in multilingual speech processing (MSP), with automatic speech recognition (ASR), speech-to-text translation (ST), and acoustic learning. (a) Vectorized single-level MSP (VS-MSP) balances all gradients together. (b) Vectorized objectives with a lower-level constraint (VC-MSP) balances supervised gradients and adds an acoustic penalty. (c) Vectorized multilevel MSP (VM-MSP) balances language objectives separately within recognition and translation. The USA hierarchy shown orders self-supervision, translation, and recognition from lower to upper level; swapping the supervised levels gives UAS. All branches contribute to one coupled training update. Original schematic based on \cite{r162}.}
\end{figure}

\textbf{Stochastic gradient weighting.} The training methods use MoDo to estimate min-norm gradient weights. Let \(r\) be the number of objectives in the current balancing subproblem, let \(D\) be the number of parameter coordinates used in the weight calculation, and let \(G(x)\in\mathbb R^{D\times r}\) collect the corresponding gradients as columns. The full-parameter formulation uses \(D=n\); restricting the calculation to selected encoder layers reduces \(D\). Write \(\lambda\in\Delta_r\) for the weights of this subproblem, and let \(\|\cdot\|_2\) denote the Euclidean norm. The ideal weight subproblem minimizes \(\tfrac12\|G(x)\lambda\|_2^2\). At iteration \(t\), let \(\widehat G_{t,1}\) and \(\widehat G_{t,2}\) be independent unbiased estimates of \(G(x_t)\) conditional on the current parameters, let \(\kappa_t>0\) be the weight step size, and let \(\Pi_{\Delta_r}\) denote Euclidean projection onto the simplex. MoDo uses

\Formula{
\lambda_{t+1}=\Pi_{\Delta_r}\!\left[
\lambda_t-\kappa_t(\widehat G_{t,1})^\top\widehat G_{t,2}\lambda_t
\right].
}

The independent estimates make the cross-product unbiased for the population gradient Gram matrix; squaring one noisy estimate would introduce a covariance term. VS-MSP includes the acoustic objective in this balancing problem. In the operational VC-MSP and VM-MSP updates above, supervised objectives are balanced and the acoustic gradient is added separately as a penalty; VM-MSP also balances the supervised groups separately. Accordingly, the published pseudocode samples unlabeled data twice for VS-MSP and once for VC-MSP and VM-MSP. This sampling distinction matters when translating a deterministic min-norm solver into speech-model training. The stochastic implementation should not be interpreted as an exact common-descent guarantee at every update. \href{https://arxiv.org/html/2508.09228v1\#S3.SS1}{Objective Soups, Equation 4 and Algorithms 1--3}

\Subtopic{5.2.3. Empirical Trade-offs and Training Cost}

The main CoVoST-2 comparison holds the model family fixed and changes the training method. Table 5 gives the paper's reported averages for the 150-million-parameter Conformer. WER averages cover the five recognition languages; BLEU, a translation-quality score for which higher values are better, averages the four translation directions. Including static and joint-training controls helps distinguish the benefit of concurrent training from that of the proposed objective organization. Objective Soups, Table 2 \cite{r162}

\Needspace{8.5\baselineskip}
\emph{Table 5. Recognition and translation on CoVoST-2 with a 150-million-parameter Conformer. Values are reported averages from \cite{r162}, Table 2; lower WER and higher BLEU are preferred.}

\begingroup
\footnotesize
\setlength{\tabcolsep}{3pt}
\renewcommand{\arraystretch}{1.16}
\begin{longtable}{@{}>{\raggedright\arraybackslash}p{\dimexpr(\linewidth-4\tabcolsep)*44/100\relax}>{\raggedright\arraybackslash}p{\dimexpr(\linewidth-4\tabcolsep)*27/100\relax}>{\raggedright\arraybackslash}p{\dimexpr(\linewidth-4\tabcolsep)*29/100\relax}@{}}
\toprule
\textbf{Training method} & \textbf{Mean recognition WER} & \textbf{Mean translation BLEU} \\
\midrule\endhead
\bottomrule\endfoot
Two-stage pre-training and fine-tuning & 20.5\% & 26.5 \\\addlinespace[3pt]
Two-stage static weighting & 20.4\% & 26.6 \\\addlinespace[3pt]
Joint training & 19.8\% & 27.5 \\\addlinespace[3pt]
VS-MSP & 19.7\% & 27.4 \\\addlinespace[3pt]
VC-MSP & 19.2\% & 28.1 \\\addlinespace[3pt]
VM-MSP, UAS & 18.4\% & 28.7 \\\addlinespace[3pt]
VM-MSP, USA & 18.7\% & 28.9 \\\addlinespace[3pt]
VM-MSP, efficient variant & 18.4\% & 28.8 \\
\end{longtable}
\endgroup

The reported VS-MSP averages are close to those of joint training, so the largest gains occur in the constrained and hierarchical formulations. Both variants improve the reported averages relative to the two-stage baseline. UAS and USA favor different metrics: UAS has lower WER, while USA has higher BLEU. The table supports a useful hierarchy in these experiments, without establishing that one order is uniformly best.

\textbf{Penalty sensitivity.} On the 83-million-parameter model, reducing the penalty increase from 0.02 to 0.002 per epoch changes UAS from 23.6\% WER and 24.6 BLEU to 25.5\% WER and 25.3 BLEU. Recognition worsens while translation improves. Under USA, the same schedule change moves WER from 23.9\% to 23.1\% and BLEU from 24.9 to 23.3. These results show that the penalty schedule changes the recognition--translation trade-off even when the hierarchy is fixed. \href{https://arxiv.org/html/2508.09228v1\#S4}{Objective Soups, Table 4}

\textbf{Computational efficiency.} The authors screen encoder layers for negative pairwise gradient cosine similarities during the first 20 epochs, reporting persistent conflict in roughly 20--30\% of backbone layers. The efficient variant uses selected-layer gradient information to compute the balancing weights while continuing model training. This reduces the size of the gradient-balancing calculation; it does not require freezing all other layers. Table 6 reports the corresponding resource measurements.

\Needspace{8.5\baselineskip}
\emph{Table 6. GPU memory and training time per epoch for the two-stage baseline and dynamic-weighting implementations. From \cite{r162}, Table 5.}

\begingroup
\footnotesize
\setlength{\tabcolsep}{3pt}
\renewcommand{\arraystretch}{1.16}
\begin{longtable}{@{}>{\raggedright\arraybackslash}p{\dimexpr(\linewidth-4\tabcolsep)*46/100\relax}>{\raggedright\arraybackslash}p{\dimexpr(\linewidth-4\tabcolsep)*25/100\relax}>{\raggedright\arraybackslash}p{\dimexpr(\linewidth-4\tabcolsep)*29/100\relax}@{}}
\toprule
\textbf{Training implementation} & \textbf{GPU memory} & \textbf{Time per epoch} \\
\midrule\endhead
\bottomrule\endfoot
Two-stage baseline & 12.5 GB & 3.5 hours \\\addlinespace[3pt]
Full dynamic weighting & 14.7 GB & 4.1 hours \\\addlinespace[3pt]
Efficient weighting & 12.8 GB & 3.7 hours \\
\end{longtable}
\endgroup

The resource measurements in Table 6 and the efficient variant's accuracy in Table 5 quantify the cost--performance trade-off. As with representation-level balancing in recommender systems, selecting the gradient information used to determine weights can reduce overhead. Here the selection is based on where acoustic-task conflict occurs in the encoder. \href{https://arxiv.org/html/2508.09228v1\#S4.SS7}{Objective Soups, Section 4.7 and Table 5}

\Subtopic{5.2.4. Preference-Guided Speech LLM Adaptation}

EA-SURF \cite{r163} addresses a complementary problem: adapting a speech large language model (LLM) to a specified preference among recognition, timestamp prediction, and translation. Its model uses a frozen acoustic encoder and a frozen base LLM, with a trainable speech adapter and low-rank adaptation modules totaling 81 million trainable parameters. Timestamp targets interleave words with their end times. All three training objectives are token cross-entropies; WER, timing error, and BLEU are evaluation metrics.

The key distinction is between \textbf{requested task priorities and loss weights}. For this model, let \(n_{\mathrm L}\) be the positive integer counting trainable parameters, and let \(x_{\mathrm L}\in\mathbb R^{n_{\mathrm L}}\) collect them. Let \(L(x_{\mathrm L})=(L_1(x_{\mathrm L}),L_2(x_{\mathrm L}),L_3(x_{\mathrm L}))\in\mathbb R^3\) collect the recognition, timestamp, and translation losses in that order, with \(j\in\{1,2,3\}\) indexing these tasks. Let \(v\in\Delta_3\), with \(v_j>0\) for every task, be the requested preference, and let \(w\in\Delta_3\) be the training weights in the linear scalarization \(\sum_{j=1}^3w_jL_j(x_{\mathrm L})\). Setting \(w=v\) need not produce the desired compromise.

EA-SURF instead measures the model relative to specialist anchors. Let \(e_j\in\mathbb R^3\) be the full loss vector of a model trained predominantly for task \(j\). Define \(d_j(x_{\mathrm L})\) as its Euclidean distance from the current loss vector, \(q_j(x_{\mathrm L})\) as its share of the total distance, and \(q_j^\star(v)\) as the requested distance share. With \(h\in\{1,2,3\}\) a summation index and a positive total distance, these quantities are

\Formula{
d_j(x_{\mathrm L})=\|L(x_{\mathrm L})-e_j\|_2,
\qquad
q_j(x_{\mathrm L})=\frac{d_j(x_{\mathrm L})}{\sum_{h=1}^3d_h(x_{\mathrm L})},
\qquad
q_j^\star(v)=\frac{1-v_j}{2}.
}

Greater priority means a smaller target distance share from that task's specialist. For example, preference \((0.4,0.4,0.2)\) maps to distance shares \((0.3,0.3,0.4)\). These targets describe geometry in training-loss space; they do not prescribe numerical WER or BLEU values.

For this algorithm, let the nonnegative integer \(t\) index outer weight-adjustment rounds, and write \(x_{\mathrm L,t}\) and \(w_t\) for the parameters and training weights at round \(t\). Let \(\epsilon_0>0\) stabilize ratios, and let \(\tau\in(0,1]\) be an adjustment gain. Define the current-to-target ratio \(r_{j,t}\) and the next weight by

\Formula{
r_{j,t}=\frac{q_j(x_{\mathrm L,t})+\epsilon_0}{q_j^\star(v)+\epsilon_0},
\qquad
w_{j,t+1}=\frac{w_{j,t}(r_{j,t})^\tau}{\sum_{h=1}^3w_{h,t}(r_{h,t})^\tau}.
}

Starting from \(w_0=v\), the method multiplies each weight by its current-to-target distance-share ratio raised to the adjustment gain, renormalizes the weights, and continues training the same model. A larger ratio gives that task a larger multiplicative adjustment. Task sampling remains fixed. EA-SURF adjusts scalarization weights using measured training-loss geometry, whereas MoDo computes weights from gradient interactions. EA-SURF, Sections 3.1--3.2 \cite{r163}

Figure 8 summarizes this preference-calibration loop.

\begin{figure}[!htb]
\centering
\includegraphics[width=.78\linewidth,height=.38\textheight,keepaspectratio]{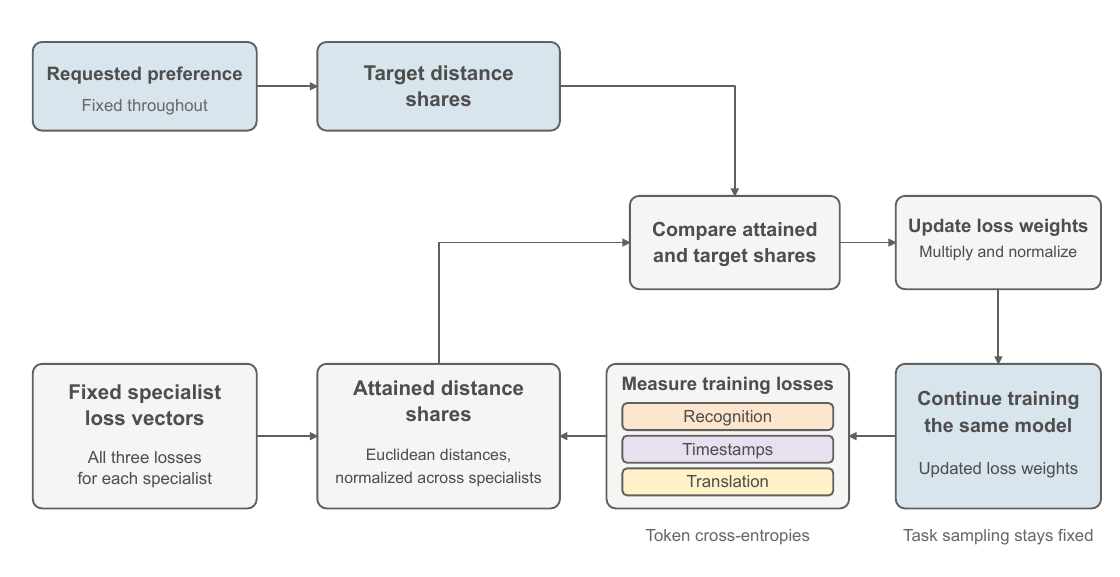}
\FigureText{Figure 8. Preference calibration during speech-model adaptation. EA-SURF converts a fixed request into target distance shares and compares them with the shares attained by the current model. Each attained share is the Euclidean distance to one of three fixed specialist loss vectors, divided by the sum of the three distances. Every loss vector contains token cross-entropies for recognition, timestamp prediction, and translation. Initial loss weights equal the requested preference. Subsequent feedback rounds adjust and normalize the weights, then continue training the same model. The preference request, specialist anchors, and task sampler remain fixed. Original schematic based on \cite{r163}.}
\end{figure}

Across six preference requests, EA-SURF reduces mean accumulated averaging shift (AAS), the reported timestamp-error metric, from 46.6 to 39.2 milliseconds and increases endpoint-inclusive normalized hypervolume, a summary of the attained trade-off set relative to a reference point, from 0.519 to 0.612. Mean BLEU improves by 0.45, while mean recognition WER worsens by 0.16 percentage points. These are trade-offs, rather than uniform task improvements. The comparison also requires three reusable specialist-training runs in addition to request-level adaptation; the reported requests are single runs, not repeated-seed uncertainty estimates. Its preference-realizability and fixed-point results are conditional and do not establish convergence of the finite-budget adaptive procedure. EA-SURF, Section 4 and Table 2 \cite{r163}

Together, these applications expose distinct controls over a shared speech model: an acoustic penalty discourages degradation of representation quality, grouped gradient balancing changes how task conflicts are handled, and preference calibration adjusts the attained compromise. Their effectiveness should be evaluated through recognition, translation, timing, and training-cost measurements appropriate to the particular formulation.

\begingroup
\setlength{\intextsep}{\textfloatsep}
\setlength{\parskip}{5pt plus 1pt minus 1pt}
\Topic{5.3 Networking Applications}\label{sec:5.3}

\Subtopic{5.3.1 Background}

Wireless networks connect devices over shared communication channels, requiring coordination of transmission decisions to use limited resources efficiently. Improving one device's performance may reduce the transmission opportunities available to others, creating trade-offs among device-level objectives and network-wide criteria such as throughput, information freshness, and fairness. This distributed decision-making structure naturally motivates multi-agent reinforcement learning (MARL), which enables devices to learn transmission policies through interaction with the network. When agents jointly optimize an aggregation of their individual returns, cooperative MARL can be interpreted as solving a scalarized MOO problem. We next review two representative works that illustrate this connection in wireless random access networks.

\Subtopic{5.3.2 Cooperative MARL for Wireless Network Optimization}

\textbf{Consensus-based decentralized MARL.} Oh et al. \cite{r164} develop a decentralized actor--critic framework in which each device learns when to transmit or wait based on its observations and interaction history. Each device receives a local reward defined as a negative weighted sum of its normalized queue length and the time since its last successful transmission, encouraging timely transmissions and reduced queue backlogs. Neighboring devices exchange only scalar rewards through average consensus to estimate the network-wide reward, which guides local actor and critic updates without centralized training or critic-parameter exchanges. The paper provides finite-time convergence bounds and reports improvements in throughput and transmission fairness. From an MOO perspective, the reward design combines two levels of scalarization: weighting performance criteria within each device and averaging rewards across devices. This produces a shared optimization criterion that coordinates competing transmission demands.

\begin{figure}[!htb]
\centering
\includegraphics[width=.74\linewidth,height=.38\textheight,keepaspectratio]{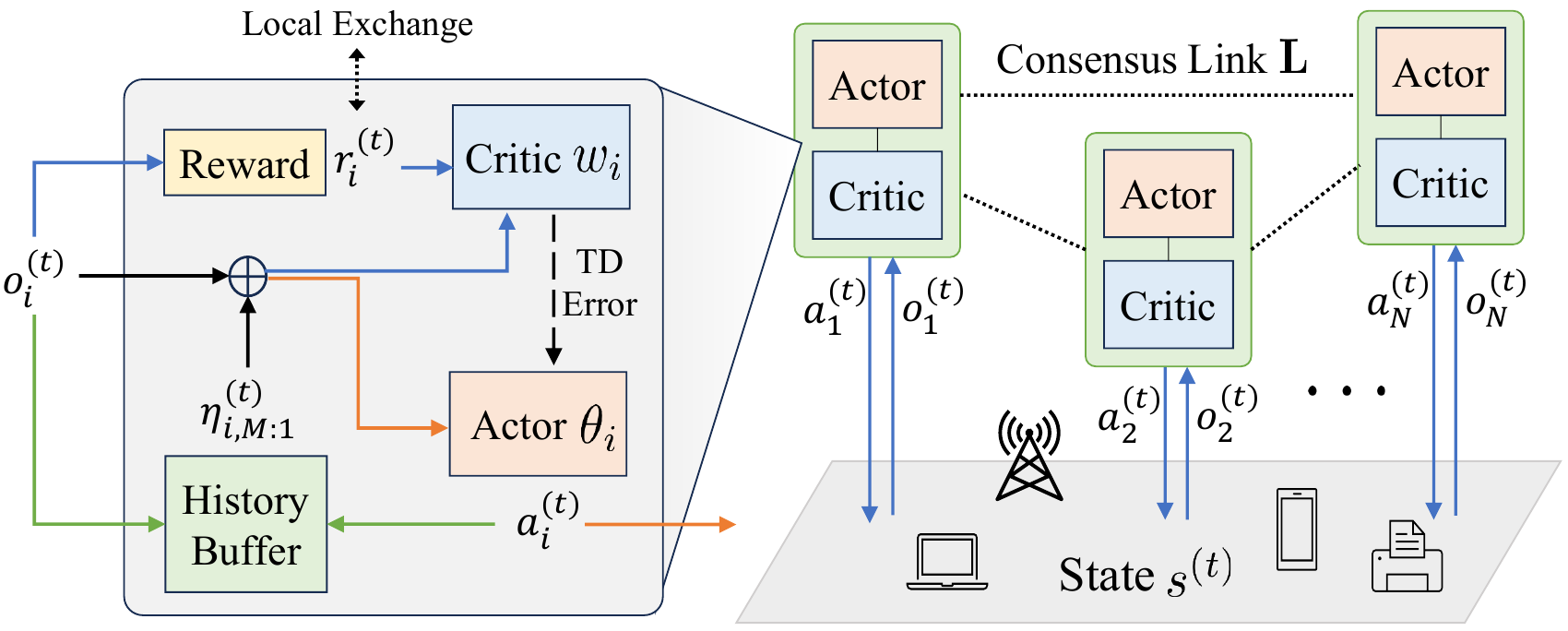}

\end{figure}

\textbf{Foundation model-aided MARL.} Building on this framework, \cite{r165} address the training overhead associated with adapting MARL to different network objectives. They pretrain a reward-agnostic foundation model through forward-dynamics prediction, learning representations of network dynamics from observation--action sequences without reward labels. During online learning, the pretrained model remains frozen as the critic backbone, while a task-specific head learns value estimates and the actor updates its transmission policy. The framework retains local reward consensus and supports three downstream tasks: minimizing worst-case age of information (Fair-AoI), maximizing sum-rate subject to minimum per-device rate requirements (Max-rate), and maximizing the minimum device throughput (Fair-rate). These tasks encode different priorities concerning efficiency and fairness and are optimized separately. The paper provides finite-time analysis with nonlinear value approximation and demonstrates faster online learning with comparable final performance. For MOO, its central relevance is the reuse of network representations across different objective formulations, providing a foundation for learning policies under varying performance preferences.

\begin{figure}[!htb]
\centering
\includegraphics[width=.76\linewidth,height=.38\textheight,keepaspectratio]{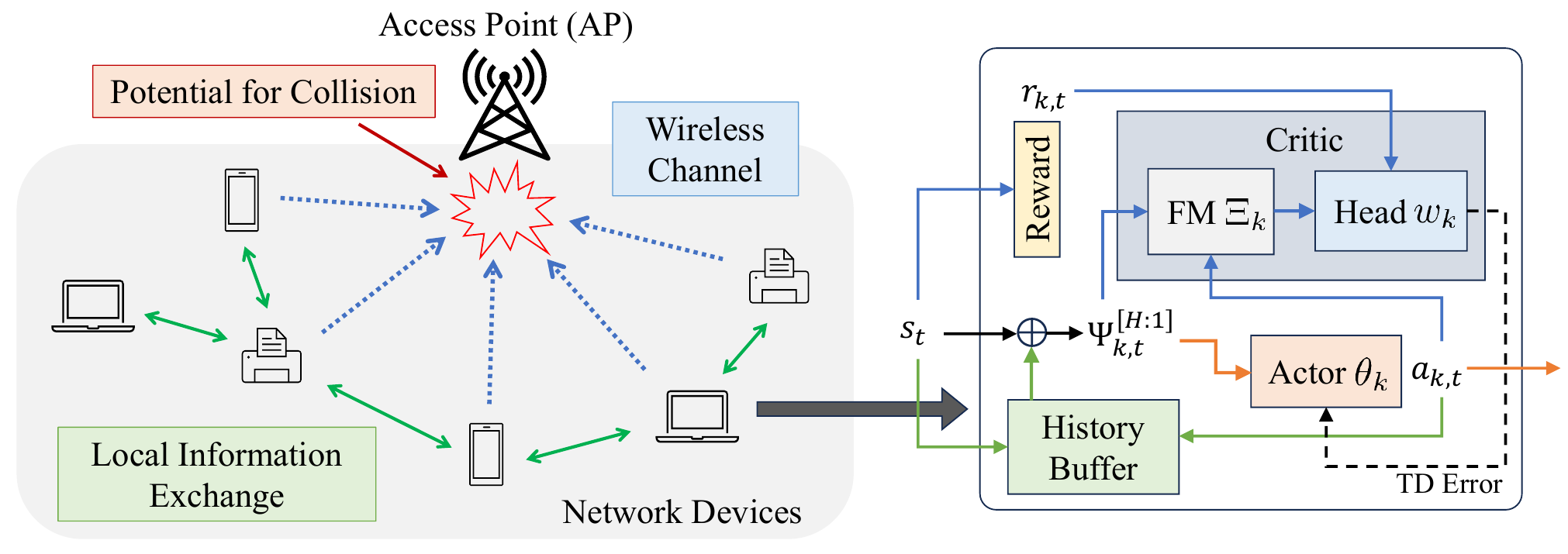}

\end{figure}

\Subtopic{5.3.3 Extensions toward Explicit MOO Framework}

These studies motivate extensions that explicitly characterize trade-offs among competing objectives. One promising direction is to retain device returns or network performance criteria as a vector objective and apply preference-guided scalarization or multi-objective policy-gradient methods to seek policies representing different trade-offs, while incorporating service requirements as constraints. The reward-agnostic backbone could further support objective-specific value heads and policies conditioned on user preferences, potentially reducing the cost of exploring the Pareto front. A key challenge is to preserve objective-specific information during decentralized coordination and establish convergence guarantees that account for communication errors and representation approximation.

\Topic{5.4 LLM Unlearning}\label{sec:5.4}

\Subtopic{5.4.1 Background}

LLM unlearning is an emerging paradigm in machine learning that aims to mitigate risks such as privacy breaches, toxic outputs, and copyright infringement by removing undesirable knowledge from models while maintaining safe, compliant, and useful model behavior.

Several benchmarks are widely used to evaluate LLM unlearning methods, including TOFU \cite{r166}, MUSE \cite{r167}, and WMDP \cite{r168}. These benchmarks assess how effectively models forget targeted information while preserving knowledge and capabilities unrelated to the unlearning targets. Common evaluation metrics include ROUGE-L scores, question-answering accuracy, answer probabilities, and truth ratios, which capture complementary aspects of forgetting efficacy and utility preservation.

\endgroup
\Needspace{10\baselineskip}
\Subtopic{5.4.2 Multi-Objective Approaches to LLM Unlearning}

Indeed, LLM unlearning naturally involves \emph{competing} objectives: on the one hand, it seeks to remove undesirable knowledge to reduce the associated risks; on the other hand, it must preserve model utility. These objectives can conflict because the knowledge targeted for removal may also include useful basic knowledge, and thus removing it can degrade the LLM's performance even on questions unrelated to the unlearning target. Prior work does not explicitly incorporate MOO techniques but still aims to balance the forget and retain gradients \cite{r169}; \cite{r170}; \cite{r171}. Recently, several MOO-based LLM unlearning methods are proposed to systematically address the problem.

Recent studies explicitly adopt multi-objective optimization to balance \emph{forgetting} and \emph{retaining} in LLM unlearning. Jin et al. \cite{r172} formulate unlearning as a two-task optimization problem that minimizes the retain loss while maximizing the forget loss. Their normalized gradient difference (NGDiff) method normalizes the two gradients before taking their difference, dynamically balancing their directions. Pan et al. \cite{r173} formulate a three-objective problem comprising an unlearning cross-entropy loss, a retain cross-entropy loss, and a KL-divergence term that preserves the original model's output distribution on retain data. Their Dual Space Multiple Gradient Descent Algorithm (DS-MGDA) combines projected objective gradients to construct a common descent direction under appropriate rank conditions. Despite these algorithmic differences, both methods primarily balance forgetting against retention. However, balancing these objectives alone does not ensure the preservation of neighboring-domain knowledge or robustness to adversarial probing. Moreover, their update rules do not explicitly incorporate user-specified preferences over competing objectives, limiting direct control over the desired trade-offs. Although these works discuss Pareto optimality or stationarity, they do not establish any finite-time convergence rates for their proposed unlearning algorithms.

\Subtopic{5.4.3 CLEAR: Preference-Guided Constrained Multi-Objective Unlearning}

To address these limitations, CLEAR~\cite{r187} formulates LLM unlearning as a \emph{constrained} multi-objective optimization problem encompassing target forgetting, general retention, neighboring-domain preservation, and robustness to prefilling attacks:

\Formula{
\begin{aligned}
\min_{\theta}\quad
\mathbf{f}(\theta)
&=
\big[
f_{\mathrm{fg}}(\theta),
f_{\mathrm{rt}}(\theta),
f_{\mathrm{nbr}}(\theta),
f_{\mathrm{rob}}(\theta)
\big]^{\top},
\quad\text{s.t.}\quad
f_i(\theta)
\le \delta_i,\quad \forall i\in\mathcal{I},
\end{aligned}
}

where \(f_i\) denotes the loss associated with the \(i\)-th objective, \(\mathcal{I}:=\{\mathrm{fg},\mathrm{rt},\mathrm{nbr},\mathrm{rob}\}\), and \(\delta_i\) specifies the corresponding \emph{task-level} tolerance. Notably, (i) the tolerances \(\delta_i\) are tunable, allowing users to specify acceptable thresholds for individual objectives; and (ii) although no finite set of objectives can capture every aspect of LLM unlearning, the numerical results suggest that these four objectives provide a representative selection and that optimizing them can also yield favorable performance in neighboring domains.

To solve this constrained MOO problem, CLEAR applies weighted-Chebyshev scalarization with an explicit user preference vector. It then establishes the first finite-time convergence guarantee for LLM unlearning, showing that the KKT residual decreases at a rate of \(\mathcal{O}(T^{-\frac{1}{2}})\). Moreover, by varying the preference vector over the simplex, users can approximate the Pareto front and select a solution that best reflects their preferences.

\begin{figure}[!htb]
\centering
\includegraphics[width=.74\linewidth,height=.38\textheight,keepaspectratio]{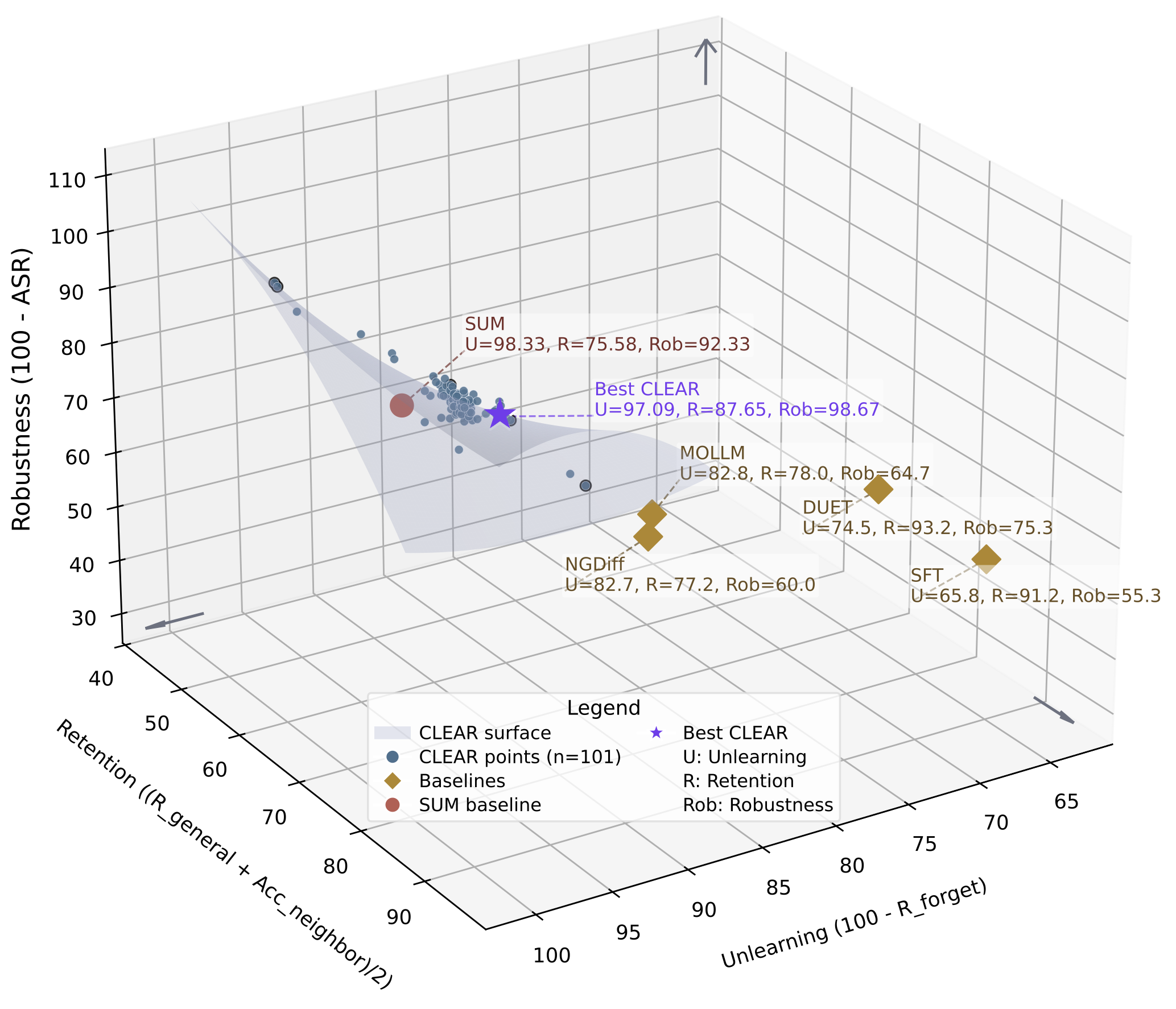}

\end{figure}

\FloatBarrier\Needspace{10.5\baselineskip}
\Topic{5.5. Multi-Objective Reinforcement Learning}\label{sec:5.5}

\Subtopic{The sequential structure of MORL}

\begin{DefinitionBox}
MORL retains the abstract objective \(F(x)=(f_1(x),\ldots,f_M(x))^\top\) and the Pareto-stationarity geometry of \hyperref[sec:pareto-stationarity]{Section 1}. Its additional structure lies in \textbf{how a policy generates the objectives, the data, and the gradient estimates}. An action affects both the current reward vector and the future states in which all subsequent rewards are collected.
\end{DefinitionBox}

\Detail{One policy generates a vector of long-term returns}

Consider a discounted MDP with finite state and action spaces \(\mathcal S\) and \(\mathcal A\), transition kernel \(P(s'\mid s,a)\), initial-state distribution \(\mu\), bounded reward vector \(r(s,a)=(r_1(s,a),\ldots,r_M(s,a))^\top\), and discount \(\gamma\in[0,1)\). Following Section 1, \(x\in\mathbb R^n\) is the decision variable, \(m\in[M]\) indexes objectives, and all objectives are minimized. Here \(x\) parameterizes a differentiable policy \(\pi_x(a\mid s)\), and

\Formula{
f_m(x)=-J_m(x),
\qquad
J_m(x)=\mathbb E_{\mu,P,\pi_x}\!\left[\sum_{\ell=0}^{\infty}\gamma^\ell r_m(s_\ell,a_\ell)\right].
}

All \(M\) return components arise from the \textbf{same controlled trajectory}. Thus, the policy cannot choose a separate state-visitation pattern for each objective: reducing energy use now, for example, can change which states are reached and what future task rewards are achievable.

\Detail{The decision variable also controls the sampling distribution}

Define the normalized discounted state--action occupancy

\Formula{
\nu_x(s,a)=(1-\gamma)\sum_{\ell=0}^{\infty}\gamma^\ell
\Pr_{\mu,P,\pi_x}(s_\ell=s,a_\ell=a).
}

Then

\Formula{
f_m(x)=-\frac{1}{1-\gamma}\sum_{s,a}\nu_x(s,a)r_m(s,a).
}

The dependence on \(x\) enters through the trajectory distribution itself. These occupancies obey the common flow constraints

\Formula{
\sum_a\nu_x(s,a)
=(1-\gamma)\mu(s)
+\gamma\sum_{s',a'}P(s\mid s',a')\nu_x(s',a'),
\qquad s\in\mathcal S.
}

Although the returns are linear in occupancy, the map \(x\mapsto\nu_x\) induced by a policy parameterization is generally nonlinear. Section 1 abstracts this structure into the functions \(f_m\) and assumes their exact gradients are available. In model-free MORL, even evaluating these functions requires interacting with an environment or using previously collected trajectories. Updating \(x\) changes the distribution needed for the next evaluation; reusing old data requires accounting for that distribution mismatch.

\Detail{Actor--critic gradients use policy-dependent value functions}

For each reward component, the action-value function satisfies the Bellman equation

\Formula{
Q_m^x(s,a)=r_m(s,a)
+\gamma\,\mathbb E_{s'\sim P(\cdot\mid s,a),\,a'\sim\pi_x(\cdot\mid s')}
\bigl[Q_m^x(s',a')\bigr].
}

For a differentiable policy with positive action probabilities, the policy-gradient theorem \cite{r186} gives

\Formula{
g_m(x):=\nabla f_m(x)
=-\frac{1}{1-\gamma}
\mathbb E_{(s,a)\sim\nu_x}
\left[\nabla_x\log\pi_x(a\mid s)\,Q_m^x(s,a)\right].
}

The factor \(1/(1-\gamma)\) matches the normalized occupancy above. This expression accounts for the policy's effect on future visitation. Replacing \(Q_m^x\) by an approximate critic provides an actor-gradient estimate; the ordinary actor update does not additionally differentiate through the critic-fitting procedure.

For fixed \(x\), the \(M\) Bellman equations share the same transition operator and policy, while their reward components can be evaluated separately. Their coupling comes from the shared actor: changing \(x\) can change all the value functions and the data distribution used to learn them.

\Detail{Actor updates, critic tracking, and gradient balancing interact}

Let \(Q_m(s,a;z_{m,t})\) be the current critic for objective \(m\). Conditional on the current actor and critic parameters, even ideal sampling from \(\nu_{x_t}\) leaves an actor-gradient bias due to critic error:

\Formula{
e_{m,t}^{\mathrm{critic}}
=-\frac{1}{1-\gamma}
\mathbb E_{\nu_{x_t}}\!\left[
\nabla_x\log\pi_{x_t}(a\mid s)
\bigl(Q_m(s,a;z_{m,t})-Q_m^{x_t}(s,a)\bigr)
\right].
}

The critic is tracking a moving Bellman fixed point. Trajectory samples are also temporally dependent, and gradients for different reward components can have correlated errors because they use the same transitions. These are structural estimation issues that the exact-gradient formulation in Section 1 leaves implicit.

An MGDA-style actor update uses Section 1's sign convention,

\Formula{
\widehat d_t=-\sum_{m\in[M]}\widehat\lambda_{m,t}\widehat g_{m,t},
\qquad x_{t+1}=x_t+\alpha_t\widehat d_t,
}

where \(\widehat\lambda_t\in\Delta_M\) balances the estimated gradients. But now a critic error can change both an individual gradient and the weights assigned to all gradients. Adaptive aggregation adds its own bias, already discussed in the \hyperref[sec:stochastic-mgda]{stochastic-methods section}, on top of critic tracking and dependent sampling. MORL analysis must therefore control these errors together and relate them to environment-interaction cost.

\Detail{MoCo: tracking the critic, the gradients, and their combination}

The actor--critic remark in MoCo, Section 3.2 \cite{r019} motivates the paper's abstract nested model

\Formula{
f_m(x)=\varphi_m\bigl(x,z_m^\star(x)\bigr),
\qquad
z_m^\star(x)=\operatorname*{argmin}_z\ell_m(x,z),
\qquad m\in[M].
}

Here \(\varphi_m\) denotes an outer objective, while \(\ell_m\) is an inner fitting objective. The actor--critic interpretation associates the inner variable with policy evaluation: the critic should approach a policy-dependent target before its output is used to estimate the actor gradient. The model assumes \(\ell_m(x,\cdot)\) is strongly convex. It is an analysis template, rather than a Bellman-specific derivation for arbitrary neural critics. Its implicit-hypergradient estimator is distinct from the ordinary policy-gradient evaluation above.

The source makes the resulting \textbf{four coupled quantities} explicit: actor parameters \(x_t\), inner estimates \(z_{m,t}\), gradient trackers \(y_{m,t}\), and combination weights \(\lambda_t\). Using Section 1's dimensions and direction convention, its recursions can be written as follows.

\begin{enumerate}
\item \textbf{Update the inner estimates.} In the abstract nested algorithm, one stochastic fitting step is

\Formula{
z_{m,t+1}=z_{m,t}-\beta_t\widehat\nabla_z\ell_m(x_t,z_{m,t}).
}

Its inexact outer-gradient estimator, denoted by \(h_{m,t}\), uses \(z_{m,t}\), the pre-update inner estimate in the source's formula. In actor--critic learning, the analogous estimation issue is that the available critic is an approximation to the current policy's value function. The precise actor estimator depends on the RL algorithm.

\item \textbf{Track each objective's gradient before combining objectives.} MoCo maintains

\Formula{
y_{m,t+1}=\Pi_{\mathcal Y_m}
\left[(1-\beta_t)y_{m,t}+\beta_t h_{m,t}\right],
\qquad
Y_t=[y_{1,t},\ldots,y_{M,t}]\in\mathbb R^{n\times M},
}

where \(\mathcal Y_m=\{y:\|y\|\leq B_m\}\) is a ball containing the true gradients under the bounded-gradient assumption. The manuscript uses the same \(\beta_t\) for inner fitting and gradient tracking. This corrects the gradient information entering the combination step; it does not merely average the final actor updates.

\item \textbf{Update the combination weights and actor.} With \(\kappa_t\) denoting the weight step size, to distinguish it from the RL discount \(\gamma\), the source's updates become

\Formula{
\lambda_{t+1}=\Pi_{\Delta_M}
\left[\lambda_t-\kappa_t(Y_t^\top Y_t+\rho I)\lambda_t\right],
\qquad
d_t=-Y_t\lambda_t,
\qquad
x_{t+1}=x_t+\alpha_t d_t.
}

These formulas use \(Y_t\) and \(\lambda_t\) for the actor step, as in the manuscript. The displayed actor update specializes its projected update to Section 1's unconstrained setting. The regularizer \(\rho>0\) makes the weight subproblem strongly convex and stabilizes its moving solution; this perturbs the unregularized MGDA weights, so its choice must also enter the convergence analysis.
\end{enumerate}

This mechanism exposes an RL-specific chain of errors. An actor update moves the critic target and the visitation distribution; critic lag affects \(h_{m,t}\); the gradient trackers must follow the changing true gradients; and their errors alter both the direction and the combination weights. Gradient correction therefore operates alongside policy evaluation and data collection, rather than replacing them.

\textbf{How the relative update speeds enter.} The manuscript's appendix bounds inner tracking error under its strong-convexity, smoothness, and moment assumptions. For horizon-dependent constant steps \(\alpha\) and \(\beta\) over \(T\) iterations, its intermediate calculation has the form

\Formula{
\frac1T\sum_{t=0}^{T-1}\mathbb E\|z_{m,t}-z_m^\star(x_t)\|^2
=\mathcal O\!\left(
\frac{1}{T\beta}+\beta+\alpha+\frac{\alpha^2}{\beta^2}
\right).
}

The terms reflect initial tracking error, stochastic fitting noise, and movement of the inner target as the actor changes. In particular, the ratio \(\alpha/\beta\) shows why moving the actor too quickly can prevent accurate policy evaluation. This is conditional nested-model analysis; it does not establish the same bound for nonlinear SAC critics with replay data. A fixed regularizer or persistent critic error also cannot be assumed to recover the exact MGDA direction asymptotically.

\textbf{What the RL experiment establishes.} The source's RL appendix uses \href{https://github.com/facebookresearch/mtrl}{MTRL} with SAC on Meta-World MT10: two million training steps, batch size 1280, evaluation every 10,000 steps, and five random seeds. These objectives correspond to different tasks with shared learned parameters, rather than reward channels on one common trajectory. Reported best average test success during training is:

\begingroup
\footnotesize
\setlength{\tabcolsep}{3pt}
\renewcommand{\arraystretch}{1.16}
\begin{longtable}{@{}>{\raggedright\arraybackslash}p{\dimexpr(\linewidth-2\tabcolsep)*48/100\relax}>{\raggedright\arraybackslash}p{\dimexpr(\linewidth-2\tabcolsep)*52/100\relax}@{}}
\toprule
\textbf{Method} & \textbf{Success, mean \(\pm\) standard error} \\
\midrule\endhead
\bottomrule\endfoot
Multi-task SAC & \(0.49\pm0.073\) \\\addlinespace[3pt]
CAGrad & \(0.83\pm0.045\) \\\addlinespace[3pt]
MoCo & \(0.75\pm0.050\) \\\addlinespace[3pt]
CAGrad + MoCo correction & \(0.86\pm0.022\) \\
\end{longtable}
\endgroup

\begin{ExampleBox}
The combined method has a higher reported point estimate than CAGrad, while MoCo alone is below CAGrad. This supports studying gradient correction together with conflict handling in multi-task actor--critic learning. It does not establish statistical significance, a neural-SAC convergence theorem, or Pareto-front coverage. MOAC \cite{r009} provides a complementary analysis directly organized around Markovian actor--critic estimation.
\end{ExampleBox}

Algorithmic comparisons with other stochastic MOO methods remain in the \hyperref[sec:inexact-mgda]{stochastic-methods section}.

%% file: references.tex
\phantomsection\addcontentsline{toc}{section}{References}
\begingroup\small
\renewcommand{\refname}{\sffamily\color{Ink}References}

\endgroup